\documentclass[10.8pt,letterpaper,onecolumn]{mystyle}

\usepackage{url}
\usepackage{xspace}
\usepackage{graphicx}
\usepackage{subcaption}
\usepackage{listings}
\usepackage{xcolor}
\usepackage{titletoc}
\usepackage{amsmath}
\usepackage{lineno}
\usepackage[export]{adjustbox}
\usepackage{bm}
\usepackage{booktabs}
\usepackage{balance}
\usepackage{color}
\usepackage{dsfont}
\usepackage{esvect}
\usepackage{float}
\usepackage{graphicx}
\usepackage{pifont}
\usepackage{import}
\usepackage{mathtools}
\usepackage{multirow}
\usepackage{stackengine}
\usepackage{stmaryrd}
\usepackage{systeme}
\usepackage{soul}
\usepackage{tabularx}
\usepackage{url}
\usepackage{tikz}
\usetikzlibrary{tikzmark}
\usetikzlibrary{calc}
\usepackage[normalem]{ulem}
\usepackage{enumitem}
\usepackage{scalerel}
\usepackage{wrapfig}

\usepackage{fontawesome5}
\usepackage{enumitem}
\usepackage{twemojis}
\usepackage{algorithm}
\usepackage{tikz}
\usepackage{etoolbox}
\usepackage{wrapfig}
\usepackage{algpseudocode}
\usepackage{xcolor} 
\definecolor{commentblue}{RGB}{40,110,130} 
\newcommand{\algcomment}[1]{\hspace{0.7em}\textcolor{commentblue}{\(\triangleright\) #1}}
\usepackage{pifont}
\usepackage{dsfont}  % \mathds{1}: the indicator (\mathbb has no digits)
\usepackage{adjustbox}
\newcommand{\method}{CAB\xspace}
\newcommand{\SCP}{SC$^2$-PCR\xspace}
\newcommand{\X}{$\times$\xspace}
\newcommand{\pp}{\,pp\xspace}

\newenvironment{fitbox}{\adjustbox{max width=\linewidth}\bgroup}{\egroup}  % shrinks a table only if too wide
\makeatletter
\newcommand{\defval}[2]{\@namedef{val@#1}{#2}}
\newcommand{\val}[1]{\@ifundefined{val@#1}{\textbf{\textcolor{red}{??\detokenize{#1}}}}{\@nameuse{val@#1}}}
\makeatother
\defval{A.full.lo.accept_or_giveup.ce}{1,668}
\defval{A.full.lo.accept_or_giveup.frontier}{\ensuremath{-}1.0}
\defval{A.full.lo.accept_or_giveup.ub}{1.5}
\defval{A.full.lo.anytime.ce}{2,280}
\defval{A.full.lo.anytime.ceratio}{1.51}
\defval{A.full.lo.anytime.drr}{+0.2}
\defval{A.full.lo.anytime.p}{0.55}
\defval{A.full.lo.anytime.pdrr}{+0.2}
\defval{A.full.lo.anytime.rr}{31.0}
\defval{A.full.lo.ce}{1,511}
\defval{A.full.lo.direct.ce}{1,405}
\defval{A.full.lo.direct.ceratio}{0.93}
\defval{A.full.lo.direct.drr}{+0.2}
\defval{A.full.lo.direct.live}{0.82}
\defval{A.full.lo.direct.livehi}{0.90}
\defval{A.full.lo.direct.livelo}{0.76}
\defval{A.full.lo.direct.rr}{31.0}
\defval{A.full.lo.learned_threshold.ce}{1,906}
\defval{A.full.lo.learned_threshold.frontier}{+0.0}
\defval{A.full.lo.learned_threshold.ub}{0.2}
\defval{A.full.lo.live.ms}{200.1}
\defval{A.full.lo.live.n}{143}
\defval{A.full.lo.mdp.ce}{1,511}
\defval{A.full.lo.mdp.frontier}{+0.2}
\defval{A.full.lo.mdp.ub}{0.1}
\defval{A.full.lo.r100k.ce}{458}
\defval{A.full.lo.r100k.ceratio}{0.30}
\defval{A.full.lo.r100k.drr}{+4.6}
\defval{A.full.lo.r100k.live}{0.34}
\defval{A.full.lo.r100k.livehi}{0.38}
\defval{A.full.lo.r100k.livelo}{0.31}
\defval{A.full.lo.r100k.p}{6.3\times10^{-12}}
\defval{A.full.lo.r100k.pdrr}{+4.6}
\defval{A.full.lo.r100k.rr}{26.5}
\defval{A.full.lo.ransac.ce}{386}
\defval{A.full.lo.ransac.ceratio}{0.26}
\defval{A.full.lo.ransac.drr}{+4.8}
\defval{A.full.lo.ransac.live}{0.30}
\defval{A.full.lo.ransac.livehi}{0.32}
\defval{A.full.lo.ransac.livelo}{0.28}
\defval{A.full.lo.ransac.p}{9.5\times10^{-12}}
\defval{A.full.lo.ransac.pdrr}{+4.8}
\defval{A.full.lo.ransac.rr}{26.3}
\defval{A.full.lo.rr}{31.2}
\defval{A.full.lo.sc2.drr}{+3.5}
\defval{A.full.lo.sc2.live}{0.21}
\defval{A.full.lo.sc2.livehi}{0.23}
\defval{A.full.lo.sc2.livelo}{0.19}
\defval{A.full.lo.sc2.rr}{27.6}
\defval{A.full.m.accept_or_giveup.ce}{1,033}
\defval{A.full.m.accept_or_giveup.frontier}{\ensuremath{-}0.7}
\defval{A.full.m.accept_or_giveup.ub}{2.5}
\defval{A.full.m.anytime.ce}{2,605}
\defval{A.full.m.anytime.ceratio}{3.48}
\defval{A.full.m.anytime.drr}{\ensuremath{-}0.2}
\defval{A.full.m.anytime.p}{1.00}
\defval{A.full.m.anytime.pdrr}{\ensuremath{-}0.2}
\defval{A.full.m.anytime.rr}{71.4}
\defval{A.full.m.ce}{749}
\defval{A.full.m.direct.ce}{1,606}
\defval{A.full.m.direct.ceratio}{2.14}
\defval{A.full.m.direct.drr}{+1.8}
\defval{A.full.m.direct.live}{2.31}
\defval{A.full.m.direct.livehi}{2.92}
\defval{A.full.m.direct.livelo}{1.86}
\defval{A.full.m.direct.rr}{69.3}
\defval{A.full.m.learned_threshold.ce}{1,051}
\defval{A.full.m.learned_threshold.frontier}{\ensuremath{-}0.1}
\defval{A.full.m.learned_threshold.ub}{1.9}
\defval{A.full.m.live.ms}{82.7}
\defval{A.full.m.live.n}{118}
\defval{A.full.m.mdp.ce}{749}
\defval{A.full.m.mdp.frontier}{+0.6}
\defval{A.full.m.mdp.ub}{0.8}
\defval{A.full.m.r100k.ce}{1,018}
\defval{A.full.m.r100k.ceratio}{1.36}
\defval{A.full.m.r100k.drr}{+1.7}
\defval{A.full.m.r100k.live}{3.33}
\defval{A.full.m.r100k.livehi}{5.06}
\defval{A.full.m.r100k.livelo}{2.17}
\defval{A.full.m.r100k.p}{0.06}
\defval{A.full.m.r100k.pdrr}{+1.7}
\defval{A.full.m.r100k.rr}{69.5}
\defval{A.full.m.ransac.ce}{245}
\defval{A.full.m.ransac.ceratio}{0.33}
\defval{A.full.m.ransac.drr}{+1.7}
\defval{A.full.m.ransac.live}{0.40}
\defval{A.full.m.ransac.livehi}{0.46}
\defval{A.full.m.ransac.livelo}{0.34}
\defval{A.full.m.ransac.p}{0.08}
\defval{A.full.m.ransac.pdrr}{+1.7}
\defval{A.full.m.ransac.rr}{69.5}
\defval{A.full.m.rr}{71.2}
\defval{A.full.m.sc2.drr}{\ensuremath{-}0.7}
\defval{A.full.m.sc2.live}{0.66}
\defval{A.full.m.sc2.livehi}{0.84}
\defval{A.full.m.sc2.livelo}{0.53}
\defval{A.full.m.sc2.rr}{71.8}
\defval{A.psh.lo.accept_or_giveup.ce}{585}
\defval{A.psh.lo.accept_or_giveup.frontier}{+1.5}
\defval{A.psh.lo.accept_or_giveup.ub}{0.2}
\defval{A.psh.lo.anytime.ce}{733}
\defval{A.psh.lo.anytime.ceratio}{1.45}
\defval{A.psh.lo.anytime.drr}{\ensuremath{-}0.2}
\defval{A.psh.lo.anytime.p}{0.77}
\defval{A.psh.lo.anytime.pdrr}{\ensuremath{-}0.2}
\defval{A.psh.lo.anytime.rr}{29.3}
\defval{A.psh.lo.ce}{505}
\defval{A.psh.lo.direct.ce}{423}
\defval{A.psh.lo.direct.ceratio}{0.84}
\defval{A.psh.lo.direct.drr}{+1.3}
\defval{A.psh.lo.direct.live}{0.74}
\defval{A.psh.lo.direct.livehi}{0.80}
\defval{A.psh.lo.direct.livelo}{0.69}
\defval{A.psh.lo.direct.rr}{27.9}
\defval{A.psh.lo.learned_threshold.ce}{607}
\defval{A.psh.lo.learned_threshold.frontier}{+1.6}
\defval{A.psh.lo.learned_threshold.ub}{0.0}
\defval{A.psh.lo.live.ms}{48.5}
\defval{A.psh.lo.live.n}{194}
\defval{A.psh.lo.mdp.ce}{505}
\defval{A.psh.lo.mdp.frontier}{+1.3}
\defval{A.psh.lo.mdp.ub}{0.8}
\defval{A.psh.lo.r100k.ce}{458}
\defval{A.psh.lo.r100k.ceratio}{0.91}
\defval{A.psh.lo.r100k.drr}{+2.6}
\defval{A.psh.lo.r100k.live}{1.46}
\defval{A.psh.lo.r100k.livehi}{1.61}
\defval{A.psh.lo.r100k.livelo}{1.33}
\defval{A.psh.lo.r100k.p}{1.6\times10^{-5}}
\defval{A.psh.lo.r100k.pdrr}{+2.6}
\defval{A.psh.lo.r100k.rr}{26.5}
\defval{A.psh.lo.ransac.ce}{386}
\defval{A.psh.lo.ransac.ceratio}{0.76}
\defval{A.psh.lo.ransac.drr}{+2.8}
\defval{A.psh.lo.ransac.live}{1.21}
\defval{A.psh.lo.ransac.livehi}{1.28}
\defval{A.psh.lo.ransac.livelo}{1.13}
\defval{A.psh.lo.ransac.p}{1.3\times10^{-5}}
\defval{A.psh.lo.ransac.pdrr}{+2.8}
\defval{A.psh.lo.ransac.rr}{26.3}
\defval{A.psh.lo.rr}{29.2}
\defval{A.psh.lo.sc2.drr}{+1.5}
\defval{A.psh.lo.sc2.live}{0.81}
\defval{A.psh.lo.sc2.livehi}{0.88}
\defval{A.psh.lo.sc2.livelo}{0.74}
\defval{A.psh.lo.sc2.rr}{27.6}
\defval{A.psh.m.accept_or_giveup.ce}{359}
\defval{A.psh.m.accept_or_giveup.frontier}{\ensuremath{-}0.3}
\defval{A.psh.m.accept_or_giveup.ub}{2.1}
\defval{A.psh.m.anytime.ce}{840}
\defval{A.psh.m.anytime.ceratio}{2.88}
\defval{A.psh.m.anytime.drr}{\ensuremath{-}0.3}
\defval{A.psh.m.anytime.p}{0.77}
\defval{A.psh.m.anytime.pdrr}{\ensuremath{-}0.3}
\defval{A.psh.m.anytime.rr}{69.7}
\defval{A.psh.m.ce}{292}
\defval{A.psh.m.direct.ce}{485}
\defval{A.psh.m.direct.ceratio}{1.66}
\defval{A.psh.m.direct.drr}{+2.6}
\defval{A.psh.m.direct.live}{1.47}
\defval{A.psh.m.direct.livehi}{1.70}
\defval{A.psh.m.direct.livelo}{1.29}
\defval{A.psh.m.direct.rr}{66.7}
\defval{A.psh.m.learned_threshold.ce}{357}
\defval{A.psh.m.learned_threshold.frontier}{\ensuremath{-}0.3}
\defval{A.psh.m.learned_threshold.ub}{2.1}
\defval{A.psh.m.live.ms}{29.4}
\defval{A.psh.m.live.n}{154}
\defval{A.psh.m.mdp.ce}{292}
\defval{A.psh.m.mdp.frontier}{+0.4}
\defval{A.psh.m.mdp.ub}{0.9}
\defval{A.psh.m.r100k.ce}{1,018}
\defval{A.psh.m.r100k.ceratio}{3.48}
\defval{A.psh.m.r100k.drr}{\ensuremath{-}0.2}
\defval{A.psh.m.r100k.live}{6.03}
\defval{A.psh.m.r100k.livehi}{7.94}
\defval{A.psh.m.r100k.livelo}{4.60}
\defval{A.psh.m.r100k.p}{0.92}
\defval{A.psh.m.r100k.pdrr}{\ensuremath{-}0.2}
\defval{A.psh.m.r100k.rr}{69.5}
\defval{A.psh.m.ransac.ce}{245}
\defval{A.psh.m.ransac.ceratio}{0.84}
\defval{A.psh.m.ransac.drr}{\ensuremath{-}0.1}
\defval{A.psh.m.ransac.live}{1.29}
\defval{A.psh.m.ransac.livehi}{1.43}
\defval{A.psh.m.ransac.livelo}{1.18}
\defval{A.psh.m.ransac.p}{0.85}
\defval{A.psh.m.ransac.pdrr}{\ensuremath{-}0.1}
\defval{A.psh.m.ransac.rr}{69.5}
\defval{A.psh.m.rr}{69.3}
\defval{A.psh.m.sc2.drr}{\ensuremath{-}2.5}
\defval{A.psh.m.sc2.live}{1.86}
\defval{A.psh.m.sc2.livehi}{2.16}
\defval{A.psh.m.sc2.livelo}{1.62}
\defval{A.psh.m.sc2.rr}{71.8}
\defval{A.waste.psh.lo.share}{58}
\defval{A.waste.psh.m.share}{22}
\defval{abl.anchors.true}{35.6}
\defval{abl.full.sc}{71.4}
\defval{abl.full.tr}{72.2}
\defval{abl.ratio.top100.true}{12.5}
\defval{abl.ratio.top100.zero}{15}
\defval{abl.sc2.k0.gain.one}{+1.5}
\defval{abl.sc2.k0.gain.two}{+7.5}
\defval{abl.sc2.k0.one}{52.8}
\defval{abl.sc2.k0.ratio}{51.3}
\defval{abl.sc2.k0.two}{58.8}
\defval{abl.sc2.k1.gain.one}{\ensuremath{-}3.4}
\defval{abl.sc2.k1.gain.two}{+1.4}
\defval{abl.sc2.k1.one}{57.8}
\defval{abl.sc2.k1.ratio}{61.2}
\defval{abl.sc2.k1.two}{62.6}
\defval{abl.sc2.k2.gain.one}{\ensuremath{-}3.7}
\defval{abl.sc2.k2.gain.two}{\ensuremath{-}0.7}
\defval{abl.sc2.k2.one}{63.8}
\defval{abl.sc2.k2.ratio}{67.5}
\defval{abl.sc2.k2.two}{66.8}
\defval{abl.stage0.sc2.compat}{34}
\defval{abl.stage0.sc2.ratio}{52}
\defval{abl.stage0.turbo.compat}{134}
\defval{abl.stage0.turbo.factor}{4.3}
\defval{abl.stage0.turbo.ratio}{31}
\defval{abl.top250.one}{82.6}
\defval{abl.top250.ratio}{27.8}
\defval{abl.top250.two}{104.7}
\defval{abl.torder.log}{29}
\defval{abl.torder.micro}{7.2}
\defval{abl.turbo.k0.one}{52.9}
\defval{abl.turbo.k0.ratio}{51.7}
\defval{abl.turbo.k0.two}{59.4}
\defval{abl.turbo.k1.one}{58.2}
\defval{abl.turbo.k1.ratio}{61.2}
\defval{abl.turbo.k1.two}{62.9}
\defval{abl.turbo.k2.one}{63.8}
\defval{abl.turbo.k2.ratio}{67.2}
\defval{abl.turbo.k2.two}{66.6}
\defval{abl3.clf.dr.max}{0.49}
\defval{abl3.clf.faster}{10}
\defval{abl3.clf.gain.max}{22}
\defval{abl3.clf.n}{16}
\defval{abl3.clf.riskier}{11}
\defval{abl3.clf.slower}{5}
\defval{abl3.gate.dr.max}{0.00}
\defval{abl3.gate.faster}{16}
\defval{abl3.gate.gain.max}{12}
\defval{abl3.gate.n}{16}
\defval{abl3.gate.riskier}{0}
\defval{abl3.gate.slower}{0}
\defval{abl3.sc.bh.clf.risk}{0.29}
\defval{abl3.sc.bh.clf.speed}{1.81}
\defval{abl3.sc.bh.gate.risk}{0.10}
\defval{abl3.sc.bh.gate.speed}{1.69}
\defval{abl3.sc.bh.v2.risk}{0.10}
\defval{abl3.sc.bh.v2.speed}{1.67}
\defval{abl3.sc.bh.v3.risk}{0.24}
\defval{abl3.sc.bh.v3.speed}{1.82}
\defval{abl3.sc.bl.clf.risk}{0.11}
\defval{abl3.sc.bl.clf.speed}{1.01}
\defval{abl3.sc.bl.gate.risk}{0.00}
\defval{abl3.sc.bl.gate.speed}{1.03}
\defval{abl3.sc.bl.v2.risk}{0.00}
\defval{abl3.sc.bl.v2.speed}{0.98}
\defval{abl3.sc.bl.v3.risk}{0.11}
\defval{abl3.sc.bl.v3.speed}{1.03}
\defval{abl3.sc.fki.clf.risk}{0.00}
\defval{abl3.sc.fki.clf.speed}{1.00}
\defval{abl3.sc.fki.gate.risk}{0.00}
\defval{abl3.sc.fki.gate.speed}{1.00}
\defval{abl3.sc.fki.v2.risk}{0.00}
\defval{abl3.sc.fki.v2.speed}{1.00}
\defval{abl3.sc.fki.v3.risk}{0.00}
\defval{abl3.sc.fki.v3.speed}{1.00}
\defval{abl3.sc.fkr.clf.risk}{0.00}
\defval{abl3.sc.fkr.clf.speed}{1.00}
\defval{abl3.sc.fkr.gate.risk}{0.00}
\defval{abl3.sc.fkr.gate.speed}{1.00}
\defval{abl3.sc.fkr.v2.risk}{0.00}
\defval{abl3.sc.fkr.v2.speed}{1.00}
\defval{abl3.sc.fkr.v3.risk}{0.00}
\defval{abl3.sc.fkr.v3.speed}{1.00}
\defval{abl3.sc.flo.clf.risk}{0.17}
\defval{abl3.sc.flo.clf.speed}{1.06}
\defval{abl3.sc.flo.gate.risk}{0.28}
\defval{abl3.sc.flo.gate.speed}{1.15}
\defval{abl3.sc.flo.v2.risk}{0.45}
\defval{abl3.sc.flo.v2.speed}{1.13}
\defval{abl3.sc.flo.v3.risk}{0.11}
\defval{abl3.sc.flo.v3.speed}{1.08}
\defval{abl3.sc.fm.clf.risk}{0.31}
\defval{abl3.sc.fm.clf.speed}{1.02}
\defval{abl3.sc.fm.gate.risk}{0.31}
\defval{abl3.sc.fm.gate.speed}{1.09}
\defval{abl3.sc.fm.v2.risk}{0.43}
\defval{abl3.sc.fm.v2.speed}{1.06}
\defval{abl3.sc.fm.v3.risk}{0.18}
\defval{abl3.sc.fm.v3.speed}{1.05}
\defval{abl3.sc.ki.clf.risk}{0.54}
\defval{abl3.sc.ki.clf.speed}{1.21}
\defval{abl3.sc.ki.gate.risk}{0.18}
\defval{abl3.sc.ki.gate.speed}{1.25}
\defval{abl3.sc.ki.v2.risk}{0.18}
\defval{abl3.sc.ki.v2.speed}{1.15}
\defval{abl3.sc.ki.v3.risk}{0.36}
\defval{abl3.sc.ki.v3.speed}{1.30}
\defval{abl3.sc.kr.clf.risk}{0.23}
\defval{abl3.sc.kr.clf.speed}{0.96}
\defval{abl3.sc.kr.gate.risk}{0.08}
\defval{abl3.sc.kr.gate.speed}{1.06}
\defval{abl3.sc.kr.v2.risk}{0.08}
\defval{abl3.sc.kr.v2.speed}{0.95}
\defval{abl3.sc.kr.v3.risk}{0.15}
\defval{abl3.sc.kr.v3.speed}{1.10}
\defval{abl3.sc.lo.clf.risk}{0.17}
\defval{abl3.sc.lo.clf.speed}{1.00}
\defval{abl3.sc.lo.gate.risk}{0.06}
\defval{abl3.sc.lo.gate.speed}{1.02}
\defval{abl3.sc.lo.v2.risk}{0.06}
\defval{abl3.sc.lo.v2.speed}{0.97}
\defval{abl3.sc.lo.v3.risk}{0.11}
\defval{abl3.sc.lo.v3.speed}{1.03}
\defval{abl3.sc.m.clf.risk}{0.37}
\defval{abl3.sc.m.clf.speed}{1.69}
\defval{abl3.sc.m.gate.risk}{0.12}
\defval{abl3.sc.m.gate.speed}{1.59}
\defval{abl3.sc.m.v2.risk}{0.12}
\defval{abl3.sc.m.v2.speed}{1.55}
\defval{abl3.sc.m.v3.risk}{0.37}
\defval{abl3.sc.m.v3.speed}{1.71}
\defval{abl3.tr.bh.clf.risk}{0.43}
\defval{abl3.tr.bh.clf.speed}{1.89}
\defval{abl3.tr.bh.gate.risk}{0.05}
\defval{abl3.tr.bh.gate.speed}{1.59}
\defval{abl3.tr.bh.v2.risk}{0.05}
\defval{abl3.tr.bh.v2.speed}{1.57}
\defval{abl3.tr.bh.v3.risk}{0.38}
\defval{abl3.tr.bh.v3.speed}{1.90}
\defval{abl3.tr.bl.clf.risk}{0.11}
\defval{abl3.tr.bl.clf.speed}{1.02}
\defval{abl3.tr.bl.gate.risk}{0.00}
\defval{abl3.tr.bl.gate.speed}{1.01}
\defval{abl3.tr.bl.v2.risk}{0.00}
\defval{abl3.tr.bl.v2.speed}{0.98}
\defval{abl3.tr.bl.v3.risk}{0.00}
\defval{abl3.tr.bl.v3.speed}{1.05}
\defval{abl3.tr.fki.clf.risk}{0.00}
\defval{abl3.tr.fki.clf.speed}{1.00}
\defval{abl3.tr.fki.gate.risk}{0.00}
\defval{abl3.tr.fki.gate.speed}{1.00}
\defval{abl3.tr.fki.v2.risk}{0.00}
\defval{abl3.tr.fki.v2.speed}{1.00}
\defval{abl3.tr.fki.v3.risk}{0.00}
\defval{abl3.tr.fki.v3.speed}{1.00}
\defval{abl3.tr.fkr.clf.risk}{0.00}
\defval{abl3.tr.fkr.clf.speed}{1.00}
\defval{abl3.tr.fkr.gate.risk}{0.00}
\defval{abl3.tr.fkr.gate.speed}{1.00}
\defval{abl3.tr.fkr.v2.risk}{0.00}
\defval{abl3.tr.fkr.v2.speed}{1.00}
\defval{abl3.tr.fkr.v3.risk}{0.00}
\defval{abl3.tr.fkr.v3.speed}{1.00}
\defval{abl3.tr.flo.clf.risk}{0.34}
\defval{abl3.tr.flo.clf.speed}{1.10}
\defval{abl3.tr.flo.gate.risk}{0.28}
\defval{abl3.tr.flo.gate.speed}{1.14}
\defval{abl3.tr.flo.v2.risk}{0.39}
\defval{abl3.tr.flo.v2.speed}{1.10}
\defval{abl3.tr.flo.v3.risk}{0.28}
\defval{abl3.tr.flo.v3.speed}{1.12}
\defval{abl3.tr.fm.clf.risk}{0.74}
\defval{abl3.tr.fm.clf.speed}{1.04}
\defval{abl3.tr.fm.gate.risk}{0.43}
\defval{abl3.tr.fm.gate.speed}{1.08}
\defval{abl3.tr.fm.v2.risk}{0.55}
\defval{abl3.tr.fm.v2.speed}{1.05}
\defval{abl3.tr.fm.v3.risk}{0.55}
\defval{abl3.tr.fm.v3.speed}{1.07}
\defval{abl3.tr.ki.clf.risk}{0.18}
\defval{abl3.tr.ki.clf.speed}{1.08}
\defval{abl3.tr.ki.gate.risk}{0.18}
\defval{abl3.tr.ki.gate.speed}{1.21}
\defval{abl3.tr.ki.v2.risk}{0.36}
\defval{abl3.tr.ki.v2.speed}{1.14}
\defval{abl3.tr.ki.v3.risk}{0.18}
\defval{abl3.tr.ki.v3.speed}{1.18}
\defval{abl3.tr.kr.clf.risk}{0.08}
\defval{abl3.tr.kr.clf.speed}{0.91}
\defval{abl3.tr.kr.gate.risk}{0.15}
\defval{abl3.tr.kr.gate.speed}{1.06}
\defval{abl3.tr.kr.v2.risk}{0.31}
\defval{abl3.tr.kr.v2.speed}{0.95}
\defval{abl3.tr.kr.v3.risk}{0.00}
\defval{abl3.tr.kr.v3.speed}{1.06}
\defval{abl3.tr.lo.clf.risk}{0.22}
\defval{abl3.tr.lo.clf.speed}{1.01}
\defval{abl3.tr.lo.gate.risk}{0.06}
\defval{abl3.tr.lo.gate.speed}{1.00}
\defval{abl3.tr.lo.v2.risk}{0.06}
\defval{abl3.tr.lo.v2.speed}{0.97}
\defval{abl3.tr.lo.v3.risk}{0.17}
\defval{abl3.tr.lo.v3.speed}{1.04}
\defval{abl3.tr.m.clf.risk}{0.68}
\defval{abl3.tr.m.clf.speed}{1.77}
\defval{abl3.tr.m.gate.risk}{0.18}
\defval{abl3.tr.m.gate.speed}{1.47}
\defval{abl3.tr.m.v2.risk}{0.18}
\defval{abl3.tr.m.v2.speed}{1.45}
\defval{abl3.tr.m.v3.risk}{0.55}
\defval{abl3.tr.m.v3.speed}{1.77}
\defval{abl3.v3.dr.max}{0.37}
\defval{abl3.v3.faster}{14}
\defval{abl3.v3.gain.max}{22}
\defval{abl3.v3.n}{16}
\defval{abl3.v3.riskier}{9}
\defval{abl3.v3.slower}{2}
\defval{anch.bh.ge50}{34}
\defval{anch.bh.lt5}{21}
\defval{anch.bh.mean}{37.1}
\defval{anch.bh.zero}{9}
\defval{anch.bl.ge50}{4}
\defval{anch.bl.lt5}{65}
\defval{anch.bl.mean}{8.5}
\defval{anch.bl.zero}{35}
\defval{anch.fki.ge50}{90}
\defval{anch.fki.lt5}{2}
\defval{anch.fki.mean}{81.1}
\defval{anch.fki.zero}{1}
\defval{anch.fkr.ge50}{89}
\defval{anch.fkr.lt5}{2}
\defval{anch.fkr.mean}{82.6}
\defval{anch.fkr.zero}{1}
\defval{anch.flo.ge50}{27}
\defval{anch.flo.lt5}{33}
\defval{anch.flo.mean}{28.8}
\defval{anch.flo.zero}{21}
\defval{anch.fm.ge50}{80}
\defval{anch.fm.lt5}{5}
\defval{anch.fm.mean}{74.2}
\defval{anch.fm.zero}{3}
\defval{anch.ki.ge50}{0}
\defval{anch.ki.lt5}{85}
\defval{anch.ki.mean}{2.4}
\defval{anch.ki.zero}{51}
\defval{anch.kr.ge50}{0}
\defval{anch.kr.lt5}{93}
\defval{anch.kr.mean}{1.2}
\defval{anch.kr.zero}{69}
\defval{anch.lo.ge50}{3}
\defval{anch.lo.lt5}{68}
\defval{anch.lo.mean}{7.3}
\defval{anch.lo.zero}{42}
\defval{anch.m.ge50}{29}
\defval{anch.m.lt5}{24}
\defval{anch.m.mean}{33.6}
\defval{anch.m.zero}{9}
\defval{anch.test.mid.gain.hi}{33.6}
\defval{anch.test.mid.gain.lo}{23.0}
\defval{anch.test.n}{3,404}
\defval{anch.th.ge50}{37}
\defval{anch.th.lt5}{14}
\defval{anch.th.mean}{39.6}
\defval{anch.th.zero}{4}
\defval{anch.tl.ge50}{2}
\defval{anch.tl.lt5}{62}
\defval{anch.tl.mean}{7.8}
\defval{anch.tl.zero}{32}
\defval{bh.marg.risk.max}{0.38}
\defval{bh.marg.risk.min}{0.29}
\defval{bh.n.test}{2,092}
\defval{bh.unsolv.time.range}{15--16}
\defval{bl.marg.risk.max}{0.33}
\defval{bl.marg.risk.min}{0.11}
\defval{bl.n.test}{908}
\defval{bl.unsolv.time.range}{59--60}
\defval{cab.live.min}{0.91}
\defval{cab.live.min.pct}{10}
\defval{cab.live.min.where}{TurboReg on the KITTI raw drives}
\defval{cab.risk.max}{0.62}
\defval{cab.risk.n}{72}
\defval{cal.group.worst.max}{0.54}
\defval{cal.kitti.marg.over.max}{51}
\defval{cal.sc.3DLoMatch.marginal.nmin}{300}
\defval{cal.sc.3DLoMatch.marginal.over}{0}
\defval{cal.sc.3DLoMatch.marginal.pool}{0.00}
\defval{cal.sc.3DLoMatch.marginal.worst}{0.11}
\defval{cal.sc.3DLoMatch.mondrian.nmin}{1,200}
\defval{cal.sc.3DLoMatch.mondrian.over}{0}
\defval{cal.sc.3DLoMatch.mondrian.pool}{0.06}
\defval{cal.sc.3DLoMatch.mondrian.worst}{0.06}
\defval{cal.sc.3DMatch.marginal.nmin}{300}
\defval{cal.sc.3DMatch.marginal.over}{1}
\defval{cal.sc.3DMatch.marginal.pool}{0.62}
\defval{cal.sc.3DMatch.marginal.worst}{1.11}
\defval{cal.sc.3DMatch.mondrian.nmin}{1,200}
\defval{cal.sc.3DMatch.mondrian.over}{0}
\defval{cal.sc.3DMatch.mondrian.pool}{0.12}
\defval{cal.sc.3DMatch.mondrian.worst}{0.25}
\defval{cal.sc.kitti_test.marginal.nmin}{300}
\defval{cal.sc.kitti_test.marginal.over}{0}
\defval{cal.sc.kitti_test.marginal.pool}{0.54}
\defval{cal.sc.kitti_test.marginal.worst}{0.54}
\defval{cal.sc.kitti_test.mondrian.nmin}{1,200}
\defval{cal.sc.kitti_test.mondrian.over}{0}
\defval{cal.sc.kitti_test.mondrian.pool}{0.18}
\defval{cal.sc.kitti_test.mondrian.worst}{0.18}
\defval{cal.tr.3DLoMatch.marginal.nmin}{300}
\defval{cal.tr.3DLoMatch.marginal.over}{0}
\defval{cal.tr.3DLoMatch.marginal.pool}{0.06}
\defval{cal.tr.3DLoMatch.marginal.worst}{0.17}
\defval{cal.tr.3DLoMatch.mondrian.nmin}{1,200}
\defval{cal.tr.3DLoMatch.mondrian.over}{0}
\defval{cal.tr.3DLoMatch.mondrian.pool}{0.06}
\defval{cal.tr.3DLoMatch.mondrian.worst}{0.06}
\defval{cal.tr.3DMatch.marginal.nmin}{300}
\defval{cal.tr.3DMatch.marginal.over}{3}
\defval{cal.tr.3DMatch.marginal.pool}{0.68}
\defval{cal.tr.3DMatch.marginal.worst}{1.05}
\defval{cal.tr.3DMatch.mondrian.nmin}{1,200}
\defval{cal.tr.3DMatch.mondrian.over}{0}
\defval{cal.tr.3DMatch.mondrian.pool}{0.18}
\defval{cal.tr.3DMatch.mondrian.worst}{0.37}
\defval{cal.tr.kitti_test.marginal.nmin}{300}
\defval{cal.tr.kitti_test.marginal.over}{51}
\defval{cal.tr.kitti_test.marginal.pool}{1.62}
\defval{cal.tr.kitti_test.marginal.worst}{2.88}
\defval{cal.tr.kitti_test.mondrian.nmin}{900}
\defval{cal.tr.kitti_test.mondrian.over}{0}
\defval{cal.tr.kitti_test.mondrian.pool}{0.36}
\defval{cal.tr.kitti_test.mondrian.worst}{0.54}
\defval{eq.mc.bh.cab.rel}{0.45}
\defval{eq.mc.bh.cab.rr}{86.7}
\defval{eq.mc.bh.cheap.100.cab}{88.5}
\defval{eq.mc.bh.cheap.100.fullrr}{89.3}
\defval{eq.mc.bh.cheap.100.rr}{87.0}
\defval{eq.mc.bh.cheap.200.cab}{88.5}
\defval{eq.mc.bh.cheap.200.fullrr}{89.3}
\defval{eq.mc.bh.cheap.200.rr}{88.9}
\defval{eq.mc.bh.compat.1000.cab}{86.7}
\defval{eq.mc.bh.compat.1000.fullrr}{87.4}
\defval{eq.mc.bh.compat.1000.rr}{79.7}
\defval{eq.mc.bh.compat.2000.cab}{86.7}
\defval{eq.mc.bh.compat.2000.fullrr}{87.4}
\defval{eq.mc.bh.compat.2000.rr}{83.7}
\defval{eq.mc.bh.compat.250.cab}{86.7}
\defval{eq.mc.bh.compat.250.fullrr}{87.4}
\defval{eq.mc.bh.compat.250.rr}{70.5}
\defval{eq.mc.bh.compat.500.cab}{86.7}
\defval{eq.mc.bh.compat.500.fullrr}{87.4}
\defval{eq.mc.bh.compat.500.rr}{75.2}
\defval{eq.mc.bh.fm1.1000.cab}{86.7}
\defval{eq.mc.bh.fm1.1000.fullrr}{87.4}
\defval{eq.mc.bh.fm1.1000.rr}{83.4}
\defval{eq.mc.bh.fm1.2000.cab}{86.7}
\defval{eq.mc.bh.fm1.2000.fullrr}{87.4}
\defval{eq.mc.bh.fm1.2000.rr}{85.0}
\defval{eq.mc.bh.fm1.250.cab}{86.7}
\defval{eq.mc.bh.fm1.250.fullrr}{87.4}
\defval{eq.mc.bh.fm1.250.rr}{77.9}
\defval{eq.mc.bh.fm1.500.cab}{86.7}
\defval{eq.mc.bh.fm1.500.fullrr}{87.4}
\defval{eq.mc.bh.fm1.500.rr}{81.1}
\defval{eq.mc.bh.fm2.1000.cab}{88.9}
\defval{eq.mc.bh.fm2.1000.fullrr}{89.5}
\defval{eq.mc.bh.fm2.1000.rr}{87.4}
\defval{eq.mc.bh.fm2.2000.cab}{88.9}
\defval{eq.mc.bh.fm2.2000.fullrr}{89.5}
\defval{eq.mc.bh.fm2.2000.rr}{88.3}
\defval{eq.mc.bh.fm2.250.cab}{88.9}
\defval{eq.mc.bh.fm2.250.fullrr}{89.5}
\defval{eq.mc.bh.fm2.250.rr}{84.1}
\defval{eq.mc.bh.fm2.500.cab}{88.9}
\defval{eq.mc.bh.fm2.500.fullrr}{89.5}
\defval{eq.mc.bh.fm2.500.rr}{85.5}
\defval{eq.mc.bh.full.rr}{87.4}
\defval{eq.mc.bh.rand.1000.cab}{86.7}
\defval{eq.mc.bh.rand.1000.fullrr}{87.4}
\defval{eq.mc.bh.rand.1000.rr}{80.4}
\defval{eq.mc.bh.rand.2000.cab}{86.7}
\defval{eq.mc.bh.rand.2000.fullrr}{87.4}
\defval{eq.mc.bh.rand.2000.rr}{85.2}
\defval{eq.mc.bh.rand.250.cab}{86.7}
\defval{eq.mc.bh.rand.250.fullrr}{87.4}
\defval{eq.mc.bh.rand.250.rr}{56.6}
\defval{eq.mc.bh.rand.500.cab}{86.7}
\defval{eq.mc.bh.rand.500.fullrr}{87.4}
\defval{eq.mc.bh.rand.500.rr}{72.9}
\defval{eq.mc.bh.rand2000.gap}{+1.5}
\defval{eq.mc.bh.rand2000.loss}{2.2}
\defval{eq.mc.bh.rand2000.p}{0.05}
\defval{eq.mc.bh.rand2000.risk}{3.63}
\defval{eq.mc.bh.rand2000.rr}{85.2}
\defval{eq.mc.bh.ratio.1000.cab}{86.7}
\defval{eq.mc.bh.ratio.1000.fullrr}{87.4}
\defval{eq.mc.bh.ratio.1000.rr}{74.6}
\defval{eq.mc.bh.ratio.2000.cab}{86.7}
\defval{eq.mc.bh.ratio.2000.fullrr}{87.4}
\defval{eq.mc.bh.ratio.2000.rr}{82.2}
\defval{eq.mc.bh.ratio.250.cab}{86.7}
\defval{eq.mc.bh.ratio.250.fullrr}{87.4}
\defval{eq.mc.bh.ratio.250.rr}{54.9}
\defval{eq.mc.bh.ratio.500.cab}{86.7}
\defval{eq.mc.bh.ratio.500.fullrr}{87.4}
\defval{eq.mc.bh.ratio.500.rr}{66.9}
\defval{eq.mc.cab.ms}{1,645}
\defval{eq.mc.cab.speed}{2.55}
\defval{eq.mc.cheap.min.ms}{1,695}
\defval{eq.mc.cheap.reach.ms}{1,757}
\defval{eq.mc.cheap.reach.x}{1.1}
\defval{eq.mc.compat.1000.ms}{284}
\defval{eq.mc.compat.2000.ms}{1,205}
\defval{eq.mc.compat.250.ms}{43}
\defval{eq.mc.compat.500.ms}{92}
\defval{eq.mc.compat.atcab}{84.2}
\defval{eq.mc.compat.gap}{+2.5}
\defval{eq.mc.compat.gapu}{2.5}
\defval{eq.mc.compat.min.ms}{43}
\defval{eq.mc.compat.reach.ms}{3,629}
\defval{eq.mc.compat.reach.x}{2.2}
\defval{eq.mc.fm1.1000.ms}{519}
\defval{eq.mc.fm1.2000.ms}{1,436}
\defval{eq.mc.fm1.250.ms}{312}
\defval{eq.mc.fm1.500.ms}{356}
\defval{eq.mc.fm1.atcab}{85.2}
\defval{eq.mc.fm1.gap}{+1.5}
\defval{eq.mc.fm1.gapu}{1.5}
\defval{eq.mc.fm1.min.ms}{312}
\defval{eq.mc.fm1.reach.ms}{3,390}
\defval{eq.mc.fm1.reach.x}{2.1}
\defval{eq.mc.fm1.signal.ms}{282}
\defval{eq.mc.fm2.1000.ms}{832}
\defval{eq.mc.fm2.2000.ms}{1,745}
\defval{eq.mc.fm2.250.ms}{604}
\defval{eq.mc.fm2.500.ms}{653}
\defval{eq.mc.fm2.atcab}{88.2}
\defval{eq.mc.fm2.gap}{+0.7}
\defval{eq.mc.fm2.gapu}{0.7}
\defval{eq.mc.fm2.min.ms}{604}
\defval{eq.mc.fm2.reach.ms}{2,970}
\defval{eq.mc.fm2.reach.x}{1.8}
\defval{eq.mc.fm2.signal.ms}{567}
\defval{eq.mc.full.ms}{4,195}
\defval{eq.mc.live.n}{300}
\defval{eq.mc.lo.best.d}{+0.0}
\defval{eq.mc.lo.best.risk}{1.79}
\defval{eq.mc.lo.best.trel}{0.79}
\defval{eq.mc.lo.cab.rel}{0.95}
\defval{eq.mc.lo.cab.risk}{0.00}
\defval{eq.mc.lo.cab.rr}{37.1}
\defval{eq.mc.lo.cab.trel}{0.95}
\defval{eq.mc.lo.cheap.100.cab}{41.3}
\defval{eq.mc.lo.cheap.100.fullrr}{41.3}
\defval{eq.mc.lo.cheap.100.rr}{40.4}
\defval{eq.mc.lo.cheap.200.cab}{41.3}
\defval{eq.mc.lo.cheap.200.fullrr}{41.3}
\defval{eq.mc.lo.cheap.200.rr}{39.9}
\defval{eq.mc.lo.compat.1000.cab}{37.1}
\defval{eq.mc.lo.compat.1000.fullrr}{37.1}
\defval{eq.mc.lo.compat.1000.rr}{29.0}
\defval{eq.mc.lo.compat.2000.cab}{37.1}
\defval{eq.mc.lo.compat.2000.fullrr}{37.1}
\defval{eq.mc.lo.compat.2000.rr}{32.3}
\defval{eq.mc.lo.compat.250.cab}{37.1}
\defval{eq.mc.lo.compat.250.fullrr}{37.1}
\defval{eq.mc.lo.compat.250.rr}{22.6}
\defval{eq.mc.lo.compat.500.cab}{37.1}
\defval{eq.mc.lo.compat.500.fullrr}{37.1}
\defval{eq.mc.lo.compat.500.rr}{25.1}
\defval{eq.mc.lo.fm1.1000.cab}{37.1}
\defval{eq.mc.lo.fm1.1000.fullrr}{37.1}
\defval{eq.mc.lo.fm1.1000.rr}{32.2}
\defval{eq.mc.lo.fm1.2000.cab}{37.1}
\defval{eq.mc.lo.fm1.2000.fullrr}{37.1}
\defval{eq.mc.lo.fm1.2000.rr}{35.8}
\defval{eq.mc.lo.fm1.250.cab}{37.1}
\defval{eq.mc.lo.fm1.250.fullrr}{37.1}
\defval{eq.mc.lo.fm1.250.rr}{26.2}
\defval{eq.mc.lo.fm1.500.cab}{37.1}
\defval{eq.mc.lo.fm1.500.fullrr}{37.1}
\defval{eq.mc.lo.fm1.500.rr}{30.0}
\defval{eq.mc.lo.fm2.1000.cab}{39.5}
\defval{eq.mc.lo.fm2.1000.fullrr}{39.5}
\defval{eq.mc.lo.fm2.1000.rr}{38.6}
\defval{eq.mc.lo.fm2.2000.cab}{39.5}
\defval{eq.mc.lo.fm2.2000.fullrr}{39.5}
\defval{eq.mc.lo.fm2.2000.rr}{39.5}
\defval{eq.mc.lo.fm2.250.cab}{39.5}
\defval{eq.mc.lo.fm2.250.fullrr}{39.5}
\defval{eq.mc.lo.fm2.250.rr}{33.4}
\defval{eq.mc.lo.fm2.500.cab}{39.5}
\defval{eq.mc.lo.fm2.500.fullrr}{39.5}
\defval{eq.mc.lo.fm2.500.rr}{36.3}
\defval{eq.mc.lo.full.rr}{37.1}
\defval{eq.mc.lo.fullrr}{37.1}
\defval{eq.mc.lo.minloss}{\ensuremath{-}0.0}
\defval{eq.mc.lo.minrisk}{1.35}
\defval{eq.mc.lo.rand.1000.cab}{37.1}
\defval{eq.mc.lo.rand.1000.fullrr}{37.1}
\defval{eq.mc.lo.rand.1000.rr}{30.0}
\defval{eq.mc.lo.rand.2000.cab}{37.1}
\defval{eq.mc.lo.rand.2000.fullrr}{37.1}
\defval{eq.mc.lo.rand.2000.rr}{34.1}
\defval{eq.mc.lo.rand.250.cab}{37.1}
\defval{eq.mc.lo.rand.250.fullrr}{37.1}
\defval{eq.mc.lo.rand.250.rr}{11.3}
\defval{eq.mc.lo.rand.500.cab}{37.1}
\defval{eq.mc.lo.rand.500.fullrr}{37.1}
\defval{eq.mc.lo.rand.500.rr}{20.4}
\defval{eq.mc.lo.rand2000.gap}{+3.0}
\defval{eq.mc.lo.rand2000.loss}{3.0}
\defval{eq.mc.lo.rand2000.p}{5.8\times10^{-4}}
\defval{eq.mc.lo.rand2000.risk}{4.83}
\defval{eq.mc.lo.rand2000.rr}{34.1}
\defval{eq.mc.lo.ratio.1000.cab}{37.1}
\defval{eq.mc.lo.ratio.1000.fullrr}{37.1}
\defval{eq.mc.lo.ratio.1000.rr}{27.6}
\defval{eq.mc.lo.ratio.2000.cab}{37.1}
\defval{eq.mc.lo.ratio.2000.fullrr}{37.1}
\defval{eq.mc.lo.ratio.2000.rr}{32.1}
\defval{eq.mc.lo.ratio.250.cab}{37.1}
\defval{eq.mc.lo.ratio.250.fullrr}{37.1}
\defval{eq.mc.lo.ratio.250.rr}{13.2}
\defval{eq.mc.lo.ratio.500.cab}{37.1}
\defval{eq.mc.lo.ratio.500.fullrr}{37.1}
\defval{eq.mc.lo.ratio.500.rr}{19.3}
\defval{eq.mc.rand.1000.ms}{189}
\defval{eq.mc.rand.2000.ms}{1,013}
\defval{eq.mc.rand.250.ms}{15}
\defval{eq.mc.rand.500.ms}{40}
\defval{eq.mc.rand.atcab}{85.6}
\defval{eq.mc.rand.gap}{+1.1}
\defval{eq.mc.rand.gapu}{1.1}
\defval{eq.mc.rand.min.ms}{15}
\defval{eq.mc.rand.reach.ms}{3,182}
\defval{eq.mc.rand.reach.x}{1.9}
\defval{eq.mc.rand2000.ms}{1,013}
\defval{eq.mc.ratio.1000.ms}{202}
\defval{eq.mc.ratio.2000.ms}{1,033}
\defval{eq.mc.ratio.250.ms}{18}
\defval{eq.mc.ratio.500.ms}{47}
\defval{eq.mc.ratio.atcab}{83.2}
\defval{eq.mc.ratio.gap}{+3.5}
\defval{eq.mc.ratio.gapu}{3.5}
\defval{eq.mc.ratio.min.ms}{18}
\defval{eq.mc.ratio.reach.ms}{3,769}
\defval{eq.mc.ratio.reach.x}{2.3}
\defval{eq.mc.topk.100.ms}{1,695}
\defval{eq.mc.topk.200.ms}{1,773}
\defval{eq.n.bh}{1,046}
\defval{eq.n.lo}{891}
\defval{eq.reach.x.max}{2.3}
\defval{eq.reach.x.min}{1.1}
\defval{eq.sc.bh.cab.rel}{0.51}
\defval{eq.sc.bh.cab.rr}{86.1}
\defval{eq.sc.bh.cheap.0.01.cab}{86.6}
\defval{eq.sc.bh.cheap.0.01.fullrr}{87.0}
\defval{eq.sc.bh.cheap.0.01.rr}{85.1}
\defval{eq.sc.bh.cheap.0.025.cab}{86.6}
\defval{eq.sc.bh.cheap.0.025.fullrr}{87.0}
\defval{eq.sc.bh.cheap.0.025.rr}{85.9}
\defval{eq.sc.bh.compat.1000.cab}{86.1}
\defval{eq.sc.bh.compat.1000.fullrr}{86.3}
\defval{eq.sc.bh.compat.1000.rr}{78.4}
\defval{eq.sc.bh.compat.2000.cab}{86.1}
\defval{eq.sc.bh.compat.2000.fullrr}{86.3}
\defval{eq.sc.bh.compat.2000.rr}{82.9}
\defval{eq.sc.bh.compat.250.cab}{86.1}
\defval{eq.sc.bh.compat.250.fullrr}{86.3}
\defval{eq.sc.bh.compat.250.rr}{70.1}
\defval{eq.sc.bh.compat.500.cab}{86.1}
\defval{eq.sc.bh.compat.500.fullrr}{86.3}
\defval{eq.sc.bh.compat.500.rr}{74.4}
\defval{eq.sc.bh.fm1.1000.cab}{86.1}
\defval{eq.sc.bh.fm1.1000.fullrr}{86.3}
\defval{eq.sc.bh.fm1.1000.rr}{82.9}
\defval{eq.sc.bh.fm1.2000.cab}{86.1}
\defval{eq.sc.bh.fm1.2000.fullrr}{86.3}
\defval{eq.sc.bh.fm1.2000.rr}{84.9}
\defval{eq.sc.bh.fm1.250.cab}{86.1}
\defval{eq.sc.bh.fm1.250.fullrr}{86.3}
\defval{eq.sc.bh.fm1.250.rr}{78.3}
\defval{eq.sc.bh.fm1.500.cab}{86.1}
\defval{eq.sc.bh.fm1.500.fullrr}{86.3}
\defval{eq.sc.bh.fm1.500.rr}{80.3}
\defval{eq.sc.bh.fm2.1000.cab}{87.4}
\defval{eq.sc.bh.fm2.1000.fullrr}{87.6}
\defval{eq.sc.bh.fm2.1000.rr}{87.0}
\defval{eq.sc.bh.fm2.2000.cab}{87.4}
\defval{eq.sc.bh.fm2.2000.fullrr}{87.6}
\defval{eq.sc.bh.fm2.2000.rr}{87.8}
\defval{eq.sc.bh.fm2.250.cab}{87.4}
\defval{eq.sc.bh.fm2.250.fullrr}{87.6}
\defval{eq.sc.bh.fm2.250.rr}{84.5}
\defval{eq.sc.bh.fm2.500.cab}{87.4}
\defval{eq.sc.bh.fm2.500.fullrr}{87.6}
\defval{eq.sc.bh.fm2.500.rr}{86.2}
\defval{eq.sc.bh.full.rr}{86.3}
\defval{eq.sc.bh.rand.1000.cab}{86.1}
\defval{eq.sc.bh.rand.1000.fullrr}{86.3}
\defval{eq.sc.bh.rand.1000.rr}{81.7}
\defval{eq.sc.bh.rand.2000.cab}{86.1}
\defval{eq.sc.bh.rand.2000.fullrr}{86.3}
\defval{eq.sc.bh.rand.2000.rr}{84.5}
\defval{eq.sc.bh.rand.250.cab}{86.1}
\defval{eq.sc.bh.rand.250.fullrr}{86.3}
\defval{eq.sc.bh.rand.250.rr}{67.8}
\defval{eq.sc.bh.rand.500.cab}{86.1}
\defval{eq.sc.bh.rand.500.fullrr}{86.3}
\defval{eq.sc.bh.rand.500.rr}{77.3}
\defval{eq.sc.bh.rand2000.gap}{+1.6}
\defval{eq.sc.bh.rand2000.loss}{1.8}
\defval{eq.sc.bh.rand2000.p}{0.03}
\defval{eq.sc.bh.rand2000.risk}{3.35}
\defval{eq.sc.bh.rand2000.rr}{84.5}
\defval{eq.sc.bh.ratio.1000.cab}{86.1}
\defval{eq.sc.bh.ratio.1000.fullrr}{86.3}
\defval{eq.sc.bh.ratio.1000.rr}{76.0}
\defval{eq.sc.bh.ratio.2000.cab}{86.1}
\defval{eq.sc.bh.ratio.2000.fullrr}{86.3}
\defval{eq.sc.bh.ratio.2000.rr}{83.8}
\defval{eq.sc.bh.ratio.250.cab}{86.1}
\defval{eq.sc.bh.ratio.250.fullrr}{86.3}
\defval{eq.sc.bh.ratio.250.rr}{57.4}
\defval{eq.sc.bh.ratio.500.cab}{86.1}
\defval{eq.sc.bh.ratio.500.fullrr}{86.3}
\defval{eq.sc.bh.ratio.500.rr}{66.8}
\defval{eq.sc.cab.ms}{415}
\defval{eq.sc.cab.speed}{1.59}
\defval{eq.sc.cheap.min.ms}{553}
\defval{eq.sc.cheap.reach.ms}{632}
\defval{eq.sc.cheap.reach.x}{1.5}
\defval{eq.sc.compat.1000.ms}{107}
\defval{eq.sc.compat.2000.ms}{258}
\defval{eq.sc.compat.250.ms}{29}
\defval{eq.sc.compat.500.ms}{51}
\defval{eq.sc.compat.atcab}{84.2}
\defval{eq.sc.compat.gap}{+1.9}
\defval{eq.sc.compat.gapu}{1.9}
\defval{eq.sc.compat.min.ms}{29}
\defval{eq.sc.compat.reach.ms}{637}
\defval{eq.sc.compat.reach.x}{1.5}
\defval{eq.sc.fm1.1000.ms}{402}
\defval{eq.sc.fm1.2000.ms}{554}
\defval{eq.sc.fm1.250.ms}{303}
\defval{eq.sc.fm1.500.ms}{330}
\defval{eq.sc.fm1.atcab}{83.1}
\defval{eq.sc.fm1.gap}{+3.0}
\defval{eq.sc.fm1.gapu}{3.0}
\defval{eq.sc.fm1.min.ms}{303}
\defval{eq.sc.fm1.reach.ms}{645}
\defval{eq.sc.fm1.reach.x}{1.6}
\defval{eq.sc.fm1.signal.ms}{280}
\defval{eq.sc.fm2.1000.ms}{699}
\defval{eq.sc.fm2.2000.ms}{849}
\defval{eq.sc.fm2.250.ms}{606}
\defval{eq.sc.fm2.500.ms}{631}
\defval{eq.sc.fm2.min.ms}{606}
\defval{eq.sc.fm2.reach.ms}{656}
\defval{eq.sc.fm2.reach.x}{1.6}
\defval{eq.sc.fm2.signal.ms}{584}
\defval{eq.sc.full.ms}{660}
\defval{eq.sc.live.n}{300}
\defval{eq.sc.lo.best.d}{\ensuremath{-}2.6}
\defval{eq.sc.lo.best.risk}{4.49}
\defval{eq.sc.lo.best.trel}{0.75}
\defval{eq.sc.lo.cab.rel}{0.98}
\defval{eq.sc.lo.cab.risk}{0.00}
\defval{eq.sc.lo.cab.rr}{37.5}
\defval{eq.sc.lo.cab.trel}{1.00}
\defval{eq.sc.lo.cheap.0.01.cab}{41.7}
\defval{eq.sc.lo.cheap.0.01.fullrr}{41.7}
\defval{eq.sc.lo.cheap.0.01.rr}{34.5}
\defval{eq.sc.lo.cheap.0.025.cab}{41.7}
\defval{eq.sc.lo.cheap.0.025.fullrr}{41.7}
\defval{eq.sc.lo.cheap.0.025.rr}{38.1}
\defval{eq.sc.lo.compat.1000.cab}{37.5}
\defval{eq.sc.lo.compat.1000.fullrr}{37.5}
\defval{eq.sc.lo.compat.1000.rr}{28.2}
\defval{eq.sc.lo.compat.2000.cab}{37.5}
\defval{eq.sc.lo.compat.2000.fullrr}{37.5}
\defval{eq.sc.lo.compat.2000.rr}{32.3}
\defval{eq.sc.lo.compat.250.cab}{37.5}
\defval{eq.sc.lo.compat.250.fullrr}{37.5}
\defval{eq.sc.lo.compat.250.rr}{21.1}
\defval{eq.sc.lo.compat.500.cab}{37.5}
\defval{eq.sc.lo.compat.500.fullrr}{37.5}
\defval{eq.sc.lo.compat.500.rr}{24.5}
\defval{eq.sc.lo.fm1.1000.cab}{37.5}
\defval{eq.sc.lo.fm1.1000.fullrr}{37.5}
\defval{eq.sc.lo.fm1.1000.rr}{31.5}
\defval{eq.sc.lo.fm1.2000.cab}{37.5}
\defval{eq.sc.lo.fm1.2000.fullrr}{37.5}
\defval{eq.sc.lo.fm1.2000.rr}{34.9}
\defval{eq.sc.lo.fm1.250.cab}{37.5}
\defval{eq.sc.lo.fm1.250.fullrr}{37.5}
\defval{eq.sc.lo.fm1.250.rr}{24.8}
\defval{eq.sc.lo.fm1.500.cab}{37.5}
\defval{eq.sc.lo.fm1.500.fullrr}{37.5}
\defval{eq.sc.lo.fm1.500.rr}{28.7}
\defval{eq.sc.lo.fm2.1000.cab}{39.2}
\defval{eq.sc.lo.fm2.1000.fullrr}{39.2}
\defval{eq.sc.lo.fm2.1000.rr}{35.0}
\defval{eq.sc.lo.fm2.2000.cab}{39.2}
\defval{eq.sc.lo.fm2.2000.fullrr}{39.2}
\defval{eq.sc.lo.fm2.2000.rr}{38.1}
\defval{eq.sc.lo.fm2.250.cab}{39.2}
\defval{eq.sc.lo.fm2.250.fullrr}{39.2}
\defval{eq.sc.lo.fm2.250.rr}{32.1}
\defval{eq.sc.lo.fm2.500.cab}{39.2}
\defval{eq.sc.lo.fm2.500.fullrr}{39.2}
\defval{eq.sc.lo.fm2.500.rr}{35.4}
\defval{eq.sc.lo.full.rr}{37.5}
\defval{eq.sc.lo.fullrr}{37.5}
\defval{eq.sc.lo.minloss}{2.6}
\defval{eq.sc.lo.minrisk}{4.04}
\defval{eq.sc.lo.rand.1000.cab}{37.5}
\defval{eq.sc.lo.rand.1000.fullrr}{37.5}
\defval{eq.sc.lo.rand.1000.rr}{30.3}
\defval{eq.sc.lo.rand.2000.cab}{37.5}
\defval{eq.sc.lo.rand.2000.fullrr}{37.5}
\defval{eq.sc.lo.rand.2000.rr}{33.8}
\defval{eq.sc.lo.rand.250.cab}{37.5}
\defval{eq.sc.lo.rand.250.fullrr}{37.5}
\defval{eq.sc.lo.rand.250.rr}{12.9}
\defval{eq.sc.lo.rand.500.cab}{37.5}
\defval{eq.sc.lo.rand.500.fullrr}{37.5}
\defval{eq.sc.lo.rand.500.rr}{22.7}
\defval{eq.sc.lo.rand2000.gap}{+3.7}
\defval{eq.sc.lo.rand2000.loss}{3.7}
\defval{eq.sc.lo.rand2000.p}{5.6\times10^{-6}}
\defval{eq.sc.lo.rand2000.risk}{4.83}
\defval{eq.sc.lo.rand2000.rr}{33.8}
\defval{eq.sc.lo.ratio.1000.cab}{37.5}
\defval{eq.sc.lo.ratio.1000.fullrr}{37.5}
\defval{eq.sc.lo.ratio.1000.rr}{25.7}
\defval{eq.sc.lo.ratio.2000.cab}{37.5}
\defval{eq.sc.lo.ratio.2000.fullrr}{37.5}
\defval{eq.sc.lo.ratio.2000.rr}{32.0}
\defval{eq.sc.lo.ratio.250.cab}{37.5}
\defval{eq.sc.lo.ratio.250.fullrr}{37.5}
\defval{eq.sc.lo.ratio.250.rr}{14.0}
\defval{eq.sc.lo.ratio.500.cab}{37.5}
\defval{eq.sc.lo.ratio.500.fullrr}{37.5}
\defval{eq.sc.lo.ratio.500.rr}{18.9}
\defval{eq.sc.rand.1000.ms}{132}
\defval{eq.sc.rand.2000.ms}{282}
\defval{eq.sc.rand.250.ms}{27}
\defval{eq.sc.rand.500.ms}{56}
\defval{eq.sc.rand.atcab}{85.1}
\defval{eq.sc.rand.gap}{+1.0}
\defval{eq.sc.rand.gapu}{1.0}
\defval{eq.sc.rand.min.ms}{27}
\defval{eq.sc.rand.reach.ms}{618}
\defval{eq.sc.rand.reach.x}{1.5}
\defval{eq.sc.rand2000.ms}{282}
\defval{eq.sc.ratio.1000.ms}{127}
\defval{eq.sc.ratio.2000.ms}{273}
\defval{eq.sc.ratio.250.ms}{28}
\defval{eq.sc.ratio.500.ms}{62}
\defval{eq.sc.ratio.atcab}{84.7}
\defval{eq.sc.ratio.gap}{+1.4}
\defval{eq.sc.ratio.gapu}{1.4}
\defval{eq.sc.ratio.min.ms}{28}
\defval{eq.sc.ratio.reach.ms}{629}
\defval{eq.sc.ratio.reach.x}{1.5}
\defval{eq.tr.bh.cab.rel}{0.51}
\defval{eq.tr.bh.cab.rr}{87.2}
\defval{eq.tr.bh.cheap.250.cab}{87.4}
\defval{eq.tr.bh.cheap.250.fullrr}{87.8}
\defval{eq.tr.bh.cheap.250.rr}{85.9}
\defval{eq.tr.bh.cheap.500.cab}{87.4}
\defval{eq.tr.bh.cheap.500.fullrr}{87.8}
\defval{eq.tr.bh.cheap.500.rr}{86.6}
\defval{eq.tr.bh.compat.1000.cab}{87.2}
\defval{eq.tr.bh.compat.1000.fullrr}{87.6}
\defval{eq.tr.bh.compat.1000.rr}{78.5}
\defval{eq.tr.bh.compat.2000.cab}{87.2}
\defval{eq.tr.bh.compat.2000.fullrr}{87.6}
\defval{eq.tr.bh.compat.2000.rr}{83.3}
\defval{eq.tr.bh.compat.250.cab}{87.2}
\defval{eq.tr.bh.compat.250.fullrr}{87.6}
\defval{eq.tr.bh.compat.250.rr}{69.6}
\defval{eq.tr.bh.compat.500.cab}{87.2}
\defval{eq.tr.bh.compat.500.fullrr}{87.6}
\defval{eq.tr.bh.compat.500.rr}{74.6}
\defval{eq.tr.bh.fm1.1000.cab}{87.2}
\defval{eq.tr.bh.fm1.1000.fullrr}{87.6}
\defval{eq.tr.bh.fm1.1000.rr}{83.4}
\defval{eq.tr.bh.fm1.2000.cab}{87.2}
\defval{eq.tr.bh.fm1.2000.fullrr}{87.6}
\defval{eq.tr.bh.fm1.2000.rr}{84.8}
\defval{eq.tr.bh.fm1.250.cab}{87.2}
\defval{eq.tr.bh.fm1.250.fullrr}{87.6}
\defval{eq.tr.bh.fm1.250.rr}{78.4}
\defval{eq.tr.bh.fm1.500.cab}{87.2}
\defval{eq.tr.bh.fm1.500.fullrr}{87.6}
\defval{eq.tr.bh.fm1.500.rr}{81.0}
\defval{eq.tr.bh.fm2.1000.cab}{88.3}
\defval{eq.tr.bh.fm2.1000.fullrr}{88.5}
\defval{eq.tr.bh.fm2.1000.rr}{87.6}
\defval{eq.tr.bh.fm2.2000.cab}{88.3}
\defval{eq.tr.bh.fm2.2000.fullrr}{88.5}
\defval{eq.tr.bh.fm2.2000.rr}{87.8}
\defval{eq.tr.bh.fm2.250.cab}{88.3}
\defval{eq.tr.bh.fm2.250.fullrr}{88.5}
\defval{eq.tr.bh.fm2.250.rr}{84.7}
\defval{eq.tr.bh.fm2.500.cab}{88.3}
\defval{eq.tr.bh.fm2.500.fullrr}{88.5}
\defval{eq.tr.bh.fm2.500.rr}{86.2}
\defval{eq.tr.bh.full.rr}{87.6}
\defval{eq.tr.bh.rand.1000.cab}{87.2}
\defval{eq.tr.bh.rand.1000.fullrr}{87.6}
\defval{eq.tr.bh.rand.1000.rr}{81.1}
\defval{eq.tr.bh.rand.2000.cab}{87.2}
\defval{eq.tr.bh.rand.2000.fullrr}{87.6}
\defval{eq.tr.bh.rand.2000.rr}{84.4}
\defval{eq.tr.bh.rand.250.cab}{87.2}
\defval{eq.tr.bh.rand.250.fullrr}{87.6}
\defval{eq.tr.bh.rand.250.rr}{60.5}
\defval{eq.tr.bh.rand.500.cab}{87.2}
\defval{eq.tr.bh.rand.500.fullrr}{87.6}
\defval{eq.tr.bh.rand.500.rr}{74.9}
\defval{eq.tr.bh.rand2000.gap}{+2.8}
\defval{eq.tr.bh.rand2000.loss}{3.2}
\defval{eq.tr.bh.rand2000.p}{2.5\times10^{-5}}
\defval{eq.tr.bh.rand2000.risk}{3.82}
\defval{eq.tr.bh.rand2000.rr}{84.4}
\defval{eq.tr.bh.ratio.1000.cab}{87.2}
\defval{eq.tr.bh.ratio.1000.fullrr}{87.6}
\defval{eq.tr.bh.ratio.1000.rr}{75.3}
\defval{eq.tr.bh.ratio.2000.cab}{87.2}
\defval{eq.tr.bh.ratio.2000.fullrr}{87.6}
\defval{eq.tr.bh.ratio.2000.rr}{83.0}
\defval{eq.tr.bh.ratio.250.cab}{87.2}
\defval{eq.tr.bh.ratio.250.fullrr}{87.6}
\defval{eq.tr.bh.ratio.250.rr}{55.5}
\defval{eq.tr.bh.ratio.500.cab}{87.2}
\defval{eq.tr.bh.ratio.500.fullrr}{87.6}
\defval{eq.tr.bh.ratio.500.rr}{66.5}
\defval{eq.tr.cab.ms}{567}
\defval{eq.tr.cab.speed}{1.81}
\defval{eq.tr.cheap.min.ms}{644}
\defval{eq.tr.cheap.reach.ms}{917}
\defval{eq.tr.cheap.reach.x}{1.6}
\defval{eq.tr.compat.1000.ms}{184}
\defval{eq.tr.compat.2000.ms}{405}
\defval{eq.tr.compat.250.ms}{62}
\defval{eq.tr.compat.500.ms}{100}
\defval{eq.tr.compat.atcab}{84.4}
\defval{eq.tr.compat.gap}{+2.8}
\defval{eq.tr.compat.gapu}{2.8}
\defval{eq.tr.compat.min.ms}{62}
\defval{eq.tr.compat.reach.ms}{969}
\defval{eq.tr.compat.reach.x}{1.7}
\defval{eq.tr.fm1.1000.ms}{445}
\defval{eq.tr.fm1.2000.ms}{673}
\defval{eq.tr.fm1.250.ms}{310}
\defval{eq.tr.fm1.500.ms}{348}
\defval{eq.tr.fm1.atcab}{84.3}
\defval{eq.tr.fm1.gap}{+2.9}
\defval{eq.tr.fm1.gapu}{2.9}
\defval{eq.tr.fm1.min.ms}{310}
\defval{eq.tr.fm1.reach.ms}{972}
\defval{eq.tr.fm1.reach.x}{1.7}
\defval{eq.tr.fm1.signal.ms}{278}
\defval{eq.tr.fm2.1000.ms}{754}
\defval{eq.tr.fm2.2000.ms}{978}
\defval{eq.tr.fm2.250.ms}{627}
\defval{eq.tr.fm2.500.ms}{665}
\defval{eq.tr.fm2.min.ms}{627}
\defval{eq.tr.fm2.reach.ms}{967}
\defval{eq.tr.fm2.reach.x}{1.7}
\defval{eq.tr.fm2.signal.ms}{580}
\defval{eq.tr.full.ms}{1,027}
\defval{eq.tr.k1.250.ms}{644}
\defval{eq.tr.k1.500.ms}{697}
\defval{eq.tr.live.n}{300}
\defval{eq.tr.lo.best.d}{\ensuremath{-}1.3}
\defval{eq.tr.lo.best.risk}{3.14}
\defval{eq.tr.lo.best.trel}{0.65}
\defval{eq.tr.lo.cab.rel}{0.97}
\defval{eq.tr.lo.cab.risk}{0.22}
\defval{eq.tr.lo.cab.rr}{37.6}
\defval{eq.tr.lo.cab.trel}{0.99}
\defval{eq.tr.lo.cheap.250.cab}{42.2}
\defval{eq.tr.lo.cheap.250.fullrr}{42.2}
\defval{eq.tr.lo.cheap.250.rr}{40.8}
\defval{eq.tr.lo.cheap.500.cab}{42.2}
\defval{eq.tr.lo.cheap.500.fullrr}{42.2}
\defval{eq.tr.lo.cheap.500.rr}{40.8}
\defval{eq.tr.lo.compat.1000.cab}{37.6}
\defval{eq.tr.lo.compat.1000.fullrr}{37.7}
\defval{eq.tr.lo.compat.1000.rr}{27.7}
\defval{eq.tr.lo.compat.2000.cab}{37.6}
\defval{eq.tr.lo.compat.2000.fullrr}{37.7}
\defval{eq.tr.lo.compat.2000.rr}{32.2}
\defval{eq.tr.lo.compat.250.cab}{37.6}
\defval{eq.tr.lo.compat.250.fullrr}{37.7}
\defval{eq.tr.lo.compat.250.rr}{21.3}
\defval{eq.tr.lo.compat.500.cab}{37.6}
\defval{eq.tr.lo.compat.500.fullrr}{37.7}
\defval{eq.tr.lo.compat.500.rr}{24.5}
\defval{eq.tr.lo.fm1.1000.cab}{37.6}
\defval{eq.tr.lo.fm1.1000.fullrr}{37.7}
\defval{eq.tr.lo.fm1.1000.rr}{31.2}
\defval{eq.tr.lo.fm1.2000.cab}{37.6}
\defval{eq.tr.lo.fm1.2000.fullrr}{37.7}
\defval{eq.tr.lo.fm1.2000.rr}{35.5}
\defval{eq.tr.lo.fm1.250.cab}{37.6}
\defval{eq.tr.lo.fm1.250.fullrr}{37.7}
\defval{eq.tr.lo.fm1.250.rr}{25.7}
\defval{eq.tr.lo.fm1.500.cab}{37.6}
\defval{eq.tr.lo.fm1.500.fullrr}{37.7}
\defval{eq.tr.lo.fm1.500.rr}{29.7}
\defval{eq.tr.lo.fm2.1000.cab}{40.1}
\defval{eq.tr.lo.fm2.1000.fullrr}{39.9}
\defval{eq.tr.lo.fm2.1000.rr}{36.1}
\defval{eq.tr.lo.fm2.2000.cab}{40.1}
\defval{eq.tr.lo.fm2.2000.fullrr}{39.9}
\defval{eq.tr.lo.fm2.2000.rr}{37.7}
\defval{eq.tr.lo.fm2.250.cab}{40.1}
\defval{eq.tr.lo.fm2.250.fullrr}{39.9}
\defval{eq.tr.lo.fm2.250.rr}{32.1}
\defval{eq.tr.lo.fm2.500.cab}{40.1}
\defval{eq.tr.lo.fm2.500.fullrr}{39.9}
\defval{eq.tr.lo.fm2.500.rr}{36.1}
\defval{eq.tr.lo.full.rr}{37.7}
\defval{eq.tr.lo.fullrr}{37.7}
\defval{eq.tr.lo.minloss}{1.3}
\defval{eq.tr.lo.minrisk}{2.69}
\defval{eq.tr.lo.rand.1000.cab}{37.6}
\defval{eq.tr.lo.rand.1000.fullrr}{37.7}
\defval{eq.tr.lo.rand.1000.rr}{29.0}
\defval{eq.tr.lo.rand.2000.cab}{37.6}
\defval{eq.tr.lo.rand.2000.fullrr}{37.7}
\defval{eq.tr.lo.rand.2000.rr}{34.3}
\defval{eq.tr.lo.rand.250.cab}{37.6}
\defval{eq.tr.lo.rand.250.fullrr}{37.7}
\defval{eq.tr.lo.rand.250.rr}{12.2}
\defval{eq.tr.lo.rand.500.cab}{37.6}
\defval{eq.tr.lo.rand.500.fullrr}{37.7}
\defval{eq.tr.lo.rand.500.rr}{22.7}
\defval{eq.tr.lo.rand2000.gap}{+3.3}
\defval{eq.tr.lo.rand2000.loss}{3.4}
\defval{eq.tr.lo.rand2000.p}{3.4\times10^{-4}}
\defval{eq.tr.lo.rand2000.risk}{5.27}
\defval{eq.tr.lo.rand2000.rr}{34.3}
\defval{eq.tr.lo.ratio.1000.cab}{37.6}
\defval{eq.tr.lo.ratio.1000.fullrr}{37.7}
\defval{eq.tr.lo.ratio.1000.rr}{25.7}
\defval{eq.tr.lo.ratio.2000.cab}{37.6}
\defval{eq.tr.lo.ratio.2000.fullrr}{37.7}
\defval{eq.tr.lo.ratio.2000.rr}{32.0}
\defval{eq.tr.lo.ratio.250.cab}{37.6}
\defval{eq.tr.lo.ratio.250.fullrr}{37.7}
\defval{eq.tr.lo.ratio.250.rr}{13.7}
\defval{eq.tr.lo.ratio.500.cab}{37.6}
\defval{eq.tr.lo.ratio.500.fullrr}{37.7}
\defval{eq.tr.lo.ratio.500.rr}{19.5}
\defval{eq.tr.rand.1000.ms}{140}
\defval{eq.tr.rand.2000.ms}{393}
\defval{eq.tr.rand.250.ms}{5}
\defval{eq.tr.rand.500.ms}{31}
\defval{eq.tr.rand.atcab}{85.3}
\defval{eq.tr.rand.gap}{+1.9}
\defval{eq.tr.rand.gapu}{1.9}
\defval{eq.tr.rand.min.ms}{5}
\defval{eq.tr.rand.reach.ms}{948}
\defval{eq.tr.rand.reach.x}{1.7}
\defval{eq.tr.rand2000.ms}{393}
\defval{eq.tr.ratio.1000.ms}{151}
\defval{eq.tr.ratio.2000.ms}{392}
\defval{eq.tr.ratio.250.ms}{10}
\defval{eq.tr.ratio.500.ms}{40}
\defval{eq.tr.ratio.atcab}{84.3}
\defval{eq.tr.ratio.gap}{+2.9}
\defval{eq.tr.ratio.gapu}{2.9}
\defval{eq.tr.ratio.min.ms}{10}
\defval{eq.tr.ratio.reach.ms}{972}
\defval{eq.tr.ratio.reach.x}{1.7}
\defval{ev.groups.n}{60}
\defval{ev.groups.over}{2}
\defval{ev.groups.over.lost}{9}
\defval{ev.groups.over.n}{428}
\defval{ev.groups.over.risk}{2.10}
\defval{ev.groups.over.step}{0.2}
\defval{ev.refit.n}{120}
\defval{ev.refit.over}{1}
\defval{ev.refit.risk.max}{1.08}
\defval{ev.worst.group.fpfh.max}{0.67}
\defval{ev.worst.group.max}{2.10}
\defval{ev.worst.marg.fpfh.max}{1.67}
\defval{ev.worst.marg.max}{3.24}
\defval{ev.worst.marg.min}{0.00}
\defval{ev3.groups.n}{60}
\defval{ev3.groups.over}{1}
\defval{ev3.groups.over.lost}{9}
\defval{ev3.groups.over.n}{428}
\defval{ev3.groups.over.risk}{2.10}
\defval{ev3.groups.over.where}{TurboReg on 3DMatch (FCGF), hard group}
\defval{ev3.refit.n}{10}
\defval{ev3.refit.over}{0}
\defval{ev3.refit.risk.max}{0.68}
\defval{ev3.refit.sc.lo.max}{1.05}
\defval{ev3.refit.sc.lo.med}{1.03}
\defval{ev3.refit.sc.lo.min}{1.01}
\defval{ev3.refit.sc.m.max}{1.84}
\defval{ev3.refit.sc.m.med}{1.73}
\defval{ev3.refit.sc.m.min}{1.50}
\defval{ev3.refit.tr.lo.max}{1.05}
\defval{ev3.refit.tr.lo.med}{1.04}
\defval{ev3.refit.tr.lo.min}{1.02}
\defval{ev3.refit.tr.m.max}{1.91}
\defval{ev3.refit.tr.m.med}{1.75}
\defval{ev3.refit.tr.m.min}{1.45}
\defval{ev3.scene.hi.n}{10}
\defval{ev3.scene.hi.sc.faster}{10}
\defval{ev3.scene.hi.sc.max}{3.44}
\defval{ev3.scene.hi.sc.min}{1.08}
\defval{ev3.scene.hi.sc.risk.max}{0.00}
\defval{ev3.scene.hi.sc.risk.n}{0}
\defval{ev3.scene.hi.sc.vs2}{10}
\defval{ev3.scene.hi.tr.faster}{10}
\defval{ev3.scene.hi.tr.max}{5.64}
\defval{ev3.scene.hi.tr.min}{1.17}
\defval{ev3.scene.hi.tr.risk.max}{0.00}
\defval{ev3.scene.hi.tr.risk.n}{0}
\defval{ev3.scene.hi.tr.vs2}{10}
\defval{ev3.scene.lo.n}{10}
\defval{ev3.scene.lo.sc.faster}{8}
\defval{ev3.scene.lo.sc.max}{1.20}
\defval{ev3.scene.lo.sc.min}{0.98}
\defval{ev3.scene.lo.sc.risk.max}{0.00}
\defval{ev3.scene.lo.sc.risk.n}{0}
\defval{ev3.scene.lo.sc.vs2}{9}
\defval{ev3.scene.lo.tr.faster}{9}
\defval{ev3.scene.lo.tr.max}{1.18}
\defval{ev3.scene.lo.tr.min}{0.99}
\defval{ev3.scene.lo.tr.risk.max}{1.33}
\defval{ev3.scene.lo.tr.risk.n}{1}
\defval{ev3.scene.lo.tr.vs2}{10}
\defval{ex.gain.max}{+22}
\defval{ex.gain.min}{\ensuremath{-}6}
\defval{ex.risk.max}{0.79}
\defval{ex.sc.3DLoMatch.base}{0.97}
\defval{ex.sc.3DLoMatch.best}{1.00}
\defval{ex.sc.3DMatch.base}{1.55}
\defval{ex.sc.3DMatch.best}{1.69}
\defval{ex.sc.fcgfown_3DLoMatch.base}{1.13}
\defval{ex.sc.fcgfown_3DLoMatch.best}{1.06}
\defval{ex.sc.fcgfown_3DMatch.base}{1.06}
\defval{ex.sc.fcgfown_3DMatch.best}{1.02}
\defval{ex.sc.kitti_test.base}{1.15}
\defval{ex.sc.kitti_test.best}{1.21}
\defval{ex.sc.v2_indoor_fcgf.chosen}{quadratic logistic}
\defval{ex.sc.v2_indoor_fpfh.chosen}{boosted trees}
\defval{ex.sc.v2_kitti_fpfh.chosen}{quadratic logistic}
\defval{ex.tr.3DLoMatch.base}{0.97}
\defval{ex.tr.3DLoMatch.best}{1.01}
\defval{ex.tr.3DMatch.base}{1.45}
\defval{ex.tr.3DMatch.best}{1.77}
\defval{ex.tr.fcgfown_3DLoMatch.base}{1.10}
\defval{ex.tr.fcgfown_3DLoMatch.best}{1.10}
\defval{ex.tr.fcgfown_3DMatch.base}{1.05}
\defval{ex.tr.fcgfown_3DMatch.best}{1.04}
\defval{ex.tr.kitti_test.base}{1.14}
\defval{ex.tr.kitti_test.best}{1.08}
\defval{ex.tr.v2_indoor_fcgf.chosen}{boosted trees}
\defval{ex.tr.v2_indoor_fpfh.chosen}{boosted trees}
\defval{ex.tr.v2_kitti_fpfh.chosen}{logistic, $C{=}0.1$}
\defval{fid.fcgf.indoor.gap.max}{1.3}
\defval{fid.fcgf.indoor.gap.min}{0.5}
\defval{fid.fcgf.kitti.gap.max}{4.3}
\defval{fid.fcgf.kitti.gap.min}{3.3}
\defval{fid.fpfh.indoor.gap.max}{4.4}
\defval{fid.fpfh.indoor.gap.min}{2.0}
\defval{fid.fpfh.kitti.gap.max}{5.5}
\defval{fid.fpfh.kitti.gap.min}{4.1}
\defval{fid.mc.fcgf.ki.gap}{4.6}
\defval{fid.mc.fcgf.ki.ours}{93.2}
\defval{fid.mc.fcgf.lo.gap}{0.5}
\defval{fid.mc.fcgf.lo.ours}{59.4}
\defval{fid.mc.fcgf.m.gap}{1.3}
\defval{fid.mc.fcgf.m.ours}{92.4}
\defval{fid.mc.fpfh.ki.gap}{6.7}
\defval{fid.mc.fpfh.ki.ours}{92.8}
\defval{fid.mc.fpfh.lo.gap}{3.6}
\defval{fid.mc.fpfh.lo.ours}{37.3}
\defval{fid.mc.fpfh.m.gap}{2.8}
\defval{fid.mc.fpfh.m.ours}{81.3}
\defval{fid.sc.fcgf.ki.gap}{3.3}
\defval{fid.sc.fcgf.ki.ours}{93.9}
\defval{fid.sc.fcgf.lo.gap}{0.5}
\defval{fid.sc.fcgf.lo.ours}{58.2}
\defval{fid.sc.fcgf.m.gap}{0.6}
\defval{fid.sc.fcgf.m.ours}{92.5}
\defval{fid.sc.fpfh.ki.gap}{4.1}
\defval{fid.sc.fpfh.ki.ours}{92.3}
\defval{fid.sc.fpfh.lo.gap}{2.0}
\defval{fid.sc.fpfh.lo.ours}{36.6}
\defval{fid.sc.fpfh.m.gap}{2.2}
\defval{fid.sc.fpfh.m.ours}{81.5}
\defval{fid.tr.fcgf.ki.gap}{4.3}
\defval{fid.tr.fcgf.ki.ours}{93.9}
\defval{fid.tr.fcgf.lo.gap}{1.3}
\defval{fid.tr.fcgf.lo.ours}{58.4}
\defval{fid.tr.fcgf.m.gap}{1.0}
\defval{fid.tr.fcgf.m.ours}{92.6}
\defval{fid.tr.fpfh.ki.gap}{5.5}
\defval{fid.tr.fpfh.ki.ours}{92.3}
\defval{fid.tr.fpfh.lo.gap}{4.4}
\defval{fid.tr.fpfh.lo.ours}{36.6}
\defval{fid.tr.fpfh.m.gap}{2.2}
\defval{fid.tr.fpfh.m.ours}{81.9}
\defval{fki.marg.risk.max}{0.00}
\defval{fki.marg.risk.min}{0.00}
\defval{fki.n.test}{555}
\defval{fki.unsolv.time.range}{6--7}
\defval{fkr.marg.risk.max}{0.00}
\defval{fkr.marg.risk.min}{0.00}
\defval{fkr.n.test}{203}
\defval{fkr.unsolv.time.range}{8}
\defval{flo.marg.risk.max}{1.35}
\defval{flo.marg.risk.min}{0.00}
\defval{flo.n.test}{1,781}
\defval{flo.unsolv.time.range}{41}
\defval{fm.marg.risk.max}{1.29}
\defval{fm.marg.risk.min}{0.00}
\defval{fm.n.test}{1,623}
\defval{fm.unsolv.time.range}{6}
\defval{gate.dev.overhead.max}{20}
\defval{gate.dev.overhead.min}{10}
\defval{gate.dev.pred.ms}{4}
\defval{gate.dev.thread.diff}{\ensuremath{-}1}
\defval{gate.order.ms}{11.6}
\defval{gate.pred.hgb.ms}{3.2}
\defval{gate.pred.logit.ms}{0.6}
\defval{gate.sc.3DLoMatch.cab}{0.97}
\defval{gate.sc.3DLoMatch.gate}{1.01}
\defval{gate.sc.3DMatch.cab}{1.55}
\defval{gate.sc.3DMatch.gate}{1.58}
\defval{gate.signals.ms}{11.5}
\defval{gate.tr.3DLoMatch.cab}{0.97}
\defval{gate.tr.3DLoMatch.gate}{1.00}
\defval{gate.tr.3DMatch.cab}{1.45}
\defval{gate.tr.3DMatch.gate}{1.47}
\defval{gpu.agree.mean}{100}
\defval{gpu.agree.min}{98}
\defval{gpu.conds.n}{30}
\defval{gpu.cpugap.max}{0.14}
\defval{gpu.device}{Tesla T4}
\defval{gpu.fullagree.min}{98}
\defval{gpu.gate.faster}{23}
\defval{gpu.mc.bh.fullms}{1,848}
\defval{gpu.mc.bh.fullrr}{88.0}
\defval{gpu.mc.bh.n}{300}
\defval{gpu.mc.bh.v2.agree}{100}
\defval{gpu.mc.bh.v2.risk}{0.00}
\defval{gpu.mc.bh.v2.rr}{88.0}
\defval{gpu.mc.bh.v2.speed}{2.17}
\defval{gpu.mc.bh.v2.speedhi}{2.65}
\defval{gpu.mc.bh.v2.speedlo}{1.82}
\defval{gpu.mc.bh.v3.agree}{100}
\defval{gpu.mc.bh.v3.risk}{1.00}
\defval{gpu.mc.bh.v3.rr}{87.0}
\defval{gpu.mc.bh.v3.speed}{3.04}
\defval{gpu.mc.bh.v3.speedhi}{3.79}
\defval{gpu.mc.bh.v3.speedlo}{2.51}
\defval{gpu.mc.bl.fullms}{975}
\defval{gpu.mc.bl.fullrr}{43.7}
\defval{gpu.mc.bl.n}{300}
\defval{gpu.mc.bl.v2.agree}{100}
\defval{gpu.mc.bl.v2.risk}{0.00}
\defval{gpu.mc.bl.v2.rr}{43.7}
\defval{gpu.mc.bl.v2.speed}{0.95}
\defval{gpu.mc.bl.v2.speedhi}{0.97}
\defval{gpu.mc.bl.v2.speedlo}{0.94}
\defval{gpu.mc.bl.v3.agree}{100}
\defval{gpu.mc.bl.v3.risk}{0.33}
\defval{gpu.mc.bl.v3.rr}{43.3}
\defval{gpu.mc.bl.v3.speed}{0.99}
\defval{gpu.mc.bl.v3.speedhi}{1.02}
\defval{gpu.mc.bl.v3.speedlo}{0.96}
\defval{gpu.mc.flo.fullms}{1,788}
\defval{gpu.mc.flo.fullrr}{60.7}
\defval{gpu.mc.flo.n}{300}
\defval{gpu.mc.flo.v2.agree}{100}
\defval{gpu.mc.flo.v2.risk}{0.33}
\defval{gpu.mc.flo.v2.rr}{60.7}
\defval{gpu.mc.flo.v2.speed}{1.07}
\defval{gpu.mc.flo.v2.speedhi}{1.12}
\defval{gpu.mc.flo.v2.speedlo}{1.03}
\defval{gpu.mc.flo.v3.agree}{100}
\defval{gpu.mc.flo.v3.risk}{0.00}
\defval{gpu.mc.flo.v3.rr}{60.7}
\defval{gpu.mc.flo.v3.speed}{1.03}
\defval{gpu.mc.flo.v3.speedhi}{1.06}
\defval{gpu.mc.flo.v3.speedlo}{1.00}
\defval{gpu.mc.fm.fullms}{2,508}
\defval{gpu.mc.fm.fullrr}{92.0}
\defval{gpu.mc.fm.n}{300}
\defval{gpu.mc.fm.v2.agree}{100}
\defval{gpu.mc.fm.v2.risk}{0.33}
\defval{gpu.mc.fm.v2.rr}{92.7}
\defval{gpu.mc.fm.v2.speed}{1.05}
\defval{gpu.mc.fm.v2.speedhi}{1.08}
\defval{gpu.mc.fm.v2.speedlo}{1.03}
\defval{gpu.mc.fm.v3.agree}{100}
\defval{gpu.mc.fm.v3.risk}{0.33}
\defval{gpu.mc.fm.v3.rr}{92.0}
\defval{gpu.mc.fm.v3.speed}{1.04}
\defval{gpu.mc.fm.v3.speedhi}{1.07}
\defval{gpu.mc.fm.v3.speedlo}{1.02}
\defval{gpu.mc.ki.fullms}{841}
\defval{gpu.mc.ki.fullrr}{92.3}
\defval{gpu.mc.ki.n}{300}
\defval{gpu.mc.ki.v2.agree}{100}
\defval{gpu.mc.ki.v2.risk}{0.33}
\defval{gpu.mc.ki.v2.rr}{92.0}
\defval{gpu.mc.ki.v2.speed}{1.24}
\defval{gpu.mc.ki.v2.speedhi}{1.34}
\defval{gpu.mc.ki.v2.speedlo}{1.16}
\defval{gpu.mc.ki.v3.agree}{100}
\defval{gpu.mc.ki.v3.risk}{0.33}
\defval{gpu.mc.ki.v3.rr}{92.0}
\defval{gpu.mc.ki.v3.speed}{1.30}
\defval{gpu.mc.ki.v3.speedhi}{1.39}
\defval{gpu.mc.ki.v3.speedlo}{1.21}
\defval{gpu.mc.kr.fullms}{926}
\defval{gpu.mc.kr.fullrr}{64.0}
\defval{gpu.mc.kr.n}{300}
\defval{gpu.mc.kr.v2.agree}{100}
\defval{gpu.mc.kr.v2.risk}{0.00}
\defval{gpu.mc.kr.v2.rr}{64.0}
\defval{gpu.mc.kr.v2.speed}{1.10}
\defval{gpu.mc.kr.v2.speedhi}{1.32}
\defval{gpu.mc.kr.v2.speedlo}{0.97}
\defval{gpu.mc.kr.v3.agree}{100}
\defval{gpu.mc.kr.v3.risk}{0.00}
\defval{gpu.mc.kr.v3.rr}{64.0}
\defval{gpu.mc.kr.v3.speed}{1.08}
\defval{gpu.mc.kr.v3.speedhi}{1.14}
\defval{gpu.mc.kr.v3.speedlo}{1.04}
\defval{gpu.mc.lo.fullms}{988}
\defval{gpu.mc.lo.fullrr}{42.7}
\defval{gpu.mc.lo.n}{300}
\defval{gpu.mc.lo.v2.agree}{100}
\defval{gpu.mc.lo.v2.risk}{0.00}
\defval{gpu.mc.lo.v2.rr}{42.7}
\defval{gpu.mc.lo.v2.speed}{0.97}
\defval{gpu.mc.lo.v2.speedhi}{0.99}
\defval{gpu.mc.lo.v2.speedlo}{0.95}
\defval{gpu.mc.lo.v3.agree}{100}
\defval{gpu.mc.lo.v3.risk}{0.00}
\defval{gpu.mc.lo.v3.rr}{42.7}
\defval{gpu.mc.lo.v3.speed}{1.02}
\defval{gpu.mc.lo.v3.speedhi}{1.07}
\defval{gpu.mc.lo.v3.speedlo}{0.99}
\defval{gpu.mc.m.fullms}{1,523}
\defval{gpu.mc.m.fullrr}{81.7}
\defval{gpu.mc.m.n}{300}
\defval{gpu.mc.m.v2.agree}{100}
\defval{gpu.mc.m.v2.risk}{0.00}
\defval{gpu.mc.m.v2.rr}{81.7}
\defval{gpu.mc.m.v2.speed}{1.86}
\defval{gpu.mc.m.v2.speedhi}{2.17}
\defval{gpu.mc.m.v2.speedlo}{1.61}
\defval{gpu.mc.m.v3.agree}{100}
\defval{gpu.mc.m.v3.risk}{0.00}
\defval{gpu.mc.m.v3.rr}{82.0}
\defval{gpu.mc.m.v3.speed}{2.43}
\defval{gpu.mc.m.v3.speedhi}{2.89}
\defval{gpu.mc.m.v3.speedlo}{2.08}
\defval{gpu.mc.sets.n}{10}
\defval{gpu.mc.th.fullms}{2,064}
\defval{gpu.mc.th.fullrr}{91.3}
\defval{gpu.mc.th.n}{300}
\defval{gpu.mc.th.v2.agree}{100}
\defval{gpu.mc.th.v2.risk}{0.33}
\defval{gpu.mc.th.v2.rr}{91.0}
\defval{gpu.mc.th.v2.speed}{3.45}
\defval{gpu.mc.th.v2.speedhi}{4.34}
\defval{gpu.mc.th.v2.speedlo}{2.75}
\defval{gpu.mc.th.v3.agree}{100}
\defval{gpu.mc.th.v3.risk}{0.00}
\defval{gpu.mc.th.v3.rr}{91.3}
\defval{gpu.mc.th.v3.speed}{3.44}
\defval{gpu.mc.th.v3.speedhi}{4.31}
\defval{gpu.mc.th.v3.speedlo}{2.73}
\defval{gpu.mc.tl.fullms}{1,170}
\defval{gpu.mc.tl.fullrr}{56.7}
\defval{gpu.mc.tl.n}{300}
\defval{gpu.mc.tl.v2.agree}{100}
\defval{gpu.mc.tl.v2.risk}{0.00}
\defval{gpu.mc.tl.v2.rr}{56.7}
\defval{gpu.mc.tl.v2.speed}{1.01}
\defval{gpu.mc.tl.v2.speedhi}{1.05}
\defval{gpu.mc.tl.v2.speedlo}{0.98}
\defval{gpu.mc.tl.v3.agree}{99}
\defval{gpu.mc.tl.v3.risk}{0.00}
\defval{gpu.mc.tl.v3.rr}{56.7}
\defval{gpu.mc.tl.v3.speed}{1.00}
\defval{gpu.mc.tl.v3.speedhi}{1.04}
\defval{gpu.mc.tl.v3.speedlo}{0.96}
\defval{gpu.sc.bh.fullms}{589}
\defval{gpu.sc.bh.fullrr}{87.7}
\defval{gpu.sc.bh.n}{300}
\defval{gpu.sc.bh.v2.agree}{100}
\defval{gpu.sc.bh.v2.risk}{0.33}
\defval{gpu.sc.bh.v2.rr}{87.3}
\defval{gpu.sc.bh.v2.speed}{1.57}
\defval{gpu.sc.bh.v2.speedhi}{1.72}
\defval{gpu.sc.bh.v2.speedlo}{1.44}
\defval{gpu.sc.bh.v3.agree}{99}
\defval{gpu.sc.bh.v3.risk}{0.33}
\defval{gpu.sc.bh.v3.rr}{87.3}
\defval{gpu.sc.bh.v3.speed}{1.73}
\defval{gpu.sc.bh.v3.speedhi}{1.90}
\defval{gpu.sc.bh.v3.speedlo}{1.57}
\defval{gpu.sc.bl.fullms}{528}
\defval{gpu.sc.bl.fullrr}{42.0}
\defval{gpu.sc.bl.n}{300}
\defval{gpu.sc.bl.v2.agree}{99}
\defval{gpu.sc.bl.v2.risk}{0.00}
\defval{gpu.sc.bl.v2.rr}{42.0}
\defval{gpu.sc.bl.v2.speed}{0.93}
\defval{gpu.sc.bl.v2.speedhi}{0.94}
\defval{gpu.sc.bl.v2.speedlo}{0.91}
\defval{gpu.sc.bl.v3.agree}{98}
\defval{gpu.sc.bl.v3.risk}{0.33}
\defval{gpu.sc.bl.v3.rr}{41.7}
\defval{gpu.sc.bl.v3.speed}{0.98}
\defval{gpu.sc.bl.v3.speedhi}{1.00}
\defval{gpu.sc.bl.v3.speedlo}{0.95}
\defval{gpu.sc.flo.fullms}{592}
\defval{gpu.sc.flo.fullrr}{61.7}
\defval{gpu.sc.flo.n}{300}
\defval{gpu.sc.flo.v2.agree}{99}
\defval{gpu.sc.flo.v2.risk}{0.33}
\defval{gpu.sc.flo.v2.rr}{61.7}
\defval{gpu.sc.flo.v2.speed}{1.04}
\defval{gpu.sc.flo.v2.speedhi}{1.09}
\defval{gpu.sc.flo.v2.speedlo}{1.01}
\defval{gpu.sc.flo.v3.agree}{100}
\defval{gpu.sc.flo.v3.risk}{0.00}
\defval{gpu.sc.flo.v3.rr}{61.7}
\defval{gpu.sc.flo.v3.speed}{1.02}
\defval{gpu.sc.flo.v3.speedhi}{1.05}
\defval{gpu.sc.flo.v3.speedlo}{0.99}
\defval{gpu.sc.fm.fullms}{654}
\defval{gpu.sc.fm.fullrr}{93.0}
\defval{gpu.sc.fm.n}{300}
\defval{gpu.sc.fm.v2.agree}{100}
\defval{gpu.sc.fm.v2.risk}{0.33}
\defval{gpu.sc.fm.v2.rr}{93.0}
\defval{gpu.sc.fm.v2.speed}{1.03}
\defval{gpu.sc.fm.v2.speedhi}{1.07}
\defval{gpu.sc.fm.v2.speedlo}{1.00}
\defval{gpu.sc.fm.v3.agree}{99}
\defval{gpu.sc.fm.v3.risk}{0.00}
\defval{gpu.sc.fm.v3.rr}{93.0}
\defval{gpu.sc.fm.v3.speed}{1.01}
\defval{gpu.sc.fm.v3.speedhi}{1.03}
\defval{gpu.sc.fm.v3.speedlo}{0.98}
\defval{gpu.sc.ki.fullms}{742}
\defval{gpu.sc.ki.fullrr}{92.3}
\defval{gpu.sc.ki.n}{300}
\defval{gpu.sc.ki.v2.agree}{98}
\defval{gpu.sc.ki.v2.risk}{0.33}
\defval{gpu.sc.ki.v2.rr}{92.0}
\defval{gpu.sc.ki.v2.speed}{1.08}
\defval{gpu.sc.ki.v2.speedhi}{1.14}
\defval{gpu.sc.ki.v2.speedlo}{1.02}
\defval{gpu.sc.ki.v3.agree}{98}
\defval{gpu.sc.ki.v3.risk}{1.00}
\defval{gpu.sc.ki.v3.rr}{91.3}
\defval{gpu.sc.ki.v3.speed}{1.21}
\defval{gpu.sc.ki.v3.speedhi}{1.29}
\defval{gpu.sc.ki.v3.speedlo}{1.14}
\defval{gpu.sc.kr.fullms}{741}
\defval{gpu.sc.kr.fullrr}{61.3}
\defval{gpu.sc.kr.n}{300}
\defval{gpu.sc.kr.v2.agree}{98}
\defval{gpu.sc.kr.v2.risk}{0.00}
\defval{gpu.sc.kr.v2.rr}{61.7}
\defval{gpu.sc.kr.v2.speed}{0.93}
\defval{gpu.sc.kr.v2.speedhi}{0.97}
\defval{gpu.sc.kr.v2.speedlo}{0.89}
\defval{gpu.sc.kr.v3.agree}{100}
\defval{gpu.sc.kr.v3.risk}{0.00}
\defval{gpu.sc.kr.v3.rr}{61.3}
\defval{gpu.sc.kr.v3.speed}{1.07}
\defval{gpu.sc.kr.v3.speedhi}{1.11}
\defval{gpu.sc.kr.v3.speedlo}{1.03}
\defval{gpu.sc.lo.fullms}{555}
\defval{gpu.sc.lo.fullrr}{43.7}
\defval{gpu.sc.lo.n}{300}
\defval{gpu.sc.lo.v2.agree}{100}
\defval{gpu.sc.lo.v2.risk}{0.00}
\defval{gpu.sc.lo.v2.rr}{43.7}
\defval{gpu.sc.lo.v2.speed}{0.97}
\defval{gpu.sc.lo.v2.speedhi}{0.99}
\defval{gpu.sc.lo.v2.speedlo}{0.94}
\defval{gpu.sc.lo.v3.agree}{99}
\defval{gpu.sc.lo.v3.risk}{0.33}
\defval{gpu.sc.lo.v3.rr}{43.7}
\defval{gpu.sc.lo.v3.speed}{1.01}
\defval{gpu.sc.lo.v3.speedhi}{1.05}
\defval{gpu.sc.lo.v3.speedlo}{0.98}
\defval{gpu.sc.m.fullms}{621}
\defval{gpu.sc.m.fullrr}{83.7}
\defval{gpu.sc.m.n}{300}
\defval{gpu.sc.m.v2.agree}{100}
\defval{gpu.sc.m.v2.risk}{0.33}
\defval{gpu.sc.m.v2.rr}{83.7}
\defval{gpu.sc.m.v2.speed}{1.60}
\defval{gpu.sc.m.v2.speedhi}{1.76}
\defval{gpu.sc.m.v2.speedlo}{1.46}
\defval{gpu.sc.m.v3.agree}{100}
\defval{gpu.sc.m.v3.risk}{0.33}
\defval{gpu.sc.m.v3.rr}{83.3}
\defval{gpu.sc.m.v3.speed}{1.66}
\defval{gpu.sc.m.v3.speedhi}{1.83}
\defval{gpu.sc.m.v3.speedlo}{1.52}
\defval{gpu.sc.th.fullms}{550}
\defval{gpu.sc.th.fullrr}{91.7}
\defval{gpu.sc.th.n}{300}
\defval{gpu.sc.th.v2.agree}{100}
\defval{gpu.sc.th.v2.risk}{0.00}
\defval{gpu.sc.th.v2.rr}{91.7}
\defval{gpu.sc.th.v2.speed}{1.74}
\defval{gpu.sc.th.v2.speedhi}{1.93}
\defval{gpu.sc.th.v2.speedlo}{1.59}
\defval{gpu.sc.th.v3.agree}{100}
\defval{gpu.sc.th.v3.risk}{0.00}
\defval{gpu.sc.th.v3.rr}{91.7}
\defval{gpu.sc.th.v3.speed}{1.78}
\defval{gpu.sc.th.v3.speedhi}{1.96}
\defval{gpu.sc.th.v3.speedlo}{1.62}
\defval{gpu.sc.tl.fullms}{591}
\defval{gpu.sc.tl.fullrr}{57.0}
\defval{gpu.sc.tl.n}{300}
\defval{gpu.sc.tl.v2.agree}{100}
\defval{gpu.sc.tl.v2.risk}{0.00}
\defval{gpu.sc.tl.v2.rr}{57.0}
\defval{gpu.sc.tl.v2.speed}{0.97}
\defval{gpu.sc.tl.v2.speedhi}{1.00}
\defval{gpu.sc.tl.v2.speedlo}{0.95}
\defval{gpu.sc.tl.v3.agree}{100}
\defval{gpu.sc.tl.v3.risk}{0.00}
\defval{gpu.sc.tl.v3.rr}{57.0}
\defval{gpu.sc.tl.v3.speed}{1.00}
\defval{gpu.sc.tl.v3.speedhi}{1.03}
\defval{gpu.sc.tl.v3.speedlo}{0.97}
\defval{gpu.sets.n}{10}
\defval{gpu.tr.bh.fullms}{661}
\defval{gpu.tr.bh.fullrr}{88.3}
\defval{gpu.tr.bh.n}{300}
\defval{gpu.tr.bh.v2.agree}{100}
\defval{gpu.tr.bh.v2.risk}{0.00}
\defval{gpu.tr.bh.v2.rr}{88.3}
\defval{gpu.tr.bh.v2.speed}{1.42}
\defval{gpu.tr.bh.v2.speedhi}{1.54}
\defval{gpu.tr.bh.v2.speedlo}{1.32}
\defval{gpu.tr.bh.v3.agree}{100}
\defval{gpu.tr.bh.v3.risk}{0.33}
\defval{gpu.tr.bh.v3.rr}{88.0}
\defval{gpu.tr.bh.v3.speed}{1.78}
\defval{gpu.tr.bh.v3.speedhi}{1.96}
\defval{gpu.tr.bh.v3.speedlo}{1.62}
\defval{gpu.tr.bl.fullms}{595}
\defval{gpu.tr.bl.fullrr}{41.3}
\defval{gpu.tr.bl.n}{300}
\defval{gpu.tr.bl.v2.agree}{100}
\defval{gpu.tr.bl.v2.risk}{0.00}
\defval{gpu.tr.bl.v2.rr}{41.3}
\defval{gpu.tr.bl.v2.speed}{0.93}
\defval{gpu.tr.bl.v2.speedhi}{0.95}
\defval{gpu.tr.bl.v2.speedlo}{0.91}
\defval{gpu.tr.bl.v3.agree}{100}
\defval{gpu.tr.bl.v3.risk}{0.00}
\defval{gpu.tr.bl.v3.rr}{41.3}
\defval{gpu.tr.bl.v3.speed}{0.98}
\defval{gpu.tr.bl.v3.speedhi}{1.01}
\defval{gpu.tr.bl.v3.speedlo}{0.95}
\defval{gpu.tr.flo.fullms}{667}
\defval{gpu.tr.flo.fullrr}{59.3}
\defval{gpu.tr.flo.n}{300}
\defval{gpu.tr.flo.v2.agree}{100}
\defval{gpu.tr.flo.v2.risk}{0.33}
\defval{gpu.tr.flo.v2.rr}{59.3}
\defval{gpu.tr.flo.v2.speed}{1.00}
\defval{gpu.tr.flo.v2.speedhi}{1.04}
\defval{gpu.tr.flo.v2.speedlo}{0.97}
\defval{gpu.tr.flo.v3.agree}{100}
\defval{gpu.tr.flo.v3.risk}{0.00}
\defval{gpu.tr.flo.v3.rr}{59.7}
\defval{gpu.tr.flo.v3.speed}{1.02}
\defval{gpu.tr.flo.v3.speedhi}{1.06}
\defval{gpu.tr.flo.v3.speedlo}{0.99}
\defval{gpu.tr.fm.fullms}{738}
\defval{gpu.tr.fm.fullrr}{93.7}
\defval{gpu.tr.fm.n}{300}
\defval{gpu.tr.fm.v2.agree}{100}
\defval{gpu.tr.fm.v2.risk}{0.33}
\defval{gpu.tr.fm.v2.rr}{93.7}
\defval{gpu.tr.fm.v2.speed}{0.99}
\defval{gpu.tr.fm.v2.speedhi}{1.03}
\defval{gpu.tr.fm.v2.speedlo}{0.96}
\defval{gpu.tr.fm.v3.agree}{100}
\defval{gpu.tr.fm.v3.risk}{0.00}
\defval{gpu.tr.fm.v3.rr}{94.0}
\defval{gpu.tr.fm.v3.speed}{1.04}
\defval{gpu.tr.fm.v3.speedhi}{1.08}
\defval{gpu.tr.fm.v3.speedlo}{1.01}
\defval{gpu.tr.ki.fullms}{802}
\defval{gpu.tr.ki.fullrr}{92.7}
\defval{gpu.tr.ki.n}{300}
\defval{gpu.tr.ki.v2.agree}{99}
\defval{gpu.tr.ki.v2.risk}{1.00}
\defval{gpu.tr.ki.v2.rr}{92.0}
\defval{gpu.tr.ki.v2.speed}{1.08}
\defval{gpu.tr.ki.v2.speedhi}{1.15}
\defval{gpu.tr.ki.v2.speedlo}{1.02}
\defval{gpu.tr.ki.v3.agree}{100}
\defval{gpu.tr.ki.v3.risk}{0.33}
\defval{gpu.tr.ki.v3.rr}{92.3}
\defval{gpu.tr.ki.v3.speed}{1.11}
\defval{gpu.tr.ki.v3.speedhi}{1.17}
\defval{gpu.tr.ki.v3.speedlo}{1.06}
\defval{gpu.tr.kr.fullms}{803}
\defval{gpu.tr.kr.fullrr}{62.0}
\defval{gpu.tr.kr.n}{300}
\defval{gpu.tr.kr.v2.agree}{100}
\defval{gpu.tr.kr.v2.risk}{0.00}
\defval{gpu.tr.kr.v2.rr}{62.7}
\defval{gpu.tr.kr.v2.speed}{0.91}
\defval{gpu.tr.kr.v2.speedhi}{0.95}
\defval{gpu.tr.kr.v2.speedlo}{0.88}
\defval{gpu.tr.kr.v3.agree}{100}
\defval{gpu.tr.kr.v3.risk}{0.00}
\defval{gpu.tr.kr.v3.rr}{62.0}
\defval{gpu.tr.kr.v3.speed}{1.01}
\defval{gpu.tr.kr.v3.speedhi}{1.04}
\defval{gpu.tr.kr.v3.speedlo}{0.98}
\defval{gpu.tr.lo.fullms}{630}
\defval{gpu.tr.lo.fullrr}{44.0}
\defval{gpu.tr.lo.n}{300}
\defval{gpu.tr.lo.v2.agree}{100}
\defval{gpu.tr.lo.v2.risk}{0.00}
\defval{gpu.tr.lo.v2.rr}{44.0}
\defval{gpu.tr.lo.v2.speed}{0.94}
\defval{gpu.tr.lo.v2.speedhi}{0.97}
\defval{gpu.tr.lo.v2.speedlo}{0.92}
\defval{gpu.tr.lo.v3.agree}{100}
\defval{gpu.tr.lo.v3.risk}{0.00}
\defval{gpu.tr.lo.v3.rr}{44.0}
\defval{gpu.tr.lo.v3.speed}{1.01}
\defval{gpu.tr.lo.v3.speedhi}{1.04}
\defval{gpu.tr.lo.v3.speedlo}{0.97}
\defval{gpu.tr.m.fullms}{699}
\defval{gpu.tr.m.fullrr}{82.7}
\defval{gpu.tr.m.n}{300}
\defval{gpu.tr.m.v2.agree}{100}
\defval{gpu.tr.m.v2.risk}{0.00}
\defval{gpu.tr.m.v2.rr}{82.7}
\defval{gpu.tr.m.v2.speed}{1.37}
\defval{gpu.tr.m.v2.speedhi}{1.49}
\defval{gpu.tr.m.v2.speedlo}{1.27}
\defval{gpu.tr.m.v3.agree}{100}
\defval{gpu.tr.m.v3.risk}{0.33}
\defval{gpu.tr.m.v3.rr}{82.3}
\defval{gpu.tr.m.v3.speed}{1.68}
\defval{gpu.tr.m.v3.speedhi}{1.85}
\defval{gpu.tr.m.v3.speedlo}{1.54}
\defval{gpu.tr.th.fullms}{618}
\defval{gpu.tr.th.fullrr}{93.0}
\defval{gpu.tr.th.n}{300}
\defval{gpu.tr.th.v2.agree}{100}
\defval{gpu.tr.th.v2.risk}{0.33}
\defval{gpu.tr.th.v2.rr}{92.7}
\defval{gpu.tr.th.v2.speed}{1.51}
\defval{gpu.tr.th.v2.speedhi}{1.64}
\defval{gpu.tr.th.v2.speedlo}{1.39}
\defval{gpu.tr.th.v3.agree}{100}
\defval{gpu.tr.th.v3.risk}{0.00}
\defval{gpu.tr.th.v3.rr}{93.0}
\defval{gpu.tr.th.v3.speed}{1.98}
\defval{gpu.tr.th.v3.speedhi}{2.20}
\defval{gpu.tr.th.v3.speedlo}{1.80}
\defval{gpu.tr.tl.fullms}{662}
\defval{gpu.tr.tl.fullrr}{56.3}
\defval{gpu.tr.tl.n}{300}
\defval{gpu.tr.tl.v2.agree}{100}
\defval{gpu.tr.tl.v2.risk}{0.00}
\defval{gpu.tr.tl.v2.rr}{56.3}
\defval{gpu.tr.tl.v2.speed}{0.95}
\defval{gpu.tr.tl.v2.speedhi}{0.97}
\defval{gpu.tr.tl.v2.speedlo}{0.93}
\defval{gpu.tr.tl.v3.agree}{100}
\defval{gpu.tr.tl.v3.risk}{0.00}
\defval{gpu.tr.tl.v3.rr}{56.3}
\defval{gpu.tr.tl.v3.speed}{1.02}
\defval{gpu.tr.tl.v3.speedhi}{1.05}
\defval{gpu.tr.tl.v3.speedlo}{0.99}
\defval{gpu.v3.risk.max}{1.00}
\defval{gpu.v3.risk.max.count}{2}
\defval{gpu.v3.risk.max.lost}{3}
\defval{gpu.v3.risk.max.n}{300}
\defval{gpu.v3.risk.max.where}{SC$^2$-PCR on KITTI odometry}
\defval{ki.marg.risk.max}{0.90}
\defval{ki.marg.risk.min}{0.00}
\defval{ki.n.calib}{1,058}
\defval{ki.n.cert}{1,238}
\defval{ki.n.test}{555}
\defval{ki.n.train}{300}
\defval{ki.n.val}{180}
\defval{ki.thr.sc2}{1.20}
\defval{ki.thr.turbo}{0.072}
\defval{ki.unsolv.time.range}{7--8}
\defval{kr.marg.risk.max}{1.37}
\defval{kr.marg.risk.min}{0.00}
\defval{kr.n.test}{1,310}
\defval{kr.unsolv.time.range}{38--39}
\defval{lat.lo.slower}{89--90}
\defval{lat.overhead.p99.max}{36}
\defval{lat.overhead.p99.where}{TurboReg on the KITTI raw drives}
\defval{lat.sc.bh.cab.p50}{308}
\defval{lat.sc.bh.cab.p90}{862}
\defval{lat.sc.bh.cab.p99}{933}
\defval{lat.sc.bh.full.p50}{717}
\defval{lat.sc.bh.full.p90}{801}
\defval{lat.sc.bh.full.p99}{879}
\defval{lat.sc.bh.overhead.p99}{+6}
\defval{lat.sc.bh.slower}{49}
\defval{lat.sc.bl.cab.p50}{684}
\defval{lat.sc.bl.cab.p90}{854}
\defval{lat.sc.bl.cab.p99}{913}
\defval{lat.sc.bl.full.p50}{652}
\defval{lat.sc.bl.full.p90}{786}
\defval{lat.sc.bl.full.p99}{837}
\defval{lat.sc.bl.overhead.p99}{+9}
\defval{lat.sc.bl.slower}{94}
\defval{lat.sc.flo.cab.p50}{709}
\defval{lat.sc.flo.cab.p90}{774}
\defval{lat.sc.flo.cab.p99}{868}
\defval{lat.sc.flo.full.p50}{681}
\defval{lat.sc.flo.full.p90}{730}
\defval{lat.sc.flo.full.p99}{890}
\defval{lat.sc.flo.overhead.p99}{\ensuremath{-}3}
\defval{lat.sc.flo.slower}{79}
\defval{lat.sc.fm.cab.p50}{728}
\defval{lat.sc.fm.cab.p90}{775}
\defval{lat.sc.fm.cab.p99}{846}
\defval{lat.sc.fm.full.p50}{687}
\defval{lat.sc.fm.full.p90}{732}
\defval{lat.sc.fm.full.p99}{869}
\defval{lat.sc.fm.overhead.p99}{\ensuremath{-}3}
\defval{lat.sc.fm.slower}{83}
\defval{lat.sc.ki.cab.p50}{1,423}
\defval{lat.sc.ki.cab.p90}{1,517}
\defval{lat.sc.ki.cab.p99}{1,597}
\defval{lat.sc.ki.full.p50}{1,085}
\defval{lat.sc.ki.full.p90}{1,132}
\defval{lat.sc.ki.full.p99}{1,181}
\defval{lat.sc.ki.overhead.p99}{+35}
\defval{lat.sc.ki.slower}{58}
\defval{lat.sc.kr.cab.p50}{1,436}
\defval{lat.sc.kr.cab.p90}{1,512}
\defval{lat.sc.kr.cab.p99}{1,562}
\defval{lat.sc.kr.full.p50}{1,079}
\defval{lat.sc.kr.full.p90}{1,120}
\defval{lat.sc.kr.full.p99}{1,195}
\defval{lat.sc.kr.overhead.p99}{+31}
\defval{lat.sc.kr.slower}{73}
\defval{lat.sc.lo.cab.p50}{778}
\defval{lat.sc.lo.cab.p90}{858}
\defval{lat.sc.lo.cab.p99}{980}
\defval{lat.sc.lo.full.p50}{722}
\defval{lat.sc.lo.full.p90}{792}
\defval{lat.sc.lo.full.p99}{944}
\defval{lat.sc.lo.overhead.p99}{+4}
\defval{lat.sc.lo.slower}{89}
\defval{lat.sc.m.cab.p50}{251}
\defval{lat.sc.m.cab.p90}{843}
\defval{lat.sc.m.cab.p99}{929}
\defval{lat.sc.m.full.p50}{727}
\defval{lat.sc.m.full.p90}{781}
\defval{lat.sc.m.full.p99}{842}
\defval{lat.sc.m.overhead.p99}{+10}
\defval{lat.sc.m.slower}{50}
\defval{lat.tr.bh.cab.p50}{886}
\defval{lat.tr.bh.cab.p90}{1,229}
\defval{lat.tr.bh.cab.p99}{1,293}
\defval{lat.tr.bh.full.p50}{1,114}
\defval{lat.tr.bh.full.p90}{1,132}
\defval{lat.tr.bh.full.p99}{1,179}
\defval{lat.tr.bh.overhead.p99}{+10}
\defval{lat.tr.bh.slower}{53}
\defval{lat.tr.bl.cab.p50}{1,037}
\defval{lat.tr.bl.cab.p90}{1,229}
\defval{lat.tr.bl.cab.p99}{1,307}
\defval{lat.tr.bl.full.p50}{978}
\defval{lat.tr.bl.full.p90}{1,127}
\defval{lat.tr.bl.full.p99}{1,204}
\defval{lat.tr.bl.overhead.p99}{+9}
\defval{lat.tr.bl.slower}{93}
\defval{lat.tr.flo.cab.p50}{1,217}
\defval{lat.tr.flo.cab.p90}{1,253}
\defval{lat.tr.flo.cab.p99}{1,306}
\defval{lat.tr.flo.full.p50}{1,117}
\defval{lat.tr.flo.full.p90}{1,142}
\defval{lat.tr.flo.full.p99}{1,195}
\defval{lat.tr.flo.overhead.p99}{+9}
\defval{lat.tr.flo.slower}{83}
\defval{lat.tr.fm.cab.p50}{1,238}
\defval{lat.tr.fm.cab.p90}{1,284}
\defval{lat.tr.fm.cab.p99}{1,341}
\defval{lat.tr.fm.full.p50}{1,135}
\defval{lat.tr.fm.full.p90}{1,179}
\defval{lat.tr.fm.full.p99}{1,242}
\defval{lat.tr.fm.overhead.p99}{+8}
\defval{lat.tr.fm.slower}{86}
\defval{lat.tr.ki.cab.p50}{1,418}
\defval{lat.tr.ki.cab.p90}{1,553}
\defval{lat.tr.ki.cab.p99}{1,644}
\defval{lat.tr.ki.full.p50}{1,108}
\defval{lat.tr.ki.full.p90}{1,145}
\defval{lat.tr.ki.full.p99}{1,226}
\defval{lat.tr.ki.overhead.p99}{+34}
\defval{lat.tr.ki.slower}{58}
\defval{lat.tr.kr.cab.p50}{1,487}
\defval{lat.tr.kr.cab.p90}{1,558}
\defval{lat.tr.kr.cab.p99}{1,643}
\defval{lat.tr.kr.full.p50}{1,108}
\defval{lat.tr.kr.full.p90}{1,143}
\defval{lat.tr.kr.full.p99}{1,211}
\defval{lat.tr.kr.overhead.p99}{+36}
\defval{lat.tr.kr.slower}{74}
\defval{lat.tr.lo.cab.p50}{1,190}
\defval{lat.tr.lo.cab.p90}{1,229}
\defval{lat.tr.lo.cab.p99}{1,283}
\defval{lat.tr.lo.full.p50}{1,110}
\defval{lat.tr.lo.full.p90}{1,124}
\defval{lat.tr.lo.full.p99}{1,180}
\defval{lat.tr.lo.overhead.p99}{+9}
\defval{lat.tr.lo.slower}{90}
\defval{lat.tr.m.cab.p50}{903}
\defval{lat.tr.m.cab.p90}{1,230}
\defval{lat.tr.m.cab.p99}{1,295}
\defval{lat.tr.m.full.p50}{1,115}
\defval{lat.tr.m.full.p90}{1,133}
\defval{lat.tr.m.full.p99}{1,183}
\defval{lat.tr.m.overhead.p99}{+9}
\defval{lat.tr.m.slower}{57}
\defval{live.agree.indoor.min}{99.7}
\defval{live.agree.min}{97}
\defval{live.agree.minall}{94}
\defval{live.retimed}{0}
\defval{live.stall.s}{0}
\defval{lo.marg.risk.max}{0.56}
\defval{lo.marg.risk.min}{0.00}
\defval{lo.n.test}{1,781}
\defval{lo.unsolv.time.range}{65}
\defval{m.marg.risk.max}{0.68}
\defval{m.marg.risk.min}{0.43}
\defval{m.n.test}{1,623}
\defval{m.unsolv.time.range}{18--19}
\defval{marg.compat.risk.max}{1.17}
\defval{marg.risk.max}{1.17}
\defval{marg.risk.over}{3}
\defval{mc.bh.compat.group.full}{85.7}
\defval{mc.bh.compat.group.fullms}{8,017}
\defval{mc.bh.compat.group.ladder}{250-4000}
\defval{mc.bh.compat.group.loss}{0.00}
\defval{mc.bh.compat.group.ms}{4,373}
\defval{mc.bh.compat.group.ni}{yes}
\defval{mc.bh.compat.group.nlost}{1}
\defval{mc.bh.compat.group.ops}{1.54}
\defval{mc.bh.compat.group.p}{1.00}
\defval{mc.bh.compat.group.risk}{0.05}
\defval{mc.bh.compat.group.rr}{85.7}
\defval{mc.bh.compat.group.speed}{1.83}
\defval{mc.bh.compat.group.ub}{0.10}
\defval{mc.bh.compat.live.agree}{100}
\defval{mc.bh.compat.live.lost}{0}
\defval{mc.bh.compat.live.ms}{2,418}
\defval{mc.bh.compat.live.speed}{1.70}
\defval{mc.bh.compat.live.speedhi}{1.92}
\defval{mc.bh.compat.live.speedlo}{1.53}
\defval{mc.bh.compat.marg.full}{85.7}
\defval{mc.bh.compat.marg.fullms}{8,017}
\defval{mc.bh.compat.marg.ladder}{500-4000}
\defval{mc.bh.compat.marg.loss}{0.62}
\defval{mc.bh.compat.marg.ms}{2,390}
\defval{mc.bh.compat.marg.ni}{yes}
\defval{mc.bh.compat.marg.nlost}{15}
\defval{mc.bh.compat.marg.ops}{2.85}
\defval{mc.bh.compat.marg.p}{0.002}
\defval{mc.bh.compat.marg.risk}{0.72}
\defval{mc.bh.compat.marg.rr}{85.1}
\defval{mc.bh.compat.marg.speed}{3.35}
\defval{mc.bh.compat.marg.ub}{0.96}
\defval{mc.bh.live.fullms}{4,113}
\defval{mc.bh.live.fullrr}{88}
\defval{mc.bh.live.n}{300}
\defval{mc.bh.ratio.group.full}{85.7}
\defval{mc.bh.ratio.group.fullms}{8,017}
\defval{mc.bh.ratio.group.ladder}{x4}
\defval{mc.bh.ratio.group.loss}{0.10}
\defval{mc.bh.ratio.group.ms}{4,056}
\defval{mc.bh.ratio.group.ni}{yes}
\defval{mc.bh.ratio.group.nlost}{3}
\defval{mc.bh.ratio.group.ops}{1.69}
\defval{mc.bh.ratio.group.p}{0.62}
\defval{mc.bh.ratio.group.risk}{0.14}
\defval{mc.bh.ratio.group.rr}{85.6}
\defval{mc.bh.ratio.group.speed}{1.98}
\defval{mc.bh.ratio.group.ub}{0.24}
\defval{mc.bh.ratio.marg.full}{85.7}
\defval{mc.bh.ratio.marg.fullms}{8,017}
\defval{mc.bh.ratio.marg.ladder}{x4}
\defval{mc.bh.ratio.marg.loss}{0.19}
\defval{mc.bh.ratio.marg.ms}{3,281}
\defval{mc.bh.ratio.marg.ni}{yes}
\defval{mc.bh.ratio.marg.nlost}{6}
\defval{mc.bh.ratio.marg.ops}{2.06}
\defval{mc.bh.ratio.marg.p}{0.29}
\defval{mc.bh.ratio.marg.risk}{0.29}
\defval{mc.bh.ratio.marg.rr}{85.5}
\defval{mc.bh.ratio.marg.speed}{2.44}
\defval{mc.bh.ratio.marg.ub}{0.43}
\defval{mc.bl.compat.group.full}{43.5}
\defval{mc.bl.compat.group.fullms}{6,023}
\defval{mc.bl.compat.group.ladder}{250-4000}
\defval{mc.bl.compat.group.loss}{0.00}
\defval{mc.bl.compat.group.ms}{5,970}
\defval{mc.bl.compat.group.ni}{yes}
\defval{mc.bl.compat.group.nlost}{0}
\defval{mc.bl.compat.group.ops}{1.02}
\defval{mc.bl.compat.group.p}{1.00}
\defval{mc.bl.compat.group.risk}{0.00}
\defval{mc.bl.compat.group.rr}{43.5}
\defval{mc.bl.compat.group.speed}{1.01}
\defval{mc.bl.compat.group.ub}{0.00}
\defval{mc.bl.compat.live.agree}{100}
\defval{mc.bl.compat.live.lost}{0}
\defval{mc.bl.compat.live.ms}{3,011}
\defval{mc.bl.compat.live.speed}{1.01}
\defval{mc.bl.compat.live.speedhi}{1.02}
\defval{mc.bl.compat.live.speedlo}{0.99}
\defval{mc.bl.compat.marg.full}{43.5}
\defval{mc.bl.compat.marg.fullms}{6,023}
\defval{mc.bl.compat.marg.ladder}{500-4000}
\defval{mc.bl.compat.marg.loss}{0.00}
\defval{mc.bl.compat.marg.ms}{5,193}
\defval{mc.bl.compat.marg.ni}{yes}
\defval{mc.bl.compat.marg.nlost}{0}
\defval{mc.bl.compat.marg.ops}{1.18}
\defval{mc.bl.compat.marg.p}{1.00}
\defval{mc.bl.compat.marg.risk}{0.00}
\defval{mc.bl.compat.marg.rr}{43.5}
\defval{mc.bl.compat.marg.speed}{1.16}
\defval{mc.bl.compat.marg.ub}{0.00}
\defval{mc.bl.live.fullms}{3,028}
\defval{mc.bl.live.fullrr}{44}
\defval{mc.bl.live.n}{300}
\defval{mc.bl.ratio.group.full}{43.5}
\defval{mc.bl.ratio.group.fullms}{6,023}
\defval{mc.bl.ratio.group.ladder}{x4}
\defval{mc.bl.ratio.group.loss}{0.33}
\defval{mc.bl.ratio.group.ms}{6,088}
\defval{mc.bl.ratio.group.ni}{yes}
\defval{mc.bl.ratio.group.nlost}{3}
\defval{mc.bl.ratio.group.ops}{1.03}
\defval{mc.bl.ratio.group.p}{0.25}
\defval{mc.bl.ratio.group.risk}{0.33}
\defval{mc.bl.ratio.group.rr}{43.2}
\defval{mc.bl.ratio.group.speed}{0.99}
\defval{mc.bl.ratio.group.ub}{0.66}
\defval{mc.bl.ratio.marg.full}{43.5}
\defval{mc.bl.ratio.marg.fullms}{6,023}
\defval{mc.bl.ratio.marg.ladder}{x4}
\defval{mc.bl.ratio.marg.loss}{0.00}
\defval{mc.bl.ratio.marg.ms}{5,989}
\defval{mc.bl.ratio.marg.ni}{yes}
\defval{mc.bl.ratio.marg.nlost}{0}
\defval{mc.bl.ratio.marg.ops}{1.04}
\defval{mc.bl.ratio.marg.p}{1.00}
\defval{mc.bl.ratio.marg.risk}{0.00}
\defval{mc.bl.ratio.marg.rr}{43.5}
\defval{mc.bl.ratio.marg.speed}{1.01}
\defval{mc.bl.ratio.marg.ub}{0.00}
\defval{mc.fki.compat.group.full}{93.2}
\defval{mc.fki.compat.group.fullms}{15,863}
\defval{mc.fki.compat.group.ladder}{full}
\defval{mc.fki.compat.group.loss}{0.00}
\defval{mc.fki.compat.group.ms}{15,863}
\defval{mc.fki.compat.group.ni}{yes}
\defval{mc.fki.compat.group.nlost}{0}
\defval{mc.fki.compat.group.ops}{1.00}
\defval{mc.fki.compat.group.p}{1.00}
\defval{mc.fki.compat.group.risk}{0.00}
\defval{mc.fki.compat.group.rr}{93.2}
\defval{mc.fki.compat.group.speed}{1.00}
\defval{mc.fki.compat.group.ub}{0.00}
\defval{mc.fki.compat.marg.full}{93.2}
\defval{mc.fki.compat.marg.fullms}{15,863}
\defval{mc.fki.compat.marg.ladder}{full}
\defval{mc.fki.compat.marg.loss}{0.00}
\defval{mc.fki.compat.marg.ms}{15,863}
\defval{mc.fki.compat.marg.ni}{yes}
\defval{mc.fki.compat.marg.nlost}{0}
\defval{mc.fki.compat.marg.ops}{1.00}
\defval{mc.fki.compat.marg.p}{1.00}
\defval{mc.fki.compat.marg.risk}{0.00}
\defval{mc.fki.compat.marg.rr}{93.2}
\defval{mc.fki.compat.marg.speed}{1.00}
\defval{mc.fki.compat.marg.ub}{0.00}
\defval{mc.fki.ratio.group.full}{93.2}
\defval{mc.fki.ratio.group.fullms}{15,863}
\defval{mc.fki.ratio.group.ladder}{full}
\defval{mc.fki.ratio.group.loss}{0.00}
\defval{mc.fki.ratio.group.ms}{15,863}
\defval{mc.fki.ratio.group.ni}{yes}
\defval{mc.fki.ratio.group.nlost}{0}
\defval{mc.fki.ratio.group.ops}{1.00}
\defval{mc.fki.ratio.group.p}{1.00}
\defval{mc.fki.ratio.group.risk}{0.00}
\defval{mc.fki.ratio.group.rr}{93.2}
\defval{mc.fki.ratio.group.speed}{1.00}
\defval{mc.fki.ratio.group.ub}{0.00}
\defval{mc.fki.ratio.marg.full}{93.2}
\defval{mc.fki.ratio.marg.fullms}{15,863}
\defval{mc.fki.ratio.marg.ladder}{full}
\defval{mc.fki.ratio.marg.loss}{0.00}
\defval{mc.fki.ratio.marg.ms}{15,863}
\defval{mc.fki.ratio.marg.ni}{yes}
\defval{mc.fki.ratio.marg.nlost}{0}
\defval{mc.fki.ratio.marg.ops}{1.00}
\defval{mc.fki.ratio.marg.p}{1.00}
\defval{mc.fki.ratio.marg.risk}{0.00}
\defval{mc.fki.ratio.marg.rr}{93.2}
\defval{mc.fki.ratio.marg.speed}{1.00}
\defval{mc.fki.ratio.marg.ub}{0.00}
\defval{mc.fkr.compat.group.full}{89.7}
\defval{mc.fkr.compat.group.fullms}{21,613}
\defval{mc.fkr.compat.group.ladder}{full}
\defval{mc.fkr.compat.group.loss}{0.00}
\defval{mc.fkr.compat.group.ms}{21,613}
\defval{mc.fkr.compat.group.ni}{yes}
\defval{mc.fkr.compat.group.nlost}{0}
\defval{mc.fkr.compat.group.ops}{1.00}
\defval{mc.fkr.compat.group.p}{1.00}
\defval{mc.fkr.compat.group.risk}{0.00}
\defval{mc.fkr.compat.group.rr}{89.7}
\defval{mc.fkr.compat.group.speed}{1.00}
\defval{mc.fkr.compat.group.ub}{0.00}
\defval{mc.fkr.compat.marg.full}{89.7}
\defval{mc.fkr.compat.marg.fullms}{21,613}
\defval{mc.fkr.compat.marg.ladder}{full}
\defval{mc.fkr.compat.marg.loss}{0.00}
\defval{mc.fkr.compat.marg.ms}{21,613}
\defval{mc.fkr.compat.marg.ni}{yes}
\defval{mc.fkr.compat.marg.nlost}{0}
\defval{mc.fkr.compat.marg.ops}{1.00}
\defval{mc.fkr.compat.marg.p}{1.00}
\defval{mc.fkr.compat.marg.risk}{0.00}
\defval{mc.fkr.compat.marg.rr}{89.7}
\defval{mc.fkr.compat.marg.speed}{1.00}
\defval{mc.fkr.compat.marg.ub}{0.00}
\defval{mc.fkr.ratio.group.full}{89.7}
\defval{mc.fkr.ratio.group.fullms}{21,613}
\defval{mc.fkr.ratio.group.ladder}{full}
\defval{mc.fkr.ratio.group.loss}{0.00}
\defval{mc.fkr.ratio.group.ms}{21,613}
\defval{mc.fkr.ratio.group.ni}{yes}
\defval{mc.fkr.ratio.group.nlost}{0}
\defval{mc.fkr.ratio.group.ops}{1.00}
\defval{mc.fkr.ratio.group.p}{1.00}
\defval{mc.fkr.ratio.group.risk}{0.00}
\defval{mc.fkr.ratio.group.rr}{89.7}
\defval{mc.fkr.ratio.group.speed}{1.00}
\defval{mc.fkr.ratio.group.ub}{0.00}
\defval{mc.fkr.ratio.marg.full}{89.7}
\defval{mc.fkr.ratio.marg.fullms}{21,613}
\defval{mc.fkr.ratio.marg.ladder}{full}
\defval{mc.fkr.ratio.marg.loss}{0.00}
\defval{mc.fkr.ratio.marg.ms}{21,613}
\defval{mc.fkr.ratio.marg.ni}{yes}
\defval{mc.fkr.ratio.marg.nlost}{0}
\defval{mc.fkr.ratio.marg.ops}{1.00}
\defval{mc.fkr.ratio.marg.p}{1.00}
\defval{mc.fkr.ratio.marg.risk}{0.00}
\defval{mc.fkr.ratio.marg.rr}{89.7}
\defval{mc.fkr.ratio.marg.speed}{1.00}
\defval{mc.fkr.ratio.marg.ub}{0.00}
\defval{mc.flo.compat.group.full}{59.4}
\defval{mc.flo.compat.group.fullms}{10,920}
\defval{mc.flo.compat.group.ladder}{500-4000}
\defval{mc.flo.compat.group.loss}{0.22}
\defval{mc.flo.compat.group.ms}{9,257}
\defval{mc.flo.compat.group.ni}{yes}
\defval{mc.flo.compat.group.nlost}{6}
\defval{mc.flo.compat.group.ops}{1.20}
\defval{mc.flo.compat.group.p}{0.29}
\defval{mc.flo.compat.group.risk}{0.34}
\defval{mc.flo.compat.group.rr}{59.2}
\defval{mc.flo.compat.group.speed}{1.18}
\defval{mc.flo.compat.group.ub}{0.51}
\defval{mc.flo.compat.live.agree}{100}
\defval{mc.flo.compat.live.lost}{1}
\defval{mc.flo.compat.live.ms}{3,621}
\defval{mc.flo.compat.live.speed}{1.13}
\defval{mc.flo.compat.live.speedhi}{1.19}
\defval{mc.flo.compat.live.speedlo}{1.08}
\defval{mc.flo.compat.marg.full}{59.4}
\defval{mc.flo.compat.marg.fullms}{10,920}
\defval{mc.flo.compat.marg.ladder}{250-500-4000}
\defval{mc.flo.compat.marg.loss}{0.51}
\defval{mc.flo.compat.marg.ms}{7,140}
\defval{mc.flo.compat.marg.ni}{yes}
\defval{mc.flo.compat.marg.nlost}{12}
\defval{mc.flo.compat.marg.ops}{1.45}
\defval{mc.flo.compat.marg.p}{0.04}
\defval{mc.flo.compat.marg.risk}{0.67}
\defval{mc.flo.compat.marg.rr}{58.9}
\defval{mc.flo.compat.marg.speed}{1.53}
\defval{mc.flo.compat.marg.ub}{0.84}
\defval{mc.flo.live.fullms}{4,086}
\defval{mc.flo.live.fullrr}{61}
\defval{mc.flo.live.n}{300}
\defval{mc.flo.ratio.group.full}{59.4}
\defval{mc.flo.ratio.group.fullms}{10,920}
\defval{mc.flo.ratio.group.ladder}{500-4000}
\defval{mc.flo.ratio.group.loss}{0.28}
\defval{mc.flo.ratio.group.ms}{10,164}
\defval{mc.flo.ratio.group.ni}{yes}
\defval{mc.flo.ratio.group.nlost}{5}
\defval{mc.flo.ratio.group.ops}{1.08}
\defval{mc.flo.ratio.group.p}{0.06}
\defval{mc.flo.ratio.group.risk}{0.28}
\defval{mc.flo.ratio.group.rr}{59.1}
\defval{mc.flo.ratio.group.speed}{1.07}
\defval{mc.flo.ratio.group.ub}{0.51}
\defval{mc.flo.ratio.marg.full}{59.4}
\defval{mc.flo.ratio.marg.fullms}{10,920}
\defval{mc.flo.ratio.marg.ladder}{500-4000}
\defval{mc.flo.ratio.marg.loss}{0.90}
\defval{mc.flo.ratio.marg.ms}{7,308}
\defval{mc.flo.ratio.marg.ni}{yes}
\defval{mc.flo.ratio.marg.nlost}{20}
\defval{mc.flo.ratio.marg.ops}{1.38}
\defval{mc.flo.ratio.marg.p}{0.002}
\defval{mc.flo.ratio.marg.risk}{1.12}
\defval{mc.flo.ratio.marg.rr}{58.5}
\defval{mc.flo.ratio.marg.speed}{1.49}
\defval{mc.flo.ratio.marg.ub}{1.35}
\defval{mc.fm.compat.group.full}{92.4}
\defval{mc.fm.compat.group.fullms}{12,819}
\defval{mc.fm.compat.group.ladder}{500-4000}
\defval{mc.fm.compat.group.loss}{0.00}
\defval{mc.fm.compat.group.ms}{11,714}
\defval{mc.fm.compat.group.ni}{yes}
\defval{mc.fm.compat.group.nlost}{4}
\defval{mc.fm.compat.group.ops}{1.11}
\defval{mc.fm.compat.group.p}{1.00}
\defval{mc.fm.compat.group.risk}{0.25}
\defval{mc.fm.compat.group.rr}{92.4}
\defval{mc.fm.compat.group.speed}{1.09}
\defval{mc.fm.compat.group.ub}{0.31}
\defval{mc.fm.compat.live.agree}{100}
\defval{mc.fm.compat.live.lost}{1}
\defval{mc.fm.compat.live.ms}{3,783}
\defval{mc.fm.compat.live.speed}{1.11}
\defval{mc.fm.compat.live.speedhi}{1.16}
\defval{mc.fm.compat.live.speedlo}{1.07}
\defval{mc.fm.compat.marg.full}{92.4}
\defval{mc.fm.compat.marg.fullms}{12,819}
\defval{mc.fm.compat.marg.ladder}{250-500-4000}
\defval{mc.fm.compat.marg.loss}{0.25}
\defval{mc.fm.compat.marg.ms}{1,798}
\defval{mc.fm.compat.marg.ni}{yes}
\defval{mc.fm.compat.marg.nlost}{13}
\defval{mc.fm.compat.marg.ops}{6.93}
\defval{mc.fm.compat.marg.p}{0.52}
\defval{mc.fm.compat.marg.risk}{0.80}
\defval{mc.fm.compat.marg.rr}{92.1}
\defval{mc.fm.compat.marg.speed}{7.13}
\defval{mc.fm.compat.marg.ub}{0.74}
\defval{mc.fm.live.fullms}{4,198}
\defval{mc.fm.live.fullrr}{92}
\defval{mc.fm.live.n}{300}
\defval{mc.fm.ratio.group.full}{92.4}
\defval{mc.fm.ratio.group.fullms}{12,819}
\defval{mc.fm.ratio.group.ladder}{500-4000}
\defval{mc.fm.ratio.group.loss}{\ensuremath{-}0.12}
\defval{mc.fm.ratio.group.ms}{12,431}
\defval{mc.fm.ratio.group.ni}{yes}
\defval{mc.fm.ratio.group.nlost}{1}
\defval{mc.fm.ratio.group.ops}{1.04}
\defval{mc.fm.ratio.group.p}{0.62}
\defval{mc.fm.ratio.group.risk}{0.06}
\defval{mc.fm.ratio.group.rr}{92.5}
\defval{mc.fm.ratio.group.speed}{1.03}
\defval{mc.fm.ratio.group.ub}{0.06}
\defval{mc.fm.ratio.marg.full}{92.4}
\defval{mc.fm.ratio.marg.fullms}{12,819}
\defval{mc.fm.ratio.marg.ladder}{500-4000}
\defval{mc.fm.ratio.marg.loss}{0.12}
\defval{mc.fm.ratio.marg.ms}{2,006}
\defval{mc.fm.ratio.marg.ni}{yes}
\defval{mc.fm.ratio.marg.nlost}{12}
\defval{mc.fm.ratio.marg.ops}{6.12}
\defval{mc.fm.ratio.marg.p}{0.83}
\defval{mc.fm.ratio.marg.risk}{0.74}
\defval{mc.fm.ratio.marg.rr}{92.2}
\defval{mc.fm.ratio.marg.speed}{6.39}
\defval{mc.fm.ratio.marg.ub}{0.62}
\defval{mc.ki.compat.group.full}{92.8}
\defval{mc.ki.compat.group.fullms}{14,616}
\defval{mc.ki.compat.group.ladder}{500-2000-4000}
\defval{mc.ki.compat.group.loss}{0.18}
\defval{mc.ki.compat.group.ms}{10,468}
\defval{mc.ki.compat.group.ni}{yes}
\defval{mc.ki.compat.group.nlost}{1}
\defval{mc.ki.compat.group.ops}{1.58}
\defval{mc.ki.compat.group.p}{1.00}
\defval{mc.ki.compat.group.risk}{0.18}
\defval{mc.ki.compat.group.rr}{92.6}
\defval{mc.ki.compat.group.speed}{1.40}
\defval{mc.ki.compat.group.ub}{0.54}
\defval{mc.ki.compat.live.agree}{95}
\defval{mc.ki.compat.live.lost}{0}
\defval{mc.ki.compat.live.ms}{1,095}
\defval{mc.ki.compat.live.speed}{1.35}
\defval{mc.ki.compat.live.speedhi}{1.46}
\defval{mc.ki.compat.live.speedlo}{1.25}
\defval{mc.ki.compat.marg.full}{92.8}
\defval{mc.ki.compat.marg.fullms}{14,616}
\defval{mc.ki.compat.marg.ladder}{500-2000-4000}
\defval{mc.ki.compat.marg.loss}{0.72}
\defval{mc.ki.compat.marg.ms}{9,166}
\defval{mc.ki.compat.marg.ni}{no}
\defval{mc.ki.compat.marg.nlost}{4}
\defval{mc.ki.compat.marg.ops}{1.84}
\defval{mc.ki.compat.marg.p}{0.12}
\defval{mc.ki.compat.marg.risk}{0.72}
\defval{mc.ki.compat.marg.rr}{92.1}
\defval{mc.ki.compat.marg.speed}{1.59}
\defval{mc.ki.compat.marg.ub}{1.26}
\defval{mc.ki.live.fullms}{1,480}
\defval{mc.ki.live.fullrr}{92}
\defval{mc.ki.live.n}{300}
\defval{mc.ki.ratio.group.full}{92.8}
\defval{mc.ki.ratio.group.fullms}{14,616}
\defval{mc.ki.ratio.group.ladder}{250-1000-2000-4000}
\defval{mc.ki.ratio.group.loss}{0.00}
\defval{mc.ki.ratio.group.ms}{11,698}
\defval{mc.ki.ratio.group.ni}{yes}
\defval{mc.ki.ratio.group.nlost}{0}
\defval{mc.ki.ratio.group.ops}{1.37}
\defval{mc.ki.ratio.group.p}{1.00}
\defval{mc.ki.ratio.group.risk}{0.00}
\defval{mc.ki.ratio.group.rr}{92.8}
\defval{mc.ki.ratio.group.speed}{1.25}
\defval{mc.ki.ratio.group.ub}{0.00}
\defval{mc.ki.ratio.marg.full}{92.8}
\defval{mc.ki.ratio.marg.fullms}{14,616}
\defval{mc.ki.ratio.marg.ladder}{full}
\defval{mc.ki.ratio.marg.loss}{0.00}
\defval{mc.ki.ratio.marg.ms}{14,616}
\defval{mc.ki.ratio.marg.ni}{yes}
\defval{mc.ki.ratio.marg.nlost}{0}
\defval{mc.ki.ratio.marg.ops}{1.00}
\defval{mc.ki.ratio.marg.p}{1.00}
\defval{mc.ki.ratio.marg.risk}{0.00}
\defval{mc.ki.ratio.marg.rr}{92.8}
\defval{mc.ki.ratio.marg.speed}{1.00}
\defval{mc.ki.ratio.marg.ub}{0.00}
\defval{mc.kr.compat.group.full}{64.5}
\defval{mc.kr.compat.group.fullms}{11,404}
\defval{mc.kr.compat.group.ladder}{500-2000-4000}
\defval{mc.kr.compat.group.loss}{0.15}
\defval{mc.kr.compat.group.ms}{10,296}
\defval{mc.kr.compat.group.ni}{yes}
\defval{mc.kr.compat.group.nlost}{2}
\defval{mc.kr.compat.group.ops}{1.21}
\defval{mc.kr.compat.group.p}{0.50}
\defval{mc.kr.compat.group.risk}{0.15}
\defval{mc.kr.compat.group.rr}{64.4}
\defval{mc.kr.compat.group.speed}{1.11}
\defval{mc.kr.compat.group.ub}{0.31}
\defval{mc.kr.compat.live.agree}{98}
\defval{mc.kr.compat.live.lost}{0}
\defval{mc.kr.compat.live.ms}{1,414}
\defval{mc.kr.compat.live.speed}{1.13}
\defval{mc.kr.compat.live.speedhi}{1.28}
\defval{mc.kr.compat.live.speedlo}{1.03}
\defval{mc.kr.compat.marg.full}{64.5}
\defval{mc.kr.compat.marg.fullms}{11,404}
\defval{mc.kr.compat.marg.ladder}{500-2000-4000}
\defval{mc.kr.compat.marg.loss}{1.15}
\defval{mc.kr.compat.marg.ms}{8,949}
\defval{mc.kr.compat.marg.ni}{no}
\defval{mc.kr.compat.marg.nlost}{18}
\defval{mc.kr.compat.marg.ops}{1.41}
\defval{mc.kr.compat.marg.p}{0.001}
\defval{mc.kr.compat.marg.risk}{1.37}
\defval{mc.kr.compat.marg.rr}{63.4}
\defval{mc.kr.compat.marg.speed}{1.27}
\defval{mc.kr.compat.marg.ub}{1.76}
\defval{mc.kr.live.fullms}{1,600}
\defval{mc.kr.live.fullrr}{64}
\defval{mc.kr.live.n}{300}
\defval{mc.kr.ratio.group.full}{64.5}
\defval{mc.kr.ratio.group.fullms}{11,404}
\defval{mc.kr.ratio.group.ladder}{250-1000-2000-4000}
\defval{mc.kr.ratio.group.loss}{0.08}
\defval{mc.kr.ratio.group.ms}{10,900}
\defval{mc.kr.ratio.group.ni}{yes}
\defval{mc.kr.ratio.group.nlost}{1}
\defval{mc.kr.ratio.group.ops}{1.12}
\defval{mc.kr.ratio.group.p}{1.00}
\defval{mc.kr.ratio.group.risk}{0.08}
\defval{mc.kr.ratio.group.rr}{64.4}
\defval{mc.kr.ratio.group.speed}{1.05}
\defval{mc.kr.ratio.group.ub}{0.23}
\defval{mc.kr.ratio.marg.full}{64.5}
\defval{mc.kr.ratio.marg.fullms}{11,404}
\defval{mc.kr.ratio.marg.ladder}{full}
\defval{mc.kr.ratio.marg.loss}{0.00}
\defval{mc.kr.ratio.marg.ms}{11,404}
\defval{mc.kr.ratio.marg.ni}{yes}
\defval{mc.kr.ratio.marg.nlost}{0}
\defval{mc.kr.ratio.marg.ops}{1.00}
\defval{mc.kr.ratio.marg.p}{1.00}
\defval{mc.kr.ratio.marg.risk}{0.00}
\defval{mc.kr.ratio.marg.rr}{64.5}
\defval{mc.kr.ratio.marg.speed}{1.00}
\defval{mc.kr.ratio.marg.ub}{0.00}
\defval{mc.live.agree.min}{94}
\defval{mc.live.retimed}{0}
\defval{mc.lo.compat.group.full}{37.3}
\defval{mc.lo.compat.group.fullms}{5,910}
\defval{mc.lo.compat.group.ladder}{250-4000}
\defval{mc.lo.compat.group.loss}{0.06}
\defval{mc.lo.compat.group.ms}{5,917}
\defval{mc.lo.compat.group.ni}{yes}
\defval{mc.lo.compat.group.nlost}{1}
\defval{mc.lo.compat.group.ops}{1.01}
\defval{mc.lo.compat.group.p}{1.00}
\defval{mc.lo.compat.group.risk}{0.06}
\defval{mc.lo.compat.group.rr}{37.2}
\defval{mc.lo.compat.group.speed}{1.00}
\defval{mc.lo.compat.group.ub}{0.17}
\defval{mc.lo.compat.live.agree}{100}
\defval{mc.lo.compat.live.lost}{0}
\defval{mc.lo.compat.live.ms}{2,982}
\defval{mc.lo.compat.live.speed}{1.01}
\defval{mc.lo.compat.live.speedhi}{1.04}
\defval{mc.lo.compat.live.speedlo}{1.00}
\defval{mc.lo.compat.marg.full}{37.3}
\defval{mc.lo.compat.marg.fullms}{5,910}
\defval{mc.lo.compat.marg.ladder}{500-4000}
\defval{mc.lo.compat.marg.loss}{0.00}
\defval{mc.lo.compat.marg.ms}{5,351}
\defval{mc.lo.compat.marg.ni}{yes}
\defval{mc.lo.compat.marg.nlost}{1}
\defval{mc.lo.compat.marg.ops}{1.13}
\defval{mc.lo.compat.marg.p}{1.00}
\defval{mc.lo.compat.marg.risk}{0.06}
\defval{mc.lo.compat.marg.rr}{37.3}
\defval{mc.lo.compat.marg.speed}{1.10}
\defval{mc.lo.compat.marg.ub}{0.11}
\defval{mc.lo.live.fullms}{3,026}
\defval{mc.lo.live.fullrr}{43}
\defval{mc.lo.live.n}{300}
\defval{mc.lo.ratio.group.full}{37.3}
\defval{mc.lo.ratio.group.fullms}{5,910}
\defval{mc.lo.ratio.group.ladder}{x4}
\defval{mc.lo.ratio.group.loss}{0.06}
\defval{mc.lo.ratio.group.ms}{6,017}
\defval{mc.lo.ratio.group.ni}{yes}
\defval{mc.lo.ratio.group.nlost}{1}
\defval{mc.lo.ratio.group.ops}{1.02}
\defval{mc.lo.ratio.group.p}{1.00}
\defval{mc.lo.ratio.group.risk}{0.06}
\defval{mc.lo.ratio.group.rr}{37.2}
\defval{mc.lo.ratio.group.speed}{0.98}
\defval{mc.lo.ratio.group.ub}{0.17}
\defval{mc.lo.ratio.marg.full}{37.3}
\defval{mc.lo.ratio.marg.fullms}{5,910}
\defval{mc.lo.ratio.marg.ladder}{x4}
\defval{mc.lo.ratio.marg.loss}{0.06}
\defval{mc.lo.ratio.marg.ms}{5,924}
\defval{mc.lo.ratio.marg.ni}{yes}
\defval{mc.lo.ratio.marg.nlost}{1}
\defval{mc.lo.ratio.marg.ops}{1.03}
\defval{mc.lo.ratio.marg.p}{1.00}
\defval{mc.lo.ratio.marg.risk}{0.06}
\defval{mc.lo.ratio.marg.rr}{37.2}
\defval{mc.lo.ratio.marg.speed}{1.00}
\defval{mc.lo.ratio.marg.ub}{0.17}
\defval{mc.m.compat.group.full}{81.3}
\defval{mc.m.compat.group.fullms}{7,492}
\defval{mc.m.compat.group.ladder}{250-4000}
\defval{mc.m.compat.group.loss}{0.18}
\defval{mc.m.compat.group.ms}{4,728}
\defval{mc.m.compat.group.ni}{yes}
\defval{mc.m.compat.group.nlost}{3}
\defval{mc.m.compat.group.ops}{1.43}
\defval{mc.m.compat.group.p}{0.25}
\defval{mc.m.compat.group.risk}{0.18}
\defval{mc.m.compat.group.rr}{81.1}
\defval{mc.m.compat.group.speed}{1.58}
\defval{mc.m.compat.group.ub}{0.37}
\defval{mc.m.compat.live.agree}{100}
\defval{mc.m.compat.live.lost}{0}
\defval{mc.m.compat.live.ms}{2,403}
\defval{mc.m.compat.live.speed}{1.62}
\defval{mc.m.compat.live.speedhi}{1.81}
\defval{mc.m.compat.live.speedlo}{1.47}
\defval{mc.m.compat.marg.full}{81.3}
\defval{mc.m.compat.marg.fullms}{7,492}
\defval{mc.m.compat.marg.ladder}{500-4000}
\defval{mc.m.compat.marg.loss}{0.49}
\defval{mc.m.compat.marg.ms}{2,801}
\defval{mc.m.compat.marg.ni}{yes}
\defval{mc.m.compat.marg.nlost}{8}
\defval{mc.m.compat.marg.ops}{2.47}
\defval{mc.m.compat.marg.p}{0.008}
\defval{mc.m.compat.marg.risk}{0.49}
\defval{mc.m.compat.marg.rr}{80.8}
\defval{mc.m.compat.marg.speed}{2.68}
\defval{mc.m.compat.marg.ub}{0.80}
\defval{mc.m.live.fullms}{3,882}
\defval{mc.m.live.fullrr}{82}
\defval{mc.m.live.n}{300}
\defval{mc.m.ratio.group.full}{81.3}
\defval{mc.m.ratio.group.fullms}{7,492}
\defval{mc.m.ratio.group.ladder}{x4}
\defval{mc.m.ratio.group.loss}{0.37}
\defval{mc.m.ratio.group.ms}{4,415}
\defval{mc.m.ratio.group.ni}{yes}
\defval{mc.m.ratio.group.nlost}{6}
\defval{mc.m.ratio.group.ops}{1.56}
\defval{mc.m.ratio.group.p}{0.03}
\defval{mc.m.ratio.group.risk}{0.37}
\defval{mc.m.ratio.group.rr}{80.9}
\defval{mc.m.ratio.group.speed}{1.70}
\defval{mc.m.ratio.group.ub}{0.62}
\defval{mc.m.ratio.marg.full}{81.3}
\defval{mc.m.ratio.marg.fullms}{7,492}
\defval{mc.m.ratio.marg.ladder}{x4}
\defval{mc.m.ratio.marg.loss}{0.74}
\defval{mc.m.ratio.marg.ms}{3,632}
\defval{mc.m.ratio.marg.ni}{no}
\defval{mc.m.ratio.marg.nlost}{12}
\defval{mc.m.ratio.marg.ops}{1.89}
\defval{mc.m.ratio.marg.p}{4.9\times10^{-4}}
\defval{mc.m.ratio.marg.risk}{0.74}
\defval{mc.m.ratio.marg.rr}{80.5}
\defval{mc.m.ratio.marg.speed}{2.06}
\defval{mc.m.ratio.marg.ub}{1.11}
\defval{mc.th.compat.group.full}{92.6}
\defval{mc.th.compat.group.fullms}{7,138}
\defval{mc.th.compat.group.ladder}{250-4000}
\defval{mc.th.compat.group.loss}{0.10}
\defval{mc.th.compat.group.ms}{2,997}
\defval{mc.th.compat.group.ni}{yes}
\defval{mc.th.compat.group.nlost}{2}
\defval{mc.th.compat.group.ops}{2.03}
\defval{mc.th.compat.group.p}{0.50}
\defval{mc.th.compat.group.risk}{0.10}
\defval{mc.th.compat.group.rr}{92.5}
\defval{mc.th.compat.group.speed}{2.38}
\defval{mc.th.compat.group.ub}{0.20}
\defval{mc.th.compat.live.agree}{100}
\defval{mc.th.compat.live.lost}{1}
\defval{mc.th.compat.live.ms}{1,573}
\defval{mc.th.compat.live.speed}{2.56}
\defval{mc.th.compat.live.speedhi}{3.01}
\defval{mc.th.compat.live.speedlo}{2.22}
\defval{mc.th.compat.marg.full}{92.6}
\defval{mc.th.compat.marg.fullms}{7,138}
\defval{mc.th.compat.marg.ladder}{500-4000}
\defval{mc.th.compat.marg.loss}{0.46}
\defval{mc.th.compat.marg.ms}{1,972}
\defval{mc.th.compat.marg.ni}{yes}
\defval{mc.th.compat.marg.nlost}{10}
\defval{mc.th.compat.marg.ops}{3.19}
\defval{mc.th.compat.marg.p}{0.01}
\defval{mc.th.compat.marg.risk}{0.51}
\defval{mc.th.compat.marg.rr}{92.2}
\defval{mc.th.compat.marg.speed}{3.62}
\defval{mc.th.compat.marg.ub}{0.71}
\defval{mc.th.live.fullms}{4,033}
\defval{mc.th.live.fullrr}{91}
\defval{mc.th.live.n}{300}
\defval{mc.th.ratio.group.full}{92.6}
\defval{mc.th.ratio.group.fullms}{7,138}
\defval{mc.th.ratio.group.ladder}{500-4000}
\defval{mc.th.ratio.group.loss}{0.05}
\defval{mc.th.ratio.group.ms}{3,280}
\defval{mc.th.ratio.group.ni}{yes}
\defval{mc.th.ratio.group.nlost}{1}
\defval{mc.th.ratio.group.ops}{1.84}
\defval{mc.th.ratio.group.p}{1.00}
\defval{mc.th.ratio.group.risk}{0.05}
\defval{mc.th.ratio.group.rr}{92.6}
\defval{mc.th.ratio.group.speed}{2.18}
\defval{mc.th.ratio.group.ub}{0.15}
\defval{mc.th.ratio.marg.full}{92.6}
\defval{mc.th.ratio.marg.fullms}{7,138}
\defval{mc.th.ratio.marg.ladder}{x4}
\defval{mc.th.ratio.marg.loss}{0.15}
\defval{mc.th.ratio.marg.ms}{2,618}
\defval{mc.th.ratio.marg.ni}{yes}
\defval{mc.th.ratio.marg.nlost}{3}
\defval{mc.th.ratio.marg.ops}{2.38}
\defval{mc.th.ratio.marg.p}{0.25}
\defval{mc.th.ratio.marg.risk}{0.15}
\defval{mc.th.ratio.marg.rr}{92.5}
\defval{mc.th.ratio.marg.speed}{2.73}
\defval{mc.th.ratio.marg.ub}{0.30}
\defval{mc.tl.compat.group.full}{54.3}
\defval{mc.tl.compat.group.fullms}{6,878}
\defval{mc.tl.compat.group.ladder}{250-4000}
\defval{mc.tl.compat.group.loss}{0.00}
\defval{mc.tl.compat.group.ms}{6,528}
\defval{mc.tl.compat.group.ni}{yes}
\defval{mc.tl.compat.group.nlost}{0}
\defval{mc.tl.compat.group.ops}{1.06}
\defval{mc.tl.compat.group.p}{1.00}
\defval{mc.tl.compat.group.risk}{0.00}
\defval{mc.tl.compat.group.rr}{54.3}
\defval{mc.tl.compat.group.speed}{1.05}
\defval{mc.tl.compat.group.ub}{0.00}
\defval{mc.tl.compat.live.agree}{100}
\defval{mc.tl.compat.live.lost}{0}
\defval{mc.tl.compat.live.ms}{3,232}
\defval{mc.tl.compat.live.speed}{1.06}
\defval{mc.tl.compat.live.speedhi}{1.10}
\defval{mc.tl.compat.live.speedlo}{1.03}
\defval{mc.tl.compat.marg.full}{54.3}
\defval{mc.tl.compat.marg.fullms}{6,878}
\defval{mc.tl.compat.marg.ladder}{500-4000}
\defval{mc.tl.compat.marg.loss}{2.47}
\defval{mc.tl.compat.marg.ms}{5,510}
\defval{mc.tl.compat.marg.ni}{no}
\defval{mc.tl.compat.marg.nlost}{16}
\defval{mc.tl.compat.marg.ops}{1.27}
\defval{mc.tl.compat.marg.p}{3.1\times10^{-5}}
\defval{mc.tl.compat.marg.risk}{2.47}
\defval{mc.tl.compat.marg.rr}{51.8}
\defval{mc.tl.compat.marg.speed}{1.25}
\defval{mc.tl.compat.marg.ub}{3.40}
\defval{mc.tl.live.fullms}{3,419}
\defval{mc.tl.live.fullrr}{57}
\defval{mc.tl.live.n}{300}
\defval{mc.tl.ratio.group.full}{54.3}
\defval{mc.tl.ratio.group.fullms}{6,878}
\defval{mc.tl.ratio.group.ladder}{500-4000}
\defval{mc.tl.ratio.group.loss}{0.00}
\defval{mc.tl.ratio.group.ms}{6,538}
\defval{mc.tl.ratio.group.ni}{yes}
\defval{mc.tl.ratio.group.nlost}{0}
\defval{mc.tl.ratio.group.ops}{1.06}
\defval{mc.tl.ratio.group.p}{1.00}
\defval{mc.tl.ratio.group.risk}{0.00}
\defval{mc.tl.ratio.group.rr}{54.3}
\defval{mc.tl.ratio.group.speed}{1.05}
\defval{mc.tl.ratio.group.ub}{0.00}
\defval{mc.tl.ratio.marg.full}{54.3}
\defval{mc.tl.ratio.marg.fullms}{6,878}
\defval{mc.tl.ratio.marg.ladder}{x4}
\defval{mc.tl.ratio.marg.loss}{0.15}
\defval{mc.tl.ratio.marg.ms}{6,530}
\defval{mc.tl.ratio.marg.ni}{yes}
\defval{mc.tl.ratio.marg.nlost}{1}
\defval{mc.tl.ratio.marg.ops}{1.08}
\defval{mc.tl.ratio.marg.p}{1.00}
\defval{mc.tl.ratio.marg.risk}{0.15}
\defval{mc.tl.ratio.marg.rr}{54.1}
\defval{mc.tl.ratio.marg.speed}{1.05}
\defval{mc.tl.ratio.marg.ub}{0.46}
\defval{pit.full.m}{2,762}
\defval{pit.full.val}{1,672}
\defval{qual.compat}{88}
\defval{qual.pair}{3DMatch/sun3d-home\_md-home\_md\_scan9\_2012\_sep\_30/55\_59}
\defval{qual.ratio}{8}
\defval{reg.sc.lo.auc}{0.68}
\defval{reg.sc.m.auc}{0.82}
\defval{reg.sc.val.auc}{0.85}
\defval{reg.tr.lo.auc}{0.68}
\defval{reg.tr.m.auc}{0.80}
\defval{reg.tr.val.auc}{0.85}
\defval{sc.bh.compat.acc}{2.92}
\defval{sc.bh.compat.fix0.ms}{72}
\defval{sc.bh.compat.fix0.rr}{68.8}
\defval{sc.bh.compat.fix1.ms}{142}
\defval{sc.bh.compat.fix1.rr}{73.7}
\defval{sc.bh.compat.fix2.ms}{339}
\defval{sc.bh.compat.fix2.rr}{77.8}
\defval{sc.bh.compat.fix3.ms}{943}
\defval{sc.bh.compat.fix3.rr}{81.9}
\defval{sc.bh.compat.fix4.ms}{2,690}
\defval{sc.bh.compat.fix4.rr}{85.2}
\defval{sc.bh.compat.group.frontier}{+2.0}
\defval{sc.bh.compat.group.full}{85.2}
\defval{sc.bh.compat.group.fullms}{2,690}
\defval{sc.bh.compat.group.ladder}{500-4000}
\defval{sc.bh.compat.group.loss}{0.05}
\defval{sc.bh.compat.group.ms}{1,612}
\defval{sc.bh.compat.group.ni}{yes}
\defval{sc.bh.compat.group.nlost}{2}
\defval{sc.bh.compat.group.ops}{1.69}
\defval{sc.bh.compat.group.opshi}{1.76}
\defval{sc.bh.compat.group.opslo}{1.63}
\defval{sc.bh.compat.group.p}{1.00}
\defval{sc.bh.compat.group.risk}{0.10}
\defval{sc.bh.compat.group.rr}{85.1}
\defval{sc.bh.compat.group.speed}{1.67}
\defval{sc.bh.compat.group.speedhi}{1.73}
\defval{sc.bh.compat.group.speedlo}{1.61}
\defval{sc.bh.compat.group.ub}{0.19}
\defval{sc.bh.compat.groupfrac}{57}
\defval{sc.bh.compat.live.lost}{1}
\defval{sc.bh.compat.live.ms}{413}
\defval{sc.bh.compat.live.rr}{88}
\defval{sc.bh.compat.live.speed}{1.56}
\defval{sc.bh.compat.live.speedhi}{1.71}
\defval{sc.bh.compat.live.speedlo}{1.43}
\defval{sc.bh.compat.marg.frontier}{+2.6}
\defval{sc.bh.compat.marg.full}{85.2}
\defval{sc.bh.compat.marg.fullms}{2,690}
\defval{sc.bh.compat.marg.ladder}{500-4000}
\defval{sc.bh.compat.marg.loss}{0.29}
\defval{sc.bh.compat.marg.ms}{1,166}
\defval{sc.bh.compat.marg.ni}{yes}
\defval{sc.bh.compat.marg.nlost}{7}
\defval{sc.bh.compat.marg.ops}{2.36}
\defval{sc.bh.compat.marg.opshi}{2.49}
\defval{sc.bh.compat.marg.opslo}{2.24}
\defval{sc.bh.compat.marg.p}{0.07}
\defval{sc.bh.compat.marg.risk}{0.33}
\defval{sc.bh.compat.marg.rr}{84.9}
\defval{sc.bh.compat.marg.speed}{2.31}
\defval{sc.bh.compat.marg.speedhi}{2.42}
\defval{sc.bh.compat.marg.speedlo}{2.20}
\defval{sc.bh.compat.marg.ub}{0.53}
\defval{sc.bh.compat.margfrac}{79}
\defval{sc.bh.compat.orc}{5.52}
\defval{sc.bh.live.compatvsratio}{1.64}
\defval{sc.bh.live.compatvsratiohi}{1.81}
\defval{sc.bh.live.compatvsratiolo}{1.50}
\defval{sc.bh.live.fullms}{642}
\defval{sc.bh.live.fullrr}{88}
\defval{sc.bh.live.n}{300}
\defval{sc.bh.ratio.acc}{2.50}
\defval{sc.bh.ratio.fix0.ms}{51}
\defval{sc.bh.ratio.fix0.rr}{55.9}
\defval{sc.bh.ratio.fix1.ms}{140}
\defval{sc.bh.ratio.fix1.rr}{66.4}
\defval{sc.bh.ratio.fix2.ms}{379}
\defval{sc.bh.ratio.fix2.rr}{75.7}
\defval{sc.bh.ratio.fix3.ms}{964}
\defval{sc.bh.ratio.fix3.rr}{81.9}
\defval{sc.bh.ratio.fix4.ms}{2,645}
\defval{sc.bh.ratio.fix4.rr}{85.2}
\defval{sc.bh.ratio.group.frontier}{\ensuremath{-}0.1}
\defval{sc.bh.ratio.group.full}{85.2}
\defval{sc.bh.ratio.group.fullms}{2,645}
\defval{sc.bh.ratio.group.ladder}{250-500-4000}
\defval{sc.bh.ratio.group.loss}{0.14}
\defval{sc.bh.ratio.group.ms}{2,666}
\defval{sc.bh.ratio.group.ni}{yes}
\defval{sc.bh.ratio.group.nlost}{4}
\defval{sc.bh.ratio.group.ops}{1.05}
\defval{sc.bh.ratio.group.opshi}{1.07}
\defval{sc.bh.ratio.group.opslo}{1.04}
\defval{sc.bh.ratio.group.p}{0.38}
\defval{sc.bh.ratio.group.risk}{0.19}
\defval{sc.bh.ratio.group.rr}{85.0}
\defval{sc.bh.ratio.group.speed}{0.99}
\defval{sc.bh.ratio.group.speedhi}{1.00}
\defval{sc.bh.ratio.group.speedlo}{0.98}
\defval{sc.bh.ratio.group.ub}{0.33}
\defval{sc.bh.ratio.groupfrac}{40}
\defval{sc.bh.ratio.live.lost}{1}
\defval{sc.bh.ratio.live.ms}{677}
\defval{sc.bh.ratio.live.rr}{88}
\defval{sc.bh.ratio.live.speed}{0.95}
\defval{sc.bh.ratio.live.speedhi}{0.98}
\defval{sc.bh.ratio.live.speedlo}{0.92}
\defval{sc.bh.ratio.marg.frontier}{+1.7}
\defval{sc.bh.ratio.marg.full}{85.2}
\defval{sc.bh.ratio.marg.fullms}{2,645}
\defval{sc.bh.ratio.marg.ladder}{x4}
\defval{sc.bh.ratio.marg.loss}{0.24}
\defval{sc.bh.ratio.marg.ms}{1,660}
\defval{sc.bh.ratio.marg.ni}{yes}
\defval{sc.bh.ratio.marg.nlost}{6}
\defval{sc.bh.ratio.marg.ops}{1.71}
\defval{sc.bh.ratio.marg.opshi}{1.78}
\defval{sc.bh.ratio.marg.opslo}{1.64}
\defval{sc.bh.ratio.marg.p}{0.12}
\defval{sc.bh.ratio.marg.risk}{0.29}
\defval{sc.bh.ratio.marg.rr}{84.9}
\defval{sc.bh.ratio.marg.speed}{1.59}
\defval{sc.bh.ratio.marg.speedhi}{1.66}
\defval{sc.bh.ratio.marg.speedlo}{1.53}
\defval{sc.bh.ratio.marg.ub}{0.43}
\defval{sc.bh.ratio.margfrac}{64}
\defval{sc.bh.ratio.orc}{4.33}
\defval{sc.bh.unsolv.pairs}{14}
\defval{sc.bh.unsolv.time}{16}
\defval{sc.bl.compat.acc}{1.23}
\defval{sc.bl.compat.fix0.ms}{75}
\defval{sc.bl.compat.fix0.rr}{23.5}
\defval{sc.bl.compat.fix1.ms}{150}
\defval{sc.bl.compat.fix1.rr}{27.9}
\defval{sc.bl.compat.fix2.ms}{350}
\defval{sc.bl.compat.fix2.rr}{32.2}
\defval{sc.bl.compat.fix3.ms}{935}
\defval{sc.bl.compat.fix3.rr}{36.1}
\defval{sc.bl.compat.fix4.ms}{2,457}
\defval{sc.bl.compat.fix4.rr}{40.5}
\defval{sc.bl.compat.group.frontier}{+0.0}
\defval{sc.bl.compat.group.full}{40.5}
\defval{sc.bl.compat.group.fullms}{2,457}
\defval{sc.bl.compat.group.ladder}{500-4000}
\defval{sc.bl.compat.group.loss}{0.00}
\defval{sc.bl.compat.group.ms}{2,501}
\defval{sc.bl.compat.group.ni}{yes}
\defval{sc.bl.compat.group.nlost}{0}
\defval{sc.bl.compat.group.ops}{1.02}
\defval{sc.bl.compat.group.opshi}{1.03}
\defval{sc.bl.compat.group.opslo}{1.00}
\defval{sc.bl.compat.group.p}{1.00}
\defval{sc.bl.compat.group.risk}{0.00}
\defval{sc.bl.compat.group.rr}{40.5}
\defval{sc.bl.compat.group.speed}{0.98}
\defval{sc.bl.compat.group.speedhi}{1.00}
\defval{sc.bl.compat.group.speedlo}{0.97}
\defval{sc.bl.compat.group.ub}{0.00}
\defval{sc.bl.compat.groupfrac}{80}
\defval{sc.bl.compat.live.lost}{0}
\defval{sc.bl.compat.live.ms}{620}
\defval{sc.bl.compat.live.rr}{42}
\defval{sc.bl.compat.live.speed}{0.94}
\defval{sc.bl.compat.live.speedhi}{0.95}
\defval{sc.bl.compat.live.speedlo}{0.92}
\defval{sc.bl.compat.marg.frontier}{+0.2}
\defval{sc.bl.compat.marg.full}{40.5}
\defval{sc.bl.compat.marg.fullms}{2,457}
\defval{sc.bl.compat.marg.ladder}{500-4000}
\defval{sc.bl.compat.marg.loss}{0.33}
\defval{sc.bl.compat.marg.ms}{2,283}
\defval{sc.bl.compat.marg.ni}{yes}
\defval{sc.bl.compat.marg.nlost}{3}
\defval{sc.bl.compat.marg.ops}{1.11}
\defval{sc.bl.compat.marg.opshi}{1.14}
\defval{sc.bl.compat.marg.opslo}{1.08}
\defval{sc.bl.compat.marg.p}{0.25}
\defval{sc.bl.compat.marg.risk}{0.33}
\defval{sc.bl.compat.marg.rr}{40.2}
\defval{sc.bl.compat.marg.speed}{1.08}
\defval{sc.bl.compat.marg.speedhi}{1.10}
\defval{sc.bl.compat.marg.speedlo}{1.05}
\defval{sc.bl.compat.marg.ub}{0.66}
\defval{sc.bl.compat.margfrac}{88}
\defval{sc.bl.compat.orc}{4.73}
\defval{sc.bl.live.compatvsratio}{1.05}
\defval{sc.bl.live.compatvsratiohi}{1.08}
\defval{sc.bl.live.compatvsratiolo}{1.03}
\defval{sc.bl.live.fullms}{579}
\defval{sc.bl.live.fullrr}{42}
\defval{sc.bl.live.n}{300}
\defval{sc.bl.ratio.acc}{1.15}
\defval{sc.bl.ratio.fix0.ms}{55}
\defval{sc.bl.ratio.fix0.rr}{14.9}
\defval{sc.bl.ratio.fix1.ms}{150}
\defval{sc.bl.ratio.fix1.rr}{22.7}
\defval{sc.bl.ratio.fix2.ms}{383}
\defval{sc.bl.ratio.fix2.rr}{30.6}
\defval{sc.bl.ratio.fix3.ms}{936}
\defval{sc.bl.ratio.fix3.rr}{36.3}
\defval{sc.bl.ratio.fix4.ms}{2,410}
\defval{sc.bl.ratio.fix4.rr}{40.5}
\defval{sc.bl.ratio.group.frontier}{\ensuremath{-}0.2}
\defval{sc.bl.ratio.group.full}{40.5}
\defval{sc.bl.ratio.group.fullms}{2,410}
\defval{sc.bl.ratio.group.ladder}{250-500-4000}
\defval{sc.bl.ratio.group.loss}{0.22}
\defval{sc.bl.ratio.group.ms}{2,558}
\defval{sc.bl.ratio.group.ni}{yes}
\defval{sc.bl.ratio.group.nlost}{2}
\defval{sc.bl.ratio.group.ops}{1.01}
\defval{sc.bl.ratio.group.opshi}{1.02}
\defval{sc.bl.ratio.group.opslo}{1.00}
\defval{sc.bl.ratio.group.p}{0.50}
\defval{sc.bl.ratio.group.risk}{0.22}
\defval{sc.bl.ratio.group.rr}{40.3}
\defval{sc.bl.ratio.group.speed}{0.94}
\defval{sc.bl.ratio.group.speedhi}{0.95}
\defval{sc.bl.ratio.group.speedlo}{0.93}
\defval{sc.bl.ratio.group.ub}{0.45}
\defval{sc.bl.ratio.groupfrac}{81}
\defval{sc.bl.ratio.live.lost}{0}
\defval{sc.bl.ratio.live.ms}{653}
\defval{sc.bl.ratio.live.rr}{42}
\defval{sc.bl.ratio.live.speed}{0.89}
\defval{sc.bl.ratio.live.speedhi}{0.90}
\defval{sc.bl.ratio.live.speedlo}{0.87}
\defval{sc.bl.ratio.marg.frontier}{\ensuremath{-}0.1}
\defval{sc.bl.ratio.marg.full}{40.5}
\defval{sc.bl.ratio.marg.fullms}{2,410}
\defval{sc.bl.ratio.marg.ladder}{x4}
\defval{sc.bl.ratio.marg.loss}{0.11}
\defval{sc.bl.ratio.marg.ms}{2,731}
\defval{sc.bl.ratio.marg.ni}{yes}
\defval{sc.bl.ratio.marg.nlost}{1}
\defval{sc.bl.ratio.marg.ops}{0.97}
\defval{sc.bl.ratio.marg.opshi}{0.98}
\defval{sc.bl.ratio.marg.opslo}{0.96}
\defval{sc.bl.ratio.marg.p}{1.00}
\defval{sc.bl.ratio.marg.risk}{0.11}
\defval{sc.bl.ratio.marg.rr}{40.4}
\defval{sc.bl.ratio.marg.speed}{0.88}
\defval{sc.bl.ratio.marg.speedhi}{0.89}
\defval{sc.bl.ratio.marg.speedlo}{0.87}
\defval{sc.bl.ratio.marg.ub}{0.33}
\defval{sc.bl.ratio.margfrac}{76}
\defval{sc.bl.ratio.orc}{4.40}
\defval{sc.bl.unsolv.pairs}{58}
\defval{sc.bl.unsolv.time}{60}
\defval{sc.fki.compat.acc}{1.00}
\defval{sc.fki.compat.fix0.ms}{88}
\defval{sc.fki.compat.fix0.rr}{92.4}
\defval{sc.fki.compat.fix1.ms}{156}
\defval{sc.fki.compat.fix1.rr}{92.6}
\defval{sc.fki.compat.fix2.ms}{353}
\defval{sc.fki.compat.fix2.rr}{93.2}
\defval{sc.fki.compat.fix3.ms}{1,070}
\defval{sc.fki.compat.fix3.rr}{92.8}
\defval{sc.fki.compat.fix4.ms}{3,930}
\defval{sc.fki.compat.fix4.rr}{93.5}
\defval{sc.fki.compat.group.frontier}{+0.0}
\defval{sc.fki.compat.group.full}{93.5}
\defval{sc.fki.compat.group.fullms}{3,930}
\defval{sc.fki.compat.group.ladder}{full}
\defval{sc.fki.compat.group.loss}{0.00}
\defval{sc.fki.compat.group.ms}{3,930}
\defval{sc.fki.compat.group.ni}{yes}
\defval{sc.fki.compat.group.nlost}{0}
\defval{sc.fki.compat.group.ops}{1.00}
\defval{sc.fki.compat.group.opshi}{1.00}
\defval{sc.fki.compat.group.opslo}{1.00}
\defval{sc.fki.compat.group.p}{1.00}
\defval{sc.fki.compat.group.risk}{0.00}
\defval{sc.fki.compat.group.rr}{93.5}
\defval{sc.fki.compat.group.speed}{1.00}
\defval{sc.fki.compat.group.speedhi}{1.00}
\defval{sc.fki.compat.group.speedlo}{1.00}
\defval{sc.fki.compat.group.ub}{0.00}
\defval{sc.fki.compat.groupfrac}{100}
\defval{sc.fki.compat.live.lost}{0}
\defval{sc.fki.compat.live.ms}{1,012}
\defval{sc.fki.compat.live.rr}{93}
\defval{sc.fki.compat.live.speed}{1.00}
\defval{sc.fki.compat.live.speedhi}{1.01}
\defval{sc.fki.compat.live.speedlo}{1.00}
\defval{sc.fki.compat.marg.frontier}{+0.0}
\defval{sc.fki.compat.marg.full}{93.5}
\defval{sc.fki.compat.marg.fullms}{3,930}
\defval{sc.fki.compat.marg.ladder}{full}
\defval{sc.fki.compat.marg.loss}{0.00}
\defval{sc.fki.compat.marg.ms}{3,930}
\defval{sc.fki.compat.marg.ni}{yes}
\defval{sc.fki.compat.marg.nlost}{0}
\defval{sc.fki.compat.marg.ops}{1.00}
\defval{sc.fki.compat.marg.opshi}{1.00}
\defval{sc.fki.compat.marg.opslo}{1.00}
\defval{sc.fki.compat.marg.p}{1.00}
\defval{sc.fki.compat.marg.risk}{0.00}
\defval{sc.fki.compat.marg.rr}{93.5}
\defval{sc.fki.compat.marg.speed}{1.00}
\defval{sc.fki.compat.marg.speedhi}{1.00}
\defval{sc.fki.compat.marg.speedlo}{1.00}
\defval{sc.fki.compat.marg.ub}{0.00}
\defval{sc.fki.compat.margfrac}{100}
\defval{sc.fki.compat.orc}{1.00}
\defval{sc.fki.live.compatvsratio}{1.00}
\defval{sc.fki.live.compatvsratiohi}{1.00}
\defval{sc.fki.live.compatvsratiolo}{1.00}
\defval{sc.fki.live.fullms}{1,014}
\defval{sc.fki.live.fullrr}{93}
\defval{sc.fki.live.n}{300}
\defval{sc.fki.ratio.acc}{1.00}
\defval{sc.fki.ratio.fix0.ms}{35}
\defval{sc.fki.ratio.fix0.rr}{90.5}
\defval{sc.fki.ratio.fix1.ms}{105}
\defval{sc.fki.ratio.fix1.rr}{91.5}
\defval{sc.fki.ratio.fix2.ms}{319}
\defval{sc.fki.ratio.fix2.rr}{92.4}
\defval{sc.fki.ratio.fix3.ms}{1,062}
\defval{sc.fki.ratio.fix3.rr}{93.2}
\defval{sc.fki.ratio.fix4.ms}{3,930}
\defval{sc.fki.ratio.fix4.rr}{93.5}
\defval{sc.fki.ratio.group.frontier}{+0.0}
\defval{sc.fki.ratio.group.full}{93.5}
\defval{sc.fki.ratio.group.fullms}{3,930}
\defval{sc.fki.ratio.group.ladder}{full}
\defval{sc.fki.ratio.group.loss}{0.00}
\defval{sc.fki.ratio.group.ms}{3,930}
\defval{sc.fki.ratio.group.ni}{yes}
\defval{sc.fki.ratio.group.nlost}{0}
\defval{sc.fki.ratio.group.ops}{1.00}
\defval{sc.fki.ratio.group.opshi}{1.00}
\defval{sc.fki.ratio.group.opslo}{1.00}
\defval{sc.fki.ratio.group.p}{1.00}
\defval{sc.fki.ratio.group.risk}{0.00}
\defval{sc.fki.ratio.group.rr}{93.5}
\defval{sc.fki.ratio.group.speed}{1.00}
\defval{sc.fki.ratio.group.speedhi}{1.00}
\defval{sc.fki.ratio.group.speedlo}{1.00}
\defval{sc.fki.ratio.group.ub}{0.00}
\defval{sc.fki.ratio.groupfrac}{100}
\defval{sc.fki.ratio.live.lost}{0}
\defval{sc.fki.ratio.live.ms}{1,014}
\defval{sc.fki.ratio.live.rr}{93}
\defval{sc.fki.ratio.live.speed}{1.00}
\defval{sc.fki.ratio.live.speedhi}{1.00}
\defval{sc.fki.ratio.live.speedlo}{1.00}
\defval{sc.fki.ratio.marg.frontier}{+0.0}
\defval{sc.fki.ratio.marg.full}{93.5}
\defval{sc.fki.ratio.marg.fullms}{3,930}
\defval{sc.fki.ratio.marg.ladder}{full}
\defval{sc.fki.ratio.marg.loss}{0.00}
\defval{sc.fki.ratio.marg.ms}{3,930}
\defval{sc.fki.ratio.marg.ni}{yes}
\defval{sc.fki.ratio.marg.nlost}{0}
\defval{sc.fki.ratio.marg.ops}{1.00}
\defval{sc.fki.ratio.marg.opshi}{1.00}
\defval{sc.fki.ratio.marg.opslo}{1.00}
\defval{sc.fki.ratio.marg.p}{1.00}
\defval{sc.fki.ratio.marg.risk}{0.00}
\defval{sc.fki.ratio.marg.rr}{93.5}
\defval{sc.fki.ratio.marg.speed}{1.00}
\defval{sc.fki.ratio.marg.speedhi}{1.00}
\defval{sc.fki.ratio.marg.speedlo}{1.00}
\defval{sc.fki.ratio.marg.ub}{0.00}
\defval{sc.fki.ratio.margfrac}{100}
\defval{sc.fki.ratio.orc}{1.00}
\defval{sc.fki.unsolv.pairs}{6}
\defval{sc.fki.unsolv.time}{7}
\defval{sc.fkr.compat.acc}{1.00}
\defval{sc.fkr.compat.fix0.ms}{93}
\defval{sc.fkr.compat.fix0.rr}{92.1}
\defval{sc.fkr.compat.fix1.ms}{164}
\defval{sc.fkr.compat.fix1.rr}{92.1}
\defval{sc.fkr.compat.fix2.ms}{367}
\defval{sc.fkr.compat.fix2.rr}{92.6}
\defval{sc.fkr.compat.fix3.ms}{1,085}
\defval{sc.fkr.compat.fix3.rr}{91.6}
\defval{sc.fkr.compat.fix4.ms}{3,997}
\defval{sc.fkr.compat.fix4.rr}{92.6}
\defval{sc.fkr.compat.group.frontier}{+0.0}
\defval{sc.fkr.compat.group.full}{92.6}
\defval{sc.fkr.compat.group.fullms}{3,997}
\defval{sc.fkr.compat.group.ladder}{full}
\defval{sc.fkr.compat.group.loss}{0.00}
\defval{sc.fkr.compat.group.ms}{3,997}
\defval{sc.fkr.compat.group.ni}{yes}
\defval{sc.fkr.compat.group.nlost}{0}
\defval{sc.fkr.compat.group.ops}{1.00}
\defval{sc.fkr.compat.group.opshi}{1.00}
\defval{sc.fkr.compat.group.opslo}{1.00}
\defval{sc.fkr.compat.group.p}{1.00}
\defval{sc.fkr.compat.group.risk}{0.00}
\defval{sc.fkr.compat.group.rr}{92.6}
\defval{sc.fkr.compat.group.speed}{1.00}
\defval{sc.fkr.compat.group.speedhi}{1.00}
\defval{sc.fkr.compat.group.speedlo}{1.00}
\defval{sc.fkr.compat.group.ub}{0.00}
\defval{sc.fkr.compat.groupfrac}{100}
\defval{sc.fkr.compat.live.lost}{0}
\defval{sc.fkr.compat.live.ms}{1,017}
\defval{sc.fkr.compat.live.rr}{93}
\defval{sc.fkr.compat.live.speed}{1.00}
\defval{sc.fkr.compat.live.speedhi}{1.01}
\defval{sc.fkr.compat.live.speedlo}{1.00}
\defval{sc.fkr.compat.marg.frontier}{+0.0}
\defval{sc.fkr.compat.marg.full}{92.6}
\defval{sc.fkr.compat.marg.fullms}{3,997}
\defval{sc.fkr.compat.marg.ladder}{full}
\defval{sc.fkr.compat.marg.loss}{0.00}
\defval{sc.fkr.compat.marg.ms}{3,997}
\defval{sc.fkr.compat.marg.ni}{yes}
\defval{sc.fkr.compat.marg.nlost}{0}
\defval{sc.fkr.compat.marg.ops}{1.00}
\defval{sc.fkr.compat.marg.opshi}{1.00}
\defval{sc.fkr.compat.marg.opslo}{1.00}
\defval{sc.fkr.compat.marg.p}{1.00}
\defval{sc.fkr.compat.marg.risk}{0.00}
\defval{sc.fkr.compat.marg.rr}{92.6}
\defval{sc.fkr.compat.marg.speed}{1.00}
\defval{sc.fkr.compat.marg.speedhi}{1.00}
\defval{sc.fkr.compat.marg.speedlo}{1.00}
\defval{sc.fkr.compat.marg.ub}{0.00}
\defval{sc.fkr.compat.margfrac}{100}
\defval{sc.fkr.compat.orc}{1.00}
\defval{sc.fkr.live.compatvsratio}{1.00}
\defval{sc.fkr.live.compatvsratiohi}{1.01}
\defval{sc.fkr.live.compatvsratiolo}{1.00}
\defval{sc.fkr.live.fullms}{1,019}
\defval{sc.fkr.live.fullrr}{93}
\defval{sc.fkr.live.n}{203}
\defval{sc.fkr.ratio.acc}{1.00}
\defval{sc.fkr.ratio.fix0.ms}{37}
\defval{sc.fkr.ratio.fix0.rr}{90.1}
\defval{sc.fkr.ratio.fix1.ms}{115}
\defval{sc.fkr.ratio.fix1.rr}{90.6}
\defval{sc.fkr.ratio.fix2.ms}{335}
\defval{sc.fkr.ratio.fix2.rr}{90.6}
\defval{sc.fkr.ratio.fix3.ms}{1,087}
\defval{sc.fkr.ratio.fix3.rr}{91.6}
\defval{sc.fkr.ratio.fix4.ms}{3,997}
\defval{sc.fkr.ratio.fix4.rr}{92.6}
\defval{sc.fkr.ratio.group.frontier}{+0.0}
\defval{sc.fkr.ratio.group.full}{92.6}
\defval{sc.fkr.ratio.group.fullms}{3,997}
\defval{sc.fkr.ratio.group.ladder}{full}
\defval{sc.fkr.ratio.group.loss}{0.00}
\defval{sc.fkr.ratio.group.ms}{3,997}
\defval{sc.fkr.ratio.group.ni}{yes}
\defval{sc.fkr.ratio.group.nlost}{0}
\defval{sc.fkr.ratio.group.ops}{1.00}
\defval{sc.fkr.ratio.group.opshi}{1.00}
\defval{sc.fkr.ratio.group.opslo}{1.00}
\defval{sc.fkr.ratio.group.p}{1.00}
\defval{sc.fkr.ratio.group.risk}{0.00}
\defval{sc.fkr.ratio.group.rr}{92.6}
\defval{sc.fkr.ratio.group.speed}{1.00}
\defval{sc.fkr.ratio.group.speedhi}{1.00}
\defval{sc.fkr.ratio.group.speedlo}{1.00}
\defval{sc.fkr.ratio.group.ub}{0.00}
\defval{sc.fkr.ratio.groupfrac}{100}
\defval{sc.fkr.ratio.live.lost}{0}
\defval{sc.fkr.ratio.live.ms}{1,019}
\defval{sc.fkr.ratio.live.rr}{93}
\defval{sc.fkr.ratio.live.speed}{1.00}
\defval{sc.fkr.ratio.live.speedhi}{1.01}
\defval{sc.fkr.ratio.live.speedlo}{1.00}
\defval{sc.fkr.ratio.marg.frontier}{+0.0}
\defval{sc.fkr.ratio.marg.full}{92.6}
\defval{sc.fkr.ratio.marg.fullms}{3,997}
\defval{sc.fkr.ratio.marg.ladder}{full}
\defval{sc.fkr.ratio.marg.loss}{0.00}
\defval{sc.fkr.ratio.marg.ms}{3,997}
\defval{sc.fkr.ratio.marg.ni}{yes}
\defval{sc.fkr.ratio.marg.nlost}{0}
\defval{sc.fkr.ratio.marg.ops}{1.00}
\defval{sc.fkr.ratio.marg.opshi}{1.00}
\defval{sc.fkr.ratio.marg.opslo}{1.00}
\defval{sc.fkr.ratio.marg.p}{1.00}
\defval{sc.fkr.ratio.marg.risk}{0.00}
\defval{sc.fkr.ratio.marg.rr}{92.6}
\defval{sc.fkr.ratio.marg.speed}{1.00}
\defval{sc.fkr.ratio.marg.speedhi}{1.00}
\defval{sc.fkr.ratio.marg.speedlo}{1.00}
\defval{sc.fkr.ratio.marg.ub}{0.00}
\defval{sc.fkr.ratio.margfrac}{100}
\defval{sc.fkr.ratio.orc}{1.00}
\defval{sc.fkr.unsolv.pairs}{7}
\defval{sc.fkr.unsolv.time}{8}
\defval{sc.flo.compat.acc}{1.66}
\defval{sc.flo.compat.fix0.ms}{71}
\defval{sc.flo.compat.fix0.rr}{44.1}
\defval{sc.flo.compat.fix1.ms}{129}
\defval{sc.flo.compat.fix1.rr}{46.8}
\defval{sc.flo.compat.fix2.ms}{281}
\defval{sc.flo.compat.fix2.rr}{51.1}
\defval{sc.flo.compat.fix3.ms}{850}
\defval{sc.flo.compat.fix3.rr}{55.0}
\defval{sc.flo.compat.fix4.ms}{2,585}
\defval{sc.flo.compat.fix4.rr}{58.0}
\defval{sc.flo.compat.group.frontier}{+0.2}
\defval{sc.flo.compat.group.full}{58.0}
\defval{sc.flo.compat.group.fullms}{2,585}
\defval{sc.flo.compat.group.ladder}{500-4000}
\defval{sc.flo.compat.group.loss}{0.28}
\defval{sc.flo.compat.group.ms}{2,290}
\defval{sc.flo.compat.group.ni}{yes}
\defval{sc.flo.compat.group.nlost}{8}
\defval{sc.flo.compat.group.ops}{1.15}
\defval{sc.flo.compat.group.opshi}{1.17}
\defval{sc.flo.compat.group.opslo}{1.12}
\defval{sc.flo.compat.group.p}{0.23}
\defval{sc.flo.compat.group.risk}{0.45}
\defval{sc.flo.compat.group.rr}{57.7}
\defval{sc.flo.compat.group.speed}{1.13}
\defval{sc.flo.compat.group.speedhi}{1.15}
\defval{sc.flo.compat.group.speedlo}{1.11}
\defval{sc.flo.compat.group.ub}{0.56}
\defval{sc.flo.compat.groupfrac}{68}
\defval{sc.flo.compat.live.lost}{0}
\defval{sc.flo.compat.live.ms}{534}
\defval{sc.flo.compat.live.rr}{62}
\defval{sc.flo.compat.live.speed}{1.08}
\defval{sc.flo.compat.live.speedhi}{1.12}
\defval{sc.flo.compat.live.speedlo}{1.04}
\defval{sc.flo.compat.marg.frontier}{+0.6}
\defval{sc.flo.compat.marg.full}{58.0}
\defval{sc.flo.compat.marg.fullms}{2,585}
\defval{sc.flo.compat.marg.ladder}{250-4000}
\defval{sc.flo.compat.marg.loss}{0.79}
\defval{sc.flo.compat.marg.ms}{1,803}
\defval{sc.flo.compat.marg.ni}{yes}
\defval{sc.flo.compat.marg.nlost}{19}
\defval{sc.flo.compat.marg.ops}{1.44}
\defval{sc.flo.compat.marg.opshi}{1.50}
\defval{sc.flo.compat.marg.opslo}{1.40}
\defval{sc.flo.compat.marg.p}{0.007}
\defval{sc.flo.compat.marg.risk}{1.07}
\defval{sc.flo.compat.marg.rr}{57.2}
\defval{sc.flo.compat.marg.speed}{1.43}
\defval{sc.flo.compat.marg.speedhi}{1.48}
\defval{sc.flo.compat.marg.speedlo}{1.39}
\defval{sc.flo.compat.marg.ub}{1.24}
\defval{sc.flo.compat.margfrac}{86}
\defval{sc.flo.compat.orc}{5.45}
\defval{sc.flo.live.compatvsratio}{1.07}
\defval{sc.flo.live.compatvsratiohi}{1.10}
\defval{sc.flo.live.compatvsratiolo}{1.04}
\defval{sc.flo.live.fullms}{575}
\defval{sc.flo.live.fullrr}{61}
\defval{sc.flo.live.n}{300}
\defval{sc.flo.ratio.acc}{1.64}
\defval{sc.flo.ratio.fix0.ms}{51}
\defval{sc.flo.ratio.fix0.rr}{39.8}
\defval{sc.flo.ratio.fix1.ms}{136}
\defval{sc.flo.ratio.fix1.rr}{46.7}
\defval{sc.flo.ratio.fix2.ms}{348}
\defval{sc.flo.ratio.fix2.rr}{53.1}
\defval{sc.flo.ratio.fix3.ms}{905}
\defval{sc.flo.ratio.fix3.rr}{57.0}
\defval{sc.flo.ratio.fix4.ms}{2,585}
\defval{sc.flo.ratio.fix4.rr}{58.0}
\defval{sc.flo.ratio.group.frontier}{\ensuremath{-}0.2}
\defval{sc.flo.ratio.group.full}{58.0}
\defval{sc.flo.ratio.group.fullms}{2,585}
\defval{sc.flo.ratio.group.ladder}{500-4000}
\defval{sc.flo.ratio.group.loss}{0.34}
\defval{sc.flo.ratio.group.ms}{2,408}
\defval{sc.flo.ratio.group.ni}{yes}
\defval{sc.flo.ratio.group.nlost}{8}
\defval{sc.flo.ratio.group.ops}{1.10}
\defval{sc.flo.ratio.group.opshi}{1.12}
\defval{sc.flo.ratio.group.opslo}{1.08}
\defval{sc.flo.ratio.group.p}{0.11}
\defval{sc.flo.ratio.group.risk}{0.45}
\defval{sc.flo.ratio.group.rr}{57.7}
\defval{sc.flo.ratio.group.speed}{1.07}
\defval{sc.flo.ratio.group.speedhi}{1.09}
\defval{sc.flo.ratio.group.speedlo}{1.06}
\defval{sc.flo.ratio.group.ub}{0.62}
\defval{sc.flo.ratio.groupfrac}{65}
\defval{sc.flo.ratio.live.lost}{1}
\defval{sc.flo.ratio.live.ms}{570}
\defval{sc.flo.ratio.live.rr}{61}
\defval{sc.flo.ratio.live.speed}{1.01}
\defval{sc.flo.ratio.live.speedhi}{1.05}
\defval{sc.flo.ratio.live.speedlo}{0.98}
\defval{sc.flo.ratio.marg.frontier}{+0.0}
\defval{sc.flo.ratio.marg.full}{58.0}
\defval{sc.flo.ratio.marg.fullms}{2,585}
\defval{sc.flo.ratio.marg.ladder}{full}
\defval{sc.flo.ratio.marg.loss}{0.00}
\defval{sc.flo.ratio.marg.ms}{2,585}
\defval{sc.flo.ratio.marg.ni}{yes}
\defval{sc.flo.ratio.marg.nlost}{0}
\defval{sc.flo.ratio.marg.ops}{1.00}
\defval{sc.flo.ratio.marg.opshi}{1.00}
\defval{sc.flo.ratio.marg.opslo}{1.00}
\defval{sc.flo.ratio.marg.p}{1.00}
\defval{sc.flo.ratio.marg.risk}{0.00}
\defval{sc.flo.ratio.marg.rr}{58.0}
\defval{sc.flo.ratio.marg.speed}{1.00}
\defval{sc.flo.ratio.marg.speedhi}{1.00}
\defval{sc.flo.ratio.marg.speedlo}{1.00}
\defval{sc.flo.ratio.marg.ub}{0.00}
\defval{sc.flo.ratio.margfrac}{61}
\defval{sc.flo.ratio.orc}{5.11}
\defval{sc.flo.unsolv.pairs}{40}
\defval{sc.flo.unsolv.time}{41}
\defval{sc.fm.compat.acc}{5.91}
\defval{sc.fm.compat.fix0.ms}{76}
\defval{sc.fm.compat.fix0.rr}{86.8}
\defval{sc.fm.compat.fix1.ms}{133}
\defval{sc.fm.compat.fix1.rr}{88.1}
\defval{sc.fm.compat.fix2.ms}{275}
\defval{sc.fm.compat.fix2.rr}{89.9}
\defval{sc.fm.compat.fix3.ms}{815}
\defval{sc.fm.compat.fix3.rr}{91.4}
\defval{sc.fm.compat.fix4.ms}{2,701}
\defval{sc.fm.compat.fix4.rr}{92.5}
\defval{sc.fm.compat.group.frontier}{\ensuremath{-}0.3}
\defval{sc.fm.compat.group.full}{92.5}
\defval{sc.fm.compat.group.fullms}{2,701}
\defval{sc.fm.compat.group.ladder}{500-4000}
\defval{sc.fm.compat.group.loss}{0.37}
\defval{sc.fm.compat.group.ms}{2,558}
\defval{sc.fm.compat.group.ni}{yes}
\defval{sc.fm.compat.group.nlost}{7}
\defval{sc.fm.compat.group.ops}{1.07}
\defval{sc.fm.compat.group.opshi}{1.09}
\defval{sc.fm.compat.group.opslo}{1.06}
\defval{sc.fm.compat.group.p}{0.07}
\defval{sc.fm.compat.group.risk}{0.43}
\defval{sc.fm.compat.group.rr}{92.2}
\defval{sc.fm.compat.group.speed}{1.06}
\defval{sc.fm.compat.group.speedhi}{1.07}
\defval{sc.fm.compat.group.speedlo}{1.04}
\defval{sc.fm.compat.group.ub}{0.68}
\defval{sc.fm.compat.groupfrac}{18}
\defval{sc.fm.compat.live.lost}{1}
\defval{sc.fm.compat.live.ms}{603}
\defval{sc.fm.compat.live.rr}{93}
\defval{sc.fm.compat.live.speed}{1.04}
\defval{sc.fm.compat.live.speedhi}{1.08}
\defval{sc.fm.compat.live.speedlo}{1.01}
\defval{sc.fm.compat.marg.frontier}{+1.2}
\defval{sc.fm.compat.marg.full}{92.5}
\defval{sc.fm.compat.marg.fullms}{2,701}
\defval{sc.fm.compat.marg.ladder}{250-4000}
\defval{sc.fm.compat.marg.loss}{0.86}
\defval{sc.fm.compat.marg.ms}{483}
\defval{sc.fm.compat.marg.ni}{no}
\defval{sc.fm.compat.marg.nlost}{21}
\defval{sc.fm.compat.marg.ops}{6.62}
\defval{sc.fm.compat.marg.opshi}{7.47}
\defval{sc.fm.compat.marg.opslo}{5.92}
\defval{sc.fm.compat.marg.p}{0.01}
\defval{sc.fm.compat.marg.risk}{1.29}
\defval{sc.fm.compat.marg.rr}{91.7}
\defval{sc.fm.compat.marg.speed}{5.59}
\defval{sc.fm.compat.marg.speedhi}{6.22}
\defval{sc.fm.compat.marg.speedlo}{5.08}
\defval{sc.fm.compat.marg.ub}{1.42}
\defval{sc.fm.compat.margfrac}{95}
\defval{sc.fm.compat.orc}{9.60}
\defval{sc.fm.live.compatvsratio}{1.05}
\defval{sc.fm.live.compatvsratiohi}{1.07}
\defval{sc.fm.live.compatvsratiolo}{1.02}
\defval{sc.fm.live.fullms}{629}
\defval{sc.fm.live.fullrr}{93}
\defval{sc.fm.live.n}{300}
\defval{sc.fm.ratio.acc}{6.40}
\defval{sc.fm.ratio.fix0.ms}{40}
\defval{sc.fm.ratio.fix0.rr}{85.1}
\defval{sc.fm.ratio.fix1.ms}{118}
\defval{sc.fm.ratio.fix1.rr}{88.6}
\defval{sc.fm.ratio.fix2.ms}{329}
\defval{sc.fm.ratio.fix2.rr}{90.8}
\defval{sc.fm.ratio.fix3.ms}{887}
\defval{sc.fm.ratio.fix3.rr}{92.1}
\defval{sc.fm.ratio.fix4.ms}{2,701}
\defval{sc.fm.ratio.fix4.rr}{92.5}
\defval{sc.fm.ratio.group.frontier}{\ensuremath{-}0.0}
\defval{sc.fm.ratio.group.full}{92.5}
\defval{sc.fm.ratio.group.fullms}{2,701}
\defval{sc.fm.ratio.group.ladder}{500-4000}
\defval{sc.fm.ratio.group.loss}{0.06}
\defval{sc.fm.ratio.group.ms}{2,615}
\defval{sc.fm.ratio.group.ni}{yes}
\defval{sc.fm.ratio.group.nlost}{5}
\defval{sc.fm.ratio.group.ops}{1.06}
\defval{sc.fm.ratio.group.opshi}{1.07}
\defval{sc.fm.ratio.group.opslo}{1.04}
\defval{sc.fm.ratio.group.p}{1.00}
\defval{sc.fm.ratio.group.risk}{0.31}
\defval{sc.fm.ratio.group.rr}{92.5}
\defval{sc.fm.ratio.group.speed}{1.03}
\defval{sc.fm.ratio.group.speedhi}{1.05}
\defval{sc.fm.ratio.group.speedlo}{1.02}
\defval{sc.fm.ratio.group.ub}{0.37}
\defval{sc.fm.ratio.groupfrac}{16}
\defval{sc.fm.ratio.live.lost}{0}
\defval{sc.fm.ratio.live.ms}{632}
\defval{sc.fm.ratio.live.rr}{93}
\defval{sc.fm.ratio.live.speed}{1.00}
\defval{sc.fm.ratio.live.speedhi}{1.03}
\defval{sc.fm.ratio.live.speedlo}{0.97}
\defval{sc.fm.ratio.marg.frontier}{+0.0}
\defval{sc.fm.ratio.marg.full}{92.5}
\defval{sc.fm.ratio.marg.fullms}{2,701}
\defval{sc.fm.ratio.marg.ladder}{full}
\defval{sc.fm.ratio.marg.loss}{0.00}
\defval{sc.fm.ratio.marg.ms}{2,701}
\defval{sc.fm.ratio.marg.ni}{yes}
\defval{sc.fm.ratio.marg.nlost}{0}
\defval{sc.fm.ratio.marg.ops}{1.00}
\defval{sc.fm.ratio.marg.opshi}{1.00}
\defval{sc.fm.ratio.marg.opslo}{1.00}
\defval{sc.fm.ratio.marg.p}{1.00}
\defval{sc.fm.ratio.marg.risk}{0.00}
\defval{sc.fm.ratio.marg.rr}{92.5}
\defval{sc.fm.ratio.marg.speed}{1.00}
\defval{sc.fm.ratio.marg.speedhi}{1.00}
\defval{sc.fm.ratio.marg.speedlo}{1.00}
\defval{sc.fm.ratio.marg.ub}{0.00}
\defval{sc.fm.ratio.margfrac}{16}
\defval{sc.fm.ratio.orc}{10.48}
\defval{sc.fm.unsolv.pairs}{6}
\defval{sc.fm.unsolv.time}{6}
\defval{sc.ki.compat.acc}{1.86}
\defval{sc.ki.compat.fix0.ms}{92}
\defval{sc.ki.compat.fix0.rr}{12.8}
\defval{sc.ki.compat.fix1.ms}{173}
\defval{sc.ki.compat.fix1.rr}{20.7}
\defval{sc.ki.compat.fix2.ms}{407}
\defval{sc.ki.compat.fix2.rr}{39.3}
\defval{sc.ki.compat.fix3.ms}{1,210}
\defval{sc.ki.compat.fix3.rr}{72.4}
\defval{sc.ki.compat.fix4.ms}{4,294}
\defval{sc.ki.compat.fix4.rr}{92.3}
\defval{sc.ki.compat.group.frontier}{+3.5}
\defval{sc.ki.compat.group.full}{92.3}
\defval{sc.ki.compat.group.fullms}{4,294}
\defval{sc.ki.compat.group.ladder}{250-2000-4000}
\defval{sc.ki.compat.group.loss}{0.18}
\defval{sc.ki.compat.group.ms}{3,721}
\defval{sc.ki.compat.group.ni}{yes}
\defval{sc.ki.compat.group.nlost}{1}
\defval{sc.ki.compat.group.ops}{1.42}
\defval{sc.ki.compat.group.opshi}{1.50}
\defval{sc.ki.compat.group.opslo}{1.34}
\defval{sc.ki.compat.group.p}{1.00}
\defval{sc.ki.compat.group.risk}{0.18}
\defval{sc.ki.compat.group.rr}{92.1}
\defval{sc.ki.compat.group.speed}{1.15}
\defval{sc.ki.compat.group.speedhi}{1.21}
\defval{sc.ki.compat.group.speedlo}{1.10}
\defval{sc.ki.compat.group.ub}{0.54}
\defval{sc.ki.compat.groupfrac}{62}
\defval{sc.ki.compat.live.lost}{0}
\defval{sc.ki.compat.live.ms}{1,013}
\defval{sc.ki.compat.live.rr}{93}
\defval{sc.ki.compat.live.speed}{1.08}
\defval{sc.ki.compat.live.speedhi}{1.14}
\defval{sc.ki.compat.live.speedlo}{1.02}
\defval{sc.ki.compat.marg.frontier}{+7.2}
\defval{sc.ki.compat.marg.full}{92.3}
\defval{sc.ki.compat.marg.fullms}{4,294}
\defval{sc.ki.compat.marg.ladder}{250-1000-2000-4000}
\defval{sc.ki.compat.marg.loss}{0.36}
\defval{sc.ki.compat.marg.ms}{3,111}
\defval{sc.ki.compat.marg.ni}{yes}
\defval{sc.ki.compat.marg.nlost}{3}
\defval{sc.ki.compat.marg.ops}{1.87}
\defval{sc.ki.compat.marg.opshi}{2.04}
\defval{sc.ki.compat.marg.opslo}{1.74}
\defval{sc.ki.compat.marg.p}{0.62}
\defval{sc.ki.compat.marg.risk}{0.54}
\defval{sc.ki.compat.marg.rr}{91.9}
\defval{sc.ki.compat.marg.speed}{1.38}
\defval{sc.ki.compat.marg.speedhi}{1.48}
\defval{sc.ki.compat.marg.speedlo}{1.29}
\defval{sc.ki.compat.marg.ub}{0.90}
\defval{sc.ki.compat.margfrac}{74}
\defval{sc.ki.compat.orc}{2.26}
\defval{sc.ki.live.compatvsratio}{0.91}
\defval{sc.ki.live.compatvsratiohi}{0.97}
\defval{sc.ki.live.compatvsratiolo}{0.85}
\defval{sc.ki.live.fullms}{1,091}
\defval{sc.ki.live.fullrr}{93}
\defval{sc.ki.live.n}{300}
\defval{sc.ki.ratio.acc}{1.88}
\defval{sc.ki.ratio.fix0.ms}{55}
\defval{sc.ki.ratio.fix0.rr}{1.6}
\defval{sc.ki.ratio.fix1.ms}{145}
\defval{sc.ki.ratio.fix1.rr}{12.3}
\defval{sc.ki.ratio.fix2.ms}{390}
\defval{sc.ki.ratio.fix2.rr}{41.4}
\defval{sc.ki.ratio.fix3.ms}{1,200}
\defval{sc.ki.ratio.fix3.rr}{75.5}
\defval{sc.ki.ratio.fix4.ms}{4,294}
\defval{sc.ki.ratio.fix4.rr}{92.3}
\defval{sc.ki.ratio.group.frontier}{+5.1}
\defval{sc.ki.ratio.group.full}{92.3}
\defval{sc.ki.ratio.group.fullms}{4,294}
\defval{sc.ki.ratio.group.ladder}{250-2000-4000}
\defval{sc.ki.ratio.group.loss}{0.00}
\defval{sc.ki.ratio.group.ms}{3,352}
\defval{sc.ki.ratio.group.ni}{yes}
\defval{sc.ki.ratio.group.nlost}{0}
\defval{sc.ki.ratio.group.ops}{1.63}
\defval{sc.ki.ratio.group.opshi}{1.75}
\defval{sc.ki.ratio.group.opslo}{1.53}
\defval{sc.ki.ratio.group.p}{1.00}
\defval{sc.ki.ratio.group.risk}{0.00}
\defval{sc.ki.ratio.group.rr}{92.3}
\defval{sc.ki.ratio.group.speed}{1.28}
\defval{sc.ki.ratio.group.speedhi}{1.36}
\defval{sc.ki.ratio.group.speedlo}{1.22}
\defval{sc.ki.ratio.group.ub}{0.00}
\defval{sc.ki.ratio.groupfrac}{68}
\defval{sc.ki.ratio.live.lost}{0}
\defval{sc.ki.ratio.live.ms}{921}
\defval{sc.ki.ratio.live.rr}{93}
\defval{sc.ki.ratio.live.speed}{1.18}
\defval{sc.ki.ratio.live.speedhi}{1.26}
\defval{sc.ki.ratio.live.speedlo}{1.11}
\defval{sc.ki.ratio.marg.frontier}{+0.0}
\defval{sc.ki.ratio.marg.full}{92.3}
\defval{sc.ki.ratio.marg.fullms}{4,294}
\defval{sc.ki.ratio.marg.ladder}{full}
\defval{sc.ki.ratio.marg.loss}{0.00}
\defval{sc.ki.ratio.marg.ms}{4,294}
\defval{sc.ki.ratio.marg.ni}{yes}
\defval{sc.ki.ratio.marg.nlost}{0}
\defval{sc.ki.ratio.marg.ops}{1.00}
\defval{sc.ki.ratio.marg.opshi}{1.00}
\defval{sc.ki.ratio.marg.opslo}{1.00}
\defval{sc.ki.ratio.marg.p}{1.00}
\defval{sc.ki.ratio.marg.risk}{0.00}
\defval{sc.ki.ratio.marg.rr}{92.3}
\defval{sc.ki.ratio.marg.speed}{1.00}
\defval{sc.ki.ratio.marg.speedhi}{1.00}
\defval{sc.ki.ratio.marg.speedlo}{1.00}
\defval{sc.ki.ratio.marg.ub}{0.00}
\defval{sc.ki.ratio.margfrac}{53}
\defval{sc.ki.ratio.orc}{2.33}
\defval{sc.ki.unsolv.pairs}{8}
\defval{sc.ki.unsolv.time}{8}
\defval{sc.kr.compat.acc}{1.18}
\defval{sc.kr.compat.fix0.ms}{97}
\defval{sc.kr.compat.fix0.rr}{6.3}
\defval{sc.kr.compat.fix1.ms}{182}
\defval{sc.kr.compat.fix1.rr}{12.7}
\defval{sc.kr.compat.fix2.ms}{425}
\defval{sc.kr.compat.fix2.rr}{24.4}
\defval{sc.kr.compat.fix3.ms}{1,256}
\defval{sc.kr.compat.fix3.rr}{43.0}
\defval{sc.kr.compat.fix4.ms}{4,411}
\defval{sc.kr.compat.fix4.rr}{61.8}
\defval{sc.kr.compat.group.frontier}{\ensuremath{-}0.1}
\defval{sc.kr.compat.group.full}{61.8}
\defval{sc.kr.compat.group.fullms}{4,411}
\defval{sc.kr.compat.group.ladder}{250-2000-4000}
\defval{sc.kr.compat.group.loss}{0.08}
\defval{sc.kr.compat.group.ms}{4,628}
\defval{sc.kr.compat.group.ni}{yes}
\defval{sc.kr.compat.group.nlost}{1}
\defval{sc.kr.compat.group.ops}{1.14}
\defval{sc.kr.compat.group.opshi}{1.16}
\defval{sc.kr.compat.group.opslo}{1.11}
\defval{sc.kr.compat.group.p}{1.00}
\defval{sc.kr.compat.group.risk}{0.08}
\defval{sc.kr.compat.group.rr}{61.7}
\defval{sc.kr.compat.group.speed}{0.95}
\defval{sc.kr.compat.group.speedhi}{0.97}
\defval{sc.kr.compat.group.speedlo}{0.94}
\defval{sc.kr.compat.group.ub}{0.23}
\defval{sc.kr.compat.groupfrac}{80}
\defval{sc.kr.compat.live.lost}{0}
\defval{sc.kr.compat.live.ms}{1,163}
\defval{sc.kr.compat.live.rr}{62}
\defval{sc.kr.compat.live.speed}{0.93}
\defval{sc.kr.compat.live.speedhi}{0.97}
\defval{sc.kr.compat.live.speedlo}{0.89}
\defval{sc.kr.compat.marg.frontier}{+1.6}
\defval{sc.kr.compat.marg.full}{61.8}
\defval{sc.kr.compat.marg.fullms}{4,411}
\defval{sc.kr.compat.marg.ladder}{250-1000-2000-4000}
\defval{sc.kr.compat.marg.loss}{0.38}
\defval{sc.kr.compat.marg.ms}{4,084}
\defval{sc.kr.compat.marg.ni}{yes}
\defval{sc.kr.compat.marg.nlost}{6}
\defval{sc.kr.compat.marg.ops}{1.39}
\defval{sc.kr.compat.marg.opshi}{1.44}
\defval{sc.kr.compat.marg.opslo}{1.35}
\defval{sc.kr.compat.marg.p}{0.12}
\defval{sc.kr.compat.marg.risk}{0.46}
\defval{sc.kr.compat.marg.rr}{61.4}
\defval{sc.kr.compat.marg.speed}{1.08}
\defval{sc.kr.compat.marg.speedhi}{1.11}
\defval{sc.kr.compat.marg.speedlo}{1.05}
\defval{sc.kr.compat.marg.ub}{0.69}
\defval{sc.kr.compat.margfrac}{91}
\defval{sc.kr.compat.orc}{2.59}
\defval{sc.kr.live.compatvsratio}{1.05}
\defval{sc.kr.live.compatvsratiohi}{1.10}
\defval{sc.kr.live.compatvsratiolo}{1.00}
\defval{sc.kr.live.fullms}{1,083}
\defval{sc.kr.live.fullrr}{62}
\defval{sc.kr.live.n}{300}
\defval{sc.kr.ratio.acc}{1.09}
\defval{sc.kr.ratio.fix0.ms}{58}
\defval{sc.kr.ratio.fix0.rr}{0.8}
\defval{sc.kr.ratio.fix1.ms}{155}
\defval{sc.kr.ratio.fix1.rr}{5.3}
\defval{sc.kr.ratio.fix2.ms}{418}
\defval{sc.kr.ratio.fix2.rr}{19.2}
\defval{sc.kr.ratio.fix3.ms}{1,257}
\defval{sc.kr.ratio.fix3.rr}{39.1}
\defval{sc.kr.ratio.fix4.ms}{4,411}
\defval{sc.kr.ratio.fix4.rr}{61.8}
\defval{sc.kr.ratio.group.frontier}{+0.1}
\defval{sc.kr.ratio.group.full}{61.8}
\defval{sc.kr.ratio.group.fullms}{4,411}
\defval{sc.kr.ratio.group.ladder}{250-2000-4000}
\defval{sc.kr.ratio.group.loss}{\ensuremath{-}0.08}
\defval{sc.kr.ratio.group.ms}{4,531}
\defval{sc.kr.ratio.group.ni}{yes}
\defval{sc.kr.ratio.group.nlost}{0}
\defval{sc.kr.ratio.group.ops}{1.18}
\defval{sc.kr.ratio.group.opshi}{1.20}
\defval{sc.kr.ratio.group.opslo}{1.15}
\defval{sc.kr.ratio.group.p}{1.00}
\defval{sc.kr.ratio.group.risk}{0.00}
\defval{sc.kr.ratio.group.rr}{61.8}
\defval{sc.kr.ratio.group.speed}{0.97}
\defval{sc.kr.ratio.group.speedhi}{0.99}
\defval{sc.kr.ratio.group.speedlo}{0.96}
\defval{sc.kr.ratio.group.ub}{0.00}
\defval{sc.kr.ratio.groupfrac}{89}
\defval{sc.kr.ratio.live.lost}{0}
\defval{sc.kr.ratio.live.ms}{1,217}
\defval{sc.kr.ratio.live.rr}{62}
\defval{sc.kr.ratio.live.speed}{0.89}
\defval{sc.kr.ratio.live.speedhi}{0.92}
\defval{sc.kr.ratio.live.speedlo}{0.86}
\defval{sc.kr.ratio.marg.frontier}{+0.0}
\defval{sc.kr.ratio.marg.full}{61.8}
\defval{sc.kr.ratio.marg.fullms}{4,411}
\defval{sc.kr.ratio.marg.ladder}{full}
\defval{sc.kr.ratio.marg.loss}{0.00}
\defval{sc.kr.ratio.marg.ms}{4,411}
\defval{sc.kr.ratio.marg.ni}{yes}
\defval{sc.kr.ratio.marg.nlost}{0}
\defval{sc.kr.ratio.marg.ops}{1.00}
\defval{sc.kr.ratio.marg.opshi}{1.00}
\defval{sc.kr.ratio.marg.opslo}{1.00}
\defval{sc.kr.ratio.marg.p}{1.00}
\defval{sc.kr.ratio.marg.risk}{0.00}
\defval{sc.kr.ratio.marg.rr}{61.8}
\defval{sc.kr.ratio.marg.speed}{1.00}
\defval{sc.kr.ratio.marg.speedhi}{1.00}
\defval{sc.kr.ratio.marg.speedlo}{1.00}
\defval{sc.kr.ratio.marg.ub}{0.00}
\defval{sc.kr.ratio.margfrac}{91}
\defval{sc.kr.ratio.orc}{2.42}
\defval{sc.kr.unsolv.pairs}{38}
\defval{sc.kr.unsolv.time}{39}
\defval{sc.lo.compat.acc}{1.18}
\defval{sc.lo.compat.fix0.ms}{84}
\defval{sc.lo.compat.fix0.rr}{21.4}
\defval{sc.lo.compat.fix1.ms}{164}
\defval{sc.lo.compat.fix1.rr}{24.7}
\defval{sc.lo.compat.fix2.ms}{367}
\defval{sc.lo.compat.fix2.rr}{28.2}
\defval{sc.lo.compat.fix3.ms}{938}
\defval{sc.lo.compat.fix3.rr}{32.2}
\defval{sc.lo.compat.fix4.ms}{2,538}
\defval{sc.lo.compat.fix4.rr}{36.6}
\defval{sc.lo.compat.group.frontier}{\ensuremath{-}0.1}
\defval{sc.lo.compat.group.full}{36.6}
\defval{sc.lo.compat.group.fullms}{2,538}
\defval{sc.lo.compat.group.ladder}{500-4000}
\defval{sc.lo.compat.group.loss}{0.06}
\defval{sc.lo.compat.group.ms}{2,614}
\defval{sc.lo.compat.group.ni}{yes}
\defval{sc.lo.compat.group.nlost}{1}
\defval{sc.lo.compat.group.ops}{1.01}
\defval{sc.lo.compat.group.opshi}{1.02}
\defval{sc.lo.compat.group.opslo}{1.00}
\defval{sc.lo.compat.group.p}{1.00}
\defval{sc.lo.compat.group.risk}{0.06}
\defval{sc.lo.compat.group.rr}{36.6}
\defval{sc.lo.compat.group.speed}{0.97}
\defval{sc.lo.compat.group.speedhi}{0.98}
\defval{sc.lo.compat.group.speedlo}{0.96}
\defval{sc.lo.compat.group.ub}{0.17}
\defval{sc.lo.compat.groupfrac}{82}
\defval{sc.lo.compat.live.lost}{0}
\defval{sc.lo.compat.live.ms}{606}
\defval{sc.lo.compat.live.rr}{43}
\defval{sc.lo.compat.live.speed}{0.96}
\defval{sc.lo.compat.live.speedhi}{0.99}
\defval{sc.lo.compat.live.speedlo}{0.94}
\defval{sc.lo.compat.marg.frontier}{+0.2}
\defval{sc.lo.compat.marg.full}{36.6}
\defval{sc.lo.compat.marg.fullms}{2,538}
\defval{sc.lo.compat.marg.ladder}{500-4000}
\defval{sc.lo.compat.marg.loss}{0.06}
\defval{sc.lo.compat.marg.ms}{2,463}
\defval{sc.lo.compat.marg.ni}{yes}
\defval{sc.lo.compat.marg.nlost}{1}
\defval{sc.lo.compat.marg.ops}{1.07}
\defval{sc.lo.compat.marg.opshi}{1.09}
\defval{sc.lo.compat.marg.opslo}{1.05}
\defval{sc.lo.compat.marg.p}{1.00}
\defval{sc.lo.compat.marg.risk}{0.06}
\defval{sc.lo.compat.marg.rr}{36.6}
\defval{sc.lo.compat.marg.speed}{1.03}
\defval{sc.lo.compat.marg.speedhi}{1.05}
\defval{sc.lo.compat.marg.speedlo}{1.02}
\defval{sc.lo.compat.marg.ub}{0.17}
\defval{sc.lo.compat.margfrac}{87}
\defval{sc.lo.compat.orc}{4.93}
\defval{sc.lo.live.compatvsratio}{1.07}
\defval{sc.lo.live.compatvsratiohi}{1.10}
\defval{sc.lo.live.compatvsratiolo}{1.03}
\defval{sc.lo.live.fullms}{584}
\defval{sc.lo.live.fullrr}{43}
\defval{sc.lo.live.n}{300}
\defval{sc.lo.ratio.acc}{1.10}
\defval{sc.lo.ratio.fix0.ms}{60}
\defval{sc.lo.ratio.fix0.rr}{13.3}
\defval{sc.lo.ratio.fix1.ms}{152}
\defval{sc.lo.ratio.fix1.rr}{19.0}
\defval{sc.lo.ratio.fix2.ms}{378}
\defval{sc.lo.ratio.fix2.rr}{25.4}
\defval{sc.lo.ratio.fix3.ms}{933}
\defval{sc.lo.ratio.fix3.rr}{32.0}
\defval{sc.lo.ratio.fix4.ms}{2,470}
\defval{sc.lo.ratio.fix4.rr}{36.6}
\defval{sc.lo.ratio.group.frontier}{\ensuremath{-}0.1}
\defval{sc.lo.ratio.group.full}{36.6}
\defval{sc.lo.ratio.group.fullms}{2,470}
\defval{sc.lo.ratio.group.ladder}{250-500-4000}
\defval{sc.lo.ratio.group.loss}{0.06}
\defval{sc.lo.ratio.group.ms}{2,641}
\defval{sc.lo.ratio.group.ni}{yes}
\defval{sc.lo.ratio.group.nlost}{1}
\defval{sc.lo.ratio.group.ops}{1.00}
\defval{sc.lo.ratio.group.opshi}{1.01}
\defval{sc.lo.ratio.group.opslo}{1.00}
\defval{sc.lo.ratio.group.p}{1.00}
\defval{sc.lo.ratio.group.risk}{0.06}
\defval{sc.lo.ratio.group.rr}{36.6}
\defval{sc.lo.ratio.group.speed}{0.94}
\defval{sc.lo.ratio.group.speedhi}{0.94}
\defval{sc.lo.ratio.group.speedlo}{0.93}
\defval{sc.lo.ratio.group.ub}{0.17}
\defval{sc.lo.ratio.groupfrac}{86}
\defval{sc.lo.ratio.live.lost}{0}
\defval{sc.lo.ratio.live.ms}{646}
\defval{sc.lo.ratio.live.rr}{43}
\defval{sc.lo.ratio.live.speed}{0.90}
\defval{sc.lo.ratio.live.speedhi}{0.93}
\defval{sc.lo.ratio.live.speedlo}{0.88}
\defval{sc.lo.ratio.marg.frontier}{+0.0}
\defval{sc.lo.ratio.marg.full}{36.6}
\defval{sc.lo.ratio.marg.fullms}{2,470}
\defval{sc.lo.ratio.marg.ladder}{x4}
\defval{sc.lo.ratio.marg.loss}{0.00}
\defval{sc.lo.ratio.marg.ms}{2,804}
\defval{sc.lo.ratio.marg.ni}{yes}
\defval{sc.lo.ratio.marg.nlost}{0}
\defval{sc.lo.ratio.marg.ops}{0.97}
\defval{sc.lo.ratio.marg.opshi}{0.98}
\defval{sc.lo.ratio.marg.opslo}{0.96}
\defval{sc.lo.ratio.marg.p}{1.00}
\defval{sc.lo.ratio.marg.risk}{0.00}
\defval{sc.lo.ratio.marg.rr}{36.6}
\defval{sc.lo.ratio.marg.speed}{0.88}
\defval{sc.lo.ratio.marg.speedhi}{0.89}
\defval{sc.lo.ratio.marg.speedlo}{0.87}
\defval{sc.lo.ratio.marg.ub}{0.00}
\defval{sc.lo.ratio.margfrac}{80}
\defval{sc.lo.ratio.orc}{4.43}
\defval{sc.lo.unsolv.pairs}{62}
\defval{sc.lo.unsolv.time}{65}
\defval{sc.m.compat.acc}{2.64}
\defval{sc.m.compat.fix0.ms}{81}
\defval{sc.m.compat.fix0.rr}{65.1}
\defval{sc.m.compat.fix1.ms}{155}
\defval{sc.m.compat.fix1.rr}{69.3}
\defval{sc.m.compat.fix2.ms}{350}
\defval{sc.m.compat.fix2.rr}{74.2}
\defval{sc.m.compat.fix3.ms}{961}
\defval{sc.m.compat.fix3.rr}{78.0}
\defval{sc.m.compat.fix4.ms}{2,825}
\defval{sc.m.compat.fix4.rr}{81.5}
\defval{sc.m.compat.group.frontier}{+1.9}
\defval{sc.m.compat.group.full}{81.5}
\defval{sc.m.compat.group.fullms}{2,825}
\defval{sc.m.compat.group.ladder}{500-4000}
\defval{sc.m.compat.group.loss}{0.00}
\defval{sc.m.compat.group.ms}{1,820}
\defval{sc.m.compat.group.ni}{yes}
\defval{sc.m.compat.group.nlost}{2}
\defval{sc.m.compat.group.ops}{1.61}
\defval{sc.m.compat.group.opshi}{1.68}
\defval{sc.m.compat.group.opslo}{1.55}
\defval{sc.m.compat.group.p}{1.00}
\defval{sc.m.compat.group.risk}{0.12}
\defval{sc.m.compat.group.rr}{81.5}
\defval{sc.m.compat.group.speed}{1.55}
\defval{sc.m.compat.group.speedhi}{1.61}
\defval{sc.m.compat.group.speedlo}{1.50}
\defval{sc.m.compat.group.ub}{0.18}
\defval{sc.m.compat.groupfrac}{59}
\defval{sc.m.compat.live.lost}{0}
\defval{sc.m.compat.live.ms}{405}
\defval{sc.m.compat.live.rr}{83}
\defval{sc.m.compat.live.speed}{1.58}
\defval{sc.m.compat.live.speedhi}{1.74}
\defval{sc.m.compat.live.speedlo}{1.45}
\defval{sc.m.compat.marg.frontier}{+2.2}
\defval{sc.m.compat.marg.full}{81.5}
\defval{sc.m.compat.marg.fullms}{2,825}
\defval{sc.m.compat.marg.ladder}{500-4000}
\defval{sc.m.compat.marg.loss}{0.49}
\defval{sc.m.compat.marg.ms}{1,385}
\defval{sc.m.compat.marg.ni}{yes}
\defval{sc.m.compat.marg.nlost}{11}
\defval{sc.m.compat.marg.ops}{2.15}
\defval{sc.m.compat.marg.opshi}{2.27}
\defval{sc.m.compat.marg.opslo}{2.04}
\defval{sc.m.compat.marg.p}{0.06}
\defval{sc.m.compat.marg.risk}{0.68}
\defval{sc.m.compat.marg.rr}{81.0}
\defval{sc.m.compat.marg.speed}{2.04}
\defval{sc.m.compat.marg.speedhi}{2.15}
\defval{sc.m.compat.marg.speedlo}{1.94}
\defval{sc.m.compat.marg.ub}{0.86}
\defval{sc.m.compat.margfrac}{77}
\defval{sc.m.compat.orc}{4.99}
\defval{sc.m.live.compatvsratio}{1.69}
\defval{sc.m.live.compatvsratiohi}{1.86}
\defval{sc.m.live.compatvsratiolo}{1.55}
\defval{sc.m.live.fullms}{639}
\defval{sc.m.live.fullrr}{83}
\defval{sc.m.live.n}{300}
\defval{sc.m.ratio.acc}{2.21}
\defval{sc.m.ratio.fix0.ms}{55}
\defval{sc.m.ratio.fix0.rr}{50.8}
\defval{sc.m.ratio.fix1.ms}{143}
\defval{sc.m.ratio.fix1.rr}{61.3}
\defval{sc.m.ratio.fix2.ms}{375}
\defval{sc.m.ratio.fix2.rr}{70.2}
\defval{sc.m.ratio.fix3.ms}{965}
\defval{sc.m.ratio.fix3.rr}{77.1}
\defval{sc.m.ratio.fix4.ms}{2,762}
\defval{sc.m.ratio.fix4.rr}{81.5}
\defval{sc.m.ratio.group.frontier}{\ensuremath{-}0.1}
\defval{sc.m.ratio.group.full}{81.5}
\defval{sc.m.ratio.group.fullms}{2,762}
\defval{sc.m.ratio.group.ladder}{250-500-4000}
\defval{sc.m.ratio.group.loss}{0.06}
\defval{sc.m.ratio.group.ms}{2,783}
\defval{sc.m.ratio.group.ni}{yes}
\defval{sc.m.ratio.group.nlost}{1}
\defval{sc.m.ratio.group.ops}{1.05}
\defval{sc.m.ratio.group.opshi}{1.07}
\defval{sc.m.ratio.group.opslo}{1.04}
\defval{sc.m.ratio.group.p}{1.00}
\defval{sc.m.ratio.group.risk}{0.06}
\defval{sc.m.ratio.group.rr}{81.5}
\defval{sc.m.ratio.group.speed}{0.99}
\defval{sc.m.ratio.group.speedhi}{1.00}
\defval{sc.m.ratio.group.speedlo}{0.98}
\defval{sc.m.ratio.group.ub}{0.18}
\defval{sc.m.ratio.groupfrac}{45}
\defval{sc.m.ratio.live.lost}{0}
\defval{sc.m.ratio.live.ms}{684}
\defval{sc.m.ratio.live.rr}{83}
\defval{sc.m.ratio.live.speed}{0.93}
\defval{sc.m.ratio.live.speedhi}{0.96}
\defval{sc.m.ratio.live.speedlo}{0.91}
\defval{sc.m.ratio.marg.frontier}{+1.8}
\defval{sc.m.ratio.marg.full}{81.5}
\defval{sc.m.ratio.marg.fullms}{2,762}
\defval{sc.m.ratio.marg.ladder}{x4}
\defval{sc.m.ratio.marg.loss}{0.49}
\defval{sc.m.ratio.marg.ms}{1,818}
\defval{sc.m.ratio.marg.ni}{yes}
\defval{sc.m.ratio.marg.nlost}{8}
\defval{sc.m.ratio.marg.ops}{1.65}
\defval{sc.m.ratio.marg.opshi}{1.73}
\defval{sc.m.ratio.marg.opslo}{1.58}
\defval{sc.m.ratio.marg.p}{0.008}
\defval{sc.m.ratio.marg.risk}{0.49}
\defval{sc.m.ratio.marg.rr}{81.0}
\defval{sc.m.ratio.marg.speed}{1.52}
\defval{sc.m.ratio.marg.speedhi}{1.58}
\defval{sc.m.ratio.marg.speedlo}{1.46}
\defval{sc.m.ratio.marg.ub}{0.80}
\defval{sc.m.ratio.margfrac}{69}
\defval{sc.m.ratio.orc}{3.90}
\defval{sc.m.unsolv.pairs}{18}
\defval{sc.m.unsolv.time}{19}
\defval{sc.th.compat.acc}{3.59}
\defval{sc.th.compat.fix0.ms}{72}
\defval{sc.th.compat.fix0.rr}{76.5}
\defval{sc.th.compat.fix1.ms}{140}
\defval{sc.th.compat.fix1.rr}{80.9}
\defval{sc.th.compat.fix2.ms}{331}
\defval{sc.th.compat.fix2.rr}{85.4}
\defval{sc.th.compat.fix3.ms}{930}
\defval{sc.th.compat.fix3.rr}{90.7}
\defval{sc.th.compat.fix4.ms}{2,491}
\defval{sc.th.compat.fix4.rr}{93.1}
\defval{sc.th.compat.group.frontier}{+1.7}
\defval{sc.th.compat.group.full}{93.1}
\defval{sc.th.compat.group.fullms}{2,491}
\defval{sc.th.compat.group.ladder}{500-4000}
\defval{sc.th.compat.group.loss}{0.00}
\defval{sc.th.compat.group.ms}{1,347}
\defval{sc.th.compat.group.ni}{yes}
\defval{sc.th.compat.group.nlost}{0}
\defval{sc.th.compat.group.ops}{1.95}
\defval{sc.th.compat.group.opshi}{2.05}
\defval{sc.th.compat.group.opslo}{1.86}
\defval{sc.th.compat.group.p}{1.00}
\defval{sc.th.compat.group.risk}{0.00}
\defval{sc.th.compat.group.rr}{93.1}
\defval{sc.th.compat.group.speed}{1.85}
\defval{sc.th.compat.group.speedhi}{1.93}
\defval{sc.th.compat.group.speedlo}{1.78}
\defval{sc.th.compat.group.ub}{0.00}
\defval{sc.th.compat.groupfrac}{52}
\defval{sc.th.compat.live.lost}{0}
\defval{sc.th.compat.live.ms}{347}
\defval{sc.th.compat.live.rr}{91}
\defval{sc.th.compat.live.speed}{1.78}
\defval{sc.th.compat.live.speedhi}{1.97}
\defval{sc.th.compat.live.speedlo}{1.61}
\defval{sc.th.compat.marg.frontier}{+1.8}
\defval{sc.th.compat.marg.full}{93.1}
\defval{sc.th.compat.marg.fullms}{2,491}
\defval{sc.th.compat.marg.ladder}{250-500-4000}
\defval{sc.th.compat.marg.loss}{0.25}
\defval{sc.th.compat.marg.ms}{1,098}
\defval{sc.th.compat.marg.ni}{yes}
\defval{sc.th.compat.marg.nlost}{6}
\defval{sc.th.compat.marg.ops}{2.40}
\defval{sc.th.compat.marg.opshi}{2.55}
\defval{sc.th.compat.marg.opslo}{2.26}
\defval{sc.th.compat.marg.p}{0.12}
\defval{sc.th.compat.marg.risk}{0.30}
\defval{sc.th.compat.marg.rr}{92.8}
\defval{sc.th.compat.marg.speed}{2.27}
\defval{sc.th.compat.marg.speedhi}{2.40}
\defval{sc.th.compat.marg.speedlo}{2.15}
\defval{sc.th.compat.marg.ub}{0.46}
\defval{sc.th.compat.margfrac}{63}
\defval{sc.th.compat.orc}{4.89}
\defval{sc.th.live.compatvsratio}{1.11}
\defval{sc.th.live.compatvsratiohi}{1.16}
\defval{sc.th.live.compatvsratiolo}{1.06}
\defval{sc.th.live.fullms}{616}
\defval{sc.th.live.fullrr}{91}
\defval{sc.th.live.n}{300}
\defval{sc.th.ratio.acc}{2.66}
\defval{sc.th.ratio.fix0.ms}{54}
\defval{sc.th.ratio.fix0.rr}{58.7}
\defval{sc.th.ratio.fix1.ms}{144}
\defval{sc.th.ratio.fix1.rr}{72.1}
\defval{sc.th.ratio.fix2.ms}{373}
\defval{sc.th.ratio.fix2.rr}{83.0}
\defval{sc.th.ratio.fix3.ms}{948}
\defval{sc.th.ratio.fix3.rr}{90.3}
\defval{sc.th.ratio.fix4.ms}{2,449}
\defval{sc.th.ratio.fix4.rr}{93.1}
\defval{sc.th.ratio.group.frontier}{+2.0}
\defval{sc.th.ratio.group.full}{93.1}
\defval{sc.th.ratio.group.fullms}{2,449}
\defval{sc.th.ratio.group.ladder}{500-4000}
\defval{sc.th.ratio.group.loss}{0.00}
\defval{sc.th.ratio.group.ms}{1,380}
\defval{sc.th.ratio.group.ni}{yes}
\defval{sc.th.ratio.group.nlost}{0}
\defval{sc.th.ratio.group.ops}{1.91}
\defval{sc.th.ratio.group.opshi}{2.01}
\defval{sc.th.ratio.group.opslo}{1.82}
\defval{sc.th.ratio.group.p}{1.00}
\defval{sc.th.ratio.group.risk}{0.00}
\defval{sc.th.ratio.group.rr}{93.1}
\defval{sc.th.ratio.group.speed}{1.77}
\defval{sc.th.ratio.group.speedhi}{1.85}
\defval{sc.th.ratio.group.speedlo}{1.71}
\defval{sc.th.ratio.group.ub}{0.00}
\defval{sc.th.ratio.groupfrac}{66}
\defval{sc.th.ratio.live.lost}{0}
\defval{sc.th.ratio.live.ms}{384}
\defval{sc.th.ratio.live.rr}{91}
\defval{sc.th.ratio.live.speed}{1.60}
\defval{sc.th.ratio.live.speedhi}{1.77}
\defval{sc.th.ratio.live.speedlo}{1.47}
\defval{sc.th.ratio.marg.frontier}{+2.1}
\defval{sc.th.ratio.marg.full}{93.1}
\defval{sc.th.ratio.marg.fullms}{2,449}
\defval{sc.th.ratio.marg.ladder}{500-4000}
\defval{sc.th.ratio.marg.loss}{0.35}
\defval{sc.th.ratio.marg.ms}{1,126}
\defval{sc.th.ratio.marg.ni}{yes}
\defval{sc.th.ratio.marg.nlost}{7}
\defval{sc.th.ratio.marg.ops}{2.38}
\defval{sc.th.ratio.marg.opshi}{2.53}
\defval{sc.th.ratio.marg.opslo}{2.24}
\defval{sc.th.ratio.marg.p}{0.02}
\defval{sc.th.ratio.marg.risk}{0.35}
\defval{sc.th.ratio.marg.rr}{92.7}
\defval{sc.th.ratio.marg.speed}{2.18}
\defval{sc.th.ratio.marg.speedhi}{2.29}
\defval{sc.th.ratio.marg.speedlo}{2.07}
\defval{sc.th.ratio.marg.ub}{0.61}
\defval{sc.th.ratio.margfrac}{82}
\defval{sc.th.ratio.orc}{3.38}
\defval{sc.th.unsolv.pairs}{7}
\defval{sc.th.unsolv.time}{8}
\defval{sc.tl.compat.acc}{1.31}
\defval{sc.tl.compat.fix0.ms}{79}
\defval{sc.tl.compat.fix0.rr}{25.2}
\defval{sc.tl.compat.fix1.ms}{162}
\defval{sc.tl.compat.fix1.rr}{30.6}
\defval{sc.tl.compat.fix2.ms}{371}
\defval{sc.tl.compat.fix2.rr}{35.9}
\defval{sc.tl.compat.fix3.ms}{969}
\defval{sc.tl.compat.fix3.rr}{44.0}
\defval{sc.tl.compat.fix4.ms}{2,802}
\defval{sc.tl.compat.fix4.rr}{52.9}
\defval{sc.tl.compat.group.frontier}{+0.0}
\defval{sc.tl.compat.group.full}{52.9}
\defval{sc.tl.compat.group.fullms}{2,802}
\defval{sc.tl.compat.group.ladder}{500-4000}
\defval{sc.tl.compat.group.loss}{0.00}
\defval{sc.tl.compat.group.ms}{2,797}
\defval{sc.tl.compat.group.ni}{yes}
\defval{sc.tl.compat.group.nlost}{0}
\defval{sc.tl.compat.group.ops}{1.04}
\defval{sc.tl.compat.group.opshi}{1.06}
\defval{sc.tl.compat.group.opslo}{1.02}
\defval{sc.tl.compat.group.p}{1.00}
\defval{sc.tl.compat.group.risk}{0.00}
\defval{sc.tl.compat.group.rr}{52.9}
\defval{sc.tl.compat.group.speed}{1.00}
\defval{sc.tl.compat.group.speedhi}{1.02}
\defval{sc.tl.compat.group.speedlo}{0.98}
\defval{sc.tl.compat.group.ub}{0.00}
\defval{sc.tl.compat.groupfrac}{77}
\defval{sc.tl.compat.live.lost}{0}
\defval{sc.tl.compat.live.ms}{686}
\defval{sc.tl.compat.live.rr}{57}
\defval{sc.tl.compat.live.speed}{0.98}
\defval{sc.tl.compat.live.speedhi}{1.01}
\defval{sc.tl.compat.live.speedlo}{0.96}
\defval{sc.tl.compat.marg.frontier}{+0.6}
\defval{sc.tl.compat.marg.full}{52.9}
\defval{sc.tl.compat.marg.fullms}{2,802}
\defval{sc.tl.compat.marg.ladder}{250-500-4000}
\defval{sc.tl.compat.marg.loss}{0.00}
\defval{sc.tl.compat.marg.ms}{2,680}
\defval{sc.tl.compat.marg.ni}{yes}
\defval{sc.tl.compat.marg.nlost}{1}
\defval{sc.tl.compat.marg.ops}{1.10}
\defval{sc.tl.compat.marg.opshi}{1.13}
\defval{sc.tl.compat.marg.opslo}{1.07}
\defval{sc.tl.compat.marg.p}{1.00}
\defval{sc.tl.compat.marg.risk}{0.15}
\defval{sc.tl.compat.marg.rr}{52.9}
\defval{sc.tl.compat.marg.speed}{1.05}
\defval{sc.tl.compat.marg.speedhi}{1.08}
\defval{sc.tl.compat.marg.speedlo}{1.02}
\defval{sc.tl.compat.marg.ub}{0.31}
\defval{sc.tl.compat.margfrac}{80}
\defval{sc.tl.compat.orc}{3.44}
\defval{sc.tl.live.compatvsratio}{1.03}
\defval{sc.tl.live.compatvsratiohi}{1.04}
\defval{sc.tl.live.compatvsratiolo}{1.01}
\defval{sc.tl.live.fullms}{674}
\defval{sc.tl.live.fullrr}{57}
\defval{sc.tl.live.n}{300}
\defval{sc.tl.ratio.acc}{1.19}
\defval{sc.tl.ratio.fix0.ms}{60}
\defval{sc.tl.ratio.fix0.rr}{14.4}
\defval{sc.tl.ratio.fix1.ms}{157}
\defval{sc.tl.ratio.fix1.rr}{22.9}
\defval{sc.tl.ratio.fix2.ms}{399}
\defval{sc.tl.ratio.fix2.rr}{34.5}
\defval{sc.tl.ratio.fix3.ms}{994}
\defval{sc.tl.ratio.fix3.rr}{46.4}
\defval{sc.tl.ratio.fix4.ms}{2,755}
\defval{sc.tl.ratio.fix4.rr}{52.9}
\defval{sc.tl.ratio.group.frontier}{+0.0}
\defval{sc.tl.ratio.group.full}{52.9}
\defval{sc.tl.ratio.group.fullms}{2,755}
\defval{sc.tl.ratio.group.ladder}{500-4000}
\defval{sc.tl.ratio.group.loss}{0.00}
\defval{sc.tl.ratio.group.ms}{2,750}
\defval{sc.tl.ratio.group.ni}{yes}
\defval{sc.tl.ratio.group.nlost}{0}
\defval{sc.tl.ratio.group.ops}{1.05}
\defval{sc.tl.ratio.group.opshi}{1.07}
\defval{sc.tl.ratio.group.opslo}{1.03}
\defval{sc.tl.ratio.group.p}{1.00}
\defval{sc.tl.ratio.group.risk}{0.00}
\defval{sc.tl.ratio.group.rr}{52.9}
\defval{sc.tl.ratio.group.speed}{1.00}
\defval{sc.tl.ratio.group.speedhi}{1.02}
\defval{sc.tl.ratio.group.speedlo}{0.99}
\defval{sc.tl.ratio.group.ub}{0.00}
\defval{sc.tl.ratio.groupfrac}{84}
\defval{sc.tl.ratio.live.lost}{0}
\defval{sc.tl.ratio.live.ms}{704}
\defval{sc.tl.ratio.live.rr}{57}
\defval{sc.tl.ratio.live.speed}{0.96}
\defval{sc.tl.ratio.live.speedhi}{0.98}
\defval{sc.tl.ratio.live.speedlo}{0.93}
\defval{sc.tl.ratio.marg.frontier}{+0.6}
\defval{sc.tl.ratio.marg.full}{52.9}
\defval{sc.tl.ratio.marg.fullms}{2,755}
\defval{sc.tl.ratio.marg.ladder}{500-4000}
\defval{sc.tl.ratio.marg.loss}{\ensuremath{-}0.15}
\defval{sc.tl.ratio.marg.ms}{2,637}
\defval{sc.tl.ratio.marg.ni}{yes}
\defval{sc.tl.ratio.marg.nlost}{0}
\defval{sc.tl.ratio.marg.ops}{1.10}
\defval{sc.tl.ratio.marg.opshi}{1.13}
\defval{sc.tl.ratio.marg.opslo}{1.07}
\defval{sc.tl.ratio.marg.p}{1.00}
\defval{sc.tl.ratio.marg.risk}{0.00}
\defval{sc.tl.ratio.marg.rr}{53.0}
\defval{sc.tl.ratio.marg.speed}{1.04}
\defval{sc.tl.ratio.marg.speedhi}{1.07}
\defval{sc.tl.ratio.marg.speedlo}{1.02}
\defval{sc.tl.ratio.marg.ub}{0.00}
\defval{sc.tl.ratio.margfrac}{88}
\defval{sc.tl.ratio.orc}{2.79}
\defval{sc.tl.unsolv.pairs}{47}
\defval{sc.tl.unsolv.time}{48}
\defval{sens.g12.risk.max}{0.90}
\defval{sens.sc.3dmatch.0.005.3.risk}{0.06}
\defval{sens.sc.3dmatch.0.005.3.speed}{0.97}
\defval{sens.sc.3dmatch.0.01.1.risk}{0.62}
\defval{sens.sc.3dmatch.0.01.1.speed}{2.04}
\defval{sens.sc.3dmatch.0.01.2.risk}{0.25}
\defval{sens.sc.3dmatch.0.01.2.speed}{1.58}
\defval{sens.sc.3dmatch.0.01.3.risk}{0.12}
\defval{sens.sc.3dmatch.0.01.3.speed}{1.55}
\defval{sens.sc.3dmatch.0.01.4.risk}{0.12}
\defval{sens.sc.3dmatch.0.01.4.speed}{1.29}
\defval{sens.sc.3dmatch.0.01.5.risk}{0.06}
\defval{sens.sc.3dmatch.0.01.5.speed}{1.19}
\defval{sens.sc.3dmatch.0.02.3.risk}{0.37}
\defval{sens.sc.3dmatch.0.02.3.speed}{1.86}
\defval{sens.sc.3dmatch.0.05.3.risk}{1.23}
\defval{sens.sc.3dmatch.0.05.3.speed}{2.25}
\defval{sens.sc.kitti.0.005.3.risk}{0.00}
\defval{sens.sc.kitti.0.005.3.speed}{1.00}
\defval{sens.sc.kitti.0.01.1.risk}{0.90}
\defval{sens.sc.kitti.0.01.1.speed}{1.41}
\defval{sens.sc.kitti.0.01.2.risk}{0.90}
\defval{sens.sc.kitti.0.01.2.speed}{1.41}
\defval{sens.sc.kitti.0.01.3.risk}{0.18}
\defval{sens.sc.kitti.0.01.3.speed}{1.15}
\defval{sens.sc.kitti.0.01.4.risk}{0.00}
\defval{sens.sc.kitti.0.01.4.speed}{1.00}
\defval{sens.sc.kitti.0.01.5.risk}{0.00}
\defval{sens.sc.kitti.0.01.5.speed}{1.00}
\defval{sens.sc.kitti.0.02.3.risk}{0.36}
\defval{sens.sc.kitti.0.02.3.speed}{1.37}
\defval{sens.sc.kitti.0.05.3.risk}{1.08}
\defval{sens.sc.kitti.0.05.3.speed}{1.48}
\defval{sens.tr.3dmatch.0.005.3.risk}{0.06}
\defval{sens.tr.3dmatch.0.005.3.speed}{0.98}
\defval{sens.tr.3dmatch.0.01.1.risk}{0.43}
\defval{sens.tr.3dmatch.0.01.1.speed}{1.80}
\defval{sens.tr.3dmatch.0.01.2.risk}{0.55}
\defval{sens.tr.3dmatch.0.01.2.speed}{1.88}
\defval{sens.tr.3dmatch.0.01.3.risk}{0.18}
\defval{sens.tr.3dmatch.0.01.3.speed}{1.45}
\defval{sens.tr.3dmatch.0.01.4.risk}{0.25}
\defval{sens.tr.3dmatch.0.01.4.speed}{1.28}
\defval{sens.tr.3dmatch.0.01.5.risk}{0.06}
\defval{sens.tr.3dmatch.0.01.5.speed}{1.19}
\defval{sens.tr.3dmatch.0.02.3.risk}{0.49}
\defval{sens.tr.3dmatch.0.02.3.speed}{1.92}
\defval{sens.tr.3dmatch.0.05.3.risk}{1.17}
\defval{sens.tr.3dmatch.0.05.3.speed}{2.19}
\defval{sens.tr.kitti.0.005.3.risk}{0.00}
\defval{sens.tr.kitti.0.005.3.speed}{1.00}
\defval{sens.tr.kitti.0.01.1.risk}{0.72}
\defval{sens.tr.kitti.0.01.1.speed}{1.34}
\defval{sens.tr.kitti.0.01.2.risk}{0.90}
\defval{sens.tr.kitti.0.01.2.speed}{1.35}
\defval{sens.tr.kitti.0.01.3.risk}{0.36}
\defval{sens.tr.kitti.0.01.3.speed}{1.14}
\defval{sens.tr.kitti.0.01.4.risk}{0.00}
\defval{sens.tr.kitti.0.01.4.speed}{1.00}
\defval{sens.tr.kitti.0.01.5.risk}{0.00}
\defval{sens.tr.kitti.0.01.5.speed}{1.00}
\defval{sens.tr.kitti.0.02.3.risk}{1.08}
\defval{sens.tr.kitti.0.02.3.speed}{1.41}
\defval{sens.tr.kitti.0.05.3.risk}{2.88}
\defval{sens.tr.kitti.0.05.3.speed}{1.52}
\defval{sens.violations}{0}
\defval{th.marg.risk.max}{0.35}
\defval{th.marg.risk.min}{0.30}
\defval{th.n.test}{1,976}
\defval{th.unsolv.time.range}{8}
\defval{tl.marg.risk.max}{0.77}
\defval{tl.marg.risk.min}{0.00}
\defval{tl.n.test}{647}
\defval{tl.unsolv.time.range}{48--49}
\defval{tr.bh.compat.acc}{2.81}
\defval{tr.bh.compat.fix0.ms}{185}
\defval{tr.bh.compat.fix0.rr}{68.5}
\defval{tr.bh.compat.fix1.ms}{319}
\defval{tr.bh.compat.fix1.rr}{73.7}
\defval{tr.bh.compat.fix2.ms}{654}
\defval{tr.bh.compat.fix2.rr}{78.2}
\defval{tr.bh.compat.fix3.ms}{1,595}
\defval{tr.bh.compat.fix3.rr}{82.0}
\defval{tr.bh.compat.fix4.ms}{4,468}
\defval{tr.bh.compat.fix4.rr}{85.7}
\defval{tr.bh.compat.group.frontier}{+2.1}
\defval{tr.bh.compat.group.full}{85.7}
\defval{tr.bh.compat.group.fullms}{4,468}
\defval{tr.bh.compat.group.ladder}{500-4000}
\defval{tr.bh.compat.group.loss}{0.00}
\defval{tr.bh.compat.group.ms}{2,841}
\defval{tr.bh.compat.group.ni}{yes}
\defval{tr.bh.compat.group.nlost}{1}
\defval{tr.bh.compat.group.ops}{1.72}
\defval{tr.bh.compat.group.opshi}{1.79}
\defval{tr.bh.compat.group.opslo}{1.66}
\defval{tr.bh.compat.group.p}{1.00}
\defval{tr.bh.compat.group.risk}{0.05}
\defval{tr.bh.compat.group.rr}{85.7}
\defval{tr.bh.compat.group.speed}{1.57}
\defval{tr.bh.compat.group.speedhi}{1.63}
\defval{tr.bh.compat.group.speedlo}{1.52}
\defval{tr.bh.compat.group.ub}{0.10}
\defval{tr.bh.compat.groupfrac}{56}
\defval{tr.bh.compat.live.lost}{0}
\defval{tr.bh.compat.live.ms}{662}
\defval{tr.bh.compat.live.rr}{88}
\defval{tr.bh.compat.live.speed}{1.49}
\defval{tr.bh.compat.live.speedhi}{1.62}
\defval{tr.bh.compat.live.speedlo}{1.37}
\defval{tr.bh.compat.marg.frontier}{+2.6}
\defval{tr.bh.compat.marg.full}{85.7}
\defval{tr.bh.compat.marg.fullms}{4,468}
\defval{tr.bh.compat.marg.ladder}{250-500-4000}
\defval{tr.bh.compat.marg.loss}{0.33}
\defval{tr.bh.compat.marg.ms}{2,205}
\defval{tr.bh.compat.marg.ni}{yes}
\defval{tr.bh.compat.marg.nlost}{8}
\defval{tr.bh.compat.marg.ops}{2.27}
\defval{tr.bh.compat.marg.opshi}{2.39}
\defval{tr.bh.compat.marg.opslo}{2.16}
\defval{tr.bh.compat.marg.p}{0.04}
\defval{tr.bh.compat.marg.risk}{0.38}
\defval{tr.bh.compat.marg.rr}{85.3}
\defval{tr.bh.compat.marg.speed}{2.03}
\defval{tr.bh.compat.marg.speedhi}{2.12}
\defval{tr.bh.compat.marg.speedlo}{1.94}
\defval{tr.bh.compat.marg.ub}{0.57}
\defval{tr.bh.compat.margfrac}{72}
\defval{tr.bh.compat.orc}{4.96}
\defval{tr.bh.live.compatvsratio}{0.91}
\defval{tr.bh.live.compatvsratiohi}{0.99}
\defval{tr.bh.live.compatvsratiolo}{0.84}
\defval{tr.bh.live.fullms}{986}
\defval{tr.bh.live.fullrr}{88}
\defval{tr.bh.live.n}{300}
\defval{tr.bh.ratio.acc}{2.71}
\defval{tr.bh.ratio.fix0.ms}{27}
\defval{tr.bh.ratio.fix0.rr}{54.0}
\defval{tr.bh.ratio.fix1.ms}{144}
\defval{tr.bh.ratio.fix1.rr}{66.4}
\defval{tr.bh.ratio.fix2.ms}{540}
\defval{tr.bh.ratio.fix2.rr}{75.0}
\defval{tr.bh.ratio.fix3.ms}{1,534}
\defval{tr.bh.ratio.fix3.rr}{81.8}
\defval{tr.bh.ratio.fix4.ms}{4,431}
\defval{tr.bh.ratio.fix4.rr}{85.7}
\defval{tr.bh.ratio.group.frontier}{+2.2}
\defval{tr.bh.ratio.group.full}{85.7}
\defval{tr.bh.ratio.group.fullms}{4,431}
\defval{tr.bh.ratio.group.ladder}{250-500-4000}
\defval{tr.bh.ratio.group.loss}{0.10}
\defval{tr.bh.ratio.group.ms}{2,727}
\defval{tr.bh.ratio.group.ni}{yes}
\defval{tr.bh.ratio.group.nlost}{4}
\defval{tr.bh.ratio.group.ops}{1.64}
\defval{tr.bh.ratio.group.opshi}{1.70}
\defval{tr.bh.ratio.group.opslo}{1.59}
\defval{tr.bh.ratio.group.p}{0.69}
\defval{tr.bh.ratio.group.risk}{0.19}
\defval{tr.bh.ratio.group.rr}{85.6}
\defval{tr.bh.ratio.group.speed}{1.62}
\defval{tr.bh.ratio.group.speedhi}{1.69}
\defval{tr.bh.ratio.group.speedlo}{1.57}
\defval{tr.bh.ratio.group.ub}{0.29}
\defval{tr.bh.ratio.groupfrac}{60}
\defval{tr.bh.ratio.live.lost}{0}
\defval{tr.bh.ratio.live.ms}{603}
\defval{tr.bh.ratio.live.rr}{88}
\defval{tr.bh.ratio.live.speed}{1.64}
\defval{tr.bh.ratio.live.speedhi}{1.80}
\defval{tr.bh.ratio.live.speedlo}{1.50}
\defval{tr.bh.ratio.marg.frontier}{+2.2}
\defval{tr.bh.ratio.marg.full}{85.7}
\defval{tr.bh.ratio.marg.fullms}{4,431}
\defval{tr.bh.ratio.marg.ladder}{x4}
\defval{tr.bh.ratio.marg.loss}{0.33}
\defval{tr.bh.ratio.marg.ms}{2,504}
\defval{tr.bh.ratio.marg.ni}{yes}
\defval{tr.bh.ratio.marg.nlost}{8}
\defval{tr.bh.ratio.marg.ops}{1.93}
\defval{tr.bh.ratio.marg.opshi}{2.02}
\defval{tr.bh.ratio.marg.opslo}{1.85}
\defval{tr.bh.ratio.marg.p}{0.04}
\defval{tr.bh.ratio.marg.risk}{0.38}
\defval{tr.bh.ratio.marg.rr}{85.3}
\defval{tr.bh.ratio.marg.speed}{1.77}
\defval{tr.bh.ratio.marg.speedhi}{1.84}
\defval{tr.bh.ratio.marg.speedlo}{1.70}
\defval{tr.bh.ratio.marg.ub}{0.57}
\defval{tr.bh.ratio.margfrac}{65}
\defval{tr.bh.ratio.orc}{4.69}
\defval{tr.bh.unsolv.pairs}{14}
\defval{tr.bh.unsolv.time}{15}
\defval{tr.bl.compat.acc}{1.22}
\defval{tr.bl.compat.fix0.ms}{146}
\defval{tr.bl.compat.fix0.rr}{23.6}
\defval{tr.bl.compat.fix1.ms}{305}
\defval{tr.bl.compat.fix1.rr}{27.6}
\defval{tr.bl.compat.fix2.ms}{650}
\defval{tr.bl.compat.fix2.rr}{32.4}
\defval{tr.bl.compat.fix3.ms}{1,591}
\defval{tr.bl.compat.fix3.rr}{35.8}
\defval{tr.bl.compat.fix4.ms}{4,089}
\defval{tr.bl.compat.fix4.rr}{40.2}
\defval{tr.bl.compat.group.frontier}{+0.0}
\defval{tr.bl.compat.group.full}{40.2}
\defval{tr.bl.compat.group.fullms}{4,089}
\defval{tr.bl.compat.group.ladder}{500-4000}
\defval{tr.bl.compat.group.loss}{0.00}
\defval{tr.bl.compat.group.ms}{4,154}
\defval{tr.bl.compat.group.ni}{yes}
\defval{tr.bl.compat.group.nlost}{0}
\defval{tr.bl.compat.group.ops}{1.05}
\defval{tr.bl.compat.group.opshi}{1.07}
\defval{tr.bl.compat.group.opslo}{1.04}
\defval{tr.bl.compat.group.p}{1.00}
\defval{tr.bl.compat.group.risk}{0.00}
\defval{tr.bl.compat.group.rr}{40.2}
\defval{tr.bl.compat.group.speed}{0.98}
\defval{tr.bl.compat.group.speedhi}{1.00}
\defval{tr.bl.compat.group.speedlo}{0.97}
\defval{tr.bl.compat.group.ub}{0.00}
\defval{tr.bl.compat.groupfrac}{80}
\defval{tr.bl.compat.live.lost}{0}
\defval{tr.bl.compat.live.ms}{940}
\defval{tr.bl.compat.live.rr}{41}
\defval{tr.bl.compat.live.speed}{0.95}
\defval{tr.bl.compat.live.speedhi}{0.98}
\defval{tr.bl.compat.live.speedlo}{0.93}
\defval{tr.bl.compat.marg.frontier}{+0.0}
\defval{tr.bl.compat.marg.full}{40.2}
\defval{tr.bl.compat.marg.fullms}{4,089}
\defval{tr.bl.compat.marg.ladder}{250-500-4000}
\defval{tr.bl.compat.marg.loss}{0.00}
\defval{tr.bl.compat.marg.ms}{4,118}
\defval{tr.bl.compat.marg.ni}{yes}
\defval{tr.bl.compat.marg.nlost}{1}
\defval{tr.bl.compat.marg.ops}{1.08}
\defval{tr.bl.compat.marg.opshi}{1.11}
\defval{tr.bl.compat.marg.opslo}{1.07}
\defval{tr.bl.compat.marg.p}{1.00}
\defval{tr.bl.compat.marg.risk}{0.11}
\defval{tr.bl.compat.marg.rr}{40.2}
\defval{tr.bl.compat.marg.speed}{0.99}
\defval{tr.bl.compat.marg.speedhi}{1.01}
\defval{tr.bl.compat.marg.speedlo}{0.98}
\defval{tr.bl.compat.marg.ub}{0.22}
\defval{tr.bl.compat.margfrac}{81}
\defval{tr.bl.compat.orc}{4.53}
\defval{tr.bl.live.compatvsratio}{0.94}
\defval{tr.bl.live.compatvsratiohi}{0.97}
\defval{tr.bl.live.compatvsratiolo}{0.92}
\defval{tr.bl.live.fullms}{895}
\defval{tr.bl.live.fullrr}{41}
\defval{tr.bl.live.n}{300}
\defval{tr.bl.ratio.acc}{1.25}
\defval{tr.bl.ratio.fix0.ms}{12}
\defval{tr.bl.ratio.fix0.rr}{16.3}
\defval{tr.bl.ratio.fix1.ms}{89}
\defval{tr.bl.ratio.fix1.rr}{22.4}
\defval{tr.bl.ratio.fix2.ms}{484}
\defval{tr.bl.ratio.fix2.rr}{30.3}
\defval{tr.bl.ratio.fix3.ms}{1,519}
\defval{tr.bl.ratio.fix3.rr}{36.6}
\defval{tr.bl.ratio.fix4.ms}{4,038}
\defval{tr.bl.ratio.fix4.rr}{40.2}
\defval{tr.bl.ratio.group.frontier}{\ensuremath{-}0.0}
\defval{tr.bl.ratio.group.full}{40.2}
\defval{tr.bl.ratio.group.fullms}{4,038}
\defval{tr.bl.ratio.group.ladder}{250-500-4000}
\defval{tr.bl.ratio.group.loss}{0.11}
\defval{tr.bl.ratio.group.ms}{3,985}
\defval{tr.bl.ratio.group.ni}{yes}
\defval{tr.bl.ratio.group.nlost}{1}
\defval{tr.bl.ratio.group.ops}{1.03}
\defval{tr.bl.ratio.group.opshi}{1.05}
\defval{tr.bl.ratio.group.opslo}{1.02}
\defval{tr.bl.ratio.group.p}{1.00}
\defval{tr.bl.ratio.group.risk}{0.11}
\defval{tr.bl.ratio.group.rr}{40.1}
\defval{tr.bl.ratio.group.speed}{1.01}
\defval{tr.bl.ratio.group.speedhi}{1.03}
\defval{tr.bl.ratio.group.speedlo}{1.00}
\defval{tr.bl.ratio.group.ub}{0.33}
\defval{tr.bl.ratio.groupfrac}{81}
\defval{tr.bl.ratio.live.lost}{0}
\defval{tr.bl.ratio.live.ms}{888}
\defval{tr.bl.ratio.live.rr}{41}
\defval{tr.bl.ratio.live.speed}{1.01}
\defval{tr.bl.ratio.live.speedhi}{1.03}
\defval{tr.bl.ratio.live.speedlo}{0.99}
\defval{tr.bl.ratio.marg.frontier}{\ensuremath{-}0.2}
\defval{tr.bl.ratio.marg.full}{40.2}
\defval{tr.bl.ratio.marg.fullms}{4,038}
\defval{tr.bl.ratio.marg.ladder}{x4}
\defval{tr.bl.ratio.marg.loss}{0.22}
\defval{tr.bl.ratio.marg.ms}{4,304}
\defval{tr.bl.ratio.marg.ni}{yes}
\defval{tr.bl.ratio.marg.nlost}{2}
\defval{tr.bl.ratio.marg.ops}{1.02}
\defval{tr.bl.ratio.marg.opshi}{1.04}
\defval{tr.bl.ratio.marg.opslo}{1.01}
\defval{tr.bl.ratio.marg.p}{0.50}
\defval{tr.bl.ratio.marg.risk}{0.22}
\defval{tr.bl.ratio.marg.rr}{40.0}
\defval{tr.bl.ratio.marg.speed}{0.94}
\defval{tr.bl.ratio.marg.speedhi}{0.95}
\defval{tr.bl.ratio.marg.speedlo}{0.93}
\defval{tr.bl.ratio.marg.ub}{0.55}
\defval{tr.bl.ratio.margfrac}{75}
\defval{tr.bl.ratio.orc}{5.06}
\defval{tr.bl.unsolv.pairs}{58}
\defval{tr.bl.unsolv.time}{59}
\defval{tr.fki.compat.acc}{1.00}
\defval{tr.fki.compat.fix0.ms}{199}
\defval{tr.fki.compat.fix0.rr}{92.4}
\defval{tr.fki.compat.fix1.ms}{324}
\defval{tr.fki.compat.fix1.rr}{92.4}
\defval{tr.fki.compat.fix2.ms}{670}
\defval{tr.fki.compat.fix2.rr}{93.0}
\defval{tr.fki.compat.fix3.ms}{1,704}
\defval{tr.fki.compat.fix3.rr}{92.8}
\defval{tr.fki.compat.fix4.ms}{5,870}
\defval{tr.fki.compat.fix4.rr}{93.5}
\defval{tr.fki.compat.group.frontier}{+0.0}
\defval{tr.fki.compat.group.full}{93.5}
\defval{tr.fki.compat.group.fullms}{5,870}
\defval{tr.fki.compat.group.ladder}{full}
\defval{tr.fki.compat.group.loss}{0.00}
\defval{tr.fki.compat.group.ms}{5,870}
\defval{tr.fki.compat.group.ni}{yes}
\defval{tr.fki.compat.group.nlost}{0}
\defval{tr.fki.compat.group.ops}{1.00}
\defval{tr.fki.compat.group.opshi}{1.00}
\defval{tr.fki.compat.group.opslo}{1.00}
\defval{tr.fki.compat.group.p}{1.00}
\defval{tr.fki.compat.group.risk}{0.00}
\defval{tr.fki.compat.group.rr}{93.5}
\defval{tr.fki.compat.group.speed}{1.00}
\defval{tr.fki.compat.group.speedhi}{1.00}
\defval{tr.fki.compat.group.speedlo}{1.00}
\defval{tr.fki.compat.group.ub}{0.00}
\defval{tr.fki.compat.groupfrac}{100}
\defval{tr.fki.compat.live.lost}{0}
\defval{tr.fki.compat.live.ms}{1,615}
\defval{tr.fki.compat.live.rr}{93}
\defval{tr.fki.compat.live.speed}{1.00}
\defval{tr.fki.compat.live.speedhi}{1.02}
\defval{tr.fki.compat.live.speedlo}{0.98}
\defval{tr.fki.compat.marg.frontier}{+0.0}
\defval{tr.fki.compat.marg.full}{93.5}
\defval{tr.fki.compat.marg.fullms}{5,870}
\defval{tr.fki.compat.marg.ladder}{full}
\defval{tr.fki.compat.marg.loss}{0.00}
\defval{tr.fki.compat.marg.ms}{5,870}
\defval{tr.fki.compat.marg.ni}{yes}
\defval{tr.fki.compat.marg.nlost}{0}
\defval{tr.fki.compat.marg.ops}{1.00}
\defval{tr.fki.compat.marg.opshi}{1.00}
\defval{tr.fki.compat.marg.opslo}{1.00}
\defval{tr.fki.compat.marg.p}{1.00}
\defval{tr.fki.compat.marg.risk}{0.00}
\defval{tr.fki.compat.marg.rr}{93.5}
\defval{tr.fki.compat.marg.speed}{1.00}
\defval{tr.fki.compat.marg.speedhi}{1.00}
\defval{tr.fki.compat.marg.speedlo}{1.00}
\defval{tr.fki.compat.marg.ub}{0.00}
\defval{tr.fki.compat.margfrac}{100}
\defval{tr.fki.compat.orc}{1.00}
\defval{tr.fki.live.compatvsratio}{0.98}
\defval{tr.fki.live.compatvsratiohi}{1.00}
\defval{tr.fki.live.compatvsratiolo}{0.96}
\defval{tr.fki.live.fullms}{1,615}
\defval{tr.fki.live.fullrr}{93}
\defval{tr.fki.live.n}{300}
\defval{tr.fki.ratio.acc}{1.00}
\defval{tr.fki.ratio.fix0.ms}{163}
\defval{tr.fki.ratio.fix0.rr}{90.1}
\defval{tr.fki.ratio.fix1.ms}{278}
\defval{tr.fki.ratio.fix1.rr}{91.5}
\defval{tr.fki.ratio.fix2.ms}{630}
\defval{tr.fki.ratio.fix2.rr}{92.3}
\defval{tr.fki.ratio.fix3.ms}{1,679}
\defval{tr.fki.ratio.fix3.rr}{93.0}
\defval{tr.fki.ratio.fix4.ms}{5,870}
\defval{tr.fki.ratio.fix4.rr}{93.5}
\defval{tr.fki.ratio.group.frontier}{+0.0}
\defval{tr.fki.ratio.group.full}{93.5}
\defval{tr.fki.ratio.group.fullms}{5,870}
\defval{tr.fki.ratio.group.ladder}{full}
\defval{tr.fki.ratio.group.loss}{0.00}
\defval{tr.fki.ratio.group.ms}{5,870}
\defval{tr.fki.ratio.group.ni}{yes}
\defval{tr.fki.ratio.group.nlost}{0}
\defval{tr.fki.ratio.group.ops}{1.00}
\defval{tr.fki.ratio.group.opshi}{1.00}
\defval{tr.fki.ratio.group.opslo}{1.00}
\defval{tr.fki.ratio.group.p}{1.00}
\defval{tr.fki.ratio.group.risk}{0.00}
\defval{tr.fki.ratio.group.rr}{93.5}
\defval{tr.fki.ratio.group.speed}{1.00}
\defval{tr.fki.ratio.group.speedhi}{1.00}
\defval{tr.fki.ratio.group.speedlo}{1.00}
\defval{tr.fki.ratio.group.ub}{0.00}
\defval{tr.fki.ratio.groupfrac}{100}
\defval{tr.fki.ratio.live.lost}{0}
\defval{tr.fki.ratio.live.ms}{1,590}
\defval{tr.fki.ratio.live.rr}{93}
\defval{tr.fki.ratio.live.speed}{1.02}
\defval{tr.fki.ratio.live.speedhi}{1.04}
\defval{tr.fki.ratio.live.speedlo}{1.00}
\defval{tr.fki.ratio.marg.frontier}{+0.0}
\defval{tr.fki.ratio.marg.full}{93.5}
\defval{tr.fki.ratio.marg.fullms}{5,870}
\defval{tr.fki.ratio.marg.ladder}{full}
\defval{tr.fki.ratio.marg.loss}{0.00}
\defval{tr.fki.ratio.marg.ms}{5,870}
\defval{tr.fki.ratio.marg.ni}{yes}
\defval{tr.fki.ratio.marg.nlost}{0}
\defval{tr.fki.ratio.marg.ops}{1.00}
\defval{tr.fki.ratio.marg.opshi}{1.00}
\defval{tr.fki.ratio.marg.opslo}{1.00}
\defval{tr.fki.ratio.marg.p}{1.00}
\defval{tr.fki.ratio.marg.risk}{0.00}
\defval{tr.fki.ratio.marg.rr}{93.5}
\defval{tr.fki.ratio.marg.speed}{1.00}
\defval{tr.fki.ratio.marg.speedhi}{1.00}
\defval{tr.fki.ratio.marg.speedlo}{1.00}
\defval{tr.fki.ratio.marg.ub}{0.00}
\defval{tr.fki.ratio.margfrac}{100}
\defval{tr.fki.ratio.orc}{1.00}
\defval{tr.fki.unsolv.pairs}{6}
\defval{tr.fki.unsolv.time}{6}
\defval{tr.fkr.compat.acc}{1.00}
\defval{tr.fkr.compat.fix0.ms}{208}
\defval{tr.fkr.compat.fix0.rr}{92.1}
\defval{tr.fkr.compat.fix1.ms}{336}
\defval{tr.fkr.compat.fix1.rr}{92.6}
\defval{tr.fkr.compat.fix2.ms}{694}
\defval{tr.fkr.compat.fix2.rr}{92.6}
\defval{tr.fkr.compat.fix3.ms}{1,687}
\defval{tr.fkr.compat.fix3.rr}{91.6}
\defval{tr.fkr.compat.fix4.ms}{5,496}
\defval{tr.fkr.compat.fix4.rr}{92.1}
\defval{tr.fkr.compat.group.frontier}{+0.0}
\defval{tr.fkr.compat.group.full}{92.1}
\defval{tr.fkr.compat.group.fullms}{5,496}
\defval{tr.fkr.compat.group.ladder}{full}
\defval{tr.fkr.compat.group.loss}{0.00}
\defval{tr.fkr.compat.group.ms}{5,496}
\defval{tr.fkr.compat.group.ni}{yes}
\defval{tr.fkr.compat.group.nlost}{0}
\defval{tr.fkr.compat.group.ops}{1.00}
\defval{tr.fkr.compat.group.opshi}{1.00}
\defval{tr.fkr.compat.group.opslo}{1.00}
\defval{tr.fkr.compat.group.p}{1.00}
\defval{tr.fkr.compat.group.risk}{0.00}
\defval{tr.fkr.compat.group.rr}{92.1}
\defval{tr.fkr.compat.group.speed}{1.00}
\defval{tr.fkr.compat.group.speedhi}{1.00}
\defval{tr.fkr.compat.group.speedlo}{1.00}
\defval{tr.fkr.compat.group.ub}{0.00}
\defval{tr.fkr.compat.groupfrac}{100}
\defval{tr.fkr.compat.live.lost}{0}
\defval{tr.fkr.compat.live.ms}{1,207}
\defval{tr.fkr.compat.live.rr}{92}
\defval{tr.fkr.compat.live.speed}{1.00}
\defval{tr.fkr.compat.live.speedhi}{1.00}
\defval{tr.fkr.compat.live.speedlo}{0.99}
\defval{tr.fkr.compat.marg.frontier}{+0.0}
\defval{tr.fkr.compat.marg.full}{92.1}
\defval{tr.fkr.compat.marg.fullms}{5,496}
\defval{tr.fkr.compat.marg.ladder}{full}
\defval{tr.fkr.compat.marg.loss}{0.00}
\defval{tr.fkr.compat.marg.ms}{5,496}
\defval{tr.fkr.compat.marg.ni}{yes}
\defval{tr.fkr.compat.marg.nlost}{0}
\defval{tr.fkr.compat.marg.ops}{1.00}
\defval{tr.fkr.compat.marg.opshi}{1.00}
\defval{tr.fkr.compat.marg.opslo}{1.00}
\defval{tr.fkr.compat.marg.p}{1.00}
\defval{tr.fkr.compat.marg.risk}{0.00}
\defval{tr.fkr.compat.marg.rr}{92.1}
\defval{tr.fkr.compat.marg.speed}{1.00}
\defval{tr.fkr.compat.marg.speedhi}{1.00}
\defval{tr.fkr.compat.marg.speedlo}{1.00}
\defval{tr.fkr.compat.marg.ub}{0.00}
\defval{tr.fkr.compat.margfrac}{100}
\defval{tr.fkr.compat.orc}{1.00}
\defval{tr.fkr.live.compatvsratio}{1.00}
\defval{tr.fkr.live.compatvsratiohi}{1.00}
\defval{tr.fkr.live.compatvsratiolo}{0.99}
\defval{tr.fkr.live.fullms}{1,205}
\defval{tr.fkr.live.fullrr}{92}
\defval{tr.fkr.live.n}{203}
\defval{tr.fkr.ratio.acc}{1.00}
\defval{tr.fkr.ratio.fix0.ms}{180}
\defval{tr.fkr.ratio.fix0.rr}{90.1}
\defval{tr.fkr.ratio.fix1.ms}{308}
\defval{tr.fkr.ratio.fix1.rr}{90.6}
\defval{tr.fkr.ratio.fix2.ms}{652}
\defval{tr.fkr.ratio.fix2.rr}{90.6}
\defval{tr.fkr.ratio.fix3.ms}{1,664}
\defval{tr.fkr.ratio.fix3.rr}{91.1}
\defval{tr.fkr.ratio.fix4.ms}{5,496}
\defval{tr.fkr.ratio.fix4.rr}{92.1}
\defval{tr.fkr.ratio.group.frontier}{+0.0}
\defval{tr.fkr.ratio.group.full}{92.1}
\defval{tr.fkr.ratio.group.fullms}{5,496}
\defval{tr.fkr.ratio.group.ladder}{full}
\defval{tr.fkr.ratio.group.loss}{0.00}
\defval{tr.fkr.ratio.group.ms}{5,496}
\defval{tr.fkr.ratio.group.ni}{yes}
\defval{tr.fkr.ratio.group.nlost}{0}
\defval{tr.fkr.ratio.group.ops}{1.00}
\defval{tr.fkr.ratio.group.opshi}{1.00}
\defval{tr.fkr.ratio.group.opslo}{1.00}
\defval{tr.fkr.ratio.group.p}{1.00}
\defval{tr.fkr.ratio.group.risk}{0.00}
\defval{tr.fkr.ratio.group.rr}{92.1}
\defval{tr.fkr.ratio.group.speed}{1.00}
\defval{tr.fkr.ratio.group.speedhi}{1.00}
\defval{tr.fkr.ratio.group.speedlo}{1.00}
\defval{tr.fkr.ratio.group.ub}{0.00}
\defval{tr.fkr.ratio.groupfrac}{100}
\defval{tr.fkr.ratio.live.lost}{0}
\defval{tr.fkr.ratio.live.ms}{1,203}
\defval{tr.fkr.ratio.live.rr}{92}
\defval{tr.fkr.ratio.live.speed}{1.00}
\defval{tr.fkr.ratio.live.speedhi}{1.00}
\defval{tr.fkr.ratio.live.speedlo}{1.00}
\defval{tr.fkr.ratio.marg.frontier}{+0.0}
\defval{tr.fkr.ratio.marg.full}{92.1}
\defval{tr.fkr.ratio.marg.fullms}{5,496}
\defval{tr.fkr.ratio.marg.ladder}{full}
\defval{tr.fkr.ratio.marg.loss}{0.00}
\defval{tr.fkr.ratio.marg.ms}{5,496}
\defval{tr.fkr.ratio.marg.ni}{yes}
\defval{tr.fkr.ratio.marg.nlost}{0}
\defval{tr.fkr.ratio.marg.ops}{1.00}
\defval{tr.fkr.ratio.marg.opshi}{1.00}
\defval{tr.fkr.ratio.marg.opslo}{1.00}
\defval{tr.fkr.ratio.marg.p}{1.00}
\defval{tr.fkr.ratio.marg.risk}{0.00}
\defval{tr.fkr.ratio.marg.rr}{92.1}
\defval{tr.fkr.ratio.marg.speed}{1.00}
\defval{tr.fkr.ratio.marg.speedhi}{1.00}
\defval{tr.fkr.ratio.marg.speedlo}{1.00}
\defval{tr.fkr.ratio.marg.ub}{0.00}
\defval{tr.fkr.ratio.margfrac}{100}
\defval{tr.fkr.ratio.orc}{1.00}
\defval{tr.fkr.unsolv.pairs}{8}
\defval{tr.fkr.unsolv.time}{8}
\defval{tr.flo.compat.acc}{1.60}
\defval{tr.flo.compat.fix0.ms}{197}
\defval{tr.flo.compat.fix0.rr}{43.6}
\defval{tr.flo.compat.fix1.ms}{334}
\defval{tr.flo.compat.fix1.rr}{46.7}
\defval{tr.flo.compat.fix2.ms}{681}
\defval{tr.flo.compat.fix2.rr}{51.4}
\defval{tr.flo.compat.fix3.ms}{1,631}
\defval{tr.flo.compat.fix3.rr}{55.1}
\defval{tr.flo.compat.fix4.ms}{4,509}
\defval{tr.flo.compat.fix4.rr}{58.4}
\defval{tr.flo.compat.group.frontier}{+0.3}
\defval{tr.flo.compat.group.full}{58.4}
\defval{tr.flo.compat.group.fullms}{4,509}
\defval{tr.flo.compat.group.ladder}{500-4000}
\defval{tr.flo.compat.group.loss}{0.17}
\defval{tr.flo.compat.group.ms}{4,081}
\defval{tr.flo.compat.group.ni}{yes}
\defval{tr.flo.compat.group.nlost}{7}
\defval{tr.flo.compat.group.ops}{1.19}
\defval{tr.flo.compat.group.opshi}{1.22}
\defval{tr.flo.compat.group.opslo}{1.16}
\defval{tr.flo.compat.group.p}{0.55}
\defval{tr.flo.compat.group.risk}{0.39}
\defval{tr.flo.compat.group.rr}{58.2}
\defval{tr.flo.compat.group.speed}{1.10}
\defval{tr.flo.compat.group.speedhi}{1.13}
\defval{tr.flo.compat.group.speedlo}{1.08}
\defval{tr.flo.compat.group.ub}{0.51}
\defval{tr.flo.compat.groupfrac}{69}
\defval{tr.flo.compat.live.lost}{1}
\defval{tr.flo.compat.live.ms}{920}
\defval{tr.flo.compat.live.rr}{59}
\defval{tr.flo.compat.live.speed}{1.03}
\defval{tr.flo.compat.live.speedhi}{1.07}
\defval{tr.flo.compat.live.speedlo}{0.99}
\defval{tr.flo.compat.marg.frontier}{+0.8}
\defval{tr.flo.compat.marg.full}{58.4}
\defval{tr.flo.compat.marg.fullms}{4,509}
\defval{tr.flo.compat.marg.ladder}{250-4000}
\defval{tr.flo.compat.marg.loss}{0.67}
\defval{tr.flo.compat.marg.ms}{3,216}
\defval{tr.flo.compat.marg.ni}{yes}
\defval{tr.flo.compat.marg.nlost}{19}
\defval{tr.flo.compat.marg.ops}{1.48}
\defval{tr.flo.compat.marg.opshi}{1.53}
\defval{tr.flo.compat.marg.opslo}{1.43}
\defval{tr.flo.compat.marg.p}{0.03}
\defval{tr.flo.compat.marg.risk}{1.07}
\defval{tr.flo.compat.marg.rr}{57.7}
\defval{tr.flo.compat.marg.speed}{1.40}
\defval{tr.flo.compat.marg.speedhi}{1.45}
\defval{tr.flo.compat.marg.speedlo}{1.36}
\defval{tr.flo.compat.marg.ub}{1.12}
\defval{tr.flo.compat.margfrac}{87}
\defval{tr.flo.compat.orc}{4.71}
\defval{tr.flo.live.compatvsratio}{1.04}
\defval{tr.flo.live.compatvsratiohi}{1.08}
\defval{tr.flo.live.compatvsratiolo}{1.00}
\defval{tr.flo.live.fullms}{946}
\defval{tr.flo.live.fullrr}{59}
\defval{tr.flo.live.n}{300}
\defval{tr.flo.ratio.acc}{1.61}
\defval{tr.flo.ratio.fix0.ms}{46}
\defval{tr.flo.ratio.fix0.rr}{38.3}
\defval{tr.flo.ratio.fix1.ms}{213}
\defval{tr.flo.ratio.fix1.rr}{44.9}
\defval{tr.flo.ratio.fix2.ms}{628}
\defval{tr.flo.ratio.fix2.rr}{53.1}
\defval{tr.flo.ratio.fix3.ms}{1,586}
\defval{tr.flo.ratio.fix3.rr}{56.0}
\defval{tr.flo.ratio.fix4.ms}{4,509}
\defval{tr.flo.ratio.fix4.rr}{58.4}
\defval{tr.flo.ratio.group.frontier}{\ensuremath{-}0.1}
\defval{tr.flo.ratio.group.full}{58.4}
\defval{tr.flo.ratio.group.fullms}{4,509}
\defval{tr.flo.ratio.group.ladder}{500-4000}
\defval{tr.flo.ratio.group.loss}{0.11}
\defval{tr.flo.ratio.group.ms}{4,434}
\defval{tr.flo.ratio.group.ni}{yes}
\defval{tr.flo.ratio.group.nlost}{2}
\defval{tr.flo.ratio.group.ops}{1.06}
\defval{tr.flo.ratio.group.opshi}{1.07}
\defval{tr.flo.ratio.group.opslo}{1.04}
\defval{tr.flo.ratio.group.p}{0.50}
\defval{tr.flo.ratio.group.risk}{0.11}
\defval{tr.flo.ratio.group.rr}{58.3}
\defval{tr.flo.ratio.group.speed}{1.02}
\defval{tr.flo.ratio.group.speedhi}{1.03}
\defval{tr.flo.ratio.group.speedlo}{1.01}
\defval{tr.flo.ratio.group.ub}{0.28}
\defval{tr.flo.ratio.groupfrac}{63}
\defval{tr.flo.ratio.live.lost}{0}
\defval{tr.flo.ratio.live.ms}{954}
\defval{tr.flo.ratio.live.rr}{59}
\defval{tr.flo.ratio.live.speed}{0.99}
\defval{tr.flo.ratio.live.speedhi}{1.02}
\defval{tr.flo.ratio.live.speedlo}{0.97}
\defval{tr.flo.ratio.marg.frontier}{\ensuremath{-}0.1}
\defval{tr.flo.ratio.marg.full}{58.4}
\defval{tr.flo.ratio.marg.fullms}{4,509}
\defval{tr.flo.ratio.marg.ladder}{500-4000}
\defval{tr.flo.ratio.marg.loss}{1.07}
\defval{tr.flo.ratio.marg.ms}{3,393}
\defval{tr.flo.ratio.marg.ni}{yes}
\defval{tr.flo.ratio.marg.nlost}{24}
\defval{tr.flo.ratio.marg.ops}{1.40}
\defval{tr.flo.ratio.marg.opshi}{1.44}
\defval{tr.flo.ratio.marg.opslo}{1.35}
\defval{tr.flo.ratio.marg.p}{5.5\times10^{-4}}
\defval{tr.flo.ratio.marg.risk}{1.35}
\defval{tr.flo.ratio.marg.rr}{57.3}
\defval{tr.flo.ratio.marg.speed}{1.33}
\defval{tr.flo.ratio.marg.speedhi}{1.37}
\defval{tr.flo.ratio.marg.speedlo}{1.29}
\defval{tr.flo.ratio.marg.ub}{1.57}
\defval{tr.flo.ratio.margfrac}{82}
\defval{tr.flo.ratio.orc}{4.86}
\defval{tr.flo.unsolv.pairs}{40}
\defval{tr.flo.unsolv.time}{41}
\defval{tr.fm.compat.acc}{5.82}
\defval{tr.fm.compat.fix0.ms}{195}
\defval{tr.fm.compat.fix0.rr}{87.0}
\defval{tr.fm.compat.fix1.ms}{323}
\defval{tr.fm.compat.fix1.rr}{88.1}
\defval{tr.fm.compat.fix2.ms}{678}
\defval{tr.fm.compat.fix2.rr}{89.7}
\defval{tr.fm.compat.fix3.ms}{1,770}
\defval{tr.fm.compat.fix3.rr}{91.4}
\defval{tr.fm.compat.fix4.ms}{5,877}
\defval{tr.fm.compat.fix4.rr}{92.6}
\defval{tr.fm.compat.group.frontier}{\ensuremath{-}0.4}
\defval{tr.fm.compat.group.full}{92.6}
\defval{tr.fm.compat.group.fullms}{5,877}
\defval{tr.fm.compat.group.ladder}{500-4000}
\defval{tr.fm.compat.group.loss}{0.49}
\defval{tr.fm.compat.group.ms}{5,620}
\defval{tr.fm.compat.group.ni}{yes}
\defval{tr.fm.compat.group.nlost}{9}
\defval{tr.fm.compat.group.ops}{1.10}
\defval{tr.fm.compat.group.opshi}{1.12}
\defval{tr.fm.compat.group.opslo}{1.09}
\defval{tr.fm.compat.group.p}{0.02}
\defval{tr.fm.compat.group.risk}{0.55}
\defval{tr.fm.compat.group.rr}{92.1}
\defval{tr.fm.compat.group.speed}{1.05}
\defval{tr.fm.compat.group.speedhi}{1.06}
\defval{tr.fm.compat.group.speedlo}{1.03}
\defval{tr.fm.compat.group.ub}{0.86}
\defval{tr.fm.compat.groupfrac}{18}
\defval{tr.fm.compat.live.lost}{1}
\defval{tr.fm.compat.live.ms}{1,042}
\defval{tr.fm.compat.live.rr}{93}
\defval{tr.fm.compat.live.speed}{1.01}
\defval{tr.fm.compat.live.speedhi}{1.05}
\defval{tr.fm.compat.live.speedlo}{0.98}
\defval{tr.fm.compat.marg.frontier}{+1.5}
\defval{tr.fm.compat.marg.full}{92.6}
\defval{tr.fm.compat.marg.fullms}{5,877}
\defval{tr.fm.compat.marg.ladder}{250-4000}
\defval{tr.fm.compat.marg.loss}{0.74}
\defval{tr.fm.compat.marg.ms}{1,066}
\defval{tr.fm.compat.marg.ni}{no}
\defval{tr.fm.compat.marg.nlost}{17}
\defval{tr.fm.compat.marg.ops}{6.70}
\defval{tr.fm.compat.marg.opshi}{7.59}
\defval{tr.fm.compat.marg.opslo}{5.98}
\defval{tr.fm.compat.marg.p}{0.02}
\defval{tr.fm.compat.marg.risk}{1.05}
\defval{tr.fm.compat.marg.rr}{91.9}
\defval{tr.fm.compat.marg.speed}{5.51}
\defval{tr.fm.compat.marg.speedhi}{6.12}
\defval{tr.fm.compat.marg.speedlo}{5.00}
\defval{tr.fm.compat.marg.ub}{1.23}
\defval{tr.fm.compat.margfrac}{95}
\defval{tr.fm.compat.orc}{9.22}
\defval{tr.fm.live.compatvsratio}{1.07}
\defval{tr.fm.live.compatvsratiohi}{1.10}
\defval{tr.fm.live.compatvsratiolo}{1.03}
\defval{tr.fm.live.fullms}{1,052}
\defval{tr.fm.live.fullrr}{93}
\defval{tr.fm.live.n}{300}
\defval{tr.fm.ratio.acc}{6.15}
\defval{tr.fm.ratio.fix0.ms}{117}
\defval{tr.fm.ratio.fix0.rr}{84.7}
\defval{tr.fm.ratio.fix1.ms}{273}
\defval{tr.fm.ratio.fix1.rr}{88.0}
\defval{tr.fm.ratio.fix2.ms}{630}
\defval{tr.fm.ratio.fix2.rr}{90.9}
\defval{tr.fm.ratio.fix3.ms}{1,711}
\defval{tr.fm.ratio.fix3.rr}{91.9}
\defval{tr.fm.ratio.fix4.ms}{5,877}
\defval{tr.fm.ratio.fix4.rr}{92.6}
\defval{tr.fm.ratio.group.frontier}{+0.0}
\defval{tr.fm.ratio.group.full}{92.6}
\defval{tr.fm.ratio.group.fullms}{5,877}
\defval{tr.fm.ratio.group.ladder}{500-4000}
\defval{tr.fm.ratio.group.loss}{0.00}
\defval{tr.fm.ratio.group.ms}{5,941}
\defval{tr.fm.ratio.group.ni}{yes}
\defval{tr.fm.ratio.group.nlost}{1}
\defval{tr.fm.ratio.group.ops}{1.03}
\defval{tr.fm.ratio.group.opshi}{1.04}
\defval{tr.fm.ratio.group.opslo}{1.02}
\defval{tr.fm.ratio.group.p}{1.00}
\defval{tr.fm.ratio.group.risk}{0.06}
\defval{tr.fm.ratio.group.rr}{92.6}
\defval{tr.fm.ratio.group.speed}{0.99}
\defval{tr.fm.ratio.group.speedhi}{1.00}
\defval{tr.fm.ratio.group.speedlo}{0.98}
\defval{tr.fm.ratio.group.ub}{0.12}
\defval{tr.fm.ratio.groupfrac}{16}
\defval{tr.fm.ratio.live.lost}{0}
\defval{tr.fm.ratio.live.ms}{1,110}
\defval{tr.fm.ratio.live.rr}{93}
\defval{tr.fm.ratio.live.speed}{0.95}
\defval{tr.fm.ratio.live.speedhi}{0.96}
\defval{tr.fm.ratio.live.speedlo}{0.93}
\defval{tr.fm.ratio.marg.frontier}{+0.3}
\defval{tr.fm.ratio.marg.full}{92.6}
\defval{tr.fm.ratio.marg.fullms}{5,877}
\defval{tr.fm.ratio.marg.ladder}{500-4000}
\defval{tr.fm.ratio.marg.loss}{0.80}
\defval{tr.fm.ratio.marg.ms}{1,252}
\defval{tr.fm.ratio.marg.ni}{no}
\defval{tr.fm.ratio.marg.nlost}{17}
\defval{tr.fm.ratio.marg.ops}{5.80}
\defval{tr.fm.ratio.marg.opshi}{6.47}
\defval{tr.fm.ratio.marg.opslo}{5.22}
\defval{tr.fm.ratio.marg.p}{0.007}
\defval{tr.fm.ratio.marg.risk}{1.05}
\defval{tr.fm.ratio.marg.rr}{91.8}
\defval{tr.fm.ratio.marg.speed}{4.69}
\defval{tr.fm.ratio.marg.speedhi}{5.14}
\defval{tr.fm.ratio.marg.speedlo}{4.31}
\defval{tr.fm.ratio.marg.ub}{1.29}
\defval{tr.fm.ratio.margfrac}{76}
\defval{tr.fm.ratio.orc}{10.10}
\defval{tr.fm.unsolv.pairs}{7}
\defval{tr.fm.unsolv.time}{6}
\defval{tr.ki.compat.acc}{1.83}
\defval{tr.ki.compat.fix0.ms}{103}
\defval{tr.ki.compat.fix0.rr}{14.2}
\defval{tr.ki.compat.fix1.ms}{226}
\defval{tr.ki.compat.fix1.rr}{22.3}
\defval{tr.ki.compat.fix2.ms}{574}
\defval{tr.ki.compat.fix2.rr}{42.3}
\defval{tr.ki.compat.fix3.ms}{1,631}
\defval{tr.ki.compat.fix3.rr}{71.5}
\defval{tr.ki.compat.fix4.ms}{5,697}
\defval{tr.ki.compat.fix4.rr}{92.3}
\defval{tr.ki.compat.group.frontier}{+3.4}
\defval{tr.ki.compat.group.full}{92.3}
\defval{tr.ki.compat.group.fullms}{5,697}
\defval{tr.ki.compat.group.ladder}{250-2000-4000}
\defval{tr.ki.compat.group.loss}{0.18}
\defval{tr.ki.compat.group.ms}{4,997}
\defval{tr.ki.compat.group.ni}{yes}
\defval{tr.ki.compat.group.nlost}{2}
\defval{tr.ki.compat.group.ops}{1.41}
\defval{tr.ki.compat.group.opshi}{1.49}
\defval{tr.ki.compat.group.opslo}{1.33}
\defval{tr.ki.compat.group.p}{1.00}
\defval{tr.ki.compat.group.risk}{0.36}
\defval{tr.ki.compat.group.rr}{92.1}
\defval{tr.ki.compat.group.speed}{1.14}
\defval{tr.ki.compat.group.speedhi}{1.20}
\defval{tr.ki.compat.group.speedlo}{1.09}
\defval{tr.ki.compat.group.ub}{0.72}
\defval{tr.ki.compat.groupfrac}{62}
\defval{tr.ki.compat.live.lost}{2}
\defval{tr.ki.compat.live.ms}{1,035}
\defval{tr.ki.compat.live.rr}{92}
\defval{tr.ki.compat.live.speed}{1.07}
\defval{tr.ki.compat.live.speedhi}{1.14}
\defval{tr.ki.compat.live.speedlo}{1.01}
\defval{tr.ki.compat.marg.frontier}{+7.0}
\defval{tr.ki.compat.marg.full}{92.3}
\defval{tr.ki.compat.marg.fullms}{5,697}
\defval{tr.ki.compat.marg.ladder}{500-2000-4000}
\defval{tr.ki.compat.marg.loss}{0.90}
\defval{tr.ki.compat.marg.ms}{4,138}
\defval{tr.ki.compat.marg.ni}{no}
\defval{tr.ki.compat.marg.nlost}{5}
\defval{tr.ki.compat.marg.ops}{1.81}
\defval{tr.ki.compat.marg.opshi}{1.96}
\defval{tr.ki.compat.marg.opslo}{1.68}
\defval{tr.ki.compat.marg.p}{0.06}
\defval{tr.ki.compat.marg.risk}{0.90}
\defval{tr.ki.compat.marg.rr}{91.4}
\defval{tr.ki.compat.marg.speed}{1.38}
\defval{tr.ki.compat.marg.speedhi}{1.47}
\defval{tr.ki.compat.marg.speedlo}{1.30}
\defval{tr.ki.compat.marg.ub}{1.62}
\defval{tr.ki.compat.margfrac}{75}
\defval{tr.ki.compat.orc}{2.21}
\defval{tr.ki.live.compatvsratio}{0.77}
\defval{tr.ki.live.compatvsratiohi}{0.84}
\defval{tr.ki.live.compatvsratiolo}{0.70}
\defval{tr.ki.live.fullms}{1,107}
\defval{tr.ki.live.fullrr}{93}
\defval{tr.ki.live.n}{300}
\defval{tr.ki.ratio.acc}{2.41}
\defval{tr.ki.ratio.fix0.ms}{8}
\defval{tr.ki.ratio.fix0.rr}{1.1}
\defval{tr.ki.ratio.fix1.ms}{50}
\defval{tr.ki.ratio.fix1.rr}{8.6}
\defval{tr.ki.ratio.fix2.ms}{242}
\defval{tr.ki.ratio.fix2.rr}{40.5}
\defval{tr.ki.ratio.fix3.ms}{1,399}
\defval{tr.ki.ratio.fix3.rr}{75.3}
\defval{tr.ki.ratio.fix4.ms}{5,697}
\defval{tr.ki.ratio.fix4.rr}{92.3}
\defval{tr.ki.ratio.group.frontier}{+7.4}
\defval{tr.ki.ratio.group.full}{92.3}
\defval{tr.ki.ratio.group.fullms}{5,697}
\defval{tr.ki.ratio.group.ladder}{250-1000-2000-4000}
\defval{tr.ki.ratio.group.loss}{0.18}
\defval{tr.ki.ratio.group.ms}{3,762}
\defval{tr.ki.ratio.group.ni}{yes}
\defval{tr.ki.ratio.group.nlost}{1}
\defval{tr.ki.ratio.group.ops}{1.78}
\defval{tr.ki.ratio.group.opshi}{1.94}
\defval{tr.ki.ratio.group.opslo}{1.64}
\defval{tr.ki.ratio.group.p}{1.00}
\defval{tr.ki.ratio.group.risk}{0.18}
\defval{tr.ki.ratio.group.rr}{92.1}
\defval{tr.ki.ratio.group.speed}{1.51}
\defval{tr.ki.ratio.group.speedhi}{1.63}
\defval{tr.ki.ratio.group.speedlo}{1.42}
\defval{tr.ki.ratio.group.ub}{0.54}
\defval{tr.ki.ratio.groupfrac}{63}
\defval{tr.ki.ratio.live.lost}{0}
\defval{tr.ki.ratio.live.ms}{797}
\defval{tr.ki.ratio.live.rr}{93}
\defval{tr.ki.ratio.live.speed}{1.39}
\defval{tr.ki.ratio.live.speedhi}{1.52}
\defval{tr.ki.ratio.live.speedlo}{1.28}
\defval{tr.ki.ratio.marg.frontier}{+9.3}
\defval{tr.ki.ratio.marg.full}{92.3}
\defval{tr.ki.ratio.marg.fullms}{5,697}
\defval{tr.ki.ratio.marg.ladder}{250-1000-2000-4000}
\defval{tr.ki.ratio.marg.loss}{0.54}
\defval{tr.ki.ratio.marg.ms}{3,194}
\defval{tr.ki.ratio.marg.ni}{no}
\defval{tr.ki.ratio.marg.nlost}{3}
\defval{tr.ki.ratio.marg.ops}{2.14}
\defval{tr.ki.ratio.marg.opshi}{2.37}
\defval{tr.ki.ratio.marg.opslo}{1.95}
\defval{tr.ki.ratio.marg.p}{0.25}
\defval{tr.ki.ratio.marg.risk}{0.54}
\defval{tr.ki.ratio.marg.rr}{91.7}
\defval{tr.ki.ratio.marg.speed}{1.78}
\defval{tr.ki.ratio.marg.speedhi}{1.95}
\defval{tr.ki.ratio.marg.speedlo}{1.65}
\defval{tr.ki.ratio.marg.ub}{1.08}
\defval{tr.ki.ratio.margfrac}{74}
\defval{tr.ki.ratio.orc}{3.08}
\defval{tr.ki.unsolv.pairs}{7}
\defval{tr.ki.unsolv.time}{7}
\defval{tr.kr.compat.acc}{1.19}
\defval{tr.kr.compat.fix0.ms}{99}
\defval{tr.kr.compat.fix0.rr}{7.2}
\defval{tr.kr.compat.fix1.ms}{212}
\defval{tr.kr.compat.fix1.rr}{14.1}
\defval{tr.kr.compat.fix2.ms}{555}
\defval{tr.kr.compat.fix2.rr}{25.5}
\defval{tr.kr.compat.fix3.ms}{1,618}
\defval{tr.kr.compat.fix3.rr}{44.0}
\defval{tr.kr.compat.fix4.ms}{5,414}
\defval{tr.kr.compat.fix4.rr}{62.6}
\defval{tr.kr.compat.group.frontier}{\ensuremath{-}0.1}
\defval{tr.kr.compat.group.full}{62.6}
\defval{tr.kr.compat.group.fullms}{5,414}
\defval{tr.kr.compat.group.ladder}{250-2000-4000}
\defval{tr.kr.compat.group.loss}{0.08}
\defval{tr.kr.compat.group.ms}{5,693}
\defval{tr.kr.compat.group.ni}{yes}
\defval{tr.kr.compat.group.nlost}{4}
\defval{tr.kr.compat.group.ops}{1.15}
\defval{tr.kr.compat.group.opshi}{1.18}
\defval{tr.kr.compat.group.opslo}{1.13}
\defval{tr.kr.compat.group.p}{1.00}
\defval{tr.kr.compat.group.risk}{0.31}
\defval{tr.kr.compat.group.rr}{62.5}
\defval{tr.kr.compat.group.speed}{0.95}
\defval{tr.kr.compat.group.speedhi}{0.97}
\defval{tr.kr.compat.group.speedlo}{0.93}
\defval{tr.kr.compat.group.ub}{0.38}
\defval{tr.kr.compat.groupfrac}{80}
\defval{tr.kr.compat.live.lost}{1}
\defval{tr.kr.compat.live.ms}{1,216}
\defval{tr.kr.compat.live.rr}{62}
\defval{tr.kr.compat.live.speed}{0.91}
\defval{tr.kr.compat.live.speedhi}{0.95}
\defval{tr.kr.compat.live.speedlo}{0.88}
\defval{tr.kr.compat.marg.frontier}{+1.6}
\defval{tr.kr.compat.marg.full}{62.6}
\defval{tr.kr.compat.marg.fullms}{5,414}
\defval{tr.kr.compat.marg.ladder}{500-2000-4000}
\defval{tr.kr.compat.marg.loss}{0.23}
\defval{tr.kr.compat.marg.ms}{5,039}
\defval{tr.kr.compat.marg.ni}{yes}
\defval{tr.kr.compat.marg.nlost}{6}
\defval{tr.kr.compat.marg.ops}{1.35}
\defval{tr.kr.compat.marg.opshi}{1.40}
\defval{tr.kr.compat.marg.opslo}{1.31}
\defval{tr.kr.compat.marg.p}{0.51}
\defval{tr.kr.compat.marg.risk}{0.46}
\defval{tr.kr.compat.marg.rr}{62.4}
\defval{tr.kr.compat.marg.speed}{1.07}
\defval{tr.kr.compat.marg.speedhi}{1.10}
\defval{tr.kr.compat.marg.speedlo}{1.05}
\defval{tr.kr.compat.marg.ub}{0.61}
\defval{tr.kr.compat.margfrac}{90}
\defval{tr.kr.compat.orc}{2.55}
\defval{tr.kr.live.compatvsratio}{0.91}
\defval{tr.kr.live.compatvsratiohi}{0.96}
\defval{tr.kr.live.compatvsratiolo}{0.87}
\defval{tr.kr.live.fullms}{1,111}
\defval{tr.kr.live.fullrr}{62}
\defval{tr.kr.live.n}{300}
\defval{tr.kr.ratio.acc}{1.18}
\defval{tr.kr.ratio.fix0.ms}{7}
\defval{tr.kr.ratio.fix0.rr}{0.9}
\defval{tr.kr.ratio.fix1.ms}{48}
\defval{tr.kr.ratio.fix1.rr}{4.6}
\defval{tr.kr.ratio.fix2.ms}{230}
\defval{tr.kr.ratio.fix2.rr}{17.9}
\defval{tr.kr.ratio.fix3.ms}{1,316}
\defval{tr.kr.ratio.fix3.rr}{39.1}
\defval{tr.kr.ratio.fix4.ms}{5,414}
\defval{tr.kr.ratio.fix4.rr}{62.6}
\defval{tr.kr.ratio.group.frontier}{+1.3}
\defval{tr.kr.ratio.group.full}{62.6}
\defval{tr.kr.ratio.group.fullms}{5,414}
\defval{tr.kr.ratio.group.ladder}{250-1000-2000-4000}
\defval{tr.kr.ratio.group.loss}{0.15}
\defval{tr.kr.ratio.group.ms}{5,168}
\defval{tr.kr.ratio.group.ni}{yes}
\defval{tr.kr.ratio.group.nlost}{2}
\defval{tr.kr.ratio.group.ops}{1.21}
\defval{tr.kr.ratio.group.opshi}{1.24}
\defval{tr.kr.ratio.group.opslo}{1.18}
\defval{tr.kr.ratio.group.p}{0.50}
\defval{tr.kr.ratio.group.risk}{0.15}
\defval{tr.kr.ratio.group.rr}{62.4}
\defval{tr.kr.ratio.group.speed}{1.05}
\defval{tr.kr.ratio.group.speedhi}{1.07}
\defval{tr.kr.ratio.group.speedlo}{1.03}
\defval{tr.kr.ratio.group.ub}{0.38}
\defval{tr.kr.ratio.groupfrac}{89}
\defval{tr.kr.ratio.live.lost}{1}
\defval{tr.kr.ratio.live.ms}{1,111}
\defval{tr.kr.ratio.live.rr}{61}
\defval{tr.kr.ratio.live.speed}{1.00}
\defval{tr.kr.ratio.live.speedhi}{1.05}
\defval{tr.kr.ratio.live.speedlo}{0.96}
\defval{tr.kr.ratio.marg.frontier}{+4.4}
\defval{tr.kr.ratio.marg.full}{62.6}
\defval{tr.kr.ratio.marg.fullms}{5,414}
\defval{tr.kr.ratio.marg.ladder}{250-1000-2000-4000}
\defval{tr.kr.ratio.marg.loss}{1.30}
\defval{tr.kr.ratio.marg.ms}{4,413}
\defval{tr.kr.ratio.marg.ni}{no}
\defval{tr.kr.ratio.marg.nlost}{18}
\defval{tr.kr.ratio.marg.ops}{1.43}
\defval{tr.kr.ratio.marg.opshi}{1.47}
\defval{tr.kr.ratio.marg.opslo}{1.38}
\defval{tr.kr.ratio.marg.p}{7.6\times10^{-5}}
\defval{tr.kr.ratio.marg.risk}{1.37}
\defval{tr.kr.ratio.marg.rr}{61.3}
\defval{tr.kr.ratio.marg.speed}{1.23}
\defval{tr.kr.ratio.marg.speedhi}{1.26}
\defval{tr.kr.ratio.marg.speedlo}{1.19}
\defval{tr.kr.ratio.marg.ub}{1.83}
\defval{tr.kr.ratio.margfrac}{105}
\defval{tr.kr.ratio.orc}{2.69}
\defval{tr.kr.unsolv.pairs}{37}
\defval{tr.kr.unsolv.time}{38}
\defval{tr.lo.compat.acc}{1.16}
\defval{tr.lo.compat.fix0.ms}{146}
\defval{tr.lo.compat.fix0.rr}{21.6}
\defval{tr.lo.compat.fix1.ms}{321}
\defval{tr.lo.compat.fix1.rr}{24.9}
\defval{tr.lo.compat.fix2.ms}{679}
\defval{tr.lo.compat.fix2.rr}{28.1}
\defval{tr.lo.compat.fix3.ms}{1,592}
\defval{tr.lo.compat.fix3.rr}{32.1}
\defval{tr.lo.compat.fix4.ms}{4,224}
\defval{tr.lo.compat.fix4.rr}{36.6}
\defval{tr.lo.compat.group.frontier}{\ensuremath{-}0.1}
\defval{tr.lo.compat.group.full}{36.6}
\defval{tr.lo.compat.group.fullms}{4,224}
\defval{tr.lo.compat.group.ladder}{500-4000}
\defval{tr.lo.compat.group.loss}{0.06}
\defval{tr.lo.compat.group.ms}{4,358}
\defval{tr.lo.compat.group.ni}{yes}
\defval{tr.lo.compat.group.nlost}{1}
\defval{tr.lo.compat.group.ops}{1.04}
\defval{tr.lo.compat.group.opshi}{1.05}
\defval{tr.lo.compat.group.opslo}{1.03}
\defval{tr.lo.compat.group.p}{1.00}
\defval{tr.lo.compat.group.risk}{0.06}
\defval{tr.lo.compat.group.rr}{36.5}
\defval{tr.lo.compat.group.speed}{0.97}
\defval{tr.lo.compat.group.speedhi}{0.98}
\defval{tr.lo.compat.group.speedlo}{0.96}
\defval{tr.lo.compat.group.ub}{0.17}
\defval{tr.lo.compat.groupfrac}{83}
\defval{tr.lo.compat.live.lost}{0}
\defval{tr.lo.compat.live.ms}{920}
\defval{tr.lo.compat.live.rr}{44}
\defval{tr.lo.compat.live.speed}{0.97}
\defval{tr.lo.compat.live.speedhi}{1.00}
\defval{tr.lo.compat.live.speedlo}{0.94}
\defval{tr.lo.compat.marg.frontier}{\ensuremath{-}0.6}
\defval{tr.lo.compat.marg.full}{36.6}
\defval{tr.lo.compat.marg.fullms}{4,224}
\defval{tr.lo.compat.marg.ladder}{250-500-4000}
\defval{tr.lo.compat.marg.loss}{0.56}
\defval{tr.lo.compat.marg.ms}{4,324}
\defval{tr.lo.compat.marg.ni}{yes}
\defval{tr.lo.compat.marg.nlost}{10}
\defval{tr.lo.compat.marg.ops}{1.06}
\defval{tr.lo.compat.marg.opshi}{1.08}
\defval{tr.lo.compat.marg.opslo}{1.05}
\defval{tr.lo.compat.marg.p}{0.002}
\defval{tr.lo.compat.marg.risk}{0.56}
\defval{tr.lo.compat.marg.rr}{36.0}
\defval{tr.lo.compat.marg.speed}{0.98}
\defval{tr.lo.compat.marg.speedhi}{0.99}
\defval{tr.lo.compat.marg.speedlo}{0.97}
\defval{tr.lo.compat.marg.ub}{0.84}
\defval{tr.lo.compat.margfrac}{84}
\defval{tr.lo.compat.orc}{4.71}
\defval{tr.lo.live.compatvsratio}{0.94}
\defval{tr.lo.live.compatvsratiohi}{0.97}
\defval{tr.lo.live.compatvsratiolo}{0.91}
\defval{tr.lo.live.fullms}{890}
\defval{tr.lo.live.fullrr}{44}
\defval{tr.lo.live.n}{300}
\defval{tr.lo.ratio.acc}{1.17}
\defval{tr.lo.ratio.fix0.ms}{11}
\defval{tr.lo.ratio.fix0.rr}{13.9}
\defval{tr.lo.ratio.fix1.ms}{81}
\defval{tr.lo.ratio.fix1.rr}{19.0}
\defval{tr.lo.ratio.fix2.ms}{469}
\defval{tr.lo.ratio.fix2.rr}{25.2}
\defval{tr.lo.ratio.fix3.ms}{1,517}
\defval{tr.lo.ratio.fix3.rr}{31.4}
\defval{tr.lo.ratio.fix4.ms}{4,100}
\defval{tr.lo.ratio.fix4.rr}{36.6}
\defval{tr.lo.ratio.group.frontier}{+0.0}
\defval{tr.lo.ratio.group.full}{36.6}
\defval{tr.lo.ratio.group.fullms}{4,100}
\defval{tr.lo.ratio.group.ladder}{250-500-4000}
\defval{tr.lo.ratio.group.loss}{0.06}
\defval{tr.lo.ratio.group.ms}{4,062}
\defval{tr.lo.ratio.group.ni}{yes}
\defval{tr.lo.ratio.group.nlost}{2}
\defval{tr.lo.ratio.group.ops}{1.03}
\defval{tr.lo.ratio.group.opshi}{1.04}
\defval{tr.lo.ratio.group.opslo}{1.02}
\defval{tr.lo.ratio.group.p}{1.00}
\defval{tr.lo.ratio.group.risk}{0.11}
\defval{tr.lo.ratio.group.rr}{36.5}
\defval{tr.lo.ratio.group.speed}{1.01}
\defval{tr.lo.ratio.group.speedhi}{1.02}
\defval{tr.lo.ratio.group.speedlo}{1.00}
\defval{tr.lo.ratio.group.ub}{0.22}
\defval{tr.lo.ratio.groupfrac}{86}
\defval{tr.lo.ratio.live.lost}{1}
\defval{tr.lo.ratio.live.ms}{861}
\defval{tr.lo.ratio.live.rr}{44}
\defval{tr.lo.ratio.live.speed}{1.03}
\defval{tr.lo.ratio.live.speedhi}{1.07}
\defval{tr.lo.ratio.live.speedlo}{1.01}
\defval{tr.lo.ratio.marg.frontier}{\ensuremath{-}0.1}
\defval{tr.lo.ratio.marg.full}{36.6}
\defval{tr.lo.ratio.marg.fullms}{4,100}
\defval{tr.lo.ratio.marg.ladder}{x4}
\defval{tr.lo.ratio.marg.loss}{0.11}
\defval{tr.lo.ratio.marg.ms}{4,369}
\defval{tr.lo.ratio.marg.ni}{yes}
\defval{tr.lo.ratio.marg.nlost}{2}
\defval{tr.lo.ratio.marg.ops}{1.02}
\defval{tr.lo.ratio.marg.opshi}{1.03}
\defval{tr.lo.ratio.marg.opslo}{1.01}
\defval{tr.lo.ratio.marg.p}{0.50}
\defval{tr.lo.ratio.marg.risk}{0.11}
\defval{tr.lo.ratio.marg.rr}{36.4}
\defval{tr.lo.ratio.marg.speed}{0.94}
\defval{tr.lo.ratio.marg.speedhi}{0.95}
\defval{tr.lo.ratio.marg.speedlo}{0.93}
\defval{tr.lo.ratio.marg.ub}{0.28}
\defval{tr.lo.ratio.margfrac}{80}
\defval{tr.lo.ratio.orc}{5.10}
\defval{tr.lo.unsolv.pairs}{62}
\defval{tr.lo.unsolv.time}{65}
\defval{tr.m.compat.acc}{2.54}
\defval{tr.m.compat.fix0.ms}{195}
\defval{tr.m.compat.fix0.rr}{65.0}
\defval{tr.m.compat.fix1.ms}{341}
\defval{tr.m.compat.fix1.rr}{69.3}
\defval{tr.m.compat.fix2.ms}{685}
\defval{tr.m.compat.fix2.rr}{74.0}
\defval{tr.m.compat.fix3.ms}{1,645}
\defval{tr.m.compat.fix3.rr}{78.3}
\defval{tr.m.compat.fix4.ms}{4,686}
\defval{tr.m.compat.fix4.rr}{81.9}
\defval{tr.m.compat.group.frontier}{+1.5}
\defval{tr.m.compat.group.full}{81.9}
\defval{tr.m.compat.group.fullms}{4,686}
\defval{tr.m.compat.group.ladder}{500-4000}
\defval{tr.m.compat.group.loss}{0.18}
\defval{tr.m.compat.group.ms}{3,233}
\defval{tr.m.compat.group.ni}{yes}
\defval{tr.m.compat.group.nlost}{3}
\defval{tr.m.compat.group.ops}{1.58}
\defval{tr.m.compat.group.opshi}{1.65}
\defval{tr.m.compat.group.opslo}{1.52}
\defval{tr.m.compat.group.p}{0.25}
\defval{tr.m.compat.group.risk}{0.18}
\defval{tr.m.compat.group.rr}{81.7}
\defval{tr.m.compat.group.speed}{1.45}
\defval{tr.m.compat.group.speedhi}{1.50}
\defval{tr.m.compat.group.speedlo}{1.40}
\defval{tr.m.compat.group.ub}{0.37}
\defval{tr.m.compat.groupfrac}{57}
\defval{tr.m.compat.live.lost}{0}
\defval{tr.m.compat.live.ms}{694}
\defval{tr.m.compat.live.rr}{83}
\defval{tr.m.compat.live.speed}{1.42}
\defval{tr.m.compat.live.speedhi}{1.55}
\defval{tr.m.compat.live.speedlo}{1.31}
\defval{tr.m.compat.marg.frontier}{+2.0}
\defval{tr.m.compat.marg.full}{81.9}
\defval{tr.m.compat.marg.fullms}{4,686}
\defval{tr.m.compat.marg.ladder}{250-500-4000}
\defval{tr.m.compat.marg.loss}{0.43}
\defval{tr.m.compat.marg.ms}{2,601}
\defval{tr.m.compat.marg.ni}{yes}
\defval{tr.m.compat.marg.nlost}{7}
\defval{tr.m.compat.marg.ops}{2.02}
\defval{tr.m.compat.marg.opshi}{2.12}
\defval{tr.m.compat.marg.opslo}{1.92}
\defval{tr.m.compat.marg.p}{0.02}
\defval{tr.m.compat.marg.risk}{0.43}
\defval{tr.m.compat.marg.rr}{81.5}
\defval{tr.m.compat.marg.speed}{1.80}
\defval{tr.m.compat.marg.speedhi}{1.89}
\defval{tr.m.compat.marg.speedlo}{1.72}
\defval{tr.m.compat.marg.ub}{0.68}
\defval{tr.m.compat.margfrac}{71}
\defval{tr.m.compat.orc}{4.63}
\defval{tr.m.live.compatvsratio}{0.89}
\defval{tr.m.live.compatvsratiohi}{0.96}
\defval{tr.m.live.compatvsratiolo}{0.83}
\defval{tr.m.live.fullms}{984}
\defval{tr.m.live.fullrr}{83}
\defval{tr.m.live.n}{300}
\defval{tr.m.ratio.acc}{2.34}
\defval{tr.m.ratio.fix0.ms}{26}
\defval{tr.m.ratio.fix0.rr}{49.0}
\defval{tr.m.ratio.fix1.ms}{140}
\defval{tr.m.ratio.fix1.rr}{60.0}
\defval{tr.m.ratio.fix2.ms}{548}
\defval{tr.m.ratio.fix2.rr}{69.3}
\defval{tr.m.ratio.fix3.ms}{1,582}
\defval{tr.m.ratio.fix3.rr}{76.6}
\defval{tr.m.ratio.fix4.ms}{4,590}
\defval{tr.m.ratio.fix4.rr}{81.9}
\defval{tr.m.ratio.group.frontier}{+2.4}
\defval{tr.m.ratio.group.full}{81.9}
\defval{tr.m.ratio.group.fullms}{4,590}
\defval{tr.m.ratio.group.ladder}{250-500-4000}
\defval{tr.m.ratio.group.loss}{0.31}
\defval{tr.m.ratio.group.ms}{3,057}
\defval{tr.m.ratio.group.ni}{yes}
\defval{tr.m.ratio.group.nlost}{6}
\defval{tr.m.ratio.group.ops}{1.52}
\defval{tr.m.ratio.group.opshi}{1.58}
\defval{tr.m.ratio.group.opslo}{1.46}
\defval{tr.m.ratio.group.p}{0.12}
\defval{tr.m.ratio.group.risk}{0.37}
\defval{tr.m.ratio.group.rr}{81.6}
\defval{tr.m.ratio.group.speed}{1.50}
\defval{tr.m.ratio.group.speedhi}{1.56}
\defval{tr.m.ratio.group.speedlo}{1.45}
\defval{tr.m.ratio.group.ub}{0.62}
\defval{tr.m.ratio.groupfrac}{64}
\defval{tr.m.ratio.live.lost}{1}
\defval{tr.m.ratio.live.ms}{621}
\defval{tr.m.ratio.live.rr}{83}
\defval{tr.m.ratio.live.speed}{1.59}
\defval{tr.m.ratio.live.speedhi}{1.74}
\defval{tr.m.ratio.live.speedlo}{1.46}
\defval{tr.m.ratio.marg.frontier}{+2.5}
\defval{tr.m.ratio.marg.full}{81.9}
\defval{tr.m.ratio.marg.fullms}{4,590}
\defval{tr.m.ratio.marg.ladder}{x4}
\defval{tr.m.ratio.marg.loss}{0.62}
\defval{tr.m.ratio.marg.ms}{2,804}
\defval{tr.m.ratio.marg.ni}{yes}
\defval{tr.m.ratio.marg.nlost}{10}
\defval{tr.m.ratio.marg.ops}{1.78}
\defval{tr.m.ratio.marg.opshi}{1.86}
\defval{tr.m.ratio.marg.opslo}{1.70}
\defval{tr.m.ratio.marg.p}{0.002}
\defval{tr.m.ratio.marg.risk}{0.62}
\defval{tr.m.ratio.marg.rr}{81.3}
\defval{tr.m.ratio.marg.speed}{1.64}
\defval{tr.m.ratio.marg.speedhi}{1.71}
\defval{tr.m.ratio.marg.speedlo}{1.57}
\defval{tr.m.ratio.marg.ub}{0.99}
\defval{tr.m.ratio.margfrac}{70}
\defval{tr.m.ratio.orc}{4.05}
\defval{tr.m.unsolv.pairs}{17}
\defval{tr.m.unsolv.time}{18}
\defval{tr.th.compat.acc}{3.22}
\defval{tr.th.compat.fix0.ms}{194}
\defval{tr.th.compat.fix0.rr}{76.6}
\defval{tr.th.compat.fix1.ms}{327}
\defval{tr.th.compat.fix1.rr}{81.1}
\defval{tr.th.compat.fix2.ms}{662}
\defval{tr.th.compat.fix2.rr}{85.4}
\defval{tr.th.compat.fix3.ms}{1,598}
\defval{tr.th.compat.fix3.rr}{90.4}
\defval{tr.th.compat.fix4.ms}{4,187}
\defval{tr.th.compat.fix4.rr}{92.9}
\defval{tr.th.compat.group.frontier}{+1.5}
\defval{tr.th.compat.group.full}{92.9}
\defval{tr.th.compat.group.fullms}{4,187}
\defval{tr.th.compat.group.ladder}{250-4000}
\defval{tr.th.compat.group.loss}{0.10}
\defval{tr.th.compat.group.ms}{2,596}
\defval{tr.th.compat.group.ni}{yes}
\defval{tr.th.compat.group.nlost}{2}
\defval{tr.th.compat.group.ops}{1.70}
\defval{tr.th.compat.group.opshi}{1.77}
\defval{tr.th.compat.group.opslo}{1.63}
\defval{tr.th.compat.group.p}{0.50}
\defval{tr.th.compat.group.risk}{0.10}
\defval{tr.th.compat.group.rr}{92.8}
\defval{tr.th.compat.group.speed}{1.61}
\defval{tr.th.compat.group.speedhi}{1.67}
\defval{tr.th.compat.group.speedlo}{1.56}
\defval{tr.th.compat.group.ub}{0.20}
\defval{tr.th.compat.groupfrac}{50}
\defval{tr.th.compat.live.lost}{1}
\defval{tr.th.compat.live.ms}{585}
\defval{tr.th.compat.live.rr}{93}
\defval{tr.th.compat.live.speed}{1.64}
\defval{tr.th.compat.live.speedhi}{1.80}
\defval{tr.th.compat.live.speedlo}{1.50}
\defval{tr.th.compat.marg.frontier}{+1.8}
\defval{tr.th.compat.marg.full}{92.9}
\defval{tr.th.compat.marg.fullms}{4,187}
\defval{tr.th.compat.marg.ladder}{250-500-4000}
\defval{tr.th.compat.marg.loss}{0.35}
\defval{tr.th.compat.marg.ms}{1,933}
\defval{tr.th.compat.marg.ni}{yes}
\defval{tr.th.compat.marg.nlost}{7}
\defval{tr.th.compat.marg.ops}{2.48}
\defval{tr.th.compat.marg.opshi}{2.63}
\defval{tr.th.compat.marg.opslo}{2.34}
\defval{tr.th.compat.marg.p}{0.02}
\defval{tr.th.compat.marg.risk}{0.35}
\defval{tr.th.compat.marg.rr}{92.6}
\defval{tr.th.compat.marg.speed}{2.17}
\defval{tr.th.compat.marg.speedhi}{2.28}
\defval{tr.th.compat.marg.speedlo}{2.06}
\defval{tr.th.compat.marg.ub}{0.56}
\defval{tr.th.compat.margfrac}{67}
\defval{tr.th.compat.orc}{4.37}
\defval{tr.th.live.compatvsratio}{0.98}
\defval{tr.th.live.compatvsratiohi}{1.05}
\defval{tr.th.live.compatvsratiolo}{0.91}
\defval{tr.th.live.fullms}{958}
\defval{tr.th.live.fullrr}{93}
\defval{tr.th.live.n}{300}
\defval{tr.th.ratio.acc}{3.83}
\defval{tr.th.ratio.fix0.ms}{24}
\defval{tr.th.ratio.fix0.rr}{57.3}
\defval{tr.th.ratio.fix1.ms}{151}
\defval{tr.th.ratio.fix1.rr}{70.9}
\defval{tr.th.ratio.fix2.ms}{568}
\defval{tr.th.ratio.fix2.rr}{82.1}
\defval{tr.th.ratio.fix3.ms}{1,541}
\defval{tr.th.ratio.fix3.rr}{89.8}
\defval{tr.th.ratio.fix4.ms}{4,132}
\defval{tr.th.ratio.fix4.rr}{92.9}
\defval{tr.th.ratio.group.frontier}{+2.0}
\defval{tr.th.ratio.group.full}{92.9}
\defval{tr.th.ratio.group.fullms}{4,132}
\defval{tr.th.ratio.group.ladder}{x4}
\defval{tr.th.ratio.group.loss}{0.05}
\defval{tr.th.ratio.group.ms}{2,440}
\defval{tr.th.ratio.group.ni}{yes}
\defval{tr.th.ratio.group.nlost}{1}
\defval{tr.th.ratio.group.ops}{1.88}
\defval{tr.th.ratio.group.opshi}{1.97}
\defval{tr.th.ratio.group.opslo}{1.80}
\defval{tr.th.ratio.group.p}{1.00}
\defval{tr.th.ratio.group.risk}{0.05}
\defval{tr.th.ratio.group.rr}{92.9}
\defval{tr.th.ratio.group.speed}{1.69}
\defval{tr.th.ratio.group.speedhi}{1.77}
\defval{tr.th.ratio.group.speedlo}{1.63}
\defval{tr.th.ratio.group.ub}{0.15}
\defval{tr.th.ratio.groupfrac}{44}
\defval{tr.th.ratio.live.lost}{0}
\defval{tr.th.ratio.live.ms}{573}
\defval{tr.th.ratio.live.rr}{93}
\defval{tr.th.ratio.live.speed}{1.67}
\defval{tr.th.ratio.live.speedhi}{1.87}
\defval{tr.th.ratio.live.speedlo}{1.52}
\defval{tr.th.ratio.marg.frontier}{+2.3}
\defval{tr.th.ratio.marg.full}{92.9}
\defval{tr.th.ratio.marg.fullms}{4,132}
\defval{tr.th.ratio.marg.ladder}{x4}
\defval{tr.th.ratio.marg.loss}{0.30}
\defval{tr.th.ratio.marg.ms}{1,997}
\defval{tr.th.ratio.marg.ni}{yes}
\defval{tr.th.ratio.marg.nlost}{6}
\defval{tr.th.ratio.marg.ops}{2.29}
\defval{tr.th.ratio.marg.opshi}{2.42}
\defval{tr.th.ratio.marg.opslo}{2.17}
\defval{tr.th.ratio.marg.p}{0.03}
\defval{tr.th.ratio.marg.risk}{0.30}
\defval{tr.th.ratio.marg.rr}{92.6}
\defval{tr.th.ratio.marg.speed}{2.07}
\defval{tr.th.ratio.marg.speedhi}{2.18}
\defval{tr.th.ratio.marg.speedlo}{1.97}
\defval{tr.th.ratio.marg.ub}{0.51}
\defval{tr.th.ratio.margfrac}{54}
\defval{tr.th.ratio.orc}{5.78}
\defval{tr.th.unsolv.pairs}{7}
\defval{tr.th.unsolv.time}{8}
\defval{tr.tl.compat.acc}{1.26}
\defval{tr.tl.compat.fix0.ms}{154}
\defval{tr.tl.compat.fix0.rr}{25.0}
\defval{tr.tl.compat.fix1.ms}{311}
\defval{tr.tl.compat.fix1.rr}{30.6}
\defval{tr.tl.compat.fix2.ms}{648}
\defval{tr.tl.compat.fix2.rr}{36.5}
\defval{tr.tl.compat.fix3.ms}{1,587}
\defval{tr.tl.compat.fix3.rr}{44.4}
\defval{tr.tl.compat.fix4.ms}{4,613}
\defval{tr.tl.compat.fix4.rr}{51.8}
\defval{tr.tl.compat.group.frontier}{+0.1}
\defval{tr.tl.compat.group.full}{51.8}
\defval{tr.tl.compat.group.fullms}{4,613}
\defval{tr.tl.compat.group.ladder}{250-4000}
\defval{tr.tl.compat.group.loss}{0.00}
\defval{tr.tl.compat.group.ms}{4,568}
\defval{tr.tl.compat.group.ni}{yes}
\defval{tr.tl.compat.group.nlost}{0}
\defval{tr.tl.compat.group.ops}{1.04}
\defval{tr.tl.compat.group.opshi}{1.06}
\defval{tr.tl.compat.group.opslo}{1.03}
\defval{tr.tl.compat.group.p}{1.00}
\defval{tr.tl.compat.group.risk}{0.00}
\defval{tr.tl.compat.group.rr}{51.8}
\defval{tr.tl.compat.group.speed}{1.01}
\defval{tr.tl.compat.group.speedhi}{1.03}
\defval{tr.tl.compat.group.speedlo}{1.00}
\defval{tr.tl.compat.group.ub}{0.00}
\defval{tr.tl.compat.groupfrac}{80}
\defval{tr.tl.compat.live.lost}{0}
\defval{tr.tl.compat.live.ms}{1,034}
\defval{tr.tl.compat.live.rr}{56}
\defval{tr.tl.compat.live.speed}{1.00}
\defval{tr.tl.compat.live.speedhi}{1.02}
\defval{tr.tl.compat.live.speedlo}{0.98}
\defval{tr.tl.compat.marg.frontier}{\ensuremath{-}0.4}
\defval{tr.tl.compat.marg.full}{51.8}
\defval{tr.tl.compat.marg.fullms}{4,613}
\defval{tr.tl.compat.marg.ladder}{250-500-4000}
\defval{tr.tl.compat.marg.loss}{0.77}
\defval{tr.tl.compat.marg.ms}{4,454}
\defval{tr.tl.compat.marg.ni}{yes}
\defval{tr.tl.compat.marg.nlost}{5}
\defval{tr.tl.compat.marg.ops}{1.13}
\defval{tr.tl.compat.marg.opshi}{1.17}
\defval{tr.tl.compat.marg.opslo}{1.10}
\defval{tr.tl.compat.marg.p}{0.06}
\defval{tr.tl.compat.marg.risk}{0.77}
\defval{tr.tl.compat.marg.rr}{51.0}
\defval{tr.tl.compat.marg.speed}{1.04}
\defval{tr.tl.compat.marg.speedhi}{1.07}
\defval{tr.tl.compat.marg.speedlo}{1.01}
\defval{tr.tl.compat.marg.ub}{1.39}
\defval{tr.tl.compat.margfrac}{82}
\defval{tr.tl.compat.orc}{3.32}
\defval{tr.tl.live.compatvsratio}{1.04}
\defval{tr.tl.live.compatvsratiohi}{1.07}
\defval{tr.tl.live.compatvsratiolo}{1.02}
\defval{tr.tl.live.fullms}{1,030}
\defval{tr.tl.live.fullrr}{56}
\defval{tr.tl.live.n}{300}
\defval{tr.tl.ratio.acc}{1.30}
\defval{tr.tl.ratio.fix0.ms}{11}
\defval{tr.tl.ratio.fix0.rr}{13.4}
\defval{tr.tl.ratio.fix1.ms}{83}
\defval{tr.tl.ratio.fix1.rr}{23.2}
\defval{tr.tl.ratio.fix2.ms}{463}
\defval{tr.tl.ratio.fix2.rr}{34.0}
\defval{tr.tl.ratio.fix3.ms}{1,518}
\defval{tr.tl.ratio.fix3.rr}{46.8}
\defval{tr.tl.ratio.fix4.ms}{4,545}
\defval{tr.tl.ratio.fix4.rr}{51.8}
\defval{tr.tl.ratio.group.frontier}{+0.0}
\defval{tr.tl.ratio.group.full}{51.8}
\defval{tr.tl.ratio.group.fullms}{4,545}
\defval{tr.tl.ratio.group.ladder}{x4}
\defval{tr.tl.ratio.group.loss}{0.00}
\defval{tr.tl.ratio.group.ms}{4,700}
\defval{tr.tl.ratio.group.ni}{yes}
\defval{tr.tl.ratio.group.nlost}{0}
\defval{tr.tl.ratio.group.ops}{1.05}
\defval{tr.tl.ratio.group.opshi}{1.07}
\defval{tr.tl.ratio.group.opslo}{1.03}
\defval{tr.tl.ratio.group.p}{1.00}
\defval{tr.tl.ratio.group.risk}{0.00}
\defval{tr.tl.ratio.group.rr}{51.8}
\defval{tr.tl.ratio.group.speed}{0.97}
\defval{tr.tl.ratio.group.speedhi}{0.99}
\defval{tr.tl.ratio.group.speedlo}{0.95}
\defval{tr.tl.ratio.group.ub}{0.00}
\defval{tr.tl.ratio.groupfrac}{74}
\defval{tr.tl.ratio.live.lost}{0}
\defval{tr.tl.ratio.live.ms}{1,080}
\defval{tr.tl.ratio.live.rr}{56}
\defval{tr.tl.ratio.live.speed}{0.95}
\defval{tr.tl.ratio.live.speedhi}{0.98}
\defval{tr.tl.ratio.live.speedlo}{0.93}
\defval{tr.tl.ratio.marg.frontier}{+0.0}
\defval{tr.tl.ratio.marg.full}{51.8}
\defval{tr.tl.ratio.marg.fullms}{4,545}
\defval{tr.tl.ratio.marg.ladder}{x4}
\defval{tr.tl.ratio.marg.loss}{0.00}
\defval{tr.tl.ratio.marg.ms}{4,569}
\defval{tr.tl.ratio.marg.ni}{yes}
\defval{tr.tl.ratio.marg.nlost}{0}
\defval{tr.tl.ratio.marg.ops}{1.08}
\defval{tr.tl.ratio.marg.opshi}{1.11}
\defval{tr.tl.ratio.marg.opslo}{1.05}
\defval{tr.tl.ratio.marg.p}{1.00}
\defval{tr.tl.ratio.marg.risk}{0.00}
\defval{tr.tl.ratio.marg.rr}{51.8}
\defval{tr.tl.ratio.marg.speed}{0.99}
\defval{tr.tl.ratio.marg.speedhi}{1.02}
\defval{tr.tl.ratio.marg.speedlo}{0.97}
\defval{tr.tl.ratio.marg.ub}{0.00}
\defval{tr.tl.ratio.margfrac}{76}
\defval{tr.tl.ratio.orc}{4.26}
\defval{tr.tl.unsolv.pairs}{47}
\defval{tr.tl.unsolv.time}{49}
\defval{v2_indoor_fcgf.n.cal}{1,331}
\defval{v2_indoor_fcgf.n.fit}{1,000}
\defval{v2_indoor_fpfh.n.cal}{3,000}
\defval{v2_indoor_fpfh.n.fit}{1,000}
\defval{v2_kitti_fcgf.n.cal}{1,107}
\defval{v2_kitti_fcgf.n.fit}{300}
\defval{v2_kitti_fpfh.n.cal}{1,238}
\defval{v2_kitti_fpfh.n.fit}{300}
\defval{v3.acct.maxdiff.group}{0.02}
\defval{v3.acct.maxdiff.marg}{0.11}
\defval{v3.gate.live.overhead.max}{48}
\defval{v3.gate.live.overhead.min}{40}
\defval{v3.lat.p99.max}{32}
\defval{v3.lat.p99.where}{TurboReg on KITTI odometry}
\defval{v3.live.min}{0.96}
\defval{v3.live.min.pct}{4}
\defval{v3.live.min.where}{SC$^2$-PCR on the held-out scenes at low overlap}
\defval{v3.liveall.min}{0.96}
\defval{v3.liveall.min.pct}{4}
\defval{v3.liveall.min.where}{SC$^2$-PCR on the held-out scenes at low overlap}
\defval{v3.marg.risk.max}{1.17}
\defval{v3.mc.bh.compat.group.full}{85.7}
\defval{v3.mc.bh.compat.group.fullms}{8,017}
\defval{v3.mc.bh.compat.group.gated}{6}
\defval{v3.mc.bh.compat.group.ladder}{500-4000}
\defval{v3.mc.bh.compat.group.loss}{0.38}
\defval{v3.mc.bh.compat.group.ms}{3,098}
\defval{v3.mc.bh.compat.group.ni}{yes}
\defval{v3.mc.bh.compat.group.nlost}{10}
\defval{v3.mc.bh.compat.group.ops}{2.19}
\defval{v3.mc.bh.compat.group.p}{0.04}
\defval{v3.mc.bh.compat.group.risk}{0.48}
\defval{v3.mc.bh.compat.group.rr}{85.3}
\defval{v3.mc.bh.compat.group.speed}{2.59}
\defval{v3.mc.bh.compat.group.ub}{0.67}
\defval{v3.mc.bh.compat.live.agree}{100}
\defval{v3.mc.bh.compat.live.lost}{3}
\defval{v3.mc.bh.compat.live.ms}{1,632}
\defval{v3.mc.bh.compat.live.speed}{2.52}
\defval{v3.mc.bh.compat.live.speedhi}{2.96}
\defval{v3.mc.bh.compat.live.speedlo}{2.19}
\defval{v3.mc.bh.compat.live.vs2}{1.48}
\defval{v3.mc.bh.compat.live.vs2hi}{1.64}
\defval{v3.mc.bh.compat.live.vs2lo}{1.34}
\defval{v3.mc.bh.compat.marg.full}{85.7}
\defval{v3.mc.bh.compat.marg.fullms}{8,017}
\defval{v3.mc.bh.compat.marg.gated}{1}
\defval{v3.mc.bh.compat.marg.ladder}{500-4000}
\defval{v3.mc.bh.compat.marg.loss}{0.53}
\defval{v3.mc.bh.compat.marg.ms}{2,442}
\defval{v3.mc.bh.compat.marg.ni}{yes}
\defval{v3.mc.bh.compat.marg.nlost}{13}
\defval{v3.mc.bh.compat.marg.ops}{2.81}
\defval{v3.mc.bh.compat.marg.p}{0.007}
\defval{v3.mc.bh.compat.marg.risk}{0.62}
\defval{v3.mc.bh.compat.marg.rr}{85.2}
\defval{v3.mc.bh.compat.marg.speed}{3.28}
\defval{v3.mc.bh.compat.marg.ub}{0.81}
\defval{v3.mc.bh.ratio.group.full}{85.7}
\defval{v3.mc.bh.ratio.group.fullms}{8,017}
\defval{v3.mc.bh.ratio.group.gated}{13}
\defval{v3.mc.bh.ratio.group.ladder}{500-4000}
\defval{v3.mc.bh.ratio.group.loss}{0.00}
\defval{v3.mc.bh.ratio.group.ms}{4,391}
\defval{v3.mc.bh.ratio.group.ni}{yes}
\defval{v3.mc.bh.ratio.group.nlost}{1}
\defval{v3.mc.bh.ratio.group.ops}{1.52}
\defval{v3.mc.bh.ratio.group.p}{1.00}
\defval{v3.mc.bh.ratio.group.risk}{0.05}
\defval{v3.mc.bh.ratio.group.rr}{85.7}
\defval{v3.mc.bh.ratio.group.speed}{1.83}
\defval{v3.mc.bh.ratio.group.ub}{0.10}
\defval{v3.mc.bh.ratio.marg.full}{85.7}
\defval{v3.mc.bh.ratio.marg.fullms}{8,017}
\defval{v3.mc.bh.ratio.marg.gated}{36}
\defval{v3.mc.bh.ratio.marg.ladder}{250-2000-4000}
\defval{v3.mc.bh.ratio.marg.loss}{0.24}
\defval{v3.mc.bh.ratio.marg.ms}{3,553}
\defval{v3.mc.bh.ratio.marg.ni}{yes}
\defval{v3.mc.bh.ratio.marg.nlost}{7}
\defval{v3.mc.bh.ratio.marg.ops}{1.91}
\defval{v3.mc.bh.ratio.marg.p}{0.18}
\defval{v3.mc.bh.ratio.marg.risk}{0.33}
\defval{v3.mc.bh.ratio.marg.rr}{85.5}
\defval{v3.mc.bh.ratio.marg.speed}{2.26}
\defval{v3.mc.bh.ratio.marg.ub}{0.48}
\defval{v3.mc.bl.compat.group.full}{43.5}
\defval{v3.mc.bl.compat.group.fullms}{6,023}
\defval{v3.mc.bl.compat.group.gated}{16}
\defval{v3.mc.bl.compat.group.ladder}{500-4000}
\defval{v3.mc.bl.compat.group.loss}{0.11}
\defval{v3.mc.bl.compat.group.ms}{5,663}
\defval{v3.mc.bl.compat.group.ni}{yes}
\defval{v3.mc.bl.compat.group.nlost}{1}
\defval{v3.mc.bl.compat.group.ops}{1.08}
\defval{v3.mc.bl.compat.group.p}{1.00}
\defval{v3.mc.bl.compat.group.risk}{0.11}
\defval{v3.mc.bl.compat.group.rr}{43.4}
\defval{v3.mc.bl.compat.group.speed}{1.06}
\defval{v3.mc.bl.compat.group.ub}{0.33}
\defval{v3.mc.bl.compat.live.agree}{100}
\defval{v3.mc.bl.compat.live.lost}{1}
\defval{v3.mc.bl.compat.live.ms}{2,843}
\defval{v3.mc.bl.compat.live.speed}{1.07}
\defval{v3.mc.bl.compat.live.speedhi}{1.11}
\defval{v3.mc.bl.compat.live.speedlo}{1.03}
\defval{v3.mc.bl.compat.live.vs2}{1.06}
\defval{v3.mc.bl.compat.live.vs2hi}{1.10}
\defval{v3.mc.bl.compat.live.vs2lo}{1.03}
\defval{v3.mc.bl.compat.marg.full}{43.5}
\defval{v3.mc.bl.compat.marg.fullms}{6,023}
\defval{v3.mc.bl.compat.marg.gated}{5}
\defval{v3.mc.bl.compat.marg.ladder}{500-4000}
\defval{v3.mc.bl.compat.marg.loss}{0.33}
\defval{v3.mc.bl.compat.marg.ms}{5,167}
\defval{v3.mc.bl.compat.marg.ni}{yes}
\defval{v3.mc.bl.compat.marg.nlost}{4}
\defval{v3.mc.bl.compat.marg.ops}{1.19}
\defval{v3.mc.bl.compat.marg.p}{0.38}
\defval{v3.mc.bl.compat.marg.risk}{0.44}
\defval{v3.mc.bl.compat.marg.rr}{43.2}
\defval{v3.mc.bl.compat.marg.speed}{1.17}
\defval{v3.mc.bl.compat.marg.ub}{0.77}
\defval{v3.mc.bl.ratio.group.full}{43.5}
\defval{v3.mc.bl.ratio.group.fullms}{6,023}
\defval{v3.mc.bl.ratio.group.gated}{29}
\defval{v3.mc.bl.ratio.group.ladder}{500-4000}
\defval{v3.mc.bl.ratio.group.loss}{0.00}
\defval{v3.mc.bl.ratio.group.ms}{5,929}
\defval{v3.mc.bl.ratio.group.ni}{yes}
\defval{v3.mc.bl.ratio.group.nlost}{0}
\defval{v3.mc.bl.ratio.group.ops}{1.02}
\defval{v3.mc.bl.ratio.group.p}{1.00}
\defval{v3.mc.bl.ratio.group.risk}{0.00}
\defval{v3.mc.bl.ratio.group.rr}{43.5}
\defval{v3.mc.bl.ratio.group.speed}{1.02}
\defval{v3.mc.bl.ratio.group.ub}{0.00}
\defval{v3.mc.bl.ratio.marg.full}{43.5}
\defval{v3.mc.bl.ratio.marg.fullms}{6,023}
\defval{v3.mc.bl.ratio.marg.gated}{83}
\defval{v3.mc.bl.ratio.marg.ladder}{250-2000-4000}
\defval{v3.mc.bl.ratio.marg.loss}{0.00}
\defval{v3.mc.bl.ratio.marg.ms}{5,844}
\defval{v3.mc.bl.ratio.marg.ni}{yes}
\defval{v3.mc.bl.ratio.marg.nlost}{0}
\defval{v3.mc.bl.ratio.marg.ops}{1.04}
\defval{v3.mc.bl.ratio.marg.p}{1.00}
\defval{v3.mc.bl.ratio.marg.risk}{0.00}
\defval{v3.mc.bl.ratio.marg.rr}{43.5}
\defval{v3.mc.bl.ratio.marg.speed}{1.03}
\defval{v3.mc.bl.ratio.marg.ub}{0.00}
\defval{v3.mc.fki.compat.group.full}{93.2}
\defval{v3.mc.fki.compat.group.fullms}{15,863}
\defval{v3.mc.fki.compat.group.gated}{0}
\defval{v3.mc.fki.compat.group.ladder}{full}
\defval{v3.mc.fki.compat.group.loss}{0.00}
\defval{v3.mc.fki.compat.group.ms}{15,863}
\defval{v3.mc.fki.compat.group.ni}{yes}
\defval{v3.mc.fki.compat.group.nlost}{0}
\defval{v3.mc.fki.compat.group.ops}{1.00}
\defval{v3.mc.fki.compat.group.p}{1.00}
\defval{v3.mc.fki.compat.group.risk}{0.00}
\defval{v3.mc.fki.compat.group.rr}{93.2}
\defval{v3.mc.fki.compat.group.speed}{1.00}
\defval{v3.mc.fki.compat.group.ub}{0.00}
\defval{v3.mc.fki.compat.marg.full}{93.2}
\defval{v3.mc.fki.compat.marg.fullms}{15,863}
\defval{v3.mc.fki.compat.marg.gated}{0}
\defval{v3.mc.fki.compat.marg.ladder}{full}
\defval{v3.mc.fki.compat.marg.loss}{0.00}
\defval{v3.mc.fki.compat.marg.ms}{15,863}
\defval{v3.mc.fki.compat.marg.ni}{yes}
\defval{v3.mc.fki.compat.marg.nlost}{0}
\defval{v3.mc.fki.compat.marg.ops}{1.00}
\defval{v3.mc.fki.compat.marg.p}{1.00}
\defval{v3.mc.fki.compat.marg.risk}{0.00}
\defval{v3.mc.fki.compat.marg.rr}{93.2}
\defval{v3.mc.fki.compat.marg.speed}{1.00}
\defval{v3.mc.fki.compat.marg.ub}{0.00}
\defval{v3.mc.fki.ratio.group.full}{93.2}
\defval{v3.mc.fki.ratio.group.fullms}{15,863}
\defval{v3.mc.fki.ratio.group.gated}{0}
\defval{v3.mc.fki.ratio.group.ladder}{full}
\defval{v3.mc.fki.ratio.group.loss}{0.00}
\defval{v3.mc.fki.ratio.group.ms}{15,863}
\defval{v3.mc.fki.ratio.group.ni}{yes}
\defval{v3.mc.fki.ratio.group.nlost}{0}
\defval{v3.mc.fki.ratio.group.ops}{1.00}
\defval{v3.mc.fki.ratio.group.p}{1.00}
\defval{v3.mc.fki.ratio.group.risk}{0.00}
\defval{v3.mc.fki.ratio.group.rr}{93.2}
\defval{v3.mc.fki.ratio.group.speed}{1.00}
\defval{v3.mc.fki.ratio.group.ub}{0.00}
\defval{v3.mc.fki.ratio.marg.full}{93.2}
\defval{v3.mc.fki.ratio.marg.fullms}{15,863}
\defval{v3.mc.fki.ratio.marg.gated}{0}
\defval{v3.mc.fki.ratio.marg.ladder}{full}
\defval{v3.mc.fki.ratio.marg.loss}{0.00}
\defval{v3.mc.fki.ratio.marg.ms}{15,863}
\defval{v3.mc.fki.ratio.marg.ni}{yes}
\defval{v3.mc.fki.ratio.marg.nlost}{0}
\defval{v3.mc.fki.ratio.marg.ops}{1.00}
\defval{v3.mc.fki.ratio.marg.p}{1.00}
\defval{v3.mc.fki.ratio.marg.risk}{0.00}
\defval{v3.mc.fki.ratio.marg.rr}{93.2}
\defval{v3.mc.fki.ratio.marg.speed}{1.00}
\defval{v3.mc.fki.ratio.marg.ub}{0.00}
\defval{v3.mc.fkr.compat.group.full}{89.7}
\defval{v3.mc.fkr.compat.group.fullms}{21,613}
\defval{v3.mc.fkr.compat.group.gated}{0}
\defval{v3.mc.fkr.compat.group.ladder}{full}
\defval{v3.mc.fkr.compat.group.loss}{0.00}
\defval{v3.mc.fkr.compat.group.ms}{21,613}
\defval{v3.mc.fkr.compat.group.ni}{yes}
\defval{v3.mc.fkr.compat.group.nlost}{0}
\defval{v3.mc.fkr.compat.group.ops}{1.00}
\defval{v3.mc.fkr.compat.group.p}{1.00}
\defval{v3.mc.fkr.compat.group.risk}{0.00}
\defval{v3.mc.fkr.compat.group.rr}{89.7}
\defval{v3.mc.fkr.compat.group.speed}{1.00}
\defval{v3.mc.fkr.compat.group.ub}{0.00}
\defval{v3.mc.fkr.compat.marg.full}{89.7}
\defval{v3.mc.fkr.compat.marg.fullms}{21,613}
\defval{v3.mc.fkr.compat.marg.gated}{0}
\defval{v3.mc.fkr.compat.marg.ladder}{full}
\defval{v3.mc.fkr.compat.marg.loss}{0.00}
\defval{v3.mc.fkr.compat.marg.ms}{21,613}
\defval{v3.mc.fkr.compat.marg.ni}{yes}
\defval{v3.mc.fkr.compat.marg.nlost}{0}
\defval{v3.mc.fkr.compat.marg.ops}{1.00}
\defval{v3.mc.fkr.compat.marg.p}{1.00}
\defval{v3.mc.fkr.compat.marg.risk}{0.00}
\defval{v3.mc.fkr.compat.marg.rr}{89.7}
\defval{v3.mc.fkr.compat.marg.speed}{1.00}
\defval{v3.mc.fkr.compat.marg.ub}{0.00}
\defval{v3.mc.fkr.ratio.group.full}{89.7}
\defval{v3.mc.fkr.ratio.group.fullms}{21,613}
\defval{v3.mc.fkr.ratio.group.gated}{0}
\defval{v3.mc.fkr.ratio.group.ladder}{full}
\defval{v3.mc.fkr.ratio.group.loss}{0.00}
\defval{v3.mc.fkr.ratio.group.ms}{21,613}
\defval{v3.mc.fkr.ratio.group.ni}{yes}
\defval{v3.mc.fkr.ratio.group.nlost}{0}
\defval{v3.mc.fkr.ratio.group.ops}{1.00}
\defval{v3.mc.fkr.ratio.group.p}{1.00}
\defval{v3.mc.fkr.ratio.group.risk}{0.00}
\defval{v3.mc.fkr.ratio.group.rr}{89.7}
\defval{v3.mc.fkr.ratio.group.speed}{1.00}
\defval{v3.mc.fkr.ratio.group.ub}{0.00}
\defval{v3.mc.fkr.ratio.marg.full}{89.7}
\defval{v3.mc.fkr.ratio.marg.fullms}{21,613}
\defval{v3.mc.fkr.ratio.marg.gated}{0}
\defval{v3.mc.fkr.ratio.marg.ladder}{full}
\defval{v3.mc.fkr.ratio.marg.loss}{0.00}
\defval{v3.mc.fkr.ratio.marg.ms}{21,613}
\defval{v3.mc.fkr.ratio.marg.ni}{yes}
\defval{v3.mc.fkr.ratio.marg.nlost}{0}
\defval{v3.mc.fkr.ratio.marg.ops}{1.00}
\defval{v3.mc.fkr.ratio.marg.p}{1.00}
\defval{v3.mc.fkr.ratio.marg.risk}{0.00}
\defval{v3.mc.fkr.ratio.marg.rr}{89.7}
\defval{v3.mc.fkr.ratio.marg.speed}{1.00}
\defval{v3.mc.fkr.ratio.marg.ub}{0.00}
\defval{v3.mc.flo.compat.group.full}{59.4}
\defval{v3.mc.flo.compat.group.fullms}{10,920}
\defval{v3.mc.flo.compat.group.gated}{40}
\defval{v3.mc.flo.compat.group.ladder}{500-4000}
\defval{v3.mc.flo.compat.group.loss}{0.06}
\defval{v3.mc.flo.compat.group.ms}{10,003}
\defval{v3.mc.flo.compat.group.ni}{yes}
\defval{v3.mc.flo.compat.group.nlost}{2}
\defval{v3.mc.flo.compat.group.ops}{1.10}
\defval{v3.mc.flo.compat.group.p}{1.00}
\defval{v3.mc.flo.compat.group.risk}{0.11}
\defval{v3.mc.flo.compat.group.rr}{59.3}
\defval{v3.mc.flo.compat.group.speed}{1.09}
\defval{v3.mc.flo.compat.group.ub}{0.22}
\defval{v3.mc.flo.compat.live.agree}{100}
\defval{v3.mc.flo.compat.live.lost}{0}
\defval{v3.mc.flo.compat.live.ms}{3,855}
\defval{v3.mc.flo.compat.live.speed}{1.06}
\defval{v3.mc.flo.compat.live.speedhi}{1.09}
\defval{v3.mc.flo.compat.live.speedlo}{1.03}
\defval{v3.mc.flo.compat.live.vs2}{0.94}
\defval{v3.mc.flo.compat.live.vs2hi}{0.97}
\defval{v3.mc.flo.compat.live.vs2lo}{0.90}
\defval{v3.mc.flo.compat.marg.full}{59.4}
\defval{v3.mc.flo.compat.marg.fullms}{10,920}
\defval{v3.mc.flo.compat.marg.gated}{0}
\defval{v3.mc.flo.compat.marg.ladder}{500-4000}
\defval{v3.mc.flo.compat.marg.loss}{0.51}
\defval{v3.mc.flo.compat.marg.ms}{6,532}
\defval{v3.mc.flo.compat.marg.ni}{yes}
\defval{v3.mc.flo.compat.marg.nlost}{15}
\defval{v3.mc.flo.compat.marg.ops}{1.59}
\defval{v3.mc.flo.compat.marg.p}{0.08}
\defval{v3.mc.flo.compat.marg.risk}{0.84}
\defval{v3.mc.flo.compat.marg.rr}{58.9}
\defval{v3.mc.flo.compat.marg.speed}{1.67}
\defval{v3.mc.flo.compat.marg.ub}{0.90}
\defval{v3.mc.flo.ratio.group.full}{59.4}
\defval{v3.mc.flo.ratio.group.fullms}{10,920}
\defval{v3.mc.flo.ratio.group.gated}{70}
\defval{v3.mc.flo.ratio.group.ladder}{500-4000}
\defval{v3.mc.flo.ratio.group.loss}{0.00}
\defval{v3.mc.flo.ratio.group.ms}{10,648}
\defval{v3.mc.flo.ratio.group.ni}{yes}
\defval{v3.mc.flo.ratio.group.nlost}{0}
\defval{v3.mc.flo.ratio.group.ops}{1.02}
\defval{v3.mc.flo.ratio.group.p}{1.00}
\defval{v3.mc.flo.ratio.group.risk}{0.00}
\defval{v3.mc.flo.ratio.group.rr}{59.4}
\defval{v3.mc.flo.ratio.group.speed}{1.03}
\defval{v3.mc.flo.ratio.group.ub}{0.00}
\defval{v3.mc.flo.ratio.marg.full}{59.4}
\defval{v3.mc.flo.ratio.marg.fullms}{10,920}
\defval{v3.mc.flo.ratio.marg.gated}{0}
\defval{v3.mc.flo.ratio.marg.ladder}{500-4000}
\defval{v3.mc.flo.ratio.marg.loss}{0.67}
\defval{v3.mc.flo.ratio.marg.ms}{7,959}
\defval{v3.mc.flo.ratio.marg.ni}{yes}
\defval{v3.mc.flo.ratio.marg.nlost}{15}
\defval{v3.mc.flo.ratio.marg.ops}{1.28}
\defval{v3.mc.flo.ratio.marg.p}{0.008}
\defval{v3.mc.flo.ratio.marg.risk}{0.84}
\defval{v3.mc.flo.ratio.marg.rr}{58.7}
\defval{v3.mc.flo.ratio.marg.speed}{1.37}
\defval{v3.mc.flo.ratio.marg.ub}{1.07}
\defval{v3.mc.fm.compat.group.full}{92.4}
\defval{v3.mc.fm.compat.group.fullms}{12,819}
\defval{v3.mc.fm.compat.group.gated}{64}
\defval{v3.mc.fm.compat.group.ladder}{500-4000}
\defval{v3.mc.fm.compat.group.loss}{0.12}
\defval{v3.mc.fm.compat.group.ms}{12,059}
\defval{v3.mc.fm.compat.group.ni}{yes}
\defval{v3.mc.fm.compat.group.nlost}{3}
\defval{v3.mc.fm.compat.group.ops}{1.07}
\defval{v3.mc.fm.compat.group.p}{0.62}
\defval{v3.mc.fm.compat.group.risk}{0.18}
\defval{v3.mc.fm.compat.group.rr}{92.2}
\defval{v3.mc.fm.compat.group.speed}{1.06}
\defval{v3.mc.fm.compat.group.ub}{0.31}
\defval{v3.mc.fm.compat.live.agree}{100}
\defval{v3.mc.fm.compat.live.lost}{1}
\defval{v3.mc.fm.compat.live.ms}{3,906}
\defval{v3.mc.fm.compat.live.speed}{1.07}
\defval{v3.mc.fm.compat.live.speedhi}{1.12}
\defval{v3.mc.fm.compat.live.speedlo}{1.04}
\defval{v3.mc.fm.compat.live.vs2}{0.97}
\defval{v3.mc.fm.compat.live.vs2hi}{0.99}
\defval{v3.mc.fm.compat.live.vs2lo}{0.95}
\defval{v3.mc.fm.compat.marg.full}{92.4}
\defval{v3.mc.fm.compat.marg.fullms}{12,819}
\defval{v3.mc.fm.compat.marg.gated}{0}
\defval{v3.mc.fm.compat.marg.ladder}{500-4000}
\defval{v3.mc.fm.compat.marg.loss}{0.12}
\defval{v3.mc.fm.compat.marg.ms}{1,656}
\defval{v3.mc.fm.compat.marg.ni}{yes}
\defval{v3.mc.fm.compat.marg.nlost}{10}
\defval{v3.mc.fm.compat.marg.ops}{7.72}
\defval{v3.mc.fm.compat.marg.p}{0.81}
\defval{v3.mc.fm.compat.marg.risk}{0.62}
\defval{v3.mc.fm.compat.marg.rr}{92.2}
\defval{v3.mc.fm.compat.marg.speed}{7.74}
\defval{v3.mc.fm.compat.marg.ub}{0.55}
\defval{v3.mc.fm.ratio.group.full}{92.4}
\defval{v3.mc.fm.ratio.group.fullms}{12,819}
\defval{v3.mc.fm.ratio.group.gated}{83}
\defval{v3.mc.fm.ratio.group.ladder}{500-4000}
\defval{v3.mc.fm.ratio.group.loss}{\ensuremath{-}0.06}
\defval{v3.mc.fm.ratio.group.ms}{12,643}
\defval{v3.mc.fm.ratio.group.ni}{yes}
\defval{v3.mc.fm.ratio.group.nlost}{0}
\defval{v3.mc.fm.ratio.group.ops}{1.01}
\defval{v3.mc.fm.ratio.group.p}{1.00}
\defval{v3.mc.fm.ratio.group.risk}{0.00}
\defval{v3.mc.fm.ratio.group.rr}{92.4}
\defval{v3.mc.fm.ratio.group.speed}{1.01}
\defval{v3.mc.fm.ratio.group.ub}{0.00}
\defval{v3.mc.fm.ratio.marg.full}{92.4}
\defval{v3.mc.fm.ratio.marg.fullms}{12,819}
\defval{v3.mc.fm.ratio.marg.gated}{0}
\defval{v3.mc.fm.ratio.marg.ladder}{500-4000}
\defval{v3.mc.fm.ratio.marg.loss}{0.25}
\defval{v3.mc.fm.ratio.marg.ms}{2,505}
\defval{v3.mc.fm.ratio.marg.ni}{yes}
\defval{v3.mc.fm.ratio.marg.nlost}{10}
\defval{v3.mc.fm.ratio.marg.ops}{4.92}
\defval{v3.mc.fm.ratio.marg.p}{0.45}
\defval{v3.mc.fm.ratio.marg.risk}{0.62}
\defval{v3.mc.fm.ratio.marg.rr}{92.1}
\defval{v3.mc.fm.ratio.marg.speed}{5.12}
\defval{v3.mc.fm.ratio.marg.ub}{0.68}
\defval{v3.mc.gate.live.overhead.max}{55}
\defval{v3.mc.gate.live.overhead.min}{10}
\defval{v3.mc.ki.compat.group.full}{92.8}
\defval{v3.mc.ki.compat.group.fullms}{14,616}
\defval{v3.mc.ki.compat.group.gated}{20}
\defval{v3.mc.ki.compat.group.ladder}{500-2000-4000}
\defval{v3.mc.ki.compat.group.loss}{0.18}
\defval{v3.mc.ki.compat.group.ms}{10,194}
\defval{v3.mc.ki.compat.group.ni}{yes}
\defval{v3.mc.ki.compat.group.nlost}{1}
\defval{v3.mc.ki.compat.group.ops}{1.58}
\defval{v3.mc.ki.compat.group.p}{1.00}
\defval{v3.mc.ki.compat.group.risk}{0.18}
\defval{v3.mc.ki.compat.group.rr}{92.6}
\defval{v3.mc.ki.compat.group.speed}{1.43}
\defval{v3.mc.ki.compat.group.ub}{0.54}
\defval{v3.mc.ki.compat.live.agree}{94}
\defval{v3.mc.ki.compat.live.lost}{0}
\defval{v3.mc.ki.compat.live.ms}{1,055}
\defval{v3.mc.ki.compat.live.speed}{1.40}
\defval{v3.mc.ki.compat.live.speedhi}{1.51}
\defval{v3.mc.ki.compat.live.speedlo}{1.31}
\defval{v3.mc.ki.compat.live.vs2}{1.04}
\defval{v3.mc.ki.compat.live.vs2hi}{1.06}
\defval{v3.mc.ki.compat.live.vs2lo}{1.02}
\defval{v3.mc.ki.compat.marg.full}{92.8}
\defval{v3.mc.ki.compat.marg.fullms}{14,616}
\defval{v3.mc.ki.compat.marg.gated}{8}
\defval{v3.mc.ki.compat.marg.ladder}{500-2000-4000}
\defval{v3.mc.ki.compat.marg.loss}{0.54}
\defval{v3.mc.ki.compat.marg.ms}{9,124}
\defval{v3.mc.ki.compat.marg.ni}{no}
\defval{v3.mc.ki.compat.marg.nlost}{3}
\defval{v3.mc.ki.compat.marg.ops}{1.82}
\defval{v3.mc.ki.compat.marg.p}{0.25}
\defval{v3.mc.ki.compat.marg.risk}{0.54}
\defval{v3.mc.ki.compat.marg.rr}{92.3}
\defval{v3.mc.ki.compat.marg.speed}{1.60}
\defval{v3.mc.ki.compat.marg.ub}{1.08}
\defval{v3.mc.ki.ratio.group.full}{92.8}
\defval{v3.mc.ki.ratio.group.fullms}{14,616}
\defval{v3.mc.ki.ratio.group.gated}{28}
\defval{v3.mc.ki.ratio.group.ladder}{250-1000-2000-4000}
\defval{v3.mc.ki.ratio.group.loss}{0.00}
\defval{v3.mc.ki.ratio.group.ms}{10,799}
\defval{v3.mc.ki.ratio.group.ni}{yes}
\defval{v3.mc.ki.ratio.group.nlost}{0}
\defval{v3.mc.ki.ratio.group.ops}{1.43}
\defval{v3.mc.ki.ratio.group.p}{1.00}
\defval{v3.mc.ki.ratio.group.risk}{0.00}
\defval{v3.mc.ki.ratio.group.rr}{92.8}
\defval{v3.mc.ki.ratio.group.speed}{1.35}
\defval{v3.mc.ki.ratio.group.ub}{0.00}
\defval{v3.mc.ki.ratio.marg.full}{92.8}
\defval{v3.mc.ki.ratio.marg.fullms}{14,616}
\defval{v3.mc.ki.ratio.marg.gated}{0}
\defval{v3.mc.ki.ratio.marg.ladder}{full}
\defval{v3.mc.ki.ratio.marg.loss}{0.00}
\defval{v3.mc.ki.ratio.marg.ms}{14,616}
\defval{v3.mc.ki.ratio.marg.ni}{yes}
\defval{v3.mc.ki.ratio.marg.nlost}{0}
\defval{v3.mc.ki.ratio.marg.ops}{1.00}
\defval{v3.mc.ki.ratio.marg.p}{1.00}
\defval{v3.mc.ki.ratio.marg.risk}{0.00}
\defval{v3.mc.ki.ratio.marg.rr}{92.8}
\defval{v3.mc.ki.ratio.marg.speed}{1.00}
\defval{v3.mc.ki.ratio.marg.ub}{0.00}
\defval{v3.mc.kr.compat.group.full}{64.5}
\defval{v3.mc.kr.compat.group.fullms}{11,404}
\defval{v3.mc.kr.compat.group.gated}{41}
\defval{v3.mc.kr.compat.group.ladder}{500-2000-4000}
\defval{v3.mc.kr.compat.group.loss}{0.15}
\defval{v3.mc.kr.compat.group.ms}{9,958}
\defval{v3.mc.kr.compat.group.ni}{yes}
\defval{v3.mc.kr.compat.group.nlost}{2}
\defval{v3.mc.kr.compat.group.ops}{1.23}
\defval{v3.mc.kr.compat.group.p}{0.50}
\defval{v3.mc.kr.compat.group.risk}{0.15}
\defval{v3.mc.kr.compat.group.rr}{64.4}
\defval{v3.mc.kr.compat.group.speed}{1.15}
\defval{v3.mc.kr.compat.group.ub}{0.31}
\defval{v3.mc.kr.compat.live.agree}{95}
\defval{v3.mc.kr.compat.live.lost}{0}
\defval{v3.mc.kr.compat.live.ms}{1,417}
\defval{v3.mc.kr.compat.live.speed}{1.13}
\defval{v3.mc.kr.compat.live.speedhi}{1.19}
\defval{v3.mc.kr.compat.live.speedlo}{1.08}
\defval{v3.mc.kr.compat.live.vs2}{1.00}
\defval{v3.mc.kr.compat.live.vs2hi}{1.08}
\defval{v3.mc.kr.compat.live.vs2lo}{0.87}
\defval{v3.mc.kr.compat.marg.full}{64.5}
\defval{v3.mc.kr.compat.marg.fullms}{11,404}
\defval{v3.mc.kr.compat.marg.gated}{22}
\defval{v3.mc.kr.compat.marg.ladder}{500-2000-4000}
\defval{v3.mc.kr.compat.marg.loss}{0.84}
\defval{v3.mc.kr.compat.marg.ms}{9,024}
\defval{v3.mc.kr.compat.marg.ni}{no}
\defval{v3.mc.kr.compat.marg.nlost}{14}
\defval{v3.mc.kr.compat.marg.ops}{1.39}
\defval{v3.mc.kr.compat.marg.p}{0.01}
\defval{v3.mc.kr.compat.marg.risk}{1.07}
\defval{v3.mc.kr.compat.marg.rr}{63.7}
\defval{v3.mc.kr.compat.marg.speed}{1.26}
\defval{v3.mc.kr.compat.marg.ub}{1.37}
\defval{v3.mc.kr.ratio.group.full}{64.5}
\defval{v3.mc.kr.ratio.group.fullms}{11,404}
\defval{v3.mc.kr.ratio.group.gated}{63}
\defval{v3.mc.kr.ratio.group.ladder}{250-1000-2000-4000}
\defval{v3.mc.kr.ratio.group.loss}{0.00}
\defval{v3.mc.kr.ratio.group.ms}{9,832}
\defval{v3.mc.kr.ratio.group.ni}{yes}
\defval{v3.mc.kr.ratio.group.nlost}{0}
\defval{v3.mc.kr.ratio.group.ops}{1.20}
\defval{v3.mc.kr.ratio.group.p}{1.00}
\defval{v3.mc.kr.ratio.group.risk}{0.00}
\defval{v3.mc.kr.ratio.group.rr}{64.5}
\defval{v3.mc.kr.ratio.group.speed}{1.16}
\defval{v3.mc.kr.ratio.group.ub}{0.00}
\defval{v3.mc.kr.ratio.marg.full}{64.5}
\defval{v3.mc.kr.ratio.marg.fullms}{11,404}
\defval{v3.mc.kr.ratio.marg.gated}{0}
\defval{v3.mc.kr.ratio.marg.ladder}{full}
\defval{v3.mc.kr.ratio.marg.loss}{0.00}
\defval{v3.mc.kr.ratio.marg.ms}{11,404}
\defval{v3.mc.kr.ratio.marg.ni}{yes}
\defval{v3.mc.kr.ratio.marg.nlost}{0}
\defval{v3.mc.kr.ratio.marg.ops}{1.00}
\defval{v3.mc.kr.ratio.marg.p}{1.00}
\defval{v3.mc.kr.ratio.marg.risk}{0.00}
\defval{v3.mc.kr.ratio.marg.rr}{64.5}
\defval{v3.mc.kr.ratio.marg.speed}{1.00}
\defval{v3.mc.kr.ratio.marg.ub}{0.00}
\defval{v3.mc.lat.p99.max}{18}
\defval{v3.mc.lat.p99.where}{Fresh scenes, low overlap}
\defval{v3.mc.lo.compat.group.full}{37.3}
\defval{v3.mc.lo.compat.group.fullms}{5,910}
\defval{v3.mc.lo.compat.group.gated}{14}
\defval{v3.mc.lo.compat.group.ladder}{500-4000}
\defval{v3.mc.lo.compat.group.loss}{0.17}
\defval{v3.mc.lo.compat.group.ms}{5,604}
\defval{v3.mc.lo.compat.group.ni}{yes}
\defval{v3.mc.lo.compat.group.nlost}{3}
\defval{v3.mc.lo.compat.group.ops}{1.07}
\defval{v3.mc.lo.compat.group.p}{0.25}
\defval{v3.mc.lo.compat.group.risk}{0.17}
\defval{v3.mc.lo.compat.group.rr}{37.1}
\defval{v3.mc.lo.compat.group.speed}{1.05}
\defval{v3.mc.lo.compat.group.ub}{0.34}
\defval{v3.mc.lo.compat.live.agree}{100}
\defval{v3.mc.lo.compat.live.lost}{0}
\defval{v3.mc.lo.compat.live.ms}{2,760}
\defval{v3.mc.lo.compat.live.speed}{1.10}
\defval{v3.mc.lo.compat.live.speedhi}{1.15}
\defval{v3.mc.lo.compat.live.speedlo}{1.05}
\defval{v3.mc.lo.compat.live.vs2}{1.08}
\defval{v3.mc.lo.compat.live.vs2hi}{1.13}
\defval{v3.mc.lo.compat.live.vs2lo}{1.04}
\defval{v3.mc.lo.compat.marg.full}{37.3}
\defval{v3.mc.lo.compat.marg.fullms}{5,910}
\defval{v3.mc.lo.compat.marg.gated}{4}
\defval{v3.mc.lo.compat.marg.ladder}{500-4000}
\defval{v3.mc.lo.compat.marg.loss}{0.22}
\defval{v3.mc.lo.compat.marg.ms}{5,304}
\defval{v3.mc.lo.compat.marg.ni}{yes}
\defval{v3.mc.lo.compat.marg.nlost}{5}
\defval{v3.mc.lo.compat.marg.ops}{1.14}
\defval{v3.mc.lo.compat.marg.p}{0.22}
\defval{v3.mc.lo.compat.marg.risk}{0.28}
\defval{v3.mc.lo.compat.marg.rr}{37.1}
\defval{v3.mc.lo.compat.marg.speed}{1.11}
\defval{v3.mc.lo.compat.marg.ub}{0.45}
\defval{v3.mc.lo.ratio.group.full}{37.3}
\defval{v3.mc.lo.ratio.group.fullms}{5,910}
\defval{v3.mc.lo.ratio.group.gated}{32}
\defval{v3.mc.lo.ratio.group.ladder}{500-4000}
\defval{v3.mc.lo.ratio.group.loss}{0.00}
\defval{v3.mc.lo.ratio.group.ms}{5,835}
\defval{v3.mc.lo.ratio.group.ni}{yes}
\defval{v3.mc.lo.ratio.group.nlost}{0}
\defval{v3.mc.lo.ratio.group.ops}{1.02}
\defval{v3.mc.lo.ratio.group.p}{1.00}
\defval{v3.mc.lo.ratio.group.risk}{0.00}
\defval{v3.mc.lo.ratio.group.rr}{37.3}
\defval{v3.mc.lo.ratio.group.speed}{1.01}
\defval{v3.mc.lo.ratio.group.ub}{0.00}
\defval{v3.mc.lo.ratio.marg.full}{37.3}
\defval{v3.mc.lo.ratio.marg.fullms}{5,910}
\defval{v3.mc.lo.ratio.marg.gated}{87}
\defval{v3.mc.lo.ratio.marg.ladder}{250-2000-4000}
\defval{v3.mc.lo.ratio.marg.loss}{0.11}
\defval{v3.mc.lo.ratio.marg.ms}{5,740}
\defval{v3.mc.lo.ratio.marg.ni}{yes}
\defval{v3.mc.lo.ratio.marg.nlost}{2}
\defval{v3.mc.lo.ratio.marg.ops}{1.04}
\defval{v3.mc.lo.ratio.marg.p}{0.50}
\defval{v3.mc.lo.ratio.marg.risk}{0.11}
\defval{v3.mc.lo.ratio.marg.rr}{37.2}
\defval{v3.mc.lo.ratio.marg.speed}{1.03}
\defval{v3.mc.lo.ratio.marg.ub}{0.22}
\defval{v3.mc.m.compat.group.full}{81.3}
\defval{v3.mc.m.compat.group.fullms}{7,492}
\defval{v3.mc.m.compat.group.gated}{4}
\defval{v3.mc.m.compat.group.ladder}{500-4000}
\defval{v3.mc.m.compat.group.loss}{0.55}
\defval{v3.mc.m.compat.group.ms}{3,501}
\defval{v3.mc.m.compat.group.ni}{yes}
\defval{v3.mc.m.compat.group.nlost}{10}
\defval{v3.mc.m.compat.group.ops}{1.96}
\defval{v3.mc.m.compat.group.p}{0.01}
\defval{v3.mc.m.compat.group.risk}{0.62}
\defval{v3.mc.m.compat.group.rr}{80.7}
\defval{v3.mc.m.compat.group.speed}{2.14}
\defval{v3.mc.m.compat.group.ub}{0.92}
\defval{v3.mc.m.compat.live.agree}{100}
\defval{v3.mc.m.compat.live.lost}{0}
\defval{v3.mc.m.compat.live.ms}{1,739}
\defval{v3.mc.m.compat.live.speed}{2.23}
\defval{v3.mc.m.compat.live.speedhi}{2.58}
\defval{v3.mc.m.compat.live.speedlo}{1.97}
\defval{v3.mc.m.compat.live.vs2}{1.38}
\defval{v3.mc.m.compat.live.vs2hi}{1.53}
\defval{v3.mc.m.compat.live.vs2lo}{1.26}
\defval{v3.mc.m.compat.marg.full}{81.3}
\defval{v3.mc.m.compat.marg.fullms}{7,492}
\defval{v3.mc.m.compat.marg.gated}{1}
\defval{v3.mc.m.compat.marg.ladder}{500-4000}
\defval{v3.mc.m.compat.marg.loss}{0.37}
\defval{v3.mc.m.compat.marg.ms}{2,797}
\defval{v3.mc.m.compat.marg.ni}{yes}
\defval{v3.mc.m.compat.marg.nlost}{8}
\defval{v3.mc.m.compat.marg.ops}{2.48}
\defval{v3.mc.m.compat.marg.p}{0.11}
\defval{v3.mc.m.compat.marg.risk}{0.49}
\defval{v3.mc.m.compat.marg.rr}{80.9}
\defval{v3.mc.m.compat.marg.speed}{2.68}
\defval{v3.mc.m.compat.marg.ub}{0.68}
\defval{v3.mc.m.ratio.group.full}{81.3}
\defval{v3.mc.m.ratio.group.fullms}{7,492}
\defval{v3.mc.m.ratio.group.gated}{13}
\defval{v3.mc.m.ratio.group.ladder}{500-4000}
\defval{v3.mc.m.ratio.group.loss}{0.06}
\defval{v3.mc.m.ratio.group.ms}{4,635}
\defval{v3.mc.m.ratio.group.ni}{yes}
\defval{v3.mc.m.ratio.group.nlost}{1}
\defval{v3.mc.m.ratio.group.ops}{1.45}
\defval{v3.mc.m.ratio.group.p}{1.00}
\defval{v3.mc.m.ratio.group.risk}{0.06}
\defval{v3.mc.m.ratio.group.rr}{81.2}
\defval{v3.mc.m.ratio.group.speed}{1.62}
\defval{v3.mc.m.ratio.group.ub}{0.18}
\defval{v3.mc.m.ratio.marg.full}{81.3}
\defval{v3.mc.m.ratio.marg.fullms}{7,492}
\defval{v3.mc.m.ratio.marg.gated}{39}
\defval{v3.mc.m.ratio.marg.ladder}{250-2000-4000}
\defval{v3.mc.m.ratio.marg.loss}{0.62}
\defval{v3.mc.m.ratio.marg.ms}{3,848}
\defval{v3.mc.m.ratio.marg.ni}{yes}
\defval{v3.mc.m.ratio.marg.nlost}{10}
\defval{v3.mc.m.ratio.marg.ops}{1.78}
\defval{v3.mc.m.ratio.marg.p}{0.002}
\defval{v3.mc.m.ratio.marg.risk}{0.62}
\defval{v3.mc.m.ratio.marg.rr}{80.7}
\defval{v3.mc.m.ratio.marg.speed}{1.95}
\defval{v3.mc.m.ratio.marg.ub}{0.99}
\defval{v3.mc.marg.risk.max}{1.07}
\defval{v3.mc.risk.max}{0.62}
\defval{v3.mc.risk.n}{24}
\defval{v3.mc.th.compat.group.full}{92.6}
\defval{v3.mc.th.compat.group.fullms}{7,138}
\defval{v3.mc.th.compat.group.gated}{28}
\defval{v3.mc.th.compat.group.ladder}{500-2000-4000}
\defval{v3.mc.th.compat.group.loss}{0.10}
\defval{v3.mc.th.compat.group.ms}{2,680}
\defval{v3.mc.th.compat.group.ni}{yes}
\defval{v3.mc.th.compat.group.nlost}{2}
\defval{v3.mc.th.compat.group.ops}{2.42}
\defval{v3.mc.th.compat.group.p}{0.50}
\defval{v3.mc.th.compat.group.risk}{0.10}
\defval{v3.mc.th.compat.group.rr}{92.5}
\defval{v3.mc.th.compat.group.speed}{2.66}
\defval{v3.mc.th.compat.group.ub}{0.25}
\defval{v3.mc.th.compat.live.agree}{100}
\defval{v3.mc.th.compat.live.lost}{0}
\defval{v3.mc.th.compat.live.ms}{1,487}
\defval{v3.mc.th.compat.live.speed}{2.71}
\defval{v3.mc.th.compat.live.speedhi}{3.21}
\defval{v3.mc.th.compat.live.speedlo}{2.31}
\defval{v3.mc.th.compat.live.vs2}{1.06}
\defval{v3.mc.th.compat.live.vs2hi}{1.17}
\defval{v3.mc.th.compat.live.vs2lo}{0.96}
\defval{v3.mc.th.compat.marg.full}{92.6}
\defval{v3.mc.th.compat.marg.fullms}{7,138}
\defval{v3.mc.th.compat.marg.gated}{11}
\defval{v3.mc.th.compat.marg.ladder}{500-2000-4000}
\defval{v3.mc.th.compat.marg.loss}{0.30}
\defval{v3.mc.th.compat.marg.ms}{1,898}
\defval{v3.mc.th.compat.marg.ni}{yes}
\defval{v3.mc.th.compat.marg.nlost}{8}
\defval{v3.mc.th.compat.marg.ops}{3.61}
\defval{v3.mc.th.compat.marg.p}{0.11}
\defval{v3.mc.th.compat.marg.risk}{0.40}
\defval{v3.mc.th.compat.marg.rr}{92.3}
\defval{v3.mc.th.compat.marg.speed}{3.76}
\defval{v3.mc.th.compat.marg.ub}{0.56}
\defval{v3.mc.th.ratio.group.full}{92.6}
\defval{v3.mc.th.ratio.group.fullms}{7,138}
\defval{v3.mc.th.ratio.group.gated}{4}
\defval{v3.mc.th.ratio.group.ladder}{500-4000}
\defval{v3.mc.th.ratio.group.loss}{0.05}
\defval{v3.mc.th.ratio.group.ms}{3,615}
\defval{v3.mc.th.ratio.group.ni}{yes}
\defval{v3.mc.th.ratio.group.nlost}{1}
\defval{v3.mc.th.ratio.group.ops}{1.69}
\defval{v3.mc.th.ratio.group.p}{1.00}
\defval{v3.mc.th.ratio.group.risk}{0.05}
\defval{v3.mc.th.ratio.group.rr}{92.6}
\defval{v3.mc.th.ratio.group.speed}{1.97}
\defval{v3.mc.th.ratio.group.ub}{0.15}
\defval{v3.mc.th.ratio.marg.full}{92.6}
\defval{v3.mc.th.ratio.marg.fullms}{7,138}
\defval{v3.mc.th.ratio.marg.gated}{42}
\defval{v3.mc.th.ratio.marg.ladder}{500-4000}
\defval{v3.mc.th.ratio.marg.loss}{0.46}
\defval{v3.mc.th.ratio.marg.ms}{4,927}
\defval{v3.mc.th.ratio.marg.ni}{yes}
\defval{v3.mc.th.ratio.marg.nlost}{9}
\defval{v3.mc.th.ratio.marg.ops}{1.27}
\defval{v3.mc.th.ratio.marg.p}{0.004}
\defval{v3.mc.th.ratio.marg.risk}{0.46}
\defval{v3.mc.th.ratio.marg.rr}{92.2}
\defval{v3.mc.th.ratio.marg.speed}{1.45}
\defval{v3.mc.th.ratio.marg.ub}{0.71}
\defval{v3.mc.tl.compat.group.full}{54.3}
\defval{v3.mc.tl.compat.group.fullms}{6,878}
\defval{v3.mc.tl.compat.group.gated}{70}
\defval{v3.mc.tl.compat.group.ladder}{500-2000-4000}
\defval{v3.mc.tl.compat.group.loss}{0.00}
\defval{v3.mc.tl.compat.group.ms}{6,471}
\defval{v3.mc.tl.compat.group.ni}{yes}
\defval{v3.mc.tl.compat.group.nlost}{0}
\defval{v3.mc.tl.compat.group.ops}{1.10}
\defval{v3.mc.tl.compat.group.p}{1.00}
\defval{v3.mc.tl.compat.group.risk}{0.00}
\defval{v3.mc.tl.compat.group.rr}{54.3}
\defval{v3.mc.tl.compat.group.speed}{1.06}
\defval{v3.mc.tl.compat.group.ub}{0.00}
\defval{v3.mc.tl.compat.live.agree}{100}
\defval{v3.mc.tl.compat.live.lost}{0}
\defval{v3.mc.tl.compat.live.ms}{3,238}
\defval{v3.mc.tl.compat.live.speed}{1.06}
\defval{v3.mc.tl.compat.live.speedhi}{1.10}
\defval{v3.mc.tl.compat.live.speedlo}{1.02}
\defval{v3.mc.tl.compat.live.vs2}{1.00}
\defval{v3.mc.tl.compat.live.vs2hi}{1.03}
\defval{v3.mc.tl.compat.live.vs2lo}{0.97}
\defval{v3.mc.tl.compat.marg.full}{54.3}
\defval{v3.mc.tl.compat.marg.fullms}{6,878}
\defval{v3.mc.tl.compat.marg.gated}{39}
\defval{v3.mc.tl.compat.marg.ladder}{500-2000-4000}
\defval{v3.mc.tl.compat.marg.loss}{0.31}
\defval{v3.mc.tl.compat.marg.ms}{5,876}
\defval{v3.mc.tl.compat.marg.ni}{yes}
\defval{v3.mc.tl.compat.marg.nlost}{2}
\defval{v3.mc.tl.compat.marg.ops}{1.25}
\defval{v3.mc.tl.compat.marg.p}{0.50}
\defval{v3.mc.tl.compat.marg.risk}{0.31}
\defval{v3.mc.tl.compat.marg.rr}{53.9}
\defval{v3.mc.tl.compat.marg.speed}{1.17}
\defval{v3.mc.tl.compat.marg.ub}{0.63}
\defval{v3.mc.tl.ratio.group.full}{54.3}
\defval{v3.mc.tl.ratio.group.fullms}{6,878}
\defval{v3.mc.tl.ratio.group.gated}{19}
\defval{v3.mc.tl.ratio.group.ladder}{500-4000}
\defval{v3.mc.tl.ratio.group.loss}{0.00}
\defval{v3.mc.tl.ratio.group.ms}{6,555}
\defval{v3.mc.tl.ratio.group.ni}{yes}
\defval{v3.mc.tl.ratio.group.nlost}{0}
\defval{v3.mc.tl.ratio.group.ops}{1.05}
\defval{v3.mc.tl.ratio.group.p}{1.00}
\defval{v3.mc.tl.ratio.group.risk}{0.00}
\defval{v3.mc.tl.ratio.group.rr}{54.3}
\defval{v3.mc.tl.ratio.group.speed}{1.05}
\defval{v3.mc.tl.ratio.group.ub}{0.00}
\defval{v3.mc.tl.ratio.marg.full}{54.3}
\defval{v3.mc.tl.ratio.marg.fullms}{6,878}
\defval{v3.mc.tl.ratio.marg.gated}{75}
\defval{v3.mc.tl.ratio.marg.ladder}{500-4000}
\defval{v3.mc.tl.ratio.marg.loss}{0.46}
\defval{v3.mc.tl.ratio.marg.ms}{6,794}
\defval{v3.mc.tl.ratio.marg.ni}{yes}
\defval{v3.mc.tl.ratio.marg.nlost}{3}
\defval{v3.mc.tl.ratio.marg.ops}{1.01}
\defval{v3.mc.tl.ratio.marg.p}{0.25}
\defval{v3.mc.tl.ratio.marg.risk}{0.46}
\defval{v3.mc.tl.ratio.marg.rr}{53.8}
\defval{v3.mc.tl.ratio.marg.speed}{1.01}
\defval{v3.mc.tl.ratio.marg.ub}{0.93}
\defval{v3.mc.v2_indoor_fcgf.compat.clf}{boosted trees}
\defval{v3.mc.v2_indoor_fcgf.compat.gate}{boosted trees}
\defval{v3.mc.v2_indoor_fcgf.ratio.clf}{quadratic logistic}
\defval{v3.mc.v2_indoor_fcgf.ratio.gate}{boosted trees}
\defval{v3.mc.v2_indoor_fpfh.compat.clf}{boosted trees}
\defval{v3.mc.v2_indoor_fpfh.compat.gate}{logistic}
\defval{v3.mc.v2_indoor_fpfh.ratio.clf}{quadratic logistic}
\defval{v3.mc.v2_indoor_fpfh.ratio.gate}{boosted trees}
\defval{v3.mc.v2_kitti_fcgf.compat.clf}{logistic}
\defval{v3.mc.v2_kitti_fcgf.compat.gate}{none}
\defval{v3.mc.v2_kitti_fcgf.ratio.clf}{logistic}
\defval{v3.mc.v2_kitti_fcgf.ratio.gate}{none}
\defval{v3.mc.v2_kitti_fpfh.compat.clf}{logistic}
\defval{v3.mc.v2_kitti_fpfh.compat.gate}{boosted trees}
\defval{v3.mc.v2_kitti_fpfh.ratio.clf}{quadratic logistic}
\defval{v3.mc.v2_kitti_fpfh.ratio.gate}{logistic}
\defval{v3.mc.v3_indoor_fpfh.compat.clf}{boosted trees}
\defval{v3.mc.v3_indoor_fpfh.compat.gate}{boosted trees}
\defval{v3.mc.v3_indoor_fpfh.ratio.clf}{quadratic logistic}
\defval{v3.mc.v3_indoor_fpfh.ratio.gate}{logistic}
\defval{v3.n.blind}{2,623}
\defval{v3.n.dropped}{377}
\defval{v3.n.fitkept}{711}
\defval{v3.n.fitnew}{289}
\defval{v3.n.sampled}{3,000}
\defval{v3.n.scenes}{10}
\defval{v3.risk.max}{0.55}
\defval{v3.risk.n}{48}
\defval{v3.riskall.max}{0.62}
\defval{v3.riskall.n}{72}
\defval{v3.sc.bh.compat.group.gated}{23}
\defval{v3.sc.bh.compat.group.ladder}{500-4000}
\defval{v3.sc.bh.compat.group.loss}{0.19}
\defval{v3.sc.bh.compat.group.ni}{yes}
\defval{v3.sc.bh.compat.group.ops}{1.83}
\defval{v3.sc.bh.compat.group.risk}{0.24}
\defval{v3.sc.bh.compat.group.rr}{85.0}
\defval{v3.sc.bh.compat.group.speed}{1.82}
\defval{v3.sc.bh.compat.group.ub}{0.38}
\defval{v3.sc.bh.compat.live.agree}{100}
\defval{v3.sc.bh.compat.live.speed}{1.59}
\defval{v3.sc.bh.compat.live.speedhi}{1.74}
\defval{v3.sc.bh.compat.live.speedlo}{1.46}
\defval{v3.sc.bh.compat.marg.gated}{6}
\defval{v3.sc.bh.compat.marg.ladder}{500-4000}
\defval{v3.sc.bh.compat.marg.loss}{0.62}
\defval{v3.sc.bh.compat.marg.ni}{yes}
\defval{v3.sc.bh.compat.marg.ops}{2.57}
\defval{v3.sc.bh.compat.marg.risk}{0.67}
\defval{v3.sc.bh.compat.marg.rr}{84.6}
\defval{v3.sc.bh.compat.marg.speed}{2.48}
\defval{v3.sc.bh.compat.marg.ub}{0.91}
\defval{v3.sc.bh.live.n}{300}
\defval{v3.sc.bh.ratio.group.gated}{35}
\defval{v3.sc.bh.ratio.group.ladder}{500-4000}
\defval{v3.sc.bh.ratio.group.loss}{0.14}
\defval{v3.sc.bh.ratio.group.ni}{yes}
\defval{v3.sc.bh.ratio.group.ops}{1.66}
\defval{v3.sc.bh.ratio.group.risk}{0.19}
\defval{v3.sc.bh.ratio.group.rr}{85.0}
\defval{v3.sc.bh.ratio.group.speed}{1.68}
\defval{v3.sc.bh.ratio.group.ub}{0.33}
\defval{v3.sc.bh.ratio.live.agree}{100}
\defval{v3.sc.bh.ratio.live.speed}{1.41}
\defval{v3.sc.bh.ratio.live.speedhi}{1.53}
\defval{v3.sc.bh.ratio.live.speedlo}{1.32}
\defval{v3.sc.bh.ratio.marg.gated}{49}
\defval{v3.sc.bh.ratio.marg.ladder}{x4}
\defval{v3.sc.bh.ratio.marg.loss}{0.29}
\defval{v3.sc.bh.ratio.marg.ni}{yes}
\defval{v3.sc.bh.ratio.marg.ops}{1.44}
\defval{v3.sc.bh.ratio.marg.risk}{0.33}
\defval{v3.sc.bh.ratio.marg.rr}{84.9}
\defval{v3.sc.bh.ratio.marg.speed}{1.46}
\defval{v3.sc.bh.ratio.marg.ub}{0.53}
\defval{v3.sc.bl.compat.group.gated}{58}
\defval{v3.sc.bl.compat.group.ladder}{500-4000}
\defval{v3.sc.bl.compat.group.loss}{0.11}
\defval{v3.sc.bl.compat.group.ni}{yes}
\defval{v3.sc.bl.compat.group.ops}{1.04}
\defval{v3.sc.bl.compat.group.risk}{0.11}
\defval{v3.sc.bl.compat.group.rr}{40.4}
\defval{v3.sc.bl.compat.group.speed}{1.03}
\defval{v3.sc.bl.compat.group.ub}{0.33}
\defval{v3.sc.bl.compat.live.agree}{100}
\defval{v3.sc.bl.compat.live.speed}{0.96}
\defval{v3.sc.bl.compat.live.speedhi}{0.98}
\defval{v3.sc.bl.compat.live.speedlo}{0.94}
\defval{v3.sc.bl.compat.marg.gated}{16}
\defval{v3.sc.bl.compat.marg.ladder}{500-4000}
\defval{v3.sc.bl.compat.marg.loss}{0.00}
\defval{v3.sc.bl.compat.marg.ni}{yes}
\defval{v3.sc.bl.compat.marg.ops}{1.13}
\defval{v3.sc.bl.compat.marg.risk}{0.11}
\defval{v3.sc.bl.compat.marg.rr}{40.5}
\defval{v3.sc.bl.compat.marg.speed}{1.10}
\defval{v3.sc.bl.compat.marg.ub}{0.22}
\defval{v3.sc.bl.live.n}{300}
\defval{v3.sc.bl.ratio.group.gated}{80}
\defval{v3.sc.bl.ratio.group.ladder}{500-4000}
\defval{v3.sc.bl.ratio.group.loss}{0.00}
\defval{v3.sc.bl.ratio.group.ni}{yes}
\defval{v3.sc.bl.ratio.group.ops}{1.02}
\defval{v3.sc.bl.ratio.group.risk}{0.00}
\defval{v3.sc.bl.ratio.group.rr}{40.5}
\defval{v3.sc.bl.ratio.group.speed}{1.02}
\defval{v3.sc.bl.ratio.group.ub}{0.00}
\defval{v3.sc.bl.ratio.live.agree}{100}
\defval{v3.sc.bl.ratio.live.speed}{0.97}
\defval{v3.sc.bl.ratio.live.speedhi}{0.99}
\defval{v3.sc.bl.ratio.live.speedlo}{0.96}
\defval{v3.sc.bl.ratio.marg.gated}{90}
\defval{v3.sc.bl.ratio.marg.ladder}{x4}
\defval{v3.sc.bl.ratio.marg.loss}{0.11}
\defval{v3.sc.bl.ratio.marg.ni}{yes}
\defval{v3.sc.bl.ratio.marg.ops}{1.01}
\defval{v3.sc.bl.ratio.marg.risk}{0.11}
\defval{v3.sc.bl.ratio.marg.rr}{40.4}
\defval{v3.sc.bl.ratio.marg.speed}{1.01}
\defval{v3.sc.bl.ratio.marg.ub}{0.33}
\defval{v3.sc.fki.compat.group.gated}{0}
\defval{v3.sc.fki.compat.group.ladder}{full}
\defval{v3.sc.fki.compat.group.loss}{0.00}
\defval{v3.sc.fki.compat.group.ni}{yes}
\defval{v3.sc.fki.compat.group.ops}{1.00}
\defval{v3.sc.fki.compat.group.risk}{0.00}
\defval{v3.sc.fki.compat.group.rr}{93.5}
\defval{v3.sc.fki.compat.group.speed}{1.00}
\defval{v3.sc.fki.compat.group.ub}{0.00}
\defval{v3.sc.fki.compat.marg.gated}{0}
\defval{v3.sc.fki.compat.marg.ladder}{full}
\defval{v3.sc.fki.compat.marg.loss}{0.00}
\defval{v3.sc.fki.compat.marg.ni}{yes}
\defval{v3.sc.fki.compat.marg.ops}{1.00}
\defval{v3.sc.fki.compat.marg.risk}{0.00}
\defval{v3.sc.fki.compat.marg.rr}{93.5}
\defval{v3.sc.fki.compat.marg.speed}{1.00}
\defval{v3.sc.fki.compat.marg.ub}{0.00}
\defval{v3.sc.fki.ratio.group.gated}{0}
\defval{v3.sc.fki.ratio.group.ladder}{full}
\defval{v3.sc.fki.ratio.group.loss}{0.00}
\defval{v3.sc.fki.ratio.group.ni}{yes}
\defval{v3.sc.fki.ratio.group.ops}{1.00}
\defval{v3.sc.fki.ratio.group.risk}{0.00}
\defval{v3.sc.fki.ratio.group.rr}{93.5}
\defval{v3.sc.fki.ratio.group.speed}{1.00}
\defval{v3.sc.fki.ratio.group.ub}{0.00}
\defval{v3.sc.fki.ratio.marg.gated}{15}
\defval{v3.sc.fki.ratio.marg.ladder}{250-4000}
\defval{v3.sc.fki.ratio.marg.loss}{0.72}
\defval{v3.sc.fki.ratio.marg.ni}{no}
\defval{v3.sc.fki.ratio.marg.ops}{3.64}
\defval{v3.sc.fki.ratio.marg.risk}{0.72}
\defval{v3.sc.fki.ratio.marg.rr}{92.8}
\defval{v3.sc.fki.ratio.marg.speed}{3.38}
\defval{v3.sc.fki.ratio.marg.ub}{1.26}
\defval{v3.sc.fkr.compat.group.gated}{0}
\defval{v3.sc.fkr.compat.group.ladder}{full}
\defval{v3.sc.fkr.compat.group.loss}{0.00}
\defval{v3.sc.fkr.compat.group.ni}{yes}
\defval{v3.sc.fkr.compat.group.ops}{1.00}
\defval{v3.sc.fkr.compat.group.risk}{0.00}
\defval{v3.sc.fkr.compat.group.rr}{92.6}
\defval{v3.sc.fkr.compat.group.speed}{1.00}
\defval{v3.sc.fkr.compat.group.ub}{0.00}
\defval{v3.sc.fkr.compat.marg.gated}{0}
\defval{v3.sc.fkr.compat.marg.ladder}{full}
\defval{v3.sc.fkr.compat.marg.loss}{0.00}
\defval{v3.sc.fkr.compat.marg.ni}{yes}
\defval{v3.sc.fkr.compat.marg.ops}{1.00}
\defval{v3.sc.fkr.compat.marg.risk}{0.00}
\defval{v3.sc.fkr.compat.marg.rr}{92.6}
\defval{v3.sc.fkr.compat.marg.speed}{1.00}
\defval{v3.sc.fkr.compat.marg.ub}{0.00}
\defval{v3.sc.fkr.ratio.group.gated}{0}
\defval{v3.sc.fkr.ratio.group.ladder}{full}
\defval{v3.sc.fkr.ratio.group.loss}{0.00}
\defval{v3.sc.fkr.ratio.group.ni}{yes}
\defval{v3.sc.fkr.ratio.group.ops}{1.00}
\defval{v3.sc.fkr.ratio.group.risk}{0.00}
\defval{v3.sc.fkr.ratio.group.rr}{92.6}
\defval{v3.sc.fkr.ratio.group.speed}{1.00}
\defval{v3.sc.fkr.ratio.group.ub}{0.00}
\defval{v3.sc.fkr.ratio.marg.gated}{15}
\defval{v3.sc.fkr.ratio.marg.ladder}{250-4000}
\defval{v3.sc.fkr.ratio.marg.loss}{0.49}
\defval{v3.sc.fkr.ratio.marg.ni}{no}
\defval{v3.sc.fkr.ratio.marg.ops}{3.39}
\defval{v3.sc.fkr.ratio.marg.risk}{0.49}
\defval{v3.sc.fkr.ratio.marg.rr}{92.1}
\defval{v3.sc.fkr.ratio.marg.speed}{3.23}
\defval{v3.sc.fkr.ratio.marg.ub}{1.48}
\defval{v3.sc.flo.compat.group.gated}{65}
\defval{v3.sc.flo.compat.group.ladder}{500-4000}
\defval{v3.sc.flo.compat.group.loss}{0.00}
\defval{v3.sc.flo.compat.group.ni}{yes}
\defval{v3.sc.flo.compat.group.ops}{1.07}
\defval{v3.sc.flo.compat.group.risk}{0.11}
\defval{v3.sc.flo.compat.group.rr}{58.0}
\defval{v3.sc.flo.compat.group.speed}{1.08}
\defval{v3.sc.flo.compat.group.ub}{0.17}
\defval{v3.sc.flo.compat.live.agree}{100}
\defval{v3.sc.flo.compat.live.speed}{1.01}
\defval{v3.sc.flo.compat.live.speedhi}{1.04}
\defval{v3.sc.flo.compat.live.speedlo}{0.98}
\defval{v3.sc.flo.compat.marg.gated}{29}
\defval{v3.sc.flo.compat.marg.ladder}{250-4000}
\defval{v3.sc.flo.compat.marg.loss}{0.45}
\defval{v3.sc.flo.compat.marg.ni}{yes}
\defval{v3.sc.flo.compat.marg.ops}{1.42}
\defval{v3.sc.flo.compat.marg.risk}{0.79}
\defval{v3.sc.flo.compat.marg.rr}{57.6}
\defval{v3.sc.flo.compat.marg.speed}{1.41}
\defval{v3.sc.flo.compat.marg.ub}{0.84}
\defval{v3.sc.flo.live.n}{300}
\defval{v3.sc.flo.ratio.group.gated}{50}
\defval{v3.sc.flo.ratio.group.ladder}{500-4000}
\defval{v3.sc.flo.ratio.group.loss}{0.28}
\defval{v3.sc.flo.ratio.group.ni}{yes}
\defval{v3.sc.flo.ratio.group.ops}{1.08}
\defval{v3.sc.flo.ratio.group.risk}{0.39}
\defval{v3.sc.flo.ratio.group.rr}{57.7}
\defval{v3.sc.flo.ratio.group.speed}{1.09}
\defval{v3.sc.flo.ratio.group.ub}{0.56}
\defval{v3.sc.flo.ratio.live.agree}{100}
\defval{v3.sc.flo.ratio.live.speed}{1.01}
\defval{v3.sc.flo.ratio.live.speedhi}{1.04}
\defval{v3.sc.flo.ratio.live.speedlo}{0.98}
\defval{v3.sc.flo.ratio.marg.gated}{0}
\defval{v3.sc.flo.ratio.marg.ladder}{full}
\defval{v3.sc.flo.ratio.marg.loss}{0.00}
\defval{v3.sc.flo.ratio.marg.ni}{yes}
\defval{v3.sc.flo.ratio.marg.ops}{1.00}
\defval{v3.sc.flo.ratio.marg.risk}{0.00}
\defval{v3.sc.flo.ratio.marg.rr}{58.0}
\defval{v3.sc.flo.ratio.marg.speed}{1.00}
\defval{v3.sc.flo.ratio.marg.ub}{0.00}
\defval{v3.sc.fm.compat.group.gated}{81}
\defval{v3.sc.fm.compat.group.ladder}{500-4000}
\defval{v3.sc.fm.compat.group.loss}{0.18}
\defval{v3.sc.fm.compat.group.ni}{yes}
\defval{v3.sc.fm.compat.group.ops}{1.04}
\defval{v3.sc.fm.compat.group.risk}{0.18}
\defval{v3.sc.fm.compat.group.rr}{92.4}
\defval{v3.sc.fm.compat.group.speed}{1.05}
\defval{v3.sc.fm.compat.group.ub}{0.37}
\defval{v3.sc.fm.compat.live.agree}{100}
\defval{v3.sc.fm.compat.live.speed}{1.04}
\defval{v3.sc.fm.compat.live.speedhi}{1.11}
\defval{v3.sc.fm.compat.live.speedlo}{1.00}
\defval{v3.sc.fm.compat.marg.gated}{4}
\defval{v3.sc.fm.compat.marg.ladder}{250-4000}
\defval{v3.sc.fm.compat.marg.loss}{0.74}
\defval{v3.sc.fm.compat.marg.ni}{no}
\defval{v3.sc.fm.compat.marg.ops}{6.44}
\defval{v3.sc.fm.compat.marg.risk}{1.17}
\defval{v3.sc.fm.compat.marg.rr}{91.8}
\defval{v3.sc.fm.compat.marg.speed}{5.40}
\defval{v3.sc.fm.compat.marg.ub}{1.23}
\defval{v3.sc.fm.live.n}{300}
\defval{v3.sc.fm.ratio.group.gated}{73}
\defval{v3.sc.fm.ratio.group.ladder}{500-4000}
\defval{v3.sc.fm.ratio.group.loss}{0.06}
\defval{v3.sc.fm.ratio.group.ni}{yes}
\defval{v3.sc.fm.ratio.group.ops}{1.04}
\defval{v3.sc.fm.ratio.group.risk}{0.31}
\defval{v3.sc.fm.ratio.group.rr}{92.5}
\defval{v3.sc.fm.ratio.group.speed}{1.05}
\defval{v3.sc.fm.ratio.group.ub}{0.37}
\defval{v3.sc.fm.ratio.live.agree}{100}
\defval{v3.sc.fm.ratio.live.speed}{1.03}
\defval{v3.sc.fm.ratio.live.speedhi}{1.10}
\defval{v3.sc.fm.ratio.live.speedlo}{0.99}
\defval{v3.sc.fm.ratio.marg.gated}{0}
\defval{v3.sc.fm.ratio.marg.ladder}{full}
\defval{v3.sc.fm.ratio.marg.loss}{0.00}
\defval{v3.sc.fm.ratio.marg.ni}{yes}
\defval{v3.sc.fm.ratio.marg.ops}{1.00}
\defval{v3.sc.fm.ratio.marg.risk}{0.00}
\defval{v3.sc.fm.ratio.marg.rr}{92.5}
\defval{v3.sc.fm.ratio.marg.speed}{1.00}
\defval{v3.sc.fm.ratio.marg.ub}{0.00}
\defval{v3.sc.ki.compat.group.gated}{26}
\defval{v3.sc.ki.compat.group.ladder}{500-2000-4000}
\defval{v3.sc.ki.compat.group.loss}{0.36}
\defval{v3.sc.ki.compat.group.ni}{yes}
\defval{v3.sc.ki.compat.group.ops}{1.54}
\defval{v3.sc.ki.compat.group.risk}{0.36}
\defval{v3.sc.ki.compat.group.rr}{91.9}
\defval{v3.sc.ki.compat.group.speed}{1.30}
\defval{v3.sc.ki.compat.group.ub}{0.90}
\defval{v3.sc.ki.compat.live.agree}{96}
\defval{v3.sc.ki.compat.live.speed}{1.24}
\defval{v3.sc.ki.compat.live.speedhi}{1.33}
\defval{v3.sc.ki.compat.live.speedlo}{1.17}
\defval{v3.sc.ki.compat.marg.gated}{11}
\defval{v3.sc.ki.compat.marg.ladder}{500-2000-4000}
\defval{v3.sc.ki.compat.marg.loss}{0.90}
\defval{v3.sc.ki.compat.marg.ni}{no}
\defval{v3.sc.ki.compat.marg.ops}{1.82}
\defval{v3.sc.ki.compat.marg.risk}{0.90}
\defval{v3.sc.ki.compat.marg.rr}{91.4}
\defval{v3.sc.ki.compat.marg.speed}{1.45}
\defval{v3.sc.ki.compat.marg.ub}{1.62}
\defval{v3.sc.ki.live.n}{300}
\defval{v3.sc.ki.ratio.group.gated}{35}
\defval{v3.sc.ki.ratio.group.ladder}{500-2000-4000}
\defval{v3.sc.ki.ratio.group.loss}{0.00}
\defval{v3.sc.ki.ratio.group.ni}{yes}
\defval{v3.sc.ki.ratio.group.ops}{1.39}
\defval{v3.sc.ki.ratio.group.risk}{0.00}
\defval{v3.sc.ki.ratio.group.rr}{92.3}
\defval{v3.sc.ki.ratio.group.speed}{1.20}
\defval{v3.sc.ki.ratio.group.ub}{0.00}
\defval{v3.sc.ki.ratio.live.agree}{98}
\defval{v3.sc.ki.ratio.live.speed}{1.13}
\defval{v3.sc.ki.ratio.live.speedhi}{1.19}
\defval{v3.sc.ki.ratio.live.speedlo}{1.08}
\defval{v3.sc.ki.ratio.marg.gated}{24}
\defval{v3.sc.ki.ratio.marg.ladder}{500-2000-4000}
\defval{v3.sc.ki.ratio.marg.loss}{0.36}
\defval{v3.sc.ki.ratio.marg.ni}{yes}
\defval{v3.sc.ki.ratio.marg.ops}{1.86}
\defval{v3.sc.ki.ratio.marg.risk}{0.36}
\defval{v3.sc.ki.ratio.marg.rr}{91.9}
\defval{v3.sc.ki.ratio.marg.speed}{1.50}
\defval{v3.sc.ki.ratio.marg.ub}{0.90}
\defval{v3.sc.kr.compat.group.gated}{61}
\defval{v3.sc.kr.compat.group.ladder}{500-2000-4000}
\defval{v3.sc.kr.compat.group.loss}{0.15}
\defval{v3.sc.kr.compat.group.ni}{yes}
\defval{v3.sc.kr.compat.group.ops}{1.18}
\defval{v3.sc.kr.compat.group.risk}{0.15}
\defval{v3.sc.kr.compat.group.rr}{61.6}
\defval{v3.sc.kr.compat.group.speed}{1.10}
\defval{v3.sc.kr.compat.group.ub}{0.31}
\defval{v3.sc.kr.compat.live.agree}{99}
\defval{v3.sc.kr.compat.live.speed}{1.08}
\defval{v3.sc.kr.compat.live.speedhi}{1.12}
\defval{v3.sc.kr.compat.live.speedlo}{1.04}
\defval{v3.sc.kr.compat.marg.gated}{23}
\defval{v3.sc.kr.compat.marg.ladder}{500-2000-4000}
\defval{v3.sc.kr.compat.marg.loss}{0.69}
\defval{v3.sc.kr.compat.marg.ni}{no}
\defval{v3.sc.kr.compat.marg.ops}{1.33}
\defval{v3.sc.kr.compat.marg.risk}{0.69}
\defval{v3.sc.kr.compat.marg.rr}{61.1}
\defval{v3.sc.kr.compat.marg.speed}{1.13}
\defval{v3.sc.kr.compat.marg.ub}{1.07}
\defval{v3.sc.kr.live.n}{300}
\defval{v3.sc.kr.ratio.group.gated}{58}
\defval{v3.sc.kr.ratio.group.ladder}{500-2000-4000}
\defval{v3.sc.kr.ratio.group.loss}{\ensuremath{-}0.08}
\defval{v3.sc.kr.ratio.group.ni}{yes}
\defval{v3.sc.kr.ratio.group.ops}{1.13}
\defval{v3.sc.kr.ratio.group.risk}{0.00}
\defval{v3.sc.kr.ratio.group.rr}{61.8}
\defval{v3.sc.kr.ratio.group.speed}{1.04}
\defval{v3.sc.kr.ratio.group.ub}{0.00}
\defval{v3.sc.kr.ratio.live.agree}{96}
\defval{v3.sc.kr.ratio.live.speed}{0.99}
\defval{v3.sc.kr.ratio.live.speedhi}{1.02}
\defval{v3.sc.kr.ratio.live.speedlo}{0.96}
\defval{v3.sc.kr.ratio.marg.gated}{56}
\defval{v3.sc.kr.ratio.marg.ladder}{500-2000-4000}
\defval{v3.sc.kr.ratio.marg.loss}{\ensuremath{-}0.08}
\defval{v3.sc.kr.ratio.marg.ni}{yes}
\defval{v3.sc.kr.ratio.marg.ops}{1.27}
\defval{v3.sc.kr.ratio.marg.risk}{0.00}
\defval{v3.sc.kr.ratio.marg.rr}{61.8}
\defval{v3.sc.kr.ratio.marg.speed}{1.15}
\defval{v3.sc.kr.ratio.marg.ub}{0.00}
\defval{v3.sc.lo.compat.group.gated}{55}
\defval{v3.sc.lo.compat.group.ladder}{500-4000}
\defval{v3.sc.lo.compat.group.loss}{0.06}
\defval{v3.sc.lo.compat.group.ni}{yes}
\defval{v3.sc.lo.compat.group.ops}{1.03}
\defval{v3.sc.lo.compat.group.risk}{0.11}
\defval{v3.sc.lo.compat.group.rr}{36.6}
\defval{v3.sc.lo.compat.group.speed}{1.03}
\defval{v3.sc.lo.compat.group.ub}{0.22}
\defval{v3.sc.lo.compat.live.agree}{100}
\defval{v3.sc.lo.compat.live.speed}{0.99}
\defval{v3.sc.lo.compat.live.speedhi}{1.02}
\defval{v3.sc.lo.compat.live.speedlo}{0.96}
\defval{v3.sc.lo.compat.marg.gated}{20}
\defval{v3.sc.lo.compat.marg.ladder}{500-4000}
\defval{v3.sc.lo.compat.marg.loss}{\ensuremath{-}0.06}
\defval{v3.sc.lo.compat.marg.ni}{yes}
\defval{v3.sc.lo.compat.marg.ops}{1.11}
\defval{v3.sc.lo.compat.marg.risk}{0.11}
\defval{v3.sc.lo.compat.marg.rr}{36.7}
\defval{v3.sc.lo.compat.marg.speed}{1.08}
\defval{v3.sc.lo.compat.marg.ub}{0.17}
\defval{v3.sc.lo.live.n}{300}
\defval{v3.sc.lo.ratio.group.gated}{82}
\defval{v3.sc.lo.ratio.group.ladder}{500-4000}
\defval{v3.sc.lo.ratio.group.loss}{0.11}
\defval{v3.sc.lo.ratio.group.ni}{yes}
\defval{v3.sc.lo.ratio.group.ops}{1.02}
\defval{v3.sc.lo.ratio.group.risk}{0.11}
\defval{v3.sc.lo.ratio.group.rr}{36.5}
\defval{v3.sc.lo.ratio.group.speed}{1.02}
\defval{v3.sc.lo.ratio.group.ub}{0.22}
\defval{v3.sc.lo.ratio.live.agree}{100}
\defval{v3.sc.lo.ratio.live.speed}{1.01}
\defval{v3.sc.lo.ratio.live.speedhi}{1.04}
\defval{v3.sc.lo.ratio.live.speedlo}{0.98}
\defval{v3.sc.lo.ratio.marg.gated}{93}
\defval{v3.sc.lo.ratio.marg.ladder}{x4}
\defval{v3.sc.lo.ratio.marg.loss}{0.11}
\defval{v3.sc.lo.ratio.marg.ni}{yes}
\defval{v3.sc.lo.ratio.marg.ops}{1.01}
\defval{v3.sc.lo.ratio.marg.risk}{0.11}
\defval{v3.sc.lo.ratio.marg.rr}{36.5}
\defval{v3.sc.lo.ratio.marg.speed}{1.01}
\defval{v3.sc.lo.ratio.marg.ub}{0.22}
\defval{v3.sc.m.compat.group.gated}{24}
\defval{v3.sc.m.compat.group.ladder}{500-4000}
\defval{v3.sc.m.compat.group.loss}{0.37}
\defval{v3.sc.m.compat.group.ni}{yes}
\defval{v3.sc.m.compat.group.ops}{1.75}
\defval{v3.sc.m.compat.group.risk}{0.37}
\defval{v3.sc.m.compat.group.rr}{81.1}
\defval{v3.sc.m.compat.group.speed}{1.71}
\defval{v3.sc.m.compat.group.ub}{0.62}
\defval{v3.sc.m.compat.live.agree}{100}
\defval{v3.sc.m.compat.live.speed}{1.55}
\defval{v3.sc.m.compat.live.speedhi}{1.69}
\defval{v3.sc.m.compat.live.speedlo}{1.43}
\defval{v3.sc.m.compat.marg.gated}{4}
\defval{v3.sc.m.compat.marg.ladder}{500-4000}
\defval{v3.sc.m.compat.marg.loss}{0.86}
\defval{v3.sc.m.compat.marg.ni}{no}
\defval{v3.sc.m.compat.marg.ops}{2.39}
\defval{v3.sc.m.compat.marg.risk}{1.11}
\defval{v3.sc.m.compat.marg.rr}{80.7}
\defval{v3.sc.m.compat.marg.speed}{2.24}
\defval{v3.sc.m.compat.marg.ub}{1.36}
\defval{v3.sc.m.live.n}{300}
\defval{v3.sc.m.ratio.group.gated}{38}
\defval{v3.sc.m.ratio.group.ladder}{500-4000}
\defval{v3.sc.m.ratio.group.loss}{0.25}
\defval{v3.sc.m.ratio.group.ni}{yes}
\defval{v3.sc.m.ratio.group.ops}{1.61}
\defval{v3.sc.m.ratio.group.risk}{0.25}
\defval{v3.sc.m.ratio.group.rr}{81.3}
\defval{v3.sc.m.ratio.group.speed}{1.59}
\defval{v3.sc.m.ratio.group.ub}{0.49}
\defval{v3.sc.m.ratio.live.agree}{100}
\defval{v3.sc.m.ratio.live.speed}{1.50}
\defval{v3.sc.m.ratio.live.speedhi}{1.62}
\defval{v3.sc.m.ratio.live.speedlo}{1.39}
\defval{v3.sc.m.ratio.marg.gated}{53}
\defval{v3.sc.m.ratio.marg.ladder}{x4}
\defval{v3.sc.m.ratio.marg.loss}{0.43}
\defval{v3.sc.m.ratio.marg.ni}{yes}
\defval{v3.sc.m.ratio.marg.ops}{1.41}
\defval{v3.sc.m.ratio.marg.risk}{0.43}
\defval{v3.sc.m.ratio.marg.rr}{81.1}
\defval{v3.sc.m.ratio.marg.speed}{1.42}
\defval{v3.sc.m.ratio.marg.ub}{0.74}
\defval{v3.sc.th.compat.group.gated}{26}
\defval{v3.sc.th.compat.group.ladder}{500-4000}
\defval{v3.sc.th.compat.group.loss}{0.00}
\defval{v3.sc.th.compat.group.ni}{yes}
\defval{v3.sc.th.compat.group.ops}{1.96}
\defval{v3.sc.th.compat.group.risk}{0.00}
\defval{v3.sc.th.compat.group.rr}{93.1}
\defval{v3.sc.th.compat.group.speed}{1.90}
\defval{v3.sc.th.compat.group.ub}{0.00}
\defval{v3.sc.th.compat.live.agree}{100}
\defval{v3.sc.th.compat.live.speed}{1.68}
\defval{v3.sc.th.compat.live.speedhi}{1.84}
\defval{v3.sc.th.compat.live.speedlo}{1.55}
\defval{v3.sc.th.compat.live.vs2}{0.95}
\defval{v3.sc.th.compat.live.vs2hi}{0.97}
\defval{v3.sc.th.compat.live.vs2lo}{0.92}
\defval{v3.sc.th.compat.marg.gated}{18}
\defval{v3.sc.th.compat.marg.ladder}{250-500-4000}
\defval{v3.sc.th.compat.marg.loss}{0.15}
\defval{v3.sc.th.compat.marg.ni}{yes}
\defval{v3.sc.th.compat.marg.ops}{2.40}
\defval{v3.sc.th.compat.marg.risk}{0.20}
\defval{v3.sc.th.compat.marg.rr}{92.9}
\defval{v3.sc.th.compat.marg.speed}{2.34}
\defval{v3.sc.th.compat.marg.ub}{0.35}
\defval{v3.sc.th.live.n}{300}
\defval{v3.sc.th.ratio.group.gated}{30}
\defval{v3.sc.th.ratio.group.ladder}{500-4000}
\defval{v3.sc.th.ratio.group.loss}{0.05}
\defval{v3.sc.th.ratio.group.ni}{yes}
\defval{v3.sc.th.ratio.group.ops}{1.93}
\defval{v3.sc.th.ratio.group.risk}{0.05}
\defval{v3.sc.th.ratio.group.rr}{93.0}
\defval{v3.sc.th.ratio.group.speed}{1.85}
\defval{v3.sc.th.ratio.group.ub}{0.15}
\defval{v3.sc.th.ratio.live.agree}{100}
\defval{v3.sc.th.ratio.live.speed}{1.62}
\defval{v3.sc.th.ratio.live.speedhi}{1.77}
\defval{v3.sc.th.ratio.live.speedlo}{1.50}
\defval{v3.sc.th.ratio.live.vs2}{1.01}
\defval{v3.sc.th.ratio.live.vs2hi}{1.05}
\defval{v3.sc.th.ratio.live.vs2lo}{0.98}
\defval{v3.sc.th.ratio.marg.gated}{0}
\defval{v3.sc.th.ratio.marg.ladder}{full}
\defval{v3.sc.th.ratio.marg.loss}{0.00}
\defval{v3.sc.th.ratio.marg.ni}{yes}
\defval{v3.sc.th.ratio.marg.ops}{1.00}
\defval{v3.sc.th.ratio.marg.risk}{0.00}
\defval{v3.sc.th.ratio.marg.rr}{93.1}
\defval{v3.sc.th.ratio.marg.speed}{1.00}
\defval{v3.sc.th.ratio.marg.ub}{0.00}
\defval{v3.sc.tl.compat.group.gated}{75}
\defval{v3.sc.tl.compat.group.ladder}{500-4000}
\defval{v3.sc.tl.compat.group.loss}{0.00}
\defval{v3.sc.tl.compat.group.ni}{yes}
\defval{v3.sc.tl.compat.group.ops}{1.05}
\defval{v3.sc.tl.compat.group.risk}{0.00}
\defval{v3.sc.tl.compat.group.rr}{52.9}
\defval{v3.sc.tl.compat.group.speed}{1.04}
\defval{v3.sc.tl.compat.group.ub}{0.00}
\defval{v3.sc.tl.compat.live.agree}{100}
\defval{v3.sc.tl.compat.live.speed}{1.01}
\defval{v3.sc.tl.compat.live.speedhi}{1.04}
\defval{v3.sc.tl.compat.live.speedlo}{0.98}
\defval{v3.sc.tl.compat.live.vs2}{1.02}
\defval{v3.sc.tl.compat.live.vs2hi}{1.04}
\defval{v3.sc.tl.compat.live.vs2lo}{1.01}
\defval{v3.sc.tl.compat.marg.gated}{59}
\defval{v3.sc.tl.compat.marg.ladder}{250-500-4000}
\defval{v3.sc.tl.compat.marg.loss}{0.00}
\defval{v3.sc.tl.compat.marg.ni}{yes}
\defval{v3.sc.tl.compat.marg.ops}{1.10}
\defval{v3.sc.tl.compat.marg.risk}{0.15}
\defval{v3.sc.tl.compat.marg.rr}{52.9}
\defval{v3.sc.tl.compat.marg.speed}{1.09}
\defval{v3.sc.tl.compat.marg.ub}{0.31}
\defval{v3.sc.tl.live.n}{300}
\defval{v3.sc.tl.ratio.group.gated}{80}
\defval{v3.sc.tl.ratio.group.ladder}{500-4000}
\defval{v3.sc.tl.ratio.group.loss}{0.00}
\defval{v3.sc.tl.ratio.group.ni}{yes}
\defval{v3.sc.tl.ratio.group.ops}{1.05}
\defval{v3.sc.tl.ratio.group.risk}{0.00}
\defval{v3.sc.tl.ratio.group.rr}{52.9}
\defval{v3.sc.tl.ratio.group.speed}{1.05}
\defval{v3.sc.tl.ratio.group.ub}{0.00}
\defval{v3.sc.tl.ratio.live.agree}{100}
\defval{v3.sc.tl.ratio.live.speed}{1.01}
\defval{v3.sc.tl.ratio.live.speedhi}{1.04}
\defval{v3.sc.tl.ratio.live.speedlo}{0.99}
\defval{v3.sc.tl.ratio.live.vs2}{1.06}
\defval{v3.sc.tl.ratio.live.vs2hi}{1.08}
\defval{v3.sc.tl.ratio.live.vs2lo}{1.04}
\defval{v3.sc.tl.ratio.marg.gated}{0}
\defval{v3.sc.tl.ratio.marg.ladder}{full}
\defval{v3.sc.tl.ratio.marg.loss}{0.00}
\defval{v3.sc.tl.ratio.marg.ni}{yes}
\defval{v3.sc.tl.ratio.marg.ops}{1.00}
\defval{v3.sc.tl.ratio.marg.risk}{0.00}
\defval{v3.sc.tl.ratio.marg.rr}{52.9}
\defval{v3.sc.tl.ratio.marg.speed}{1.00}
\defval{v3.sc.tl.ratio.marg.ub}{0.00}
\defval{v3.sc.v2_indoor_fcgf.compat.clf}{quadratic logistic}
\defval{v3.sc.v2_indoor_fcgf.compat.gate}{boosted trees}
\defval{v3.sc.v2_indoor_fcgf.ratio.clf}{logistic}
\defval{v3.sc.v2_indoor_fcgf.ratio.gate}{boosted trees}
\defval{v3.sc.v2_indoor_fpfh.compat.clf}{boosted trees}
\defval{v3.sc.v2_indoor_fpfh.compat.gate}{boosted trees}
\defval{v3.sc.v2_indoor_fpfh.ratio.clf}{quadratic logistic}
\defval{v3.sc.v2_indoor_fpfh.ratio.gate}{boosted trees}
\defval{v3.sc.v2_kitti_fcgf.compat.clf}{logistic}
\defval{v3.sc.v2_kitti_fcgf.compat.gate}{none}
\defval{v3.sc.v2_kitti_fcgf.ratio.clf}{logistic ($C{=}0.1$)}
\defval{v3.sc.v2_kitti_fcgf.ratio.gate}{none}
\defval{v3.sc.v2_kitti_fpfh.compat.clf}{quadratic logistic}
\defval{v3.sc.v2_kitti_fpfh.compat.gate}{logistic}
\defval{v3.sc.v2_kitti_fpfh.ratio.clf}{logistic ($C{=}0.1$)}
\defval{v3.sc.v2_kitti_fpfh.ratio.gate}{logistic}
\defval{v3.sc.v3_indoor_fpfh.compat.clf}{logistic ($C{=}0.1$)}
\defval{v3.sc.v3_indoor_fpfh.compat.gate}{boosted trees}
\defval{v3.sc.v3_indoor_fpfh.ratio.clf}{quadratic logistic}
\defval{v3.sc.v3_indoor_fpfh.ratio.gate}{boosted trees}
\defval{v3.tr.bh.compat.group.gated}{19}
\defval{v3.tr.bh.compat.group.ladder}{500-4000}
\defval{v3.tr.bh.compat.group.loss}{0.38}
\defval{v3.tr.bh.compat.group.ni}{yes}
\defval{v3.tr.bh.compat.group.ops}{2.09}
\defval{v3.tr.bh.compat.group.risk}{0.38}
\defval{v3.tr.bh.compat.group.rr}{85.3}
\defval{v3.tr.bh.compat.group.speed}{1.90}
\defval{v3.tr.bh.compat.group.ub}{0.62}
\defval{v3.tr.bh.compat.live.agree}{100}
\defval{v3.tr.bh.compat.live.speed}{1.87}
\defval{v3.tr.bh.compat.live.speedhi}{2.07}
\defval{v3.tr.bh.compat.live.speedlo}{1.70}
\defval{v3.tr.bh.compat.marg.gated}{8}
\defval{v3.tr.bh.compat.marg.ladder}{500-4000}
\defval{v3.tr.bh.compat.marg.loss}{0.53}
\defval{v3.tr.bh.compat.marg.ni}{yes}
\defval{v3.tr.bh.compat.marg.ops}{2.67}
\defval{v3.tr.bh.compat.marg.risk}{0.62}
\defval{v3.tr.bh.compat.marg.rr}{85.1}
\defval{v3.tr.bh.compat.marg.speed}{2.32}
\defval{v3.tr.bh.compat.marg.ub}{0.86}
\defval{v3.tr.bh.live.n}{300}
\defval{v3.tr.bh.ratio.group.gated}{30}
\defval{v3.tr.bh.ratio.group.ladder}{x4}
\defval{v3.tr.bh.ratio.group.loss}{0.00}
\defval{v3.tr.bh.ratio.group.ni}{yes}
\defval{v3.tr.bh.ratio.group.ops}{1.63}
\defval{v3.tr.bh.ratio.group.risk}{0.05}
\defval{v3.tr.bh.ratio.group.rr}{85.7}
\defval{v3.tr.bh.ratio.group.speed}{1.55}
\defval{v3.tr.bh.ratio.group.ub}{0.10}
\defval{v3.tr.bh.ratio.live.agree}{100}
\defval{v3.tr.bh.ratio.live.speed}{1.52}
\defval{v3.tr.bh.ratio.live.speedhi}{1.67}
\defval{v3.tr.bh.ratio.live.speedlo}{1.39}
\defval{v3.tr.bh.ratio.marg.gated}{100}
\defval{v3.tr.bh.ratio.marg.ladder}{250-2000-4000}
\defval{v3.tr.bh.ratio.marg.loss}{0.10}
\defval{v3.tr.bh.ratio.marg.ni}{yes}
\defval{v3.tr.bh.ratio.marg.ops}{1.00}
\defval{v3.tr.bh.ratio.marg.risk}{0.10}
\defval{v3.tr.bh.ratio.marg.rr}{85.6}
\defval{v3.tr.bh.ratio.marg.speed}{1.00}
\defval{v3.tr.bh.ratio.marg.ub}{0.24}
\defval{v3.tr.bl.compat.group.gated}{46}
\defval{v3.tr.bl.compat.group.ladder}{500-4000}
\defval{v3.tr.bl.compat.group.loss}{0.00}
\defval{v3.tr.bl.compat.group.ni}{yes}
\defval{v3.tr.bl.compat.group.ops}{1.08}
\defval{v3.tr.bl.compat.group.risk}{0.00}
\defval{v3.tr.bl.compat.group.rr}{40.2}
\defval{v3.tr.bl.compat.group.speed}{1.05}
\defval{v3.tr.bl.compat.group.ub}{0.00}
\defval{v3.tr.bl.compat.live.agree}{100}
\defval{v3.tr.bl.compat.live.speed}{1.01}
\defval{v3.tr.bl.compat.live.speedhi}{1.04}
\defval{v3.tr.bl.compat.live.speedlo}{0.98}
\defval{v3.tr.bl.compat.marg.gated}{20}
\defval{v3.tr.bl.compat.marg.ladder}{500-4000}
\defval{v3.tr.bl.compat.marg.loss}{0.22}
\defval{v3.tr.bl.compat.marg.ni}{yes}
\defval{v3.tr.bl.compat.marg.ops}{1.17}
\defval{v3.tr.bl.compat.marg.risk}{0.33}
\defval{v3.tr.bl.compat.marg.rr}{40.0}
\defval{v3.tr.bl.compat.marg.speed}{1.10}
\defval{v3.tr.bl.compat.marg.ub}{0.55}
\defval{v3.tr.bl.live.n}{300}
\defval{v3.tr.bl.ratio.group.gated}{76}
\defval{v3.tr.bl.ratio.group.ladder}{x4}
\defval{v3.tr.bl.ratio.group.loss}{0.00}
\defval{v3.tr.bl.ratio.group.ni}{yes}
\defval{v3.tr.bl.ratio.group.ops}{1.03}
\defval{v3.tr.bl.ratio.group.risk}{0.00}
\defval{v3.tr.bl.ratio.group.rr}{40.2}
\defval{v3.tr.bl.ratio.group.speed}{1.00}
\defval{v3.tr.bl.ratio.group.ub}{0.00}
\defval{v3.tr.bl.ratio.live.agree}{100}
\defval{v3.tr.bl.ratio.live.speed}{0.99}
\defval{v3.tr.bl.ratio.live.speedhi}{1.01}
\defval{v3.tr.bl.ratio.live.speedlo}{0.97}
\defval{v3.tr.bl.ratio.marg.gated}{99}
\defval{v3.tr.bl.ratio.marg.ladder}{250-2000-4000}
\defval{v3.tr.bl.ratio.marg.loss}{0.00}
\defval{v3.tr.bl.ratio.marg.ni}{yes}
\defval{v3.tr.bl.ratio.marg.ops}{1.00}
\defval{v3.tr.bl.ratio.marg.risk}{0.00}
\defval{v3.tr.bl.ratio.marg.rr}{40.2}
\defval{v3.tr.bl.ratio.marg.speed}{1.00}
\defval{v3.tr.bl.ratio.marg.ub}{0.00}
\defval{v3.tr.fki.compat.group.gated}{0}
\defval{v3.tr.fki.compat.group.ladder}{full}
\defval{v3.tr.fki.compat.group.loss}{0.00}
\defval{v3.tr.fki.compat.group.ni}{yes}
\defval{v3.tr.fki.compat.group.ops}{1.00}
\defval{v3.tr.fki.compat.group.risk}{0.00}
\defval{v3.tr.fki.compat.group.rr}{93.5}
\defval{v3.tr.fki.compat.group.speed}{1.00}
\defval{v3.tr.fki.compat.group.ub}{0.00}
\defval{v3.tr.fki.compat.marg.gated}{0}
\defval{v3.tr.fki.compat.marg.ladder}{full}
\defval{v3.tr.fki.compat.marg.loss}{0.00}
\defval{v3.tr.fki.compat.marg.ni}{yes}
\defval{v3.tr.fki.compat.marg.ops}{1.00}
\defval{v3.tr.fki.compat.marg.risk}{0.00}
\defval{v3.tr.fki.compat.marg.rr}{93.5}
\defval{v3.tr.fki.compat.marg.speed}{1.00}
\defval{v3.tr.fki.compat.marg.ub}{0.00}
\defval{v3.tr.fki.ratio.group.gated}{0}
\defval{v3.tr.fki.ratio.group.ladder}{full}
\defval{v3.tr.fki.ratio.group.loss}{0.00}
\defval{v3.tr.fki.ratio.group.ni}{yes}
\defval{v3.tr.fki.ratio.group.ops}{1.00}
\defval{v3.tr.fki.ratio.group.risk}{0.00}
\defval{v3.tr.fki.ratio.group.rr}{93.5}
\defval{v3.tr.fki.ratio.group.speed}{1.00}
\defval{v3.tr.fki.ratio.group.ub}{0.00}
\defval{v3.tr.fki.ratio.marg.gated}{0}
\defval{v3.tr.fki.ratio.marg.ladder}{full}
\defval{v3.tr.fki.ratio.marg.loss}{0.00}
\defval{v3.tr.fki.ratio.marg.ni}{yes}
\defval{v3.tr.fki.ratio.marg.ops}{1.00}
\defval{v3.tr.fki.ratio.marg.risk}{0.00}
\defval{v3.tr.fki.ratio.marg.rr}{93.5}
\defval{v3.tr.fki.ratio.marg.speed}{1.00}
\defval{v3.tr.fki.ratio.marg.ub}{0.00}
\defval{v3.tr.fkr.compat.group.gated}{0}
\defval{v3.tr.fkr.compat.group.ladder}{full}
\defval{v3.tr.fkr.compat.group.loss}{0.00}
\defval{v3.tr.fkr.compat.group.ni}{yes}
\defval{v3.tr.fkr.compat.group.ops}{1.00}
\defval{v3.tr.fkr.compat.group.risk}{0.00}
\defval{v3.tr.fkr.compat.group.rr}{92.1}
\defval{v3.tr.fkr.compat.group.speed}{1.00}
\defval{v3.tr.fkr.compat.group.ub}{0.00}
\defval{v3.tr.fkr.compat.marg.gated}{0}
\defval{v3.tr.fkr.compat.marg.ladder}{full}
\defval{v3.tr.fkr.compat.marg.loss}{0.00}
\defval{v3.tr.fkr.compat.marg.ni}{yes}
\defval{v3.tr.fkr.compat.marg.ops}{1.00}
\defval{v3.tr.fkr.compat.marg.risk}{0.00}
\defval{v3.tr.fkr.compat.marg.rr}{92.1}
\defval{v3.tr.fkr.compat.marg.speed}{1.00}
\defval{v3.tr.fkr.compat.marg.ub}{0.00}
\defval{v3.tr.fkr.ratio.group.gated}{0}
\defval{v3.tr.fkr.ratio.group.ladder}{full}
\defval{v3.tr.fkr.ratio.group.loss}{0.00}
\defval{v3.tr.fkr.ratio.group.ni}{yes}
\defval{v3.tr.fkr.ratio.group.ops}{1.00}
\defval{v3.tr.fkr.ratio.group.risk}{0.00}
\defval{v3.tr.fkr.ratio.group.rr}{92.1}
\defval{v3.tr.fkr.ratio.group.speed}{1.00}
\defval{v3.tr.fkr.ratio.group.ub}{0.00}
\defval{v3.tr.fkr.ratio.marg.gated}{0}
\defval{v3.tr.fkr.ratio.marg.ladder}{full}
\defval{v3.tr.fkr.ratio.marg.loss}{0.00}
\defval{v3.tr.fkr.ratio.marg.ni}{yes}
\defval{v3.tr.fkr.ratio.marg.ops}{1.00}
\defval{v3.tr.fkr.ratio.marg.risk}{0.00}
\defval{v3.tr.fkr.ratio.marg.rr}{92.1}
\defval{v3.tr.fkr.ratio.marg.speed}{1.00}
\defval{v3.tr.fkr.ratio.marg.ub}{0.00}
\defval{v3.tr.flo.compat.group.gated}{43}
\defval{v3.tr.flo.compat.group.ladder}{500-4000}
\defval{v3.tr.flo.compat.group.loss}{0.11}
\defval{v3.tr.flo.compat.group.ni}{yes}
\defval{v3.tr.flo.compat.group.ops}{1.17}
\defval{v3.tr.flo.compat.group.risk}{0.28}
\defval{v3.tr.flo.compat.group.rr}{58.3}
\defval{v3.tr.flo.compat.group.speed}{1.12}
\defval{v3.tr.flo.compat.group.ub}{0.39}
\defval{v3.tr.flo.compat.live.agree}{100}
\defval{v3.tr.flo.compat.live.speed}{1.05}
\defval{v3.tr.flo.compat.live.speedhi}{1.09}
\defval{v3.tr.flo.compat.live.speedlo}{1.01}
\defval{v3.tr.flo.compat.marg.gated}{0}
\defval{v3.tr.flo.compat.marg.ladder}{full}
\defval{v3.tr.flo.compat.marg.loss}{0.00}
\defval{v3.tr.flo.compat.marg.ni}{yes}
\defval{v3.tr.flo.compat.marg.ops}{1.00}
\defval{v3.tr.flo.compat.marg.risk}{0.00}
\defval{v3.tr.flo.compat.marg.rr}{58.4}
\defval{v3.tr.flo.compat.marg.speed}{1.00}
\defval{v3.tr.flo.compat.marg.ub}{0.00}
\defval{v3.tr.flo.live.n}{300}
\defval{v3.tr.flo.ratio.group.gated}{81}
\defval{v3.tr.flo.ratio.group.ladder}{500-4000}
\defval{v3.tr.flo.ratio.group.loss}{0.00}
\defval{v3.tr.flo.ratio.group.ni}{yes}
\defval{v3.tr.flo.ratio.group.ops}{1.04}
\defval{v3.tr.flo.ratio.group.risk}{0.00}
\defval{v3.tr.flo.ratio.group.rr}{58.4}
\defval{v3.tr.flo.ratio.group.speed}{1.03}
\defval{v3.tr.flo.ratio.group.ub}{0.00}
\defval{v3.tr.flo.ratio.live.agree}{100}
\defval{v3.tr.flo.ratio.live.speed}{1.02}
\defval{v3.tr.flo.ratio.live.speedhi}{1.04}
\defval{v3.tr.flo.ratio.live.speedlo}{1.00}
\defval{v3.tr.flo.ratio.marg.gated}{45}
\defval{v3.tr.flo.ratio.marg.ladder}{500-4000}
\defval{v3.tr.flo.ratio.marg.loss}{0.45}
\defval{v3.tr.flo.ratio.marg.ni}{yes}
\defval{v3.tr.flo.ratio.marg.ops}{1.34}
\defval{v3.tr.flo.ratio.marg.risk}{0.62}
\defval{v3.tr.flo.ratio.marg.rr}{57.9}
\defval{v3.tr.flo.ratio.marg.speed}{1.29}
\defval{v3.tr.flo.ratio.marg.ub}{0.79}
\defval{v3.tr.fm.compat.group.gated}{74}
\defval{v3.tr.fm.compat.group.ladder}{500-4000}
\defval{v3.tr.fm.compat.group.loss}{0.37}
\defval{v3.tr.fm.compat.group.ni}{yes}
\defval{v3.tr.fm.compat.group.ops}{1.09}
\defval{v3.tr.fm.compat.group.risk}{0.55}
\defval{v3.tr.fm.compat.group.rr}{92.2}
\defval{v3.tr.fm.compat.group.speed}{1.07}
\defval{v3.tr.fm.compat.group.ub}{0.68}
\defval{v3.tr.fm.compat.live.agree}{100}
\defval{v3.tr.fm.compat.live.speed}{1.07}
\defval{v3.tr.fm.compat.live.speedhi}{1.10}
\defval{v3.tr.fm.compat.live.speedlo}{1.04}
\defval{v3.tr.fm.compat.marg.gated}{0}
\defval{v3.tr.fm.compat.marg.ladder}{full}
\defval{v3.tr.fm.compat.marg.loss}{0.00}
\defval{v3.tr.fm.compat.marg.ni}{yes}
\defval{v3.tr.fm.compat.marg.ops}{1.00}
\defval{v3.tr.fm.compat.marg.risk}{0.00}
\defval{v3.tr.fm.compat.marg.rr}{92.6}
\defval{v3.tr.fm.compat.marg.speed}{1.00}
\defval{v3.tr.fm.compat.marg.ub}{0.00}
\defval{v3.tr.fm.live.n}{300}
\defval{v3.tr.fm.ratio.group.gated}{89}
\defval{v3.tr.fm.ratio.group.ladder}{500-4000}
\defval{v3.tr.fm.ratio.group.loss}{0.06}
\defval{v3.tr.fm.ratio.group.ni}{yes}
\defval{v3.tr.fm.ratio.group.ops}{1.02}
\defval{v3.tr.fm.ratio.group.risk}{0.12}
\defval{v3.tr.fm.ratio.group.rr}{92.5}
\defval{v3.tr.fm.ratio.group.speed}{1.02}
\defval{v3.tr.fm.ratio.group.ub}{0.25}
\defval{v3.tr.fm.ratio.live.agree}{100}
\defval{v3.tr.fm.ratio.live.speed}{1.00}
\defval{v3.tr.fm.ratio.live.speedhi}{1.01}
\defval{v3.tr.fm.ratio.live.speedlo}{0.99}
\defval{v3.tr.fm.ratio.marg.gated}{8}
\defval{v3.tr.fm.ratio.marg.ladder}{500-4000}
\defval{v3.tr.fm.ratio.marg.loss}{0.43}
\defval{v3.tr.fm.ratio.marg.ni}{yes}
\defval{v3.tr.fm.ratio.marg.ops}{5.55}
\defval{v3.tr.fm.ratio.marg.risk}{0.68}
\defval{v3.tr.fm.ratio.marg.rr}{92.2}
\defval{v3.tr.fm.ratio.marg.speed}{4.56}
\defval{v3.tr.fm.ratio.marg.ub}{0.80}
\defval{v3.tr.ki.compat.group.gated}{40}
\defval{v3.tr.ki.compat.group.ladder}{250-2000-4000}
\defval{v3.tr.ki.compat.group.loss}{0.18}
\defval{v3.tr.ki.compat.group.ni}{yes}
\defval{v3.tr.ki.compat.group.ops}{1.35}
\defval{v3.tr.ki.compat.group.risk}{0.18}
\defval{v3.tr.ki.compat.group.rr}{92.1}
\defval{v3.tr.ki.compat.group.speed}{1.18}
\defval{v3.tr.ki.compat.group.ub}{0.54}
\defval{v3.tr.ki.compat.live.agree}{97}
\defval{v3.tr.ki.compat.live.speed}{1.12}
\defval{v3.tr.ki.compat.live.speedhi}{1.18}
\defval{v3.tr.ki.compat.live.speedlo}{1.07}
\defval{v3.tr.ki.compat.marg.gated}{8}
\defval{v3.tr.ki.compat.marg.ladder}{250-2000-4000}
\defval{v3.tr.ki.compat.marg.loss}{0.54}
\defval{v3.tr.ki.compat.marg.ni}{no}
\defval{v3.tr.ki.compat.marg.ops}{1.80}
\defval{v3.tr.ki.compat.marg.risk}{0.72}
\defval{v3.tr.ki.compat.marg.rr}{91.7}
\defval{v3.tr.ki.compat.marg.speed}{1.41}
\defval{v3.tr.ki.compat.marg.ub}{1.26}
\defval{v3.tr.ki.live.n}{300}
\defval{v3.tr.ki.ratio.group.gated}{25}
\defval{v3.tr.ki.ratio.group.ladder}{250-1000-2000-4000}
\defval{v3.tr.ki.ratio.group.loss}{0.18}
\defval{v3.tr.ki.ratio.group.ni}{yes}
\defval{v3.tr.ki.ratio.group.ops}{1.73}
\defval{v3.tr.ki.ratio.group.risk}{0.18}
\defval{v3.tr.ki.ratio.group.rr}{92.1}
\defval{v3.tr.ki.ratio.group.speed}{1.51}
\defval{v3.tr.ki.ratio.group.ub}{0.54}
\defval{v3.tr.ki.ratio.live.agree}{99}
\defval{v3.tr.ki.ratio.live.speed}{1.40}
\defval{v3.tr.ki.ratio.live.speedhi}{1.52}
\defval{v3.tr.ki.ratio.live.speedlo}{1.29}
\defval{v3.tr.ki.ratio.marg.gated}{12}
\defval{v3.tr.ki.ratio.marg.ladder}{250-1000-2000-4000}
\defval{v3.tr.ki.ratio.marg.loss}{0.54}
\defval{v3.tr.ki.ratio.marg.ni}{no}
\defval{v3.tr.ki.ratio.marg.ops}{2.14}
\defval{v3.tr.ki.ratio.marg.risk}{0.54}
\defval{v3.tr.ki.ratio.marg.rr}{91.7}
\defval{v3.tr.ki.ratio.marg.speed}{1.81}
\defval{v3.tr.ki.ratio.marg.ub}{1.08}
\defval{v3.tr.kr.compat.group.gated}{71}
\defval{v3.tr.kr.compat.group.ladder}{250-2000-4000}
\defval{v3.tr.kr.compat.group.loss}{\ensuremath{-}0.08}
\defval{v3.tr.kr.compat.group.ni}{yes}
\defval{v3.tr.kr.compat.group.ops}{1.13}
\defval{v3.tr.kr.compat.group.risk}{0.00}
\defval{v3.tr.kr.compat.group.rr}{62.7}
\defval{v3.tr.kr.compat.group.speed}{1.06}
\defval{v3.tr.kr.compat.group.ub}{0.00}
\defval{v3.tr.kr.compat.live.agree}{99}
\defval{v3.tr.kr.compat.live.speed}{1.03}
\defval{v3.tr.kr.compat.live.speedhi}{1.06}
\defval{v3.tr.kr.compat.live.speedlo}{1.00}
\defval{v3.tr.kr.compat.marg.gated}{22}
\defval{v3.tr.kr.compat.marg.ladder}{250-2000-4000}
\defval{v3.tr.kr.compat.marg.loss}{0.69}
\defval{v3.tr.kr.compat.marg.ni}{no}
\defval{v3.tr.kr.compat.marg.ops}{1.37}
\defval{v3.tr.kr.compat.marg.risk}{0.92}
\defval{v3.tr.kr.compat.marg.rr}{61.9}
\defval{v3.tr.kr.compat.marg.speed}{1.15}
\defval{v3.tr.kr.compat.marg.ub}{1.15}
\defval{v3.tr.kr.live.n}{300}
\defval{v3.tr.kr.ratio.group.gated}{58}
\defval{v3.tr.kr.ratio.group.ladder}{250-1000-2000-4000}
\defval{v3.tr.kr.ratio.group.loss}{0.15}
\defval{v3.tr.kr.ratio.group.ni}{yes}
\defval{v3.tr.kr.ratio.group.ops}{1.24}
\defval{v3.tr.kr.ratio.group.risk}{0.15}
\defval{v3.tr.kr.ratio.group.rr}{62.4}
\defval{v3.tr.kr.ratio.group.speed}{1.15}
\defval{v3.tr.kr.ratio.group.ub}{0.38}
\defval{v3.tr.kr.ratio.live.agree}{99}
\defval{v3.tr.kr.ratio.live.speed}{1.10}
\defval{v3.tr.kr.ratio.live.speedhi}{1.15}
\defval{v3.tr.kr.ratio.live.speedlo}{1.06}
\defval{v3.tr.kr.ratio.marg.gated}{37}
\defval{v3.tr.kr.ratio.marg.ladder}{250-1000-2000-4000}
\defval{v3.tr.kr.ratio.marg.loss}{0.53}
\defval{v3.tr.kr.ratio.marg.ni}{yes}
\defval{v3.tr.kr.ratio.marg.ops}{1.38}
\defval{v3.tr.kr.ratio.marg.risk}{0.61}
\defval{v3.tr.kr.ratio.marg.rr}{62.1}
\defval{v3.tr.kr.ratio.marg.speed}{1.24}
\defval{v3.tr.kr.ratio.marg.ub}{0.92}
\defval{v3.tr.lo.compat.group.gated}{43}
\defval{v3.tr.lo.compat.group.ladder}{500-4000}
\defval{v3.tr.lo.compat.group.loss}{0.06}
\defval{v3.tr.lo.compat.group.ni}{yes}
\defval{v3.tr.lo.compat.group.ops}{1.08}
\defval{v3.tr.lo.compat.group.risk}{0.17}
\defval{v3.tr.lo.compat.group.rr}{36.5}
\defval{v3.tr.lo.compat.group.speed}{1.04}
\defval{v3.tr.lo.compat.group.ub}{0.28}
\defval{v3.tr.lo.compat.live.agree}{100}
\defval{v3.tr.lo.compat.live.speed}{1.03}
\defval{v3.tr.lo.compat.live.speedhi}{1.07}
\defval{v3.tr.lo.compat.live.speedlo}{1.00}
\defval{v3.tr.lo.compat.marg.gated}{23}
\defval{v3.tr.lo.compat.marg.ladder}{500-4000}
\defval{v3.tr.lo.compat.marg.loss}{0.11}
\defval{v3.tr.lo.compat.marg.ni}{yes}
\defval{v3.tr.lo.compat.marg.ops}{1.12}
\defval{v3.tr.lo.compat.marg.risk}{0.22}
\defval{v3.tr.lo.compat.marg.rr}{36.4}
\defval{v3.tr.lo.compat.marg.speed}{1.06}
\defval{v3.tr.lo.compat.marg.ub}{0.34}
\defval{v3.tr.lo.live.n}{300}
\defval{v3.tr.lo.ratio.group.gated}{79}
\defval{v3.tr.lo.ratio.group.ladder}{x4}
\defval{v3.tr.lo.ratio.group.loss}{0.06}
\defval{v3.tr.lo.ratio.group.ni}{yes}
\defval{v3.tr.lo.ratio.group.ops}{1.03}
\defval{v3.tr.lo.ratio.group.risk}{0.06}
\defval{v3.tr.lo.ratio.group.rr}{36.5}
\defval{v3.tr.lo.ratio.group.speed}{1.01}
\defval{v3.tr.lo.ratio.group.ub}{0.17}
\defval{v3.tr.lo.ratio.live.agree}{100}
\defval{v3.tr.lo.ratio.live.speed}{1.01}
\defval{v3.tr.lo.ratio.live.speedhi}{1.04}
\defval{v3.tr.lo.ratio.live.speedlo}{0.98}
\defval{v3.tr.lo.ratio.marg.gated}{100}
\defval{v3.tr.lo.ratio.marg.ladder}{250-2000-4000}
\defval{v3.tr.lo.ratio.marg.loss}{0.06}
\defval{v3.tr.lo.ratio.marg.ni}{yes}
\defval{v3.tr.lo.ratio.marg.ops}{1.00}
\defval{v3.tr.lo.ratio.marg.risk}{0.06}
\defval{v3.tr.lo.ratio.marg.rr}{36.5}
\defval{v3.tr.lo.ratio.marg.speed}{1.00}
\defval{v3.tr.lo.ratio.marg.ub}{0.17}
\defval{v3.tr.m.compat.group.gated}{17}
\defval{v3.tr.m.compat.group.ladder}{500-4000}
\defval{v3.tr.m.compat.group.loss}{0.55}
\defval{v3.tr.m.compat.group.ni}{yes}
\defval{v3.tr.m.compat.group.ops}{1.94}
\defval{v3.tr.m.compat.group.risk}{0.55}
\defval{v3.tr.m.compat.group.rr}{81.3}
\defval{v3.tr.m.compat.group.speed}{1.77}
\defval{v3.tr.m.compat.group.ub}{0.86}
\defval{v3.tr.m.compat.live.agree}{100}
\defval{v3.tr.m.compat.live.speed}{1.75}
\defval{v3.tr.m.compat.live.speedhi}{1.93}
\defval{v3.tr.m.compat.live.speedlo}{1.60}
\defval{v3.tr.m.compat.marg.gated}{6}
\defval{v3.tr.m.compat.marg.ladder}{500-4000}
\defval{v3.tr.m.compat.marg.loss}{0.74}
\defval{v3.tr.m.compat.marg.ni}{no}
\defval{v3.tr.m.compat.marg.ops}{2.41}
\defval{v3.tr.m.compat.marg.risk}{0.80}
\defval{v3.tr.m.compat.marg.rr}{81.1}
\defval{v3.tr.m.compat.marg.speed}{2.11}
\defval{v3.tr.m.compat.marg.ub}{1.17}
\defval{v3.tr.m.live.n}{300}
\defval{v3.tr.m.ratio.group.gated}{32}
\defval{v3.tr.m.ratio.group.ladder}{x4}
\defval{v3.tr.m.ratio.group.loss}{0.25}
\defval{v3.tr.m.ratio.group.ni}{yes}
\defval{v3.tr.m.ratio.group.ops}{1.56}
\defval{v3.tr.m.ratio.group.risk}{0.25}
\defval{v3.tr.m.ratio.group.rr}{81.6}
\defval{v3.tr.m.ratio.group.speed}{1.48}
\defval{v3.tr.m.ratio.group.ub}{0.49}
\defval{v3.tr.m.ratio.live.agree}{100}
\defval{v3.tr.m.ratio.live.speed}{1.50}
\defval{v3.tr.m.ratio.live.speedhi}{1.65}
\defval{v3.tr.m.ratio.live.speedlo}{1.39}
\defval{v3.tr.m.ratio.marg.gated}{100}
\defval{v3.tr.m.ratio.marg.ladder}{250-2000-4000}
\defval{v3.tr.m.ratio.marg.loss}{0.00}
\defval{v3.tr.m.ratio.marg.ni}{yes}
\defval{v3.tr.m.ratio.marg.ops}{1.00}
\defval{v3.tr.m.ratio.marg.risk}{0.00}
\defval{v3.tr.m.ratio.marg.rr}{81.9}
\defval{v3.tr.m.ratio.marg.speed}{1.00}
\defval{v3.tr.m.ratio.marg.ub}{0.00}
\defval{v3.tr.th.compat.group.gated}{20}
\defval{v3.tr.th.compat.group.ladder}{500-4000}
\defval{v3.tr.th.compat.group.loss}{0.00}
\defval{v3.tr.th.compat.group.ni}{yes}
\defval{v3.tr.th.compat.group.ops}{2.45}
\defval{v3.tr.th.compat.group.risk}{0.00}
\defval{v3.tr.th.compat.group.rr}{92.9}
\defval{v3.tr.th.compat.group.speed}{2.19}
\defval{v3.tr.th.compat.group.ub}{0.00}
\defval{v3.tr.th.compat.live.agree}{100}
\defval{v3.tr.th.compat.live.speed}{2.10}
\defval{v3.tr.th.compat.live.speedhi}{2.36}
\defval{v3.tr.th.compat.live.speedlo}{1.90}
\defval{v3.tr.th.compat.live.vs2}{1.28}
\defval{v3.tr.th.compat.live.vs2hi}{1.39}
\defval{v3.tr.th.compat.live.vs2lo}{1.18}
\defval{v3.tr.th.compat.marg.gated}{2}
\defval{v3.tr.th.compat.marg.ladder}{500-4000}
\defval{v3.tr.th.compat.marg.loss}{0.25}
\defval{v3.tr.th.compat.marg.ni}{yes}
\defval{v3.tr.th.compat.marg.ops}{3.02}
\defval{v3.tr.th.compat.marg.risk}{0.25}
\defval{v3.tr.th.compat.marg.rr}{92.7}
\defval{v3.tr.th.compat.marg.speed}{2.55}
\defval{v3.tr.th.compat.marg.ub}{0.46}
\defval{v3.tr.th.live.n}{300}
\defval{v3.tr.th.ratio.group.gated}{28}
\defval{v3.tr.th.ratio.group.ladder}{x4}
\defval{v3.tr.th.ratio.group.loss}{0.05}
\defval{v3.tr.th.ratio.group.ni}{yes}
\defval{v3.tr.th.ratio.group.ops}{1.75}
\defval{v3.tr.th.ratio.group.risk}{0.05}
\defval{v3.tr.th.ratio.group.rr}{92.9}
\defval{v3.tr.th.ratio.group.speed}{1.66}
\defval{v3.tr.th.ratio.group.ub}{0.15}
\defval{v3.tr.th.ratio.live.agree}{100}
\defval{v3.tr.th.ratio.live.speed}{1.57}
\defval{v3.tr.th.ratio.live.speedhi}{1.73}
\defval{v3.tr.th.ratio.live.speedlo}{1.44}
\defval{v3.tr.th.ratio.live.vs2}{0.94}
\defval{v3.tr.th.ratio.live.vs2hi}{0.99}
\defval{v3.tr.th.ratio.live.vs2lo}{0.89}
\defval{v3.tr.th.ratio.marg.gated}{25}
\defval{v3.tr.th.ratio.marg.ladder}{x4}
\defval{v3.tr.th.ratio.marg.loss}{0.25}
\defval{v3.tr.th.ratio.marg.ni}{yes}
\defval{v3.tr.th.ratio.marg.ops}{2.17}
\defval{v3.tr.th.ratio.marg.risk}{0.25}
\defval{v3.tr.th.ratio.marg.rr}{92.7}
\defval{v3.tr.th.ratio.marg.speed}{2.05}
\defval{v3.tr.th.ratio.marg.ub}{0.46}
\defval{v3.tr.tl.compat.group.gated}{66}
\defval{v3.tr.tl.compat.group.ladder}{500-4000}
\defval{v3.tr.tl.compat.group.loss}{0.15}
\defval{v3.tr.tl.compat.group.ni}{yes}
\defval{v3.tr.tl.compat.group.ops}{1.10}
\defval{v3.tr.tl.compat.group.risk}{0.15}
\defval{v3.tr.tl.compat.group.rr}{51.6}
\defval{v3.tr.tl.compat.group.speed}{1.08}
\defval{v3.tr.tl.compat.group.ub}{0.46}
\defval{v3.tr.tl.compat.live.agree}{100}
\defval{v3.tr.tl.compat.live.speed}{1.05}
\defval{v3.tr.tl.compat.live.speedhi}{1.08}
\defval{v3.tr.tl.compat.live.speedlo}{1.02}
\defval{v3.tr.tl.compat.live.vs2}{1.05}
\defval{v3.tr.tl.compat.live.vs2hi}{1.08}
\defval{v3.tr.tl.compat.live.vs2lo}{1.03}
\defval{v3.tr.tl.compat.marg.gated}{14}
\defval{v3.tr.tl.compat.marg.ladder}{500-4000}
\defval{v3.tr.tl.compat.marg.loss}{0.46}
\defval{v3.tr.tl.compat.marg.ni}{yes}
\defval{v3.tr.tl.compat.marg.ops}{1.21}
\defval{v3.tr.tl.compat.marg.risk}{0.46}
\defval{v3.tr.tl.compat.marg.rr}{51.3}
\defval{v3.tr.tl.compat.marg.speed}{1.14}
\defval{v3.tr.tl.compat.marg.ub}{0.93}
\defval{v3.tr.tl.live.n}{300}
\defval{v3.tr.tl.ratio.group.gated}{75}
\defval{v3.tr.tl.ratio.group.ladder}{x4}
\defval{v3.tr.tl.ratio.group.loss}{0.00}
\defval{v3.tr.tl.ratio.group.ni}{yes}
\defval{v3.tr.tl.ratio.group.ops}{1.04}
\defval{v3.tr.tl.ratio.group.risk}{0.00}
\defval{v3.tr.tl.ratio.group.rr}{51.8}
\defval{v3.tr.tl.ratio.group.speed}{1.01}
\defval{v3.tr.tl.ratio.group.ub}{0.00}
\defval{v3.tr.tl.ratio.live.agree}{100}
\defval{v3.tr.tl.ratio.live.speed}{1.00}
\defval{v3.tr.tl.ratio.live.speedhi}{1.03}
\defval{v3.tr.tl.ratio.live.speedlo}{0.98}
\defval{v3.tr.tl.ratio.live.vs2}{1.05}
\defval{v3.tr.tl.ratio.live.vs2hi}{1.07}
\defval{v3.tr.tl.ratio.live.vs2lo}{1.03}
\defval{v3.tr.tl.ratio.marg.gated}{76}
\defval{v3.tr.tl.ratio.marg.ladder}{x4}
\defval{v3.tr.tl.ratio.marg.loss}{0.00}
\defval{v3.tr.tl.ratio.marg.ni}{yes}
\defval{v3.tr.tl.ratio.marg.ops}{1.07}
\defval{v3.tr.tl.ratio.marg.risk}{0.00}
\defval{v3.tr.tl.ratio.marg.rr}{51.8}
\defval{v3.tr.tl.ratio.marg.speed}{1.05}
\defval{v3.tr.tl.ratio.marg.ub}{0.00}
\defval{v3.tr.v2_indoor_fcgf.compat.clf}{boosted trees}
\defval{v3.tr.v2_indoor_fcgf.compat.gate}{boosted trees}
\defval{v3.tr.v2_indoor_fcgf.ratio.clf}{logistic ($C{=}0.1$)}
\defval{v3.tr.v2_indoor_fcgf.ratio.gate}{boosted trees}
\defval{v3.tr.v2_indoor_fpfh.compat.clf}{boosted trees}
\defval{v3.tr.v2_indoor_fpfh.compat.gate}{logistic}
\defval{v3.tr.v2_indoor_fpfh.ratio.clf}{quadratic logistic}
\defval{v3.tr.v2_indoor_fpfh.ratio.gate}{boosted trees}
\defval{v3.tr.v2_kitti_fcgf.compat.clf}{logistic}
\defval{v3.tr.v2_kitti_fcgf.compat.gate}{none}
\defval{v3.tr.v2_kitti_fcgf.ratio.clf}{logistic ($C{=}0.1$)}
\defval{v3.tr.v2_kitti_fcgf.ratio.gate}{none}
\defval{v3.tr.v2_kitti_fpfh.compat.clf}{logistic ($C{=}0.1$)}
\defval{v3.tr.v2_kitti_fpfh.compat.gate}{logistic}
\defval{v3.tr.v2_kitti_fpfh.ratio.clf}{logistic}
\defval{v3.tr.v2_kitti_fpfh.ratio.gate}{logistic}
\defval{v3.tr.v3_indoor_fpfh.compat.clf}{quadratic logistic}
\defval{v3.tr.v3_indoor_fpfh.compat.gate}{boosted trees}
\defval{v3.tr.v3_indoor_fpfh.ratio.clf}{logistic ($C{=}0.1$)}
\defval{v3.tr.v3_indoor_fpfh.ratio.gate}{boosted trees}
\defval{v3_indoor_fpfh.n.cal}{3,000}
\defval{v3_indoor_fpfh.n.fit}{1,000}
\defval{wc.sc.0.10.3DLoMatch.risk}{0.00}
\defval{wc.sc.0.10.3DLoMatch.speed}{0.98}
\defval{wc.sc.0.10.3DMatch.risk}{0.12}
\defval{wc.sc.0.10.3DMatch.speed}{1.34}
\defval{wc.sc.0.10.kitti_raw_blind.risk}{0.23}
\defval{wc.sc.0.10.kitti_raw_blind.speed}{0.99}
\defval{wc.sc.0.10.kitti_test.risk}{0.36}
\defval{wc.sc.0.10.kitti_test.speed}{1.00}
\defval{wc.sc.0.10.v2_blind_hi.risk}{0.05}
\defval{wc.sc.0.10.v2_blind_hi.speed}{1.41}
\defval{wc.sc.0.10.v2_blind_lo.risk}{0.00}
\defval{wc.sc.0.10.v2_blind_lo.speed}{0.99}
\defval{wc.sc.0.25.3DLoMatch.risk}{0.06}
\defval{wc.sc.0.25.3DLoMatch.speed}{0.97}
\defval{wc.sc.0.25.3DMatch.risk}{0.12}
\defval{wc.sc.0.25.3DMatch.speed}{1.55}
\defval{wc.sc.0.25.kitti_raw_blind.risk}{0.15}
\defval{wc.sc.0.25.kitti_raw_blind.speed}{1.00}
\defval{wc.sc.0.25.kitti_test.risk}{0.00}
\defval{wc.sc.0.25.kitti_test.speed}{1.05}
\defval{wc.sc.0.25.v2_blind_hi.risk}{0.10}
\defval{wc.sc.0.25.v2_blind_hi.speed}{1.67}
\defval{wc.sc.0.25.v2_blind_lo.risk}{0.00}
\defval{wc.sc.0.25.v2_blind_lo.speed}{0.98}
\defval{wc.sc.none.3DLoMatch.risk}{0.06}
\defval{wc.sc.none.3DLoMatch.speed}{0.97}
\defval{wc.sc.none.3DMatch.risk}{0.12}
\defval{wc.sc.none.3DMatch.speed}{1.55}
\defval{wc.sc.none.kitti_raw_blind.risk}{0.08}
\defval{wc.sc.none.kitti_raw_blind.speed}{0.95}
\defval{wc.sc.none.kitti_test.risk}{0.18}
\defval{wc.sc.none.kitti_test.speed}{1.15}
\defval{wc.sc.none.v2_blind_hi.risk}{0.10}
\defval{wc.sc.none.v2_blind_hi.speed}{1.67}
\defval{wc.sc.none.v2_blind_lo.risk}{0.00}
\defval{wc.sc.none.v2_blind_lo.speed}{0.98}
\defval{wc.tr.0.10.3DLoMatch.risk}{0.00}
\defval{wc.tr.0.10.3DLoMatch.speed}{1.00}
\defval{wc.tr.0.10.3DMatch.risk}{0.00}
\defval{wc.tr.0.10.3DMatch.speed}{1.00}
\defval{wc.tr.0.10.kitti_raw_blind.risk}{0.00}
\defval{wc.tr.0.10.kitti_raw_blind.speed}{1.05}
\defval{wc.tr.0.10.kitti_test.risk}{0.00}
\defval{wc.tr.0.10.kitti_test.speed}{1.07}
\defval{wc.tr.0.10.v2_blind_hi.risk}{0.00}
\defval{wc.tr.0.10.v2_blind_hi.speed}{1.00}
\defval{wc.tr.0.10.v2_blind_lo.risk}{0.00}
\defval{wc.tr.0.10.v2_blind_lo.speed}{1.00}
\defval{wc.tr.0.25.3DLoMatch.risk}{0.06}
\defval{wc.tr.0.25.3DLoMatch.speed}{0.97}
\defval{wc.tr.0.25.3DMatch.risk}{0.18}
\defval{wc.tr.0.25.3DMatch.speed}{1.45}
\defval{wc.tr.0.25.kitti_raw_blind.risk}{0.08}
\defval{wc.tr.0.25.kitti_raw_blind.speed}{1.01}
\defval{wc.tr.0.25.kitti_test.risk}{0.72}
\defval{wc.tr.0.25.kitti_test.speed}{1.09}
\defval{wc.tr.0.25.v2_blind_hi.risk}{0.05}
\defval{wc.tr.0.25.v2_blind_hi.speed}{1.57}
\defval{wc.tr.0.25.v2_blind_lo.risk}{0.00}
\defval{wc.tr.0.25.v2_blind_lo.speed}{0.98}
\defval{wc.tr.none.3DLoMatch.risk}{0.06}
\defval{wc.tr.none.3DLoMatch.speed}{0.97}
\defval{wc.tr.none.3DMatch.risk}{0.18}
\defval{wc.tr.none.3DMatch.speed}{1.45}
\defval{wc.tr.none.kitti_raw_blind.risk}{0.31}
\defval{wc.tr.none.kitti_raw_blind.speed}{0.95}
\defval{wc.tr.none.kitti_test.risk}{0.36}
\defval{wc.tr.none.kitti_test.speed}{1.14}
\defval{wc.tr.none.v2_blind_hi.risk}{0.05}
\defval{wc.tr.none.v2_blind_hi.speed}{1.57}
\defval{wc.tr.none.v2_blind_lo.risk}{0.00}
\defval{wc.tr.none.v2_blind_lo.speed}{0.98}

\makeatletter
\def\input@path{{Supp_overleaf/}}
\makeatother

\title{Not All Pairs Need All Correspondences: Correspondence-Adaptive Budgets with Calibrated Risk for Robust Point Cloud Registration}

\author[1]{Aleix Francia Albert}
\author[2]{Neil De La Fuente}
\affiliation[1]{Independent Researcher}
\affiliation[2]{ETH Zürich}
\metadata[Date]{%
    \today\\
    \textbf{Correspondence:} \email{afranciaa2501@gmail.com}\\
    \textbf{\twemoji{house with garden} Project:}
    \href{https://cab3d.github.io/}{https://cab3d.github.io/}
}

\abstract{
Robust 3D point cloud registration spends much of its runtime building compatibility structures over large correspondence sets. When the correspondences are sorted by geometric consistency, many pairs can be registered from a short prefix, although the required number of correspondences varies from pair to pair. We propose Correspondence-Adaptive Budgets (CAB), a plug-and-play wrapper around existing estimators that chooses the budget for each pair. A lightweight gate sends hard pairs directly to the full budget, and for the remaining pairs the estimator runs on increasingly long prefixes until a controller decides to stop. We calibrate the controller separately for each difficulty group using Learn-then-Test. Assuming i.i.d. pairs within each group, this guarantees with 90\% confidence that the probability of the full estimator succeeding and CAB failing is at most 1\%, regardless of the mixture of difficulty groups. On a pre-registered blind test of 2,623 previously unseen pairs, CAB matches the recall of the full estimator while achieving CPU speedups of 1.68×, 2.10× and 2.71× for SC²-PCR, TurboReg and MAC, respectively, on pairs with more than 30\% overlap. GPU speedups range from 1.78$\times$ to 3.44$\times$. At lower overlap, CAB remains at least as fast as the full budget estimator.  On a second blind test with recalibration, the risk of CAB stays at or below 0.31\%, while marginal calibration reaches 1.7--2.5\% above 30\% overlap. Over all 72 conditions, the highest realized risk is 0.62\%.
}

\teaser{%
  \begin{center}
    \vspace{4pt}
    \includegraphics[width=\textwidth]{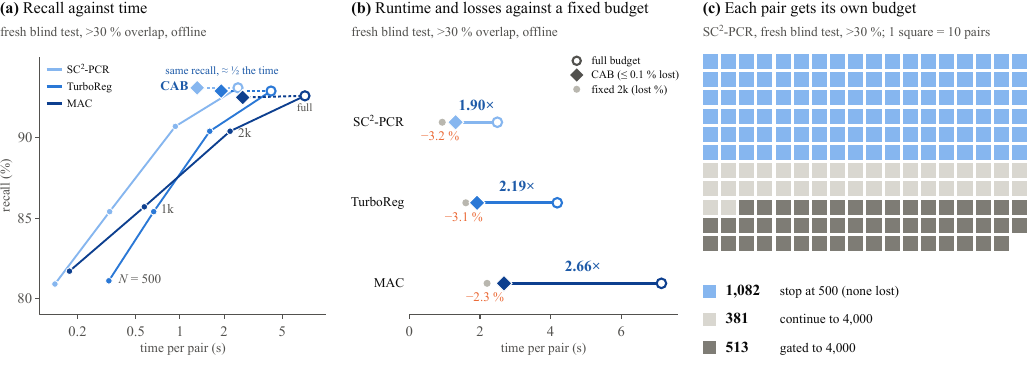}
    \captionof{figure}{\textbf{Correspondence-adaptive registration} (fresh blind test, 1{,}976 pairs with ${>}\,30$\,\% overlap; offline time per pair). (a)~Recall against time: fixed budgets of 500 to 4{,}000 correspondences trade recall for time, while \method reaches the full budget's recall in about half its time. (b)~\method runs \SCP, TurboReg and MAC 1.90--2.66$\times$ faster than the full budget and loses at most 0.1\,\% of all pairs. A fixed budget of 2{,}000 correspondences is faster still but loses 2.3--3.2\,\%.(c)~With \SCP, 1{,}082 pairs stop after the first 500 correspondences without losing a registration, 381 continue to all 4{,}000, and the gate sends 513 there directly.}
    \label{fig:teaser}
  \end{center}
}

\begin{document}
\maketitle

\newpage
\vspace{-\baselineskip}
\section{Introduction}
\label{sec:intro}

Point cloud registration estimates a rigid transformation from putative correspondences that may contain many outliers. Robust estimators handle them with higher-order geometric compatibilities, at a high computational cost. They need no training and work with any descriptor, making them suitable when in-domain training data is scarce, but their cost limits real-time use~\cite{zhang2024fastmac,yan2025turboreg}. Pairs differ in how many correspondences they need, and some cannot be registered even with all of them. With correspondences ordered by geometric consistency, \SCP registers \val{sc.m.compat.fix0.rr}\,\% of the 3DMatch pairs from the first 250 of up to 4,000 correspondences, against \val{sc.m.ratio.fix0.rr}\,\% in the usual descriptor-ratio order and \val{sc.m.compat.fix4.rr}\,\% with all of them.

\medskip
A uniform budget gives easy pairs more correspondences than they need, but hard pairs actually need all of them. Uniform sampling may discard critical inliers, while fewer seeds or simpler graphs impose fixed accuracy--efficiency trade-offs. These shortcuts do not offer control over their failures as the mix of pair difficulty changes. So the question we try to answer in this paper is: \emph{can a robust estimator adapt computation to each pair while explicitly controlling the risk?}

\medskip
We introduce Correspondence-Adaptive Budgets (CAB), a drop-in framework for adaptive robust point cloud registration that is complementary to faster estimators and graph samplers~\cite{zhang2024fastmac,yan2025turboreg}. CAB wraps these estimators unchanged and decides per pair how much input they receive, whereas their cheaper settings fix the accuracy--efficiency trade-off in advance (\cref{sec:equaltime}). CAB orders correspondences so that geometrically consistent ones, and therefore likely inliers, come first, and runs the unmodified estimator on progressively larger prefixes. A controller decides when the budget suffices, and a lightweight gate sends pairs unlikely to benefit straight to the full budget. Since average-case efficiency alone gives no control over the failures adaptation introduces, we frame adaptive budgeting as a bounded-loss problem. A loss occurs when the full-budget estimator registers a pair but CAB does not,
\[ L = \mathds{1}\{\text{full budget succeeds} \land \text{CAB fails}\}, \]
and CAB controls the probability of this event.

\medskip
Group-conditional Learn-then-Test (LTT) calibration bounds this risk within each difficulty group, hence under any group mixture, provided calibration and test pairs are i.i.d.\ within groups. Since pairs from the same scene are dependent and test scenes differ from calibration scenes, we assess the bound empirically on new scenes (\cref{sec:shift}). We evaluate CAB with three estimators and two descriptor types under pre-registered protocols, including a final blind test on 2,623 unseen indoor pairs. Above 30\% overlap (1,976 pairs), CAB achieves 1.68--2.71$\times$ CPU and 1.78--3.44$\times$ GPU speed-ups with non-inferior recall. At low overlap (647 pairs), it maintains the same recall at full-budget speed or faster (1.01--1.06$\times$). 

\medskip
Across 72 conditions, realized risk never exceeds 0.62\%, below the 1\% target. Marginal calibration and uniform sampling exceed it, while CAB's mean runtime is at most 4\% above the full budget. Unlike calibrated neural early exits~\cite{schuster2022calm,jazbec2024fastyetsafe} and PROSAC's RANSAC sample ordering~\cite{chum2005prosac}, CAB adapts the input budget of an unmodified, training-free geometric estimator. Our contributions are:

\medskip
\begin{itemize}[leftmargin=*]
\item \textbf{Informative ordering.} A two-pass geometric ordering that prioritizes likely inliers, enabling early stopping on growing prefixes.

\item \textbf{Group-conditional calibration.} Learn-then-Test per difficulty group bounds the risk of losing full-budget successes for any group mixture, formally for i.i.d.\ pairs.

\item \textbf{Adaptive efficiency.} On two blind indoor tests, CAB speeds up three estimators \val{v3.sc.th.compat.live.speed}--\val{v3.mc.th.compat.live.speed}$\times$ and 1.77--2.39$\times$ on the CPU above 30\% overlap with non-inferior recall.
\end{itemize} 
\section{Related Work} 
\label{sec:related} 

\paragraph{Correspondence-based registration.}
Robust registration starts from putative matches of hand-crafted or learned descriptors such as FPFH~\cite{rusu2009fpfh} and FCGF~\cite{choy2019fcgf}, or from overlap-aware matchers like PREDATOR~\cite{huang2021predator} and GeoTransformer~\cite{qin2022geotransformer}. Geometric consistency then rejects outliers: spectral matching~\cite{leordeanu2005spectral} and mutual voting~\cite{yang2024mutualvoting} rank matches by it, PointDSC~\cite{bai2021pointdsc} and ICC~\cite{yuan2024icc} learn inlier confidence, and SC$^2$-PCR~\cite{chen2022sc2pcr}, MAC~\cite{zhang2023mac} and TurboReg~\cite{yan2025turboreg} search compatibility graphs for hypotheses.
CAB orders and filters the input with a cheap anchor-based score.

\medskip
\paragraph{Reducing estimation cost.}
PROSAC~\cite{chum2005prosac} samples from progressively larger sets of top-ranked matches, sequential testing~\cite{chum2008optimal} abandons poor RANSAC~\cite{fischler1981ransac} hypotheses early, and BANSAC~\cite{piedade2023bansac} adapts sampling and termination. Graph-based estimators are sped up by subsampling the compatibility graph (FastMAC~\cite{zhang2024fastmac}), $k$-core pruning (KISS-Matcher~\cite{lim2025kissmatcher}) or seed-based expansion (MHopReg~\cite{wu2026mhopreg}).
CAB instead wraps an unmodified estimator; like PROSAC, it grows a ranked subset, but it reruns the estimator on nested prefixes and stops by a calibrated rule.

\medskip

\paragraph{Adaptive registration.}
Deep-PE~\cite{gao2024deeppe} learns to evaluate poses, and some pipelines adapt their computation: DIPR~\cite{ai2023dipr} exits once a consistency classifier accepts its estimate, BUFFER-X-Lite~\cite{lim2026bufferxlite} skips feature scales when the middle scale yields enough inliers, Lin et al.~\cite{lin2026rescuerouting} route hard pairs to a heavier registrar, and Mao et al.~\cite{mao2026adaptiveecp} adapt candidate budgets for image-to-point-cloud registration. Their thresholds are heuristic or tuned and none bounds the registrations that adaptation loses, as CAB does.

\medskip

\paragraph{Early exits and risk control.}
Early-exit networks~\cite{teerapittayanon2016branchynet} and adaptive matchers like LightGlue~\cite{lindenberger2023lightglue} save computation on easy inputs.
CALM~\cite{schuster2022calm} and Fast yet Safe~\cite{jazbec2024fastyetsafe} calibrate exits to stay close to the full model, and Ringel et al.~\cite{ringel2024earlytime} use Learn-then-Test~\cite{angelopoulos2021ltt} to bound how often an early prediction fails where the full-sequence classifier succeeds, also conditionally on the accumulated stopping time. CAB brings this one-sided loss to registration, calibrating per difficulty group as Mondrian conformal predictors do per category~\cite{vovk2005alrw}, so the bound holds for any mixture.

\medskip

\paragraph{Guarantees in registration.}
TEASER++~\cite{yang2020teaser} can certify per instance that its rotation estimate is globally optimal, GORE~\cite{bustos2018gore} removes only correspondences provably outside the optimal consensus set, and conformal keypoint detection~\cite{yang2023conformalpose} and CLOSURE~\cite{gao2024closure} bound pose uncertainty from calibrated noise.

CAB's guarantee is relative to the full-budget estimator, not the ground truth: for pairs i.i.d.\ within each difficulty group, it bounds per group the probability that the full budget registers a pair that CAB loses.
It certifies no individual pose and covers no scene shift beyond changes in group proportions.

\section{Method} 

% \begin{wrapfigure}{r}{0.46\linewidth} 
% \centering 
% \vspace{-16pt} 
% \includegraphics[width=\linewidth]{img/cab_method.pdf} \caption{\textbf{Overview of Correspondence-Adaptive Budgets (CAB).} (a) \textbf{Prioritize correspondences.} CAB reorders correspondences so that geometrically consistent ones come first, making small budgets informative. (b) \textbf{Allocate computation per pair.} A gate sends predicted-hard pairs straight to the full budget. For the others, a learned controller decides after each stage whether to stop, with thresholds calibrated per difficulty group to control the loss 
% relative to the full budget.} \label{fig:method} 
% \vspace{-10pt} 
% \end{wrapfigure}

\par
\paragraph{Setup and objective.} A pair of scans comes with $N$ putative correspondences $\mathcal C=\{(\mathbf p_i,\mathbf q_i)\}_{i=1}^{N}$ from descriptor matching, sorted by distinctiveness (Lowe ratio). A robust estimator $E$ maps any subset of $\mathcal C$ to a rigid transformation. The standard configuration runs it once on all $N$ correspondences, the \emph{full budget}, which is our \emph{reference}. 

\begin{figure}
    \centering
    \includegraphics[width=1\linewidth]{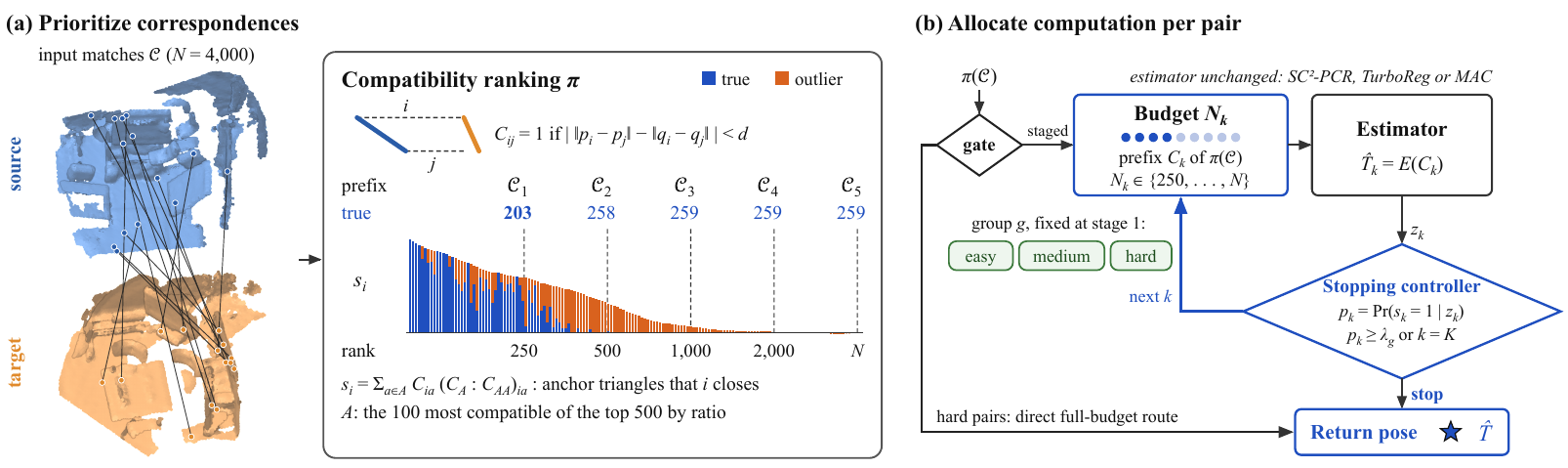}
    \caption{\textbf{Overview of Correspondence-Adaptive Budgets (CAB).} (a) \textbf{Prioritize correspondences.} CAB reorders correspondences so that geometrically consistent ones come first, making small budgets informative. (b) \textbf{Allocate computation per pair.} A gate sends predicted-hard pairs straight to the full budget. For the others, a learned controller decides after each stage whether to stop, with thresholds calibrated per difficulty group to control the loss relative to the full budget.} \label{fig:method} 
\end{figure}

\medskip
CAB runs $E$ along a ladder of budgets $N_1<\dots<N_K=N$ (\cref{fig:method}): stage $k$ returns $\hat T_k=E(\mathcal C_{\pi,N_k})$, the estimate from the first $N_k$ correspondences of an ordering $\pi$, at cumulative cost $C_k$. The last stage receives the standard input, so a pair that runs the whole ladder obtains exactly the reference estimate, but pays for the earlier stages as well. Adaptation saves time only if early stops are frequent.

\medskip
Let $s_k\in\{0,1\}$ indicate whether $\hat T_k$ satisfies the registration success criterion. A stopping policy observes signals $z_k$ after each stage, computed without ground truth, and stops at $\tau$, returning $\hat T_\tau$. We seek the cheapest policy while requiring that the probability of a full-budget success being lost under adaptation is at most $\varepsilon$:

\begin{equation}
\label{eq:objective}
\min_{\tau}\mathbb{E}[C_{\tau}]\,\text{ s.t. } R(\tau)=\Pr\big[s_K=1,\,s_{\tau}=0\big]\le\varepsilon.
\end{equation}

$R$ is the risk that adaptation adds relative to the full-budget estimator, i.e. the probability of losing a registration that the full budget would recover. We measure it against the reference rather than against the ground truth so that it counts only the registrations that adaptation loses, not the failures of the estimator itself.

\medskip
The constraint is one-sided: an early stage may also register a pair that the full budget misses, and such gains are not credited. Since the recall of CAB equals that of the reference minus its losses plus its gains, $R\le\varepsilon$ also bounds the recall CAB can give up by $\varepsilon$. Ground truth is required only to label registration success on the fitting and calibration pairs, and is not needed at test time.

\medskip
Two factors determine how inexpensive an adaptive policy can be. How effectively the ordering $\pi$ concentrates successful registrations in early stages (\cref{sec:ordering}), and how reliably the controller recognizes when sufficient evidence is already available (\cref{sec:controller,sec:Guarantee}). The ordering should place as much useful geometric information as possible in the smallest prefixes, so that registrations are recovered at low cost. The controller then allocates computation per pair, stopping as soon as the evidence suffices and continuing, or skipping the ladder altogether, when it does not.
\par
\WFclear

\subsection{Two-pass ordering} \label{sec:ordering} 
\begin{wrapfigure}{r}{0.54\linewidth}
    \centering
    \vspace{-12pt}
    \includegraphics[width=\linewidth]{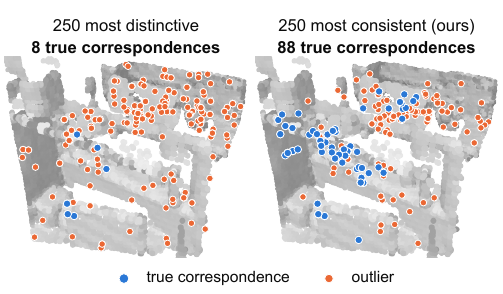}
    \caption{\textbf{What the cheap budget contains.} The correspondences given to the estimator on a 3DMatch test pair. Left: the 250 most distinctive (Lowe ratio). Right: the 250 most geometrically consistent (ours). Blue: true correspondences; orange: outliers.}
    \label{fig:qualitative}
    \vspace{-10pt}
\end{wrapfigure}

Distinctiveness alone provides a poor ranking for small correspondence budgets. On the 3DMatch validation scenes, only 27.8 of the 250 most distinctive correspondences are inliers on average. Inliers, however, tend to be mutually geometrically consistent. For two correspondences $i,j$, define \[ C_{ij} = \mathds{1}\left\{ \left| \|\mathbf p_i-\mathbf p_j\| - \|\mathbf q_i-\mathbf q_j\| \right| < d \right\}, \] where $d$ is the estimator's compatibility threshold. Scoring all correspondence pairs requires $O(N^2)$ compatibility evaluations, already comparable to the cost of constructing the estimator's compatibility structure. We instead score every correspondence against a small set $A$ of anchors with second-order support, 

\begin{equation} \label{eq:score} s_i=\sum_{a\in A} C_{ia}\,\big(C_{:A}\,C_{AA}\big)_{ia}, \end{equation}

where $C_{:A}$ keeps the anchors' columns (\SCP's second-order measure~\cite{chen2022sc2pcr} summed over the anchors, with no $N{\times}N$ matrix~\cite{leordeanu2005spectral,yang2024mutualvoting}): $s_i$ counts the anchor triangles that $i$ closes (each twice), plus the anchors compatible with $i$ ($C_{aa}=1$). Thus, a correspondence receives a high score when it is compatible with anchors that are themselves mutually compatible (\cref{fig:qualitative}). Each budget is filled with the highest-scoring correspondences, with ties preserving the ratio order. 

A budget that covers all correspondences keeps the standard input, so the full stage is exactly the reference. 

\vspace{-0.2cm}
\paragraph{Anchor selection.}
The $m=100$ most distinctive correspondences are poor anchors where they matter most. On validation pairs, they contain only 12.5 inliers on average and none in 15\% of cases, while mutually consistent outliers can reinforce one another. We therefore select as anchors the $m=100$ correspondences with highest first-order degree $\sum_{j\le P}C_{ij}$ among the $P=500$ most distinctive, increasing their inlier share to 35.6\%. The two passes cost $O(P^2+Nm^2)$, far below \SCP's $O(N^3)$ second-order products (though not below $N^2$ at $m=100$), and take 7.2\,ms per pair on one CPU core.

\vspace{-0.15cm}
\subsection{Allocate computation per pair} 
\label{sec:controller} 
CAB allocates computation through a controller with two complementary decisions: a \emph{hardness gate} (\cref{sec:Hardness_gate}) determines whether a pair should enter the adaptive route, while a \emph{stopping policy} (\cref{sec:Stopping_policy}) determines how much correspondence budget to allocate once it does. 

\vspace{-0.1cm}
\setlength{\textfloatsep}{8pt plus 2pt minus 2pt}
\begin{algorithm}[h] \caption{CAB at test time} \label{alg:cab} \begin{algorithmic}[1] \Require $\mathcal C$, estimator $E$, ladder $(N_k)_{k=1}^K$, gate and calibrated stopping rule \State $\pi,h\gets$ two-pass ordering and gate signals of $\mathcal C$ \State \textbf{if} gate$(h)$ \textbf{then return} $E(\mathcal C)$ \textbf{end if} \algcomment{Hardness gate} \For{$k=1,\dots,K$} \algcomment{Stopping policy} \State $\hat T_k\gets E(\pi(\mathcal C)_{1:N_k})$ \textbf{if} $N_k<N$, \textbf{else} $E(\mathcal C)$ \State $z_k\gets$ stage signals (changes from $k-1$ if $k>1$) \State \textbf{if} $k=1$ \textbf{then} $g\gets\operatorname{group}(z_1)$ \textbf{end if} \State \textbf{if} $\operatorname{stop}_g(z_k)$ \textbf{or} $k=K$ \textbf{ then return} $\hat T_k$ \textbf{ end if} \EndFor \end{algorithmic} \end{algorithm}
\setlength{\intextsep}{8pt plus 2pt minus 2pt}

\subsubsection{Hardness gate} 
\label{sec:Hardness_gate} 
The gate computes cheap correspondence statistics before the estimator runs (first-pass anchor degrees, second-order anchor support and Lowe-ratio statistics). A classifier predicts whether the likely cost of the adaptive route is more than that of running the full budget directly. If so, the pair is routed directly to the full budget. Its classifier and threshold are chosen to reduce out-of-fold total cost on the calibration and fitting pairs. A routed pair returns the reference itself, so the gate can only remove losses. The guarantee of \cref{sec:Guarantee}, calibrated for the stopping policy alone on all calibration pairs, holds for the gated policy unchanged, which is also why the gate may be trained on calibration pairs.

\vspace{-0.15cm}
\subsubsection{Stopping policy} 
\label{sec:Stopping_policy} 
For pairs on the adaptive route, after each stage the stopping policy observes estimator-agnostic signals. Inlier count, fractions of all $N$ and the 250 most distinctive correspondences explained by $\hat T_k$; changes in $\hat T_k$ and explained correspondences; and stage index, $\log N$, and median Lowe ratio. Two classifiers fitted on fitting pairs estimate $p_\text{now}=\Pr(s_k{=}1\mid z_k)$ and $p_\text{fin}=\Pr(s_K{=}1\mid z_k)$, the current and final-stage success probabilities. The model class (two regularised logistic regressions, quadratic logistic regression, or gradient-boosted trees) is selected jointly with the ladder, among increasing subsets of $\{250,500,1000,2000,4000\}$. \method stops when $p_\text{now}\ge\lambda_g$, one threshold per group (\cref{sec:Guarantee}). The marginal baseline may also use an accept-or-give-up rule or a Markov controller~\cite{puterman1994mdp}.

Selected for the fresh blind test: ladders $500{\to}4{,}000$ (\SCP, TurboReg) and $500{\to}2{,}000{\to}4{,}000$ (MAC), with a regularised logistic, a quadratic logistic and a gradient-boosted model; for the second, $250{\to}1{,}000{\to}4{,}000$ (\SCP, MAC) and $250{\to}4{,}000$ (TurboReg).

\vspace{-0.15cm}
\subsection{Guarantee: Learn-then-Test per group} 
\label{sec:Guarantee} For a policy indexed by $\lambda$, let $R(\lambda)$ denote the adaptation risk in \cref{eq:objective}. Policies are ordered from conservative to aggressive. On $n$ held-out calibration pairs, Learn-then-Test (LTT)~\cite{angelopoulos2021ltt} sequentially tests $H_\lambda:R(\lambda)>\varepsilon$ using exact binomial $p$-values, stopping at the first non-rejection and selecting the most aggressive previously rejected candidate. If calibration and test pairs are i.i.d.\ from the same distribution, the selected policy satisfies \[ \Pr\big(R(\hat\lambda)\le\varepsilon\big)\ge1-\delta. \] We use $\varepsilon=1\%$ and $\delta=0.1$. Even with zero observed losses, rejection requires $(1-\varepsilon)^n\le\delta$, hence $n\ge230$.

\vspace{-0.15cm}
\paragraph{Difficulty-conditional guarantees.} Benchmark splits may differ in their mix of easy and hard pairs, breaking marginal exchangeability between calibration and test data. We therefore partition pairs into $G$ difficulty groups by the number of correspondences explained after the first stage, using tercile boundaries from the fitting pairs, and calibrate each threshold $\lambda_g$ on its group's calibration pairs at level $\delta/G$. For $G=3$, even zero observed losses require at least 339 calibration pairs per group. 

\vspace{-0.15cm}
\paragraph{Proposition.} If calibration and test pairs are i.i.d.\ within each group $g$, then with probability at least $1-\delta$, the thresholds $(\hat\lambda_g)_g$ satisfy $R\le\varepsilon$ under any mixture of groups. 

\vspace{-0.15cm}
\paragraph{Proof sketch.} A union bound over the $G$ group-wise guarantees gives, with probability at least $1-\delta$, $R_g(\hat\lambda_g)\le\varepsilon$ for all $g$. Thus, for any group proportions $w_g$, \[ R=\sum_g w_gR_g\le\varepsilon\sum_g w_g=\varepsilon. \] Unlike a marginal guarantee tied to the calibration mixture, this holds under arbitrary group-proportion changes, but not within-group shifts. Since pairs share scans within scenes, while calibration and test scenes are disjoint, within-group i.i.d.\ holds only approximately, \cref{sec:shift} examines the implications.

\vspace{-0.15cm}
\paragraph{Selection before calibration.} We fix the test sequence before calibration. Using only the fitting pairs, we select the budget ladder and classifier class through out-of-fold evaluation, fitting each controller on separate folds. We then calibrate the least costly admissible candidate on held-out pairs and evaluate it once on the test set. Candidate ladders may also end below $N$; such a ladder is certified only if its always-continue policy is, and every selected ladder ends at $N$. If no policy with a lower computational cost is validated, CAB defaults to the full-budget estimator. 
\section{Experimental setup}
\label{sec:protocol}

\paragraph{Protocols.} All splits, rules, and configurations were pre-registered before processing the relevant data. The \emph{earlier held-out tests} evaluated \method without the gate on blind held-out scenes and KITTI raw drives. 

After the gate and classifier were developed on fitting, calibration, and development data, the \emph{fresh blind test} evaluated the final method once on \val{v3.n.blind} pairs from \val{v3.n.scenes} 3DMatch training scenes disjoint from every set that fits, calibrates or gates the final method (other pairs of these scenes fitted \method without the gate), after removing \val{v3.n.dropped} of \val{v3.n.sampled} sampled pairs found in earlier logs. 

\medskip
The \emph{second blind test} re-fitted on 1,298 earlier fitting and calibration pairs from 16 scenes, calibrated on 3,034 never-used pairs from 24 scenes, and tested once on 1,907 never-processed pairs from 15 further scenes, with all choices fixed beforehand. All other test sets are earlier evaluations, not blind tests of the final method. The supplementary material gives the full protocols and their history.

\vspace{0.2cm}
\begin{table}[h]
\centering\footnotesize\setlength{\tabcolsep}{22pt}
\caption{\textbf{Earlier test sets} (not blind for the final method): live speed-up and risk (\%) of \method (w/ gate), non-inferior on every set. Risk: share of all pairs (Supp.). $^\dagger$Calibration keeps the full budget.}
\label{tab:main}
\begin{fitbox}
\begin{tabular}{@{}l cc cc cc@{}}
\toprule
& \multicolumn{2}{c}{\SCP} & \multicolumn{2}{c}{TurboReg} & \multicolumn{2}{c}{MAC}\\
\cmidrule(lr){2-3}\cmidrule(lr){4-5}\cmidrule(l){6-7}
Test set & Speed & Risk & Speed & Risk & Speed & Risk\\
\midrule
\multicolumn{7}{@{}l}{\textbf{Earlier held-out tests}} \\
\cmidrule(r){1-7}
Held-out scenes & 1.59\X & 0.24 & 1.87\X & 0.38 & 2.52\X & 0.48 \\
\quad low overlap & 0.96\X & 0.11 & 1.01\X & 0.00 & 1.07\X & 0.11 \\
KITTI raw & 1.08\X & 0.15 & 1.03\X & 0.00 & 1.13\X & 0.15 \\
\midrule
\multicolumn{7}{@{}l}{\textbf{Development benchmarks}} \\
\cmidrule(r){1-7}
3DMatch & 1.55\X & 0.37 & 1.75\X & 0.55 & 2.23\X & 0.62 \\
3DLoMatch & 0.99\X & 0.11 & 1.03\X & 0.17 & 1.10\X & 0.17 \\
KITTI & 1.24\X & 0.36 & 1.12\X & 0.18 & 1.40\X & 0.18 \\
3DMatch (FCGF) & 1.04\X & 0.18 & 1.07\X & 0.55 & 1.07\X & 0.18 \\
3DLoMatch (FCGF) & 1.01\X & 0.11 & 1.05\X & 0.28 & 1.06\X & 0.11 \\
KITTI, KITTI raw (FCGF) & 1.00$\times^\dagger$ & 0.00 & 1.00$\times^\dagger$ & 0.00 & 1.00$\times^\dagger$ & 0.00 \\
\bottomrule
\end{tabular}
\end{fitbox}
\end{table}

\begin{table}[h]
\centering\footnotesize\setlength{\tabcolsep}{22pt}
\caption{\textbf{Equal time} (earlier held-out scenes, ${>}\,30$\,\% overlap, every second pair: \val{eq.n.bh}, live). $\Delta$: \method's recall lead at its own time, never as fast. Match: time a variant needs to reach \method's recall.}
\label{tab:equaltime}
\begin{fitbox}
\begin{tabular}{@{}l cc cc cc@{}}
\toprule
& \multicolumn{2}{c}{\SCP} & \multicolumn{2}{c}{TurboReg} & \multicolumn{2}{c}{MAC}\\
\cmidrule(lr){2-3}\cmidrule(lr){4-5}\cmidrule(l){6-7}
Variant & $\Delta$ & Match & $\Delta$ & Match & $\Delta$ & Match\\
\midrule
Fewer seeds / cliques (Top-$K$) & -- & 1.5\X & -- & 1.6\X & -- & 1.1\X \\
Uniform sampling & 1.0 & 1.5\X & 1.9 & 1.7\X & 1.1 & 1.9\X \\
FastMAC-style~\cite{zhang2024fastmac}, 1st order & 3.0 & 1.6\X & 2.9 & 1.7\X & 1.5 & 2.1\X \\
FastMAC-style, 2nd order & -- & 1.6\X & -- & 1.7\X & 0.7 & 1.8\X \\
Fixed budget, ratio order & 1.4 & 1.5\X & 2.9 & 1.7\X & 3.5 & 2.3\X \\
Fixed budget, our order & 1.9 & 1.5\X & 2.8 & 1.7\X & 2.5 & 2.2\X \\
\bottomrule
\end{tabular}
\end{fitbox}
\end{table}

\paragraph{Data.} The 75 3DMatch~\cite{zeng2017_3dmatch} training scenes are split by scene: 13 for calibration, 9 for the earlier held-out test, 10 for the fresh blind test, and 43 for fitting. Test results are reported at $>30\%$ and 10--30\% overlap. Official 3DMatch and 3DLoMatch~\cite{huang2021predator} test pairs serve as development benchmarks. For KITTI~\cite{geiger2012kitti}, \val{kr.n.test} blind pairs come from 49 raw drives outside odometry sequences 0--10. Odometry pairs serve for fitting, calibration, and development.

\paragraph{Correspondences and estimators.} FPFH~\cite{rusu2009fpfh} matches are Lowe-ratio sorted and capped at $N=4{,}000$. FCGF~\cite{choy2019fcgf} uses the official weights. Since these were trained on all 3DMatch training scenes, FCGF is calibrated on the validation scenes and has no blind indoor test. \SCP~\cite{chen2022sc2pcr}, TurboReg~\cite{yan2025turboreg}, and MAC~\cite{zhang2023mac} are re-implemented on CPU, within \val{fid.fpfh.indoor.gap.min}--\val{fid.fpfh.indoor.gap.max}\pp of their published FPFH recall on 3DMatch and 3DLoMatch.

\paragraph{Metrics.} A pair is registered if RE${}\le15^\circ$ and TE${}\le30$\,cm indoors (RE${}\le5^\circ$, TE${}\le60$\,cm outdoors). A configuration's \emph{loss} is its recall drop from the full budget, with a one-sided 95\,\% upper bound from a scene-stratified bootstrap~\cite{efron1993bootstrap} (2,000 within-scene resamples). It is \emph{non-inferior} if this bound is below 1\pp (2\pp at low overlap; both pre-registered). Its \emph{risk} is the fraction of all pairs registered by the full budget but not by the configuration, as in \cref{eq:objective}.

\paragraph{Timing.} Speed-ups are ratios of mean live times (throughput) over \val{sc.m.live.n} random pairs per test set, measured on a multi-threaded laptop CPU (AMD Ryzen~7 5700U), with configurations evaluated on identical pairs in rotating order. \method's timings include ordering, gate, stages, and controller, not feature matching. Beyond ordering (\cref{sec:ordering}), the gate adds $\sim$3\,ms per pair (its signals also provide the ordering), and the controller $\sim$1\,ms (development pairs), versus 0.6--4\,s for a full run (\cref{sec:main}). Compatibility-graph construction dominates CPU time, consistent with TurboReg's breakdown~\cite{yan2025turboreg}. GPU timings use an NVIDIA T4 and unoptimised PyTorch ports (full run: \val{gpu.sc.th.fullms}--\val{gpu.mc.th.fullms}\,ms); MAC's clique search remains on CPU, as in the authors' implementation. Recall and risk are evaluated on all test pairs.

\section{Results}
\label{sec:main}

\begin{table}[h]
\centering\footnotesize\setlength{\tabcolsep}{22pt}
\caption{\textbf{Blind tests} (never-processed pairs, evaluated once). RR: recall of the full budget\,/\,\method (\%). Loss: recall given up (pp) [one-sided 95\,\% bound]; \method is non-inferior throughout and gains no pair, so the loss is also its risk (target ${\le}\,1$\,\%). With no observed loss the bootstrap bound is zero; Risk UB: exact one-sided 95\,\% binomial bound. Time: live speed-up (300 pairs per part). Ops: counted-operation reduction (Supp.).}
\label{tab:blind}
\begin{fitbox}
\begin{tabular}{@{}ll c c c cc@{}}
\toprule
Overlap & Estimator & RR & Loss [UB] & Risk UB & Time & Ops\\
\midrule
\multicolumn{7}{@{}l}{\textbf{Fresh blind test} (1{,}976\,/\,647 pairs)}\\
\cmidrule(r){1-7}
 & SC$^2$-PCR & 93.1\,/\,93.1 & 0.00 [0.00] & 0.16 & 1.68\X & 1.96\X\\
${>}\,30$\,\% & TurboReg & 92.9\,/\,92.9 & 0.00 [0.00] & 0.16 & 2.10\X & 2.45\X\\
 & MAC & 92.6\,/\,92.5 & 0.10 [0.25] & 0.32 & 2.71\X & 2.42\X\\
 & SC$^2$-PCR & 52.9\,/\,52.9 & 0.00 [0.00] & 0.47 & 1.01\X & 1.05\X\\
10--30\,\% & TurboReg & 51.8\,/\,51.6 & 0.15 [0.46] & 0.74 & 1.05\X & 1.10\X\\
 & MAC & 54.3\,/\,54.3 & 0.00 [0.00] & 0.47 & 1.06\X & 1.10\X\\
\midrule
\multicolumn{7}{@{}l}{\textbf{Second blind test} (fresh calibration; 1{,}290\,/\,617 pairs)}\\
\cmidrule(r){1-7}
 & SC$^2$-PCR & 84.8\,/\,84.7 & 0.16 [0.31] & 0.49 & 1.77\X & 1.79\X\\
${>}\,30$\,\% & TurboReg & 84.6\,/\,84.4 & 0.16 [0.31] & 0.49 & 1.85\X & 1.92\X\\
 & MAC & 85.6\,/\,85.3 & 0.31 [0.54] & 0.71 & 2.39\X & 1.88\X\\
 & SC$^2$-PCR & 43.9\,/\,43.9 & 0.00 [0.00] & 0.49 & 1.01\X & 1.02\X\\
10--30\,\% & TurboReg & 45.2\,/\,45.2 & 0.00 [0.00] & 0.49 & 1.02\X & 1.05\X\\
 & MAC & 46.0\,/\,45.9 & 0.16 [0.49] & 0.77 & 1.03\X & 1.04\X\\
\bottomrule
\end{tabular}
\end{fitbox}
\end{table}

\vspace{0.2cm}
On the blind tests (\cref{tab:blind}), every choice was made using the
fitting pairs, and every threshold was calibrated before any
blind pair was processed. Above 30\,\% overlap, \method runs \SCP, TurboReg and MAC \val{v3.sc.th.compat.live.speed}\X, \val{v3.tr.th.compat.live.speed}\X and \val{v3.mc.th.compat.live.speed}\X faster on the CPU (lower 95\,\% bounds \val{v3.sc.th.compat.live.speedlo}--\val{v3.mc.th.compat.live.speedlo}\X) and up to \val{gpu.mc.th.v3.speed}\X on the GPU, giving up at most \val{v3.mc.th.compat.group.loss}\pp of recall; the costlier the estimator, the more it saves (a full run takes \val{sc.th.live.fullms}, \val{tr.th.live.fullms} and \val{mc.th.live.fullms}\,ms per pair for \SCP, TurboReg and MAC).

At low overlap the gate sends most pairs to the full budget, and \method runs at its speed or slightly faster, losing one pair in total.
Resampling whole scenes, as pairs of one scene are correlated (\cref{sec:shift}), widens the intervals (\SCP: [1.49,\,1.98]) but keeps every speed-up above 30\,\% overlap above one and every non-inferiority decision unchanged. Median pose errors stay within 0.03\textdegree{} and 0.11\,cm of the full budget's.

\paragraph{Second blind test.}
With fresh calibration, \method achieves 1.77\X, 1.85\X, and 2.39\X speed-ups above 30\,\% overlap (lower 95\,\% bounds: 1.62--2.04\X), and 1.01--1.03\X below, with non-inferior recall and risk at most 0.31\,\%. 

\setlength{\textfloatsep}{6pt}
Despite harder pairs (85\,\% full-budget recall vs.\ 93\,\% in the first test), speed-ups remain comparable. Marginal calibration on the same pairs yields 3.2--4.4\X offline speed-ups above 30\,\%, but incurs 1.7--2.5\,\% risk and fails non-inferiority for all estimators. At matched risk it is slower (1.67--2.22\X against 1.78--2.29\X).

On earlier test sets (\cref{tab:main}), \method remains non-inferior within the risk bound. On KITTI raw drives, the gate turns its slowdown without gating into a gain (\SCP: \val{v3.sc.kr.compat.live.speed}\X vs.\ \val{sc.kr.compat.live.speed}\X). FCGF yields smaller savings: most pairs register at stage one, while failures are hard to distinguish from successes. On KITTI, where FCGF's training pairs serve as fitting data, calibration retains the full budget.

\begin{table}[h]
\centering\footnotesize\setlength{\tabcolsep}{15pt}
\caption{\textbf{\method keeps the full-budget successes that fixed budgets lose} (fresh blind test, ${>}\,30$\,\% overlap, 1{,}976 pairs, our order). RR: registration recall (\%); Lost: pairs registered by the full budget but lost (\%); $T$: mean offline time per pair (ms, single-threaded, from the per-pair logs; truncated budgets include the ordering), as for the offline speed-ups of \cref{sec:shift}.}
\label{tab:paired_fixed_budgets}
\begin{fitbox}
\begin{tabular}{@{}l ccc ccc ccc@{}}
\toprule
& \multicolumn{3}{c}{\SCP} & \multicolumn{3}{c}{TurboReg} & \multicolumn{3}{c}{MAC}\\
\cmidrule(lr){2-4}\cmidrule(lr){5-7}\cmidrule(l){8-10}
Policy & RR$\uparrow$ & Lost$\downarrow$ & $T\downarrow$ & RR$\uparrow$ & Lost$\downarrow$ & $T\downarrow$ & RR$\uparrow$ & Lost$\downarrow$ & $T\downarrow$\\
\midrule
Full budget & \val{sc.th.compat.fix4.rr} & 0.0 & \val{sc.th.compat.fix4.ms} & \val{tr.th.compat.fix4.rr} & 0.0 & \val{tr.th.compat.fix4.ms} & 92.6 & 0.0 & 7{,}138\\
Fixed 500 & \val{sc.th.compat.fix1.rr} & 13.0 & \val{sc.th.compat.fix1.ms} & \val{tr.th.compat.fix1.rr} & 12.2 & \val{tr.th.compat.fix1.ms} & 81.7 & 11.2 & 176\\
Fixed 1{,}000 & \val{sc.th.compat.fix2.rr} & 8.2 & \val{sc.th.compat.fix2.ms} & \val{tr.th.compat.fix2.rr} & 8.0 & \val{tr.th.compat.fix2.ms} & 85.7 & 7.1 & 571\\
Fixed 2{,}000 & \val{sc.th.compat.fix3.rr} & 3.2 & \val{sc.th.compat.fix3.ms} & \val{tr.th.compat.fix3.rr} & 3.1 & \val{tr.th.compat.fix3.ms} & 90.4 & 2.3 & 2{,}200\\
\textbf{\method (ours)} & \textbf{93.1} & \textbf{0.0} & \textbf{1{,}311} & \textbf{92.9} & \textbf{0.0} & \textbf{1{,}916} & \textbf{92.5} & \textbf{0.1} & \textbf{2{,}680}\\
\bottomrule
\end{tabular}
\end{fitbox}
\end{table}

\vspace{-0.2cm}
\paragraph{Comparison with fixed budgets.} Fixed budgets in our order are faster but lose 11--13\,\% of all pairs at 500 correspondences and 2--3\,\% at 2,000 (\cref{tab:paired_fixed_budgets}); \method loses at most 0.1\,\% while running \val{v3.sc.th.compat.group.speed}--\val{v3.mc.th.compat.group.speed}\X faster than the full budget.

\vspace{-0.2cm}

\subsection{Guarantee under shift}
\label{sec:shift}

Over all \val{v3.riskall.n} evaluated conditions (12 test sets, three estimators, two orders), the realized risk of \method is at most \val{v3.riskall.max}\,\%. Of the 90 groups of \SCP and TurboReg the proposition bounds, \val{ev3.groups.over} exceeds 1\,\%: 2.1\,\% (\val{ev3.groups.over.lost} of \val{ev3.groups.over.n} pairs: \val{ev3.groups.over.where}).
\emph{Marginal calibration} holds only for the calibration mix: it exceeds its level on 3DMatch (\SCP: \val{v3.sc.m.compat.marg.risk}\,\%) and, for MAC, on the KITTI raw drives (\val{v3.mc.kr.compat.marg.risk}\,\%). Both excesses are within chance of 1\,\%, but the excess is clear on the second blind test.
\emph{Fixed shortcuts} have no bound at all (uniform sampling of 2{,}000 correspondences: \val{eq.sc.bh.rand2000.risk}--\val{eq.tr.bh.rand2000.risk}\,\% on the held-out scenes).

\paragraph{Dependence between pairs.}
The proposition assumes i.i.d.\ pairs within each group, but our splits are by scene: the calibration pairs come from 13 scenes and share scans (12 pairs per scan on average), and the nine calibration losses of each estimator fall in five to seven scenes (exact test of homogeneity, $p=0.04$--$0.24$). 

The bound is not a formal guarantee on new scenes, and could not be one with scenes as the independent units. Bounding the risk at 1\,\% with $\delta=0.1$ takes at least 230 scenes, as it takes 230 i.i.d.\ pairs.
The test results are thus empirical evidence that the thresholds transfer, robust to the calibration set: recalibrating without each of the 13 scenes moves the offline speed-up by up to 16\,\%, but the risk stays at most 0.57\,\% on every development set.
A deployment that needs a formal bound can calibrate on random pairs of its own scenes, each scan used once.

\paragraph{Calibration size.} On random subsets of the calibration pool, group-conditional calibration certifies early stops from \val{cal.sc.3DMatch.mondrian.nmin} pairs on and never exceeds 1\,\% risk; marginal calibration certifies from \val{cal.sc.3DMatch.marginal.nmin} but exceeds 1\,\% on some subsets (up to \val{cal.tr.kitti_test.marginal.worst}\,\%; Supp.).

\paragraph{One guarantee for all conditions.} Re-calibrated at $\delta/30$, so that its 30 policies (five calibration sets, three estimators, two orders) hold simultaneously, \method keeps the risk at most 0.37\,\% over all 72 conditions, at 1.54--2.10\X offline on the fresh pairs (Supp.).

\subsection{Equal time}
\label{sec:equaltime}

On the same pairs and clock (\cref{tab:equaltime}), every cheaper way of running each estimator that is as fast as \method registers fewer pairs, and needs \val{eq.reach.x.min}--\val{eq.reach.x.max}$\times$ \method's time to match its recall.
Fewer seeds or cliques barely save time for \SCP and TurboReg, as building the compatibility graph dominates; MAC's Top-$K$ cliques come closest.
Fixed budgets must serve the hardest pairs they keep, whereas \method adds correspondences only where the first budget failed.
A net recall difference can also hide losses: on 3DLoMatch, every variant saving at least 5\% of the time has a risk of at least \val{eq.mc.lo.minrisk}--\val{eq.sc.lo.minrisk}\%, depending on the estimator.

\subsection{Why it works}
\label{sec:why}

The speed-up is primarily determined by how often a small budget suffices and how many pairs are unsolvable. It is greatest when 250 correspondences register two thirds to three quarters of pairs, as on fresh and held-out scenes and 3DMatch. Gains are smaller on KITTI odometry, where \SCP registers only \val{sc.ki.compat.fix0.rr},\% at $N=250$, and approach one at low overlap, where 47--62\% of pairs are unsolvable. 

\medskip
After the first stage, final registration success can already be predicted with an AUROC of \val{reg.sc.lo.auc} on 3DLoMatch and \val{reg.sc.m.auc} on 3DMatch, indicating that early-stage signals contain substantial information about the final outcome. The ordering of correspondences is equally important: at $N=250$, \SCP registers \val{sc.m.compat.fix0.rr}\% of 3DMatch pairs, compared with only \val{sc.m.ratio.fix0.rr}\% under ratio ordering. This highlights the importance of prioritizing geometrically consistent correspondences when operating under tight budgets. 

\medskip
An oracle that stops each pair immediately upon success would be \val{sc.th.compat.acc}\X faster than the full budget (\SCP, fresh pairs with overlap above 30\%), compared with \val{v3.sc.th.compat.group.speed}\X for \method. At low overlap, the corresponding speed-up decreases to \val{sc.tl.compat.acc}\X, reflecting the greater difficulty of identifying successful registrations early. However, it increases to \val{sc.tl.compat.orc}\X when unsolvable pairs are also stopped after the first stage, illustrating the potential gains from distinguishing difficult but solvable pairs from those unlikely to benefit from additional computation.

\begin{figure*}[h] \centering \includegraphics[width=1\linewidth]{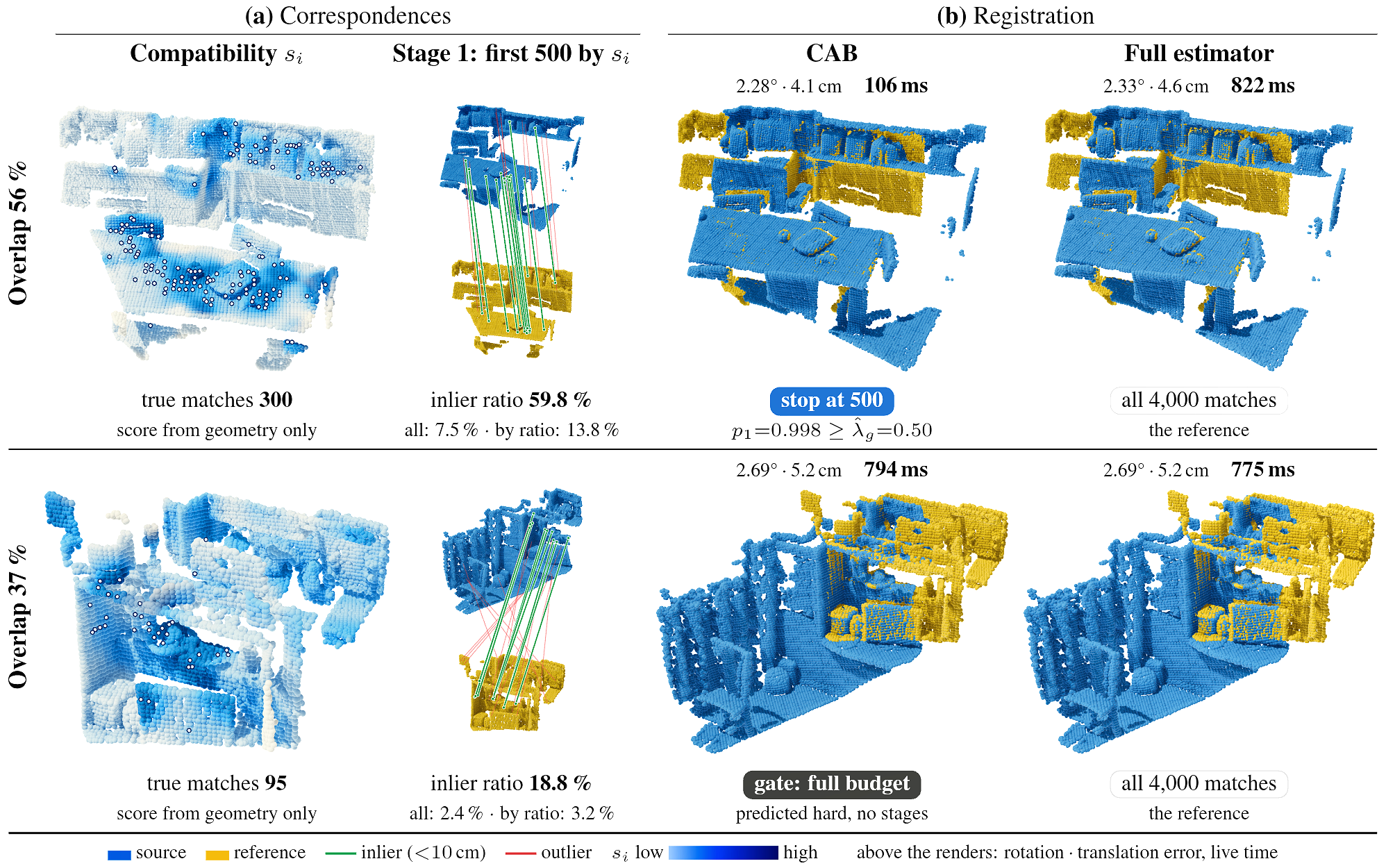} \caption{\textbf{Cheap where possible, full where needed.} \method with SC$^2$-PCR and FPFH on two 3DMatch test pairs (rows). (a)~Left: compatibility score $s_i$ (no ground truth) on the reference scan. White dots: true correspondences (${<}\,10$\,cm). Right: 24 random correspondences among the first 500 by $s_i$, the source placed by the ground truth for display, so that true ones run parallel. (b)~The source placed by each estimate. Above, rotation and translation errors and live time (median of 5 runs). On the 56\% pair, $p_.now$ reaches the calibrated threshold and \method stops, as accurate as the full estimator and $7.8\times$ faster. The gate sends the 37\,\% pair to the full budget.}
 \label{fig:cab_render} \end{figure*}

\medskip
Since stopping pairs that the full budget cannot register adds no risk, the main opportunity at low overlap is early detection of unsolvable pairs. \Cref{fig:cab_render} illustrates both regimes.

\vspace{0.3cm}
% Fig. 3 (discussed in Sec. 5.3)

\subsection{Ablations}
\label{sec:ablations}

On validation pairs, one pass using the most distinctive correspondences as anchors improves \SCP's success at $N=250$ by \val{abl.sc2.k0.gain.one}\pp; two passes yield \val{abl.sc2.k0.gain.two}\pp. Results are insensitive to $m$ and $P$ (Supp.). With ratio ordering, \method achieves offline speed-ups of 1.85\X, 1.66\X, and 1.97\X on fresh pairs, versus 1.90\X, 2.19\X, and 2.66\X with our ordering. A per-group threshold on the stage-input inliers nearly matches the learned controller. Using all explained correspondences (the pre-registered count) is slower for TurboReg and MAC. Under marginal calibration, both narrowly fail non-inferiority on the second blind test (Supp.). 

\medskip
Marginal calibration is faster (\SCP, held-out scenes, offline: \val{sc.bh.compat.marg.speed}\X versus \val{sc.bh.compat.group.speed}\X), but exceeds its risk level elsewhere (\cref{sec:shift}). 

\medskip
The gate is faster offline and never riskier in all \val{abl3.gate.n} conditions where \method cuts (\SCP, TurboReg; eight earlier sets). Live on fresh pairs above 30\,\% overlap, the final method is \val{v3.tr.th.compat.live.vs2}\X and \val{v3.mc.th.compat.live.vs2}\X as fast as \method without the gate for TurboReg and MAC, but only \val{v3.sc.th.compat.live.vs2}\X for \SCP, where gate overhead outweighs savings (\cref{sec:limitations}). On GPU, the gate is faster in \val{gpu.gate.faster} of \val{gpu.conds.n} timed conditions (three estimators, ten sets).

\section{Limitations}
\label{sec:limitations}

The bound assumes i.i.d.\ pairs within each group and does not formally extend beyond calibration scenes. Blind tests provide empirical evidence of transfer (\cref{sec:shift}). After refitting and recalibration on unseen pairs, the method remains non-inferior on a second blind test, with risk at most 0.31\,\% (\cref{sec:main}). \method reduces mean but not worst-case runtime. The 99th-percentile runtime can increase by up to \val{v3.lat.p99.max}\,\% over the full budget (\val{v3.lat.p99.where}). 

\medskip
Live gate overhead of \val{v3.gate.live.overhead.min}--\val{v3.gate.live.overhead.max}\,ms arises from OpenMP/BLAS contention. It is included in blind results and disappears with passive waiting. Both fresh blind tests use indoor scenes and FPFH. Elsewhere, speed-ups range from 0.96 to 1.40\X, and new estimators, descriptors, or domains require labelled calibration pairs. Learned descriptors are tested blindly only outdoors. 

\medskip
Wrapping the official \SCP implementation without recalibration yields a 1.85\X speed-up on 300 fresh pairs without loss (Supp.). Gains are greatest when estimator runtime dominates fixed overheads (10--55\,ms), especially for expensive estimators such as MAC and large correspondence sets.

\section{Conclusions}
\label{sec:conclusions}

Not every pair needs the full set of correspondences, but reducing computation is only useful if point cloud registration quality is preserved and the associated risk remains controlled. We address this by combining consistency-ordered budgets, difficulty-group thresholds calibrated for a preselected estimator, and a pre-estimation gate that identifies pairs likely to benefit from additional computation. 

\medskip
Together, these components make graph-based registration substantially faster where the data allow, while maintaining non-inferior recall and keeping realized risk below 1\% across test sets, including previously unseen pairs. The guarantee holds formally under i.i.d.\ sampling, while its transfer across scenes is supported by empirical results. 

\medskip
Extending the guarantee formally to unseen scenes would require substantially more calibration scenes than current benchmarks provide. The code, evaluation protocols, and per-pair logs are publicly available to support reproducibility and further investigation. 
\section{Acknowledgements}
Neil De La Fuente is funded by Rafael del Pino Foundation.

{
    \small
    \bibliographystyle{unsrtnat}
    \bibliography{main}
}

\clearpage
% Supplementary Material

% Supplementary-specific settings
% generated by scripts/supplement_assets.py from the logs and result files; do not edit by hand
\defval{supp.bp.sc.lo.at250}{21}
\defval{supp.bp.sc.lo.auc250}{0.83}
\defval{supp.bp.sc.lo.aucfail}{0.64}
\defval{supp.bp.sc.lo.fail}{63}
\defval{supp.bp.sc.lo.mid}{16}
\defval{supp.bp.sc.lo.oneshot}{1.33}
\defval{supp.bp.sc.lo.ptv}{1.14}
\defval{supp.bp.sc.lo.skip}{10.7}
\defval{supp.bp.sc.m.at250}{64}
\defval{supp.bp.sc.m.auc250}{0.93}
\defval{supp.bp.sc.m.aucfail}{0.84}
\defval{supp.bp.sc.m.fail}{18}
\defval{supp.bp.sc.m.mid}{17}
\defval{supp.bp.sc.m.oneshot}{3.59}
\defval{supp.bp.sc.m.ptv}{2.70}
\defval{supp.bp.sc.m.skip}{11.0}
\defval{supp.bp.tr.lo.at250}{21}
\defval{supp.bp.tr.lo.auc250}{0.81}
\defval{supp.bp.tr.lo.aucfail}{0.64}
\defval{supp.bp.tr.lo.fail}{63}
\defval{supp.bp.tr.lo.mid}{16}
\defval{supp.bp.tr.lo.oneshot}{1.33}
\defval{supp.bp.tr.lo.ptv}{1.12}
\defval{supp.bp.tr.lo.skip}{10.7}
\defval{supp.bp.tr.m.at250}{65}
\defval{supp.bp.tr.m.auc250}{0.93}
\defval{supp.bp.tr.m.aucfail}{0.84}
\defval{supp.bp.tr.m.fail}{18}
\defval{supp.bp.tr.m.mid}{17}
\defval{supp.bp.tr.m.oneshot}{3.51}
\defval{supp.bp.tr.m.ptv}{2.63}
\defval{supp.bp.tr.m.skip}{9.9}
\defval{supp.cal.group.nmin.max}{1{,}200}
\defval{supp.cal.group.nmin.min}{900}
\defval{supp.cp.max}{0.77}
\defval{supp.e1.kitti.full}{yes}
\defval{supp.e1.mc.th.speed}{2.10}
\defval{supp.e1.mc.th.speed.pub}{2.66}
\defval{supp.e1.n}{72}
\defval{supp.e1.ni.all}{yes}
\defval{supp.e1.risk.max}{0.37}
\defval{supp.e1.sc.th.speed}{1.54}
\defval{supp.e1.sc.th.speed.pub}{1.90}
\defval{supp.e1.tr.th.speed}{1.82}
\defval{supp.e1.tr.th.speed.pub}{2.19}
\defval{supp.f.mc.speed}{2.66}
\defval{supp.f.sc.gate.passive}{1}
\defval{supp.f.sc.gate.published}{20}
\defval{supp.f.sc.speed}{1.72}
\defval{supp.f.tr.gate.passive}{-117}
\defval{supp.f.tr.gate.published}{-128}
\defval{supp.f.tr.speed}{2.05}
\defval{supp.hr.mc.th.frac}{44}
\defval{supp.hr.mc.tl.frac}{79}
\defval{supp.hr.sc.th.frac}{53}
\defval{supp.hr.sc.tl.frac}{80}
\defval{supp.hr.th.frac.max}{64}
\defval{supp.hr.th.frac.min}{44}
\defval{supp.hr.tr.th.frac}{64}
\defval{supp.hr.tr.tl.frac}{84}
\defval{supp.mac.groups.max}{0.85}
\defval{supp.mac.groups.max.lost}{4}
\defval{supp.mac.groups.max.n}{473}
\defval{supp.mac.groups.n}{30}
\defval{supp.mac.groups.over}{0}
\defval{supp.mr.over.group}{0}
\defval{supp.mr.over.marg}{6}
\defval{supp.n.bh}{2{,}092}
\defval{supp.n.bl}{908}
\defval{supp.n.cal2}{3{,}000}
\defval{supp.n.cal4}{3{,}034}
\defval{supp.n.fit3}{1{,}000}
\defval{supp.n.fit4}{1{,}298}
\defval{supp.n.fki}{555}
\defval{supp.n.fkr}{203}
\defval{supp.n.flo}{1{,}781}
\defval{supp.n.fm}{1{,}623}
\defval{supp.n.ki}{555}
\defval{supp.n.kr}{1{,}310}
\defval{supp.n.lo}{1{,}781}
\defval{supp.n.m}{1{,}623}
\defval{supp.n.s2h}{1{,}290}
\defval{supp.n.s2l}{617}
\defval{supp.n.th}{1{,}976}
\defval{supp.n.tl}{647}
\defval{supp.off.agree}{100}
\defval{supp.off.cont}{55}
\defval{supp.off.gated}{78}
\defval{supp.off.n}{300}
\defval{supp.off.only}{7}
\defval{supp.off.stop1}{167}
\defval{supp.off.vs.ours}{0.93}
\defval{supp.ord.ratio.in250}{27.8}
\defval{supp.ord.succ.n}{300}
\defval{supp.ord.val.n}{1{,}331}
\defval{supp.ours.only}{2}
\defval{supp.pose.mc.both}{1{,}828}
\defval{supp.pose.mc.cab.re}{1.61}
\defval{supp.pose.mc.cab.te}{3.61}
\defval{supp.pose.mc.full.re}{1.59}
\defval{supp.pose.mc.full.te}{3.57}
\defval{supp.pose.sc.both}{1{,}839}
\defval{supp.pose.sc.cab.re}{1.66}
\defval{supp.pose.sc.cab.te}{3.78}
\defval{supp.pose.sc.full.re}{1.65}
\defval{supp.pose.sc.full.te}{3.71}
\defval{supp.pose.tr.both}{1{,}836}
\defval{supp.pose.tr.cab.re}{1.68}
\defval{supp.pose.tr.cab.te}{3.84}
\defval{supp.pose.tr.full.re}{1.65}
\defval{supp.pose.tr.full.te}{3.73}
\defval{supp.sb.groups.max}{0.65}
\defval{supp.sb.groups.max.lost}{4}
\defval{supp.sb.groups.max.n}{615}
\defval{supp.sb.groups.n}{18}
\defval{supp.sb.groups.over}{0}
\defval{supp.sb.marg.risk.max}{2.5}
\defval{supp.sb.marg.risk.min}{1.7}
\defval{supp.sb.marg.speed.max}{4.4}
\defval{supp.sb.marg.speed.min}{3.2}

\renewcommand{\topfraction}{0.9}
\renewcommand{\dbltopfraction}{0.9}
\renewcommand{\textfraction}{0.07}
\renewcommand{\floatpagefraction}{0.8}
\renewcommand{\dblfloatpagefraction}{0.8}
\setcounter{topnumber}{3}
\setcounter{dbltopnumber}{3}
\setcounter{totalnumber}{4}
\raggedbottom

% Supplementary numbering
\setcounter{table}{0}
\setcounter{figure}{0}
\setcounter{equation}{0}

\renewcommand{\thetable}{S\arabic{table}}
\renewcommand{\thefigure}{S\arabic{figure}}
\renewcommand{\theequation}{S\arabic{equation}}

% Supplementary title

\begin{center}
{\Large\bfseries Supplementary Material}
\end{center}
\vspace{0.5em}

% Supplementary sections
% Supplementary material (compiled on its own by supp.tex). Every number is a \val{} key: supp.* keys and the table
% rows in tables/supp/ are written by scripts/supplement_assets.py from the logs and result files, the other keys
% come from numbers.tex, as in the main paper. References to the main paper are by its section, table and equation
% numbers.
\appendix

This supplementary material provides further methodological and experimental details to complement the main paper. In sections~\ref{sec:supp:protocols} and~\ref{sec:supp:counts} we show the evaluation protocols and the definitions behind the reported results. In sections~\ref{sec:supp:ordering} and~\ref{sec:supp:controller} we further analyze the correspondence ordering and the stopping controller. In section~\ref{sec:supp:calibration} we study the calibration procedure and the sensitivity of the risk guarantees to different calibration settings. In section~\ref{sec:supp:runtime} we provide a more detailed analysis of the runtime. In section~\ref{sec:supp:results} we present additional experimental results. Finally, in section~\ref{sec:supp:exploration} we discuss alternative design choices that we explored but found unsuccessful.

\section{Experimental Protocols}
\label{sec:supp:protocols}

The claims of the main paper rest on evaluations whose splits, method and each protocol and each addendum was committed to the project's version-controlled repository before the data was processed. This section gives the protocols (\cref{sec:supp:sets,sec:supp:rules}) and their history.

\subsection{Test sets}
\label{sec:supp:sets}

\Cref{tab:supp:sets} lists every test set of the main paper.
The \emph{blind} sets were processed once, by the configuration fixed beforehand. The \emph{earlier} sets were evaluated under earlier versions of the method and are not blind for the final method (main paper, Sec.~4). Indoor pairs with overlap at most 10\,\% are excluded everywhere.

\begin{table}[h]
\centering\footnotesize\setlength{\tabcolsep}{45pt}
\caption{\textbf{Test sets} (pairs above 30\,\% overlap\,/\,at 10--30\,\%). Protocol: the protocol that fixed the set; v3-G: protocol v3, addendum~G.}
\label{tab:supp:sets}
\begin{fitbox}
\begin{tabular}{@{}lllr@{}}
\toprule
Test set & Protocol & Source & Pairs\\
\midrule
\multicolumn{4}{@{}l}{\textit{Blind for the final method}}\\
Fresh blind test & v3 & 10 3DMatch training scenes & \val{supp.n.th}\,/\,\val{supp.n.tl}\\
Second blind test & v3-G & 15 3DMatch training scenes & \val{supp.n.s2h}\,/\,\val{supp.n.s2l}\\
\midrule
\multicolumn{4}{@{}l}{\textit{Earlier held-out tests}}\\
Held-out scenes & v2 & 9 3DMatch training scenes & \val{supp.n.bh}\,/\,\val{supp.n.bl}\\
KITTI raw & v2 & 49 raw drives, no odometry seq. & \val{supp.n.kr}\\
\midrule
\multicolumn{4}{@{}l}{\textit{Development benchmarks}}\\
3DMatch, 3DLoMatch & -- & official test pairs~\cite{zeng2017_3dmatch,huang2021predator} & \val{supp.n.m}\,/\,\val{supp.n.lo}\\
KITTI & -- & odometry seq.~8--10~\cite{geiger2012kitti} & \val{supp.n.ki}\\
\bottomrule
\end{tabular}
\end{fitbox}
\end{table}

\paragraph{Fitting and calibration pairs.}
For the fresh blind test the final method is fitted on \val{supp.n.fit3} pairs of 3DMatch training scenes disjoint from the blind scenes and calibrated on \val{supp.n.cal2} pairs of 13 further scenes. 

\medskip
For the second blind test it is re-fitted on \val{supp.n.fit4} pairs of 16 scenes and calibrated on \val{supp.n.cal4} never-used pairs of 24 scenes, the 15 test scenes being disjoint from both.
FCGF~\cite{choy2019fcgf} uses the official weights, trained on all 3DMatch training scenes. 

\medskip
It is therefore calibrated on the 1{,}331 pairs of the validation scenes and has no blind indoor test.
Outdoors, FPFH is calibrated on odometry validation and held-out training pairs, and FCGF on part of the raw drives, the rest forming its test set.

\subsection{Rules fixed before the data}
\label{sec:supp:rules}

\paragraph{Method.}
The two-pass order ($P=500$, $m=100$), the budgets $\{250,500,1000,2000,4000\}$ and the candidate ladders, the controller signals, the candidate classifiers and policy families, the risk level $\varepsilon=1\,\%$, the confidence $1-\delta=0.9$, $G=3$ difficulty groups with tercile edges from the fitting pairs, and the rule \emph{choose, then calibrate}: every option is chosen on the fitting pairs alone with out-of-fold controllers, and only the chosen candidate is calibrated with Learn-then-Test~\cite{angelopoulos2021ltt} (main paper, Sec.~3.3).

\medskip
A calibrated policy that never stops before the last stage is replaced by the full budget.
Protocol~v3 adds the choice of the classifier on the fitting pairs and the hardness gate, nothing else changed.

\vspace{-0.2cm}
\paragraph{Evaluation.}
Success: RE${}\le15^\circ$ and TE${}\le30$\,cm indoors, RE${}\le5^\circ$ and TE${}\le60$\,cm outdoors.
Non-inferiority: the one-sided 95\,\% upper bound of the recall loss from a scene-stratified bootstrap~\cite{efron1993bootstrap} (2{,}000 resamples) is below 1\pp, or 2\pp at 10--30\,\% overlap.
Every blind set is evaluated once, after all selections are written to disk, for every pre-registered configuration (both orders: group-conditional and marginal calibration), and reported whatever it shows.
Live timing uses 300 random pairs per test set (seed~0), every configuration on the same pairs in rotating order on an otherwise idle machine.

\section{Definitions and counts}
\label{sec:supp:counts}

\paragraph{Conditions and groups.}
The \val{v3.riskall.n} conditions of protocol~v3 (main paper, Sec.~5.1) are 12 test sets (both overlap parts of the fresh blind test and of the held-out scenes: KITTI raw; 3DMatch, 3DLoMatch and KITTI; FCGF on 3DMatch, 3DLoMatch, KITTI and KITTI raw), three estimators and two orders (two-pass and Lowe ratio).

The \val{ev3.groups.n} groups of main Sec.~5.1 are the three difficulty groups of \SCP and TurboReg on the 10 test sets where calibration does not keep the full budget (all but FCGF on KITTI and KITTI raw). MAC adds \val{supp.mac.groups.n} groups, none above 1\,\% (largest: \val{supp.mac.groups.max}\,\%, \val{supp.mac.groups.max.lost} of \val{supp.mac.groups.max.n} pairs, 3DMatch). The 30 calibrated policies are five calibration sets (indoor FPFH of protocols v2 and v3, KITTI with FPFH, indoor FCGF, KITTI with FCGF), three estimators and two orders.

\paragraph{Risk, loss and operations.}
The risk of a configuration is the share of \emph{all} test pairs that the full budget registers and the configuration does not (main paper, Eq.~1). Main Tab.~2 uses every second held-out pair (\val{eq.n.bh}). The loss is the recall difference to the full budget, it equals the risk when no pair is gained.
Ops (main Tab.~3) counts the compatibility checks and multiply--adds of every stage and of the ordering, it counts MAC's clique enumeration only approximately, which is why MAC's live speed-up can exceed its operation-count reduction.

\paragraph{Re-implementations.}
The three estimators are re-implemented on the CPU and run on the same correspondences, budgets and success criterion.
\Cref{tab:supp:reimpl} compares their full-budget recall with the published values.
With FCGF features, the input closest to the published runs, they come within \val{fid.fcgf.indoor.gap.min}--\val{fid.fcgf.indoor.gap.max}\pp on 3DMatch and 3DLoMatch, so most of the \val{fid.fpfh.indoor.gap.min}--\val{fid.fpfh.indoor.gap.max}\pp gap with FPFH likely lies in our FPFH correspondences rather than in the estimators.
Every speed-up compares an estimator with itself on the same pairs, \cref{sec:supp:official} checks one of them against the authors' code.

\begin{table}[h]
\centering\footnotesize\setlength{\tabcolsep}{27pt}
\caption{\textbf{Re-implementations against published recall} (\%, full budget, same success criterion). Published values from TurboReg~\cite{yan2025turboreg} and, for MAC, from its paper~\cite{zhang2023mac}.}
\label{tab:supp:reimpl}
\begin{tabular}{@{}lcccccc@{}}
\toprule
& \multicolumn{2}{c}{3DMatch} & \multicolumn{2}{c}{3DLoMatch} & \multicolumn{2}{c}{KITTI}\\
\cmidrule(lr){2-3}\cmidrule(lr){4-5}\cmidrule(l){6-7}
Estimator & ours & publ. & ours & publ. & ours & publ.\\
\midrule
SC$^2$-PCR, FPFH & 81.5 & 83.7 & 36.6 & 38.6 & 92.3 & 96.4 \\
TurboReg, FPFH & 81.9 & 84.1 & 36.6 & 41.0 & 92.3 & 97.8 \\
SC$^2$-PCR, FCGF & 92.5 & 93.2 & 58.2 & 58.7 & 93.9 & 97.1 \\
TurboReg, FCGF & 92.6 & 93.6 & 58.4 & 59.7 & 93.9 & 98.2 \\
MAC, FPFH & 81.3 & 84.1 & 37.3 & 40.9 & 92.8 & 99.5 \\
MAC, FCGF & 92.4 & 93.7 & 59.4 & 59.9 & 93.2 & 97.8 \\
 
\bottomrule
\end{tabular}
\end{table}

\section{Ordering of correspondences}
\label{sec:supp:ordering}

\paragraph{Sensitivity to $m$ and $P$.}
On the \val{supp.ord.val.n} pairs of the 3DMatch validation scenes, the 250 most distinctive correspondences (Lowe-ratio order) hold \val{supp.ord.ratio.in250} true inliers on average. The first 250 of the two-pass order hold about 100 for every setting of \cref{tab:supp:ordsens}.
The table varies the number of anchors $m$ and the pool $P$ they are chosen from (main paper, Sec.~3.1; \SCP success on \val{supp.ord.succ.n} random validation pairs).
Results change little for $P\ge500$, the smaller pool $P=250$ gives a few inliers fewer and a slightly lower success rate.

\begin{table}[h]
\centering\footnotesize\setlength{\tabcolsep}{34pt}
\caption{\textbf{Sensitivity of the two-pass order} to the number of anchors $m$ and their pool $P$ (3DMatch validation pairs): mean number of true inliers among the first 250 and 500 correspondences, and \SCP success (\%) at $N=500$. Bold: the setting of the paper.}
\label{tab:supp:ordsens}
\begin{tabular}{@{}rr ccc@{}}
\toprule
$m$ & $P$ & Inliers, first 250 & Inliers, first 500 & \SCP, $N=500$\\
\midrule
50 & 250 & 96.5 & 141.4 & 62.3 \\
 & 500 & 101.8 & 147.3 & 66.3 \\
 & 1{,}000 & 103.0 & 148.4 & 65.3 \\
\midrule
100 & 250 & 96.8 & 142.3 & 63.7 \\
 & 500 & \textbf{104.7} & \textbf{150.4} & \textbf{67.0} \\
 & 1{,}000 & 107.1 & 152.3 & 68.7 \\
\midrule
200 & 250 & 96.0 & 142.1 & 65.7 \\
 & 500 & 104.7 & 151.1 & 69.7 \\
 & 1{,}000 & 109.9 & 155.2 & 68.7 \\
 
\bottomrule
\end{tabular}
\end{table}

\paragraph{End to end comparison.}
Calibrated the same way with the Lowe-ratio order instead of ours, the final method is \val{v3.sc.th.ratio.group.speed}\X, \val{v3.tr.th.ratio.group.speed}\X and \val{v3.mc.th.ratio.group.speed}\X faster offline than the full budget on the fresh pairs above 30\,\% overlap for \SCP, TurboReg and MAC (risk \val{v3.sc.th.ratio.group.risk}, \val{v3.tr.th.ratio.group.risk} and \val{v3.mc.th.ratio.group.risk}\,\%), against \val{v3.sc.th.compat.group.speed}\X, \val{v3.tr.th.compat.group.speed}\X and \val{v3.mc.th.compat.group.speed}\X with the two-pass order (risk \val{v3.sc.th.compat.group.risk}, \val{v3.tr.th.compat.group.risk} and \val{v3.mc.th.compat.group.risk}\,\%; main paper, Sec.~5.4). The order matters for TurboReg and MAC, much less for \SCP.

\paragraph{Fixed budgets in both orders.}
\Cref{tab:supp:fixed} extends main Tab.~4 to both orders and to $N=250$.
The two-pass order gains most at small budgets (\SCP at $N=250$: \val{sc.th.compat.fix0.rr} against \val{sc.th.ratio.fix0.rr}\,\%), at $N=2{,}000$ the orders are within one point.

\begin{table*}[h]
\centering\footnotesize\setlength{\tabcolsep}{10pt}
\caption{\textbf{Fixed budgets on the fresh blind test} (${>}\,30$\,\% overlap, \val{supp.n.th} pairs, offline). RR: recall (\%); $T$: mean time per pair (ms, single-threaded, from the per-pair logs; budgets in our order include the ordering). The full budget ($N=4{,}000$) is the same computation in both orders, logged in separate runs. Last row: the final method (two-pass order).}
\label{tab:supp:fixed}
\begin{tabular}{@{}r cc cc cc cc cc cc@{}}
\toprule
& \multicolumn{4}{c}{\SCP} & \multicolumn{4}{c}{TurboReg} & \multicolumn{4}{c}{MAC}\\
\cmidrule(lr){2-5}\cmidrule(lr){6-9}\cmidrule(l){10-13}
& \multicolumn{2}{c}{Two-pass} & \multicolumn{2}{c}{Lowe ratio} & \multicolumn{2}{c}{Two-pass} & \multicolumn{2}{c}{Lowe ratio} & \multicolumn{2}{c}{Two-pass} & \multicolumn{2}{c}{Lowe ratio}\\
$N$ & RR & $T$ & RR & $T$ & RR & $T$ & RR & $T$ & RR & $T$ & RR & $T$\\
\midrule
250 & 76.5 & 72 & 58.7 & 54 & 76.6 & 194 & 57.3 & 24 & 78.0 & 90 & 56.3 & 50 \\
500 & 80.9 & 140 & 72.1 & 144 & 81.1 & 327 & 70.9 & 151 & 81.7 & 176 & 71.5 & 86 \\
1{,}000 & 85.4 & 331 & 83.0 & 373 & 85.4 & 662 & 82.1 & 568 & 85.7 & 571 & 81.9 & 381 \\
2{,}000 & 90.7 & 930 & 90.3 & 948 & 90.4 & 1{,}598 & 89.8 & 1{,}541 & 90.4 & 2{,}200 & 89.5 & 1{,}847 \\
4{,}000 & 93.1 & 2{,}491 & 93.1 & 2{,}449 & 92.9 & 4{,}187 & 92.9 & 4{,}132 & 92.6 & 7{,}138 & 92.6 & 7{,}138 \\
\midrule
\method & 93.1 & 1{,}311 & \multicolumn{2}{c}{} & 92.9 & 1{,}916 & \multicolumn{2}{c}{} & 92.5 & 2{,}680 & \multicolumn{2}{c}{} \\
 
\bottomrule
\end{tabular}
\end{table*}

\vspace{0.2cm}

\section{Stopping controller}
\label{sec:supp:controller}

Keeping the final method's order, ladder, gate and calibration pairs, we replace the learned controller by one threshold on a count, calibrated with the same Learn-then-Test: stop after a stage once its estimate explains at least $t$ of all $N$ correspondences (the pre-registered count) or of the stage's own input, with $t$ from $\infty$ down to 10, per difficulty group at level $\delta/3$ or marginally at level $\delta$ (\cref{tab:supp:simple}).

Per group, the count on the stage's input nearly matches the learned controller and exceeds it on the second blind test. The pre-registered count is slower for TurboReg and MAC on the fresh pairs.
Calibrated marginally, both rules fail non-inferiority on the second blind test. The learned classifiers are thus not what holds the risk, the group-conditional calibration is.

\begin{table*}[h]
\centering\footnotesize\setlength{\tabcolsep}{14pt}
\caption{\textbf{Simple stopping rules} against the learned controller (main paper, Sec.~5.4): offline speed-up\,/\,risk (\%) above 30\,\% overlap, final method's gate in every row. Count of $N$: stop once the estimate explains $t$ of all $N$ correspondences (pre-registered); count of input: $t$ of the stage's input; group: per difficulty group at level $\delta/3$; marginal: at level $\delta$. $^\ddagger$Not non-inferior.}
\label{tab:supp:simple}
\begin{tabular}{@{}l ccc ccc@{}}
\toprule
& \multicolumn{3}{c}{Fresh blind test} & \multicolumn{3}{c}{Second blind test}\\
\cmidrule(lr){2-4}\cmidrule(l){5-7}
Rule & \SCP & TurboReg & MAC & \SCP & TurboReg & MAC\\
\midrule
\method (learned) & 1.90/0.00 & 2.19/0.00 & 2.66/0.10 & 1.78/0.16 & 1.83/0.16 & 2.29/0.31 \\
Count of $N$, group & 1.87/0.00 & 1.57/0.00 & 2.10/0.00 & 1.80/0.16 & 1.76/0.16 & 2.30/0.31 \\
Count of input, group & 1.83/0.00 & 2.11/0.00 & 2.67/0.00 & 2.01/0.23 & 1.86/0.16 & 2.74/0.39 \\
Count of $N$, marginal & 2.23/0.05 & 2.56/0.30 & 3.05/0.20 & 2.12/1.01$^\ddagger$ & 2.26/1.16$^\ddagger$ & 3.28/1.09$^\ddagger$ \\
Count of input, marginal & 2.38/0.25 & 2.43/0.25 & 3.21/0.15 & 2.13/0.93$^\ddagger$ & 2.28/1.16$^\ddagger$ & 3.48/1.24$^\ddagger$ \\
 
\bottomrule
\end{tabular}
\end{table*}

\section{Calibration}
\label{sec:supp:calibration}

\subsection{Group-conditional against marginal}
\label{sec:supp:matched}

Holding the final method's candidate (ladder, classifier, scores and gate) fixed, we calibrate it per group at level $\delta/3$ (the method) and at level $\delta$ (no union bound), and marginally at level $\delta$, for $\varepsilon\in\{0.25,0.5,1,2\}\,\%$ (\cref{tab:supp:matched}).
On the second blind test, marginal calibration exceeds its nominal level in \val{supp.mr.over.marg} of its 12 settings, group-conditional calibration in \val{supp.mr.over.group} of its 24, including the 12 at level $\delta$.

At the same level $\delta$, conditioning on the group therefore holds the risk where marginal calibration does not. The union bound ($\delta/3$) costs some speed but no risk control.

At matched realized risk, marginal calibration is not faster: at $\varepsilon=0.25\,\%$ it reaches about the risk of the method at $\varepsilon=1\,\%$ (\SCP and TurboReg: 0.16\,\% each), at a lower speed-up.
On the fresh blind test, whose mix of groups is closer to calibration, marginal calibration at $\varepsilon=0.5\,\%$ is about as fast as the method at a risk of at most 0.05\,\%.

\begin{table*}[h]
\centering\footnotesize\setlength{\tabcolsep}{6pt}
\caption{\textbf{Calibration at matched risk} (main paper, Sec.~5): offline speed-up\,/\,realized risk (\%) above 30\,\% overlap, the final method's candidate and gate throughout. Bold: risk above the nominal $\varepsilon$.}
\label{tab:supp:matched}
\begin{tabular}{@{}ll cccc cccc@{}}
\toprule
& & \multicolumn{4}{c}{Second blind test, $\varepsilon$ (\%)} & \multicolumn{4}{c}{Fresh blind test, $\varepsilon$ (\%)}\\
\cmidrule(lr){3-6}\cmidrule(l){7-10}
Estimator & Calibration & 0.25 & 0.5 & 1 & 2 & 0.25 & 0.5 & 1 & 2\\
\midrule
\SCP & group, $\delta/3$ (\method) & 1.00/0.00 & 0.94/0.00 & 1.78/0.16 & 2.09/0.70 & 1.00/0.00 & 1.42/0.00 & 1.90/0.00 & 2.30/0.05 \\
 & group, $\delta$ & 0.93/0.00 & 1.67/0.16 & 2.01/0.31 & 2.10/0.70 & 1.02/0.00 & 1.55/0.00 & 1.90/0.00 & 2.42/0.25 \\
 & marginal, $\delta$ & 1.67/0.16 & 2.01/0.31 & 2.15/\textbf{1.40} & 2.16/1.63 & 1.78/0.00 & 1.89/0.00 & 2.42/0.25 & 2.58/0.61 \\
\midrule
TurboReg & group, $\delta/3$ (\method) & 1.00/0.00 & 1.54/0.00 & 1.83/0.16 & 2.21/1.01 & 1.00/0.00 & 1.58/0.00 & 2.19/0.00 & 2.50/0.15 \\
 & group, $\delta$ & 1.48/0.00 & 1.54/0.00 & 2.08/0.31 & 2.24/1.09 & 0.96/0.00 & 1.81/0.00 & 2.23/0.00 & 2.50/0.15 \\
 & marginal, $\delta$ & 1.76/0.16 & 2.12/0.39 & 2.32/\textbf{1.63} & 2.39/\textbf{2.40} & 1.52/0.00 & 2.23/0.00 & 2.59/0.35 & 2.76/0.71 \\
\midrule
MAC & group, $\delta/3$ (\method) & 1.00/0.00 & 0.96/0.00 & 2.29/0.31 & 3.15/0.70 & 1.00/0.00 & 2.05/0.00 & 2.66/0.10 & 3.18/0.15 \\
 & group, $\delta$ & 0.95/0.00 & 2.28/0.31 & 2.29/0.31 & 3.37/1.09 & 0.85/0.00 & 2.11/0.00 & 3.06/0.15 & 3.21/0.15 \\
 & marginal, $\delta$ & 2.22/0.23 & 3.12/\textbf{0.70} & 3.41/\textbf{1.47} & 3.55/\textbf{2.02} & 2.08/0.00 & 2.92/0.05 & 3.17/0.15 & 3.39/0.35 \\
 
\bottomrule
\end{tabular}
\end{table*}

\subsection{Second blind test}
\label{sec:supp:second}

\Cref{tab:supp:second} gives both calibrations of the second blind test, each re-fitted and calibrated on the same pairs.
Marginal calibration is \val{supp.sb.marg.speed.min}--\val{supp.sb.marg.speed.max}\X faster above 30\,\% overlap but incurs a risk of \val{supp.sb.marg.risk.min}--\val{supp.sb.marg.risk.max}\,\% and fails non-inferiority for all three estimators.
Per difficulty group, none of the \val{supp.sb.groups.n} groups of the final method exceeds 1\,\%. The largest realized risk is \val{supp.sb.groups.max}\,\% (MAC, easy group above 30\,\% overlap, \val{supp.sb.groups.max.lost} of \val{supp.sb.groups.max.n} pairs).

\begin{table*}[h]
\centering\footnotesize\setlength{\tabcolsep}{13.5pt}
\caption{\textbf{Second blind test, offline} (\val{supp.n.s2h}\,/\,\val{supp.n.s2l} pairs), marginal and group-conditional calibration on the same \val{supp.n.cal4} pairs. Loss: recall given up (pp) [one-sided 95\,\% bound]; NI: non-inferior; risk in \%.}
\label{tab:supp:second}
\begin{tabular}{@{}ll cccc cccc@{}}
\toprule
& & \multicolumn{4}{c}{Marginal} & \multicolumn{4}{c}{Group-conditional (\method)}\\
\cmidrule(lr){3-6}\cmidrule(l){7-10}
Overlap & Estimator & Loss [UB] & NI & Speed & Risk & Loss [UB] & NI & Speed & Risk\\
\midrule
${>}\,30$\,\% & \SCP & 2.09 [2.87] & no & 3.45\X & 2.48 & 0.16 [0.31] & yes & 1.78\X & 0.16 \\
 & TurboReg & 1.71 [2.40] & no & 3.20\X & 2.09 & 0.16 [0.31] & yes & 1.83\X & 0.16 \\
 & MAC & 1.63 [2.25] & no & 4.44\X & 1.71 & 0.31 [0.54] & yes & 2.29\X & 0.31 \\
10--30\,\% & \SCP & 0.81 [1.46] & yes & 1.35\X & 0.97 & 0.00 [0.00] & yes & 1.03\X & 0.00 \\
 & TurboReg & 0.81 [1.46] & yes & 1.31\X & 0.97 & 0.00 [0.00] & yes & 1.04\X & 0.00 \\
 & MAC & 0.00 [0.65] & yes & 1.31\X & 0.49 & 0.16 [0.49] & yes & 1.02\X & 0.16 \\
 
\bottomrule
\end{tabular}
\end{table*}

\subsection{Risk per difficulty group and per scene}
\label{sec:supp:groups}

Each group-conditional calibration bounds the risk within its group, hence the risk of any mixture of groups, \cref{tab:supp:groups} reports the realized risk of the final method in each of the \val{ev3.groups.n} groups of \SCP and TurboReg (main paper, Sec.~5.1).
On the fresh blind test no group loses more than one pair.
One group exceeds 1\,\%: \val{ev3.groups.over.where}, \val{ev3.groups.over.lost} of \val{ev3.groups.over.n} pairs (\val{ev3.groups.over.risk}\,\%).

Its calibration pairs come from the 3DMatch validation scenes and its test pairs from the test scenes, and each group's bound holds with probability $1-\delta/G$ over the calibration draw, so one exceedance among \val{ev3.groups.n} groups is not unexpected; none of MAC's \val{supp.mac.groups.n} groups exceeds 1\,\% (\cref{sec:supp:counts}).

Per scene of the fresh blind test (\cref{tab:supp:scenes}), the final method is faster than the full budget in every scene above 30\,\% overlap and loses one pair in one scene at low overlap (TurboReg).

\begin{table*}[h]
\centering\footnotesize\setlength{\tabcolsep}{9pt}
\caption{\textbf{Risk per difficulty group} of the final method on every test set where calibration does not keep the full budget (two-pass order): realized risk (\%) with pairs lost\,/\,pairs in the group. Groups are the terciles, on the fitting pairs, of the correspondences explained after the first stage, from hard to easy; each group is calibrated on its own. Bold: above 1\,\%.}
\label{tab:supp:groups}
\begin{tabular}{@{}l ccc ccc@{}}
\toprule
& \multicolumn{3}{c}{\SCP} & \multicolumn{3}{c}{TurboReg}\\
\cmidrule(lr){2-4}\cmidrule(l){5-7}
Test set & hard & middle & easy & hard & middle & easy\\
\midrule
Fresh blind test & 0.00\,(0/350) & 0.00\,(0/796) & 0.00\,(0/830) & 0.00\,(0/360) & 0.00\,(0/785) & 0.00\,(0/831) \\
Fresh blind test, low overlap & 0.00\,(0/422) & 0.00\,(0/209) & 0.00\,(0/16) & 0.24\,(1/418) & 0.00\,(0/213) & 0.00\,(0/16) \\
\midrule
Held-out scenes & 0.20\,(1/501) & 0.29\,(2/698) & 0.22\,(2/893) & 0.20\,(1/503) & 0.86\,(6/695) & 0.11\,(1/894) \\
Held-out scenes, low overlap & 0.16\,(1/634) & 0.00\,(0/250) & 0.00\,(0/24) & 0.00\,(0/636) & 0.00\,(0/248) & 0.00\,(0/24) \\
KITTI raw & 0.00\,(0/567) & 0.42\,(2/475) & 0.00\,(0/268) & 0.00\,(0/611) & 0.00\,(0/446) & 0.00\,(0/253) \\
3DMatch & 0.21\,(1/467) & 0.74\,(4/542) & 0.16\,(1/614) & 0.63\,(3/476) & 0.93\,(5/538) & 0.16\,(1/609) \\
3DLoMatch & 0.14\,(2/1393) & 0.00\,(0/348) & 0.00\,(0/40) & 0.14\,(2/1398) & 0.29\,(1/344) & 0.00\,(0/39) \\
KITTI & 0.41\,(1/246) & 0.00\,(0/180) & 0.78\,(1/129) & 0.00\,(0/240) & 0.51\,(1/197) & 0.00\,(0/118) \\
3DMatch (FCGF) & 0.69\,(3/432) & 0.00\,(0/720) & 0.00\,(0/471) & \textbf{2.10\,(9/428)} & 0.00\,(0/718) & 0.00\,(0/477) \\
3DLoMatch (FCGF) & 0.13\,(2/1527) & 0.00\,(0/242) & 0.00\,(0/12) & 0.33\,(5/1524) & 0.00\,(0/244) & 0.00\,(0/13) \\
\bottomrule
 
\end{tabular}
\end{table*}

\begin{table*}[h]
\centering\footnotesize\setlength{\tabcolsep}{11pt}
\caption{\textbf{The fresh blind test per scene} (two-pass order, group-conditional calibration). $n$: pairs. Offline speed-up over the full budget of \method without the gate (v2) and of the final method (\method, bold), on all pairs of the scene; realized risk of \method (\%) and share of pairs the gate sends to the full budget (Gated, \%).}
\label{tab:supp:scenes}
\begin{tabular}{@{}lr cccc cccc@{}}
\toprule
& & \multicolumn{4}{c}{\SCP} & \multicolumn{4}{c}{TurboReg}\\
\cmidrule(lr){3-6}\cmidrule(l){7-10}
Scene & $n$ & v2 & \method & Risk & Gated & v2 & \method & Risk & Gated\\
\midrule
\multicolumn{10}{@{}l}{\textit{Overlap above 30\,\%}} \\
7-Scenes fire & 975 & 1.80\X & \textbf{1.83\X} & 0.00 & 22 & 1.60\X & \textbf{2.13\X} & 0.00 & 16 \\
AbS apt2-living & 48 & 3.36\X & \textbf{3.44\X} & 0.00 & 8 & 2.27\X & \textbf{5.64\X} & 0.00 & 10 \\
BundleFusion apt1\_1 & 187 & 1.66\X & \textbf{1.71\X} & 0.00 & 30 & 1.49\X & \textbf{1.93\X} & 0.00 & 22 \\
BundleFusion apt2\_1 & 108 & 1.86\X & \textbf{1.95\X} & 0.00 & 34 & 1.69\X & \textbf{2.23\X} & 0.00 & 24 \\
SUN3D harvard\_c6-hv\_c6\_1 & 77 & 1.04\X & \textbf{1.08\X} & 0.00 & 70 & 1.05\X & \textbf{1.17\X} & 0.00 & 61 \\
SUN3D hotel\_nips2012-nips\_4\_1 & 173 & 1.64\X & \textbf{1.74\X} & 0.00 & 38 & 1.48\X & \textbf{1.84\X} & 0.00 & 28 \\
SUN3D mit\_76\_417-76-417b\_1 & 89 & 2.32\X & \textbf{2.39\X} & 0.00 & 27 & 1.87\X & \textbf{3.17\X} & 0.00 & 20 \\
SUN3D mit\_76\_417-76-417b\_3 & 93 & 2.66\X & \textbf{2.74\X} & 0.00 & 18 & 1.95\X & \textbf{3.24\X} & 0.00 & 15 \\
SUN3D mit\_w20\_athena erika\_3 & 115 & 2.37\X & \textbf{2.39\X} & 0.00 & 21 & 1.74\X & \textbf{2.74\X} & 0.00 & 12 \\
SUN3D mit\_w20\_athena erika\_4 & 111 & 2.38\X & \textbf{2.42\X} & 0.00 & 18 & 1.99\X & \textbf{2.97\X} & 0.00 & 14 \\
\midrule
\multicolumn{10}{@{}l}{\textit{Overlap 10--30\,\%}} \\
7-Scenes fire & 75 & 0.96\X & \textbf{1.00\X} & 0.00 & 63 & 0.98\X & \textbf{1.06\X} & 1.33 & 59 \\
AbS apt2-living & 10 & 1.00\X & \textbf{1.20\X} & 0.00 & 80 & 1.16\X & \textbf{1.18\X} & 0.00 & 70 \\
BundleFusion apt1\_1 & 58 & 0.94\X & \textbf{0.98\X} & 0.00 & 69 & 0.96\X & \textbf{1.01\X} & 0.00 & 66 \\
BundleFusion apt2\_1 & 79 & 1.00\X & \textbf{1.04\X} & 0.00 & 80 & 1.01\X & \textbf{1.11\X} & 0.00 & 67 \\
SUN3D harvard\_c6-hv\_c6\_1 & 75 & 0.95\X & \textbf{0.99\X} & 0.00 & 85 & 0.97\X & \textbf{0.99\X} & 0.00 & 75 \\
SUN3D hotel\_nips2012-nips\_4\_1 & 125 & 1.01\X & \textbf{1.05\X} & 0.00 & 82 & 1.01\X & \textbf{1.07\X} & 0.00 & 71 \\
SUN3D mit\_76\_417-76-417b\_1 & 32 & 1.05\X & \textbf{1.13\X} & 0.00 & 81 & 1.07\X & \textbf{1.16\X} & 0.00 & 69 \\
SUN3D mit\_76\_417-76-417b\_3 & 42 & 0.99\X & \textbf{1.04\X} & 0.00 & 81 & 0.97\X & \textbf{1.05\X} & 0.00 & 69 \\
SUN3D mit\_w20\_athena erika\_3 & 83 & 1.05\X & \textbf{1.08\X} & 0.00 & 67 & 1.06\X & \textbf{1.16\X} & 0.00 & 64 \\
SUN3D mit\_w20\_athena erika\_4 & 68 & 1.06\X & \textbf{1.04\X} & 0.00 & 66 & 1.04\X & \textbf{1.10\X} & 0.00 & 50 \\
\bottomrule
 
\end{tabular}
\end{table*}

\subsection{Calibration size}
\label{sec:supp:calsize}

We calibrate on random subsets of the calibration pool (20 per size) and evaluate on the development benchmarks (\cref{tab:supp:calsize,tab:supp:calsum}).
Group-conditional calibration needs at least 339 pairs per group even with no loss (main paper, Sec.~3.3). Most subsets allow early stops from \val{supp.cal.group.nmin.min}--\val{supp.cal.group.nmin.max} pairs on, and no subset exceeds 1\,\% risk.

Marginal calibration allows early stops from 300 pairs on and is faster, but exceeds 1\,\% on some subsets, up to \val{cal.tr.kitti_test.marginal.worst}\,\% for TurboReg on KITTI.

\begin{table}[t]
\centering\footnotesize\setlength{\tabcolsep}{15pt}
\caption{\textbf{Calibration size on 3DMatch}: median offline speed-up, largest test risk (\%) over the 20 subsets, and share of subsets above 1\,\% risk (--: none).}
\label{tab:supp:calsize}
\begin{fitbox}
\begin{tabular}{@{}r cc ccc cc ccc@{}}
\toprule
& \multicolumn{5}{c}{\SCP} & \multicolumn{5}{c}{TurboReg}\\
\cmidrule(lr){2-6}\cmidrule(l){7-11}
& \multicolumn{2}{c}{Group} & \multicolumn{3}{c}{Marginal} & \multicolumn{2}{c}{Group} & \multicolumn{3}{c}{Marginal}\\
$n$ & Speed & Max & Speed & Max & ${>}1\%$ & Speed & Max & Speed & Max & ${>}1\%$\\
\midrule
300 & 1.00 & 0.00 & 1.48 & 0.62 & -- & 1.00 & 0.00 & 1.56 & 0.68 & -- \\
600 & 1.00 & 0.00 & 1.73 & 0.68 & -- & 1.00 & 0.00 & 1.81 & 0.68 & -- \\
900 & 1.00 & 0.06 & 1.86 & 1.11 & 5\,\% & 1.00 & 0.06 & 1.92 & 1.05 & 5\,\% \\
1{,}200 & 1.26 & 0.25 & 1.95 & 1.11 & 5\,\% & 1.06 & 0.37 & 2.01 & 1.05 & 5\,\% \\
1{,}800 & 1.26 & 0.12 & 1.95 & 0.68 & -- & 1.08 & 0.37 & 2.08 & 1.05 & 10\,\% \\
2{,}400 & 1.31 & 0.12 & 1.95 & 0.68 & -- & 1.10 & 0.37 & 2.08 & 0.68 & -- \\
3{,}000 & 1.55 & 0.12 & 2.04 & 0.62 & -- & 1.45 & 0.18 & 2.08 & 0.68 & -- \\
 
\bottomrule
\end{tabular}
\end{fitbox}
\end{table}

\begin{table}[t]
\centering\footnotesize\setlength{\tabcolsep}{24pt}
\caption{\textbf{Calibration size, summary.} Min.\ $n$: smallest subset size at which most subsets allow early stops; ${>}1$\,\%: share (\%) of the calibrations (all sizes) whose test risk exceeds 1\,\%; max: largest test risk (\%).}
\label{tab:supp:calsum}
\begin{fitbox}
\begin{tabular}{@{}lcccccc@{}}
\toprule
& \multicolumn{3}{c}{Group-conditional} & \multicolumn{3}{c}{Marginal}\\
\cmidrule(lr){2-4}\cmidrule(l){5-7}
Estimator, test set & min.\ $n$ & ${>}1$\,\% & max & min.\ $n$ & ${>}1$\,\% & max\\
\midrule
SC$^2$-PCR, 3DMatch & 1,200 & 0 & 0.25 & 300 & 1 & 1.11 \\
SC$^2$-PCR, 3DLoMatch & 1,200 & 0 & 0.06 & 300 & 0 & 0.11 \\
TurboReg, 3DMatch & 1,200 & 0 & 0.37 & 300 & 3 & 1.05 \\
TurboReg, 3DLoMatch & 1,200 & 0 & 0.06 & 300 & 0 & 0.17 \\
SC$^2$-PCR, KITTI & 1,200 & 0 & 0.18 & 300 & 0 & 0.54 \\
TurboReg, KITTI & 900 & 0 & 0.54 & 300 & 51 & 2.88 \\
 
\bottomrule
\end{tabular}
\end{fitbox}
\end{table}

\vspace{0.2cm}
\subsection{One guarantee for all conditions}
\label{sec:supp:e1}

Each of the 30 calibrated policies holds its bound with probability $1-\delta$ on its own.
Re-calibrating all of them at level $\delta/30$ (addendum~E1) makes them hold simultaneously.

KITTI's calibration sets are then too small, so its policies keep the full budget; indoors, the offline speed-up on the fresh pairs above 30\,\% overlap drops from \val{supp.e1.sc.th.speed.pub}, \val{supp.e1.tr.th.speed.pub} and \val{supp.e1.mc.th.speed.pub}\X to \val{supp.e1.sc.th.speed}, \val{supp.e1.tr.th.speed} and \val{supp.e1.mc.th.speed}\X, and over all \val{supp.e1.n} conditions the risk stays at most \val{supp.e1.risk.max}\,\%, with non-inferior recall throughout.

\subsection{Worst-case variant}
\label{sec:supp:worst}

Protocol~v2 pre-registered a worst-case variant of the method of that protocol (without the gate): a ladder is a candidate only if running all its stages costs at most $(1+\rho)$ times the full budget on 95\,\% of the fitting pairs (\cref{tab:supp:worst}).
With $\rho=0.25$, the outdoor ladder changes and removes the slowdown on the KITTI raw drives at a smaller speed-up on KITTI odometry, while the indoor selection is unchanged. With $\rho=0.10$ the indoor speed-ups shrink or vanish.
Every variant stays within the risk level on every test set.

\begin{table*}[h]
\centering\footnotesize\setlength{\tabcolsep}{3.2pt}
\caption{\textbf{Worst-case variant} (pre-registered in protocol~v2; method of protocol~v2, two-pass order, group-conditional): selected ladders (indoor\,/\,outdoor), offline speed-up and, in parentheses, risk (\%) on every FPFH test set of that protocol. $\rho$: bound on the whole-ladder cost relative to the full budget on 95\,\% of the fitting pairs (none: no bound). Ladders list their budgets; x4: 250-1000-4000; full: the full budget.}
\label{tab:supp:worst}
\begin{tabular}{@{}llcllllll@{}}
\toprule
& & & \multicolumn{3}{c}{Earlier held-out tests} & \multicolumn{3}{c}{Development benchmarks}\\
\cmidrule(lr){4-6}\cmidrule(l){7-9}
Estimator & $\rho$ & Ladders & Held-out & Held-out, low & KITTI raw & 3DMatch & 3DLoMatch & KITTI\\
\midrule
SC$^2$-PCR & none & 500-4000 / 250-2000-4000 & 1.67\X\,(0.10) & 0.98\X\,(0.00) & 0.95\X\,(0.08) & 1.55\X\,(0.12) & 0.97\X\,(0.06) & 1.15\X\,(0.18) \\
 & 0.25 & 500-4000 / x4 & 1.67\X\,(0.10) & 0.98\X\,(0.00) & 1.00\X\,(0.15) & 1.55\X\,(0.12) & 0.97\X\,(0.06) & 1.05\X\,(0.00) \\
 & 0.10 & 250-4000 / 250-500-4000 & 1.41\X\,(0.05) & 0.99\X\,(0.00) & 0.99\X\,(0.23) & 1.34\X\,(0.12) & 0.98\X\,(0.00) & 1.00\X\,(0.36) \\
\midrule
TurboReg & none & 500-4000 / 250-2000-4000 & 1.57\X\,(0.05) & 0.98\X\,(0.00) & 0.95\X\,(0.31) & 1.45\X\,(0.18) & 0.97\X\,(0.06) & 1.14\X\,(0.36) \\
 & 0.25 & 500-4000 / x4 & 1.57\X\,(0.05) & 0.98\X\,(0.00) & 1.01\X\,(0.08) & 1.45\X\,(0.18) & 0.97\X\,(0.06) & 1.09\X\,(0.72) \\
 & 0.10 & full / 500-4000 & 1.00\X\,(0.00) & 1.00\X\,(0.00) & 1.05\X\,(0.00) & 1.00\X\,(0.00) & 1.00\X\,(0.00) & 1.07\X\,(0.00) \\
 
\bottomrule
\end{tabular}
\end{table*}

\section{Runtime}
\label{sec:supp:runtime}

\subsection{Components}

Timed on 100 development pairs in the live setting (one process, multi-threaded BLAS), the two-pass order takes \val{gate.order.ms}\,ms per pair (\val{abl.torder.micro}\,ms on one core), the gate's signals \val{gate.signals.ms}\,ms, and one prediction of the gate's classifier \val{gate.pred.hgb.ms}\,ms (logistic regression: \val{gate.pred.logit.ms}\,ms).

As the signals also return the order, the gate adds about 3\,ms per pair in our order but about 15\,ms in the Lowe-ratio order.
The controller's predictions take about 1\,ms per pair.

A full run takes \val{sc.th.live.fullms}, \val{tr.th.live.fullms} and \val{mc.th.live.fullms}\,ms per fresh pair above 30\,\% overlap for \SCP, TurboReg and MAC.

\newpage
\subsection{The gate's live overhead}
\label{sec:supp:gate}

Live, the gate costs \val{v3.gate.live.overhead.min}--\val{v3.gate.live.overhead.max}\,ms per fresh pair rather than the 3\,ms above (main paper, Sec.~6).

Addendum~E2 traced this to the classifier's OpenMP threads, which keep spinning after a prediction and compete with the estimator's BLAS threads, the blind results include this cost.

Re-timed on the same fresh pairs with passive waiting (\texttt{OMP\_WAIT\_POLICY=PASSIVE}, addendum~F), \SCP above 30\,\% overlap is \val{supp.f.sc.gate.passive}\,ms per pair slower than without the gate instead of \val{supp.f.sc.gate.published}\,ms, and every live speed-up stays within its interval (\SCP, TurboReg, MAC: \val{supp.f.sc.speed}, \val{supp.f.tr.speed} and \val{supp.f.mc.speed}\X).

\subsection{An official implementation}
\label{sec:supp:official}

To check that the speed-ups do not depend on our re-implementations, we timed the authors' \SCP code~\cite{chen2022sc2pcr} (official release, commit \texttt{19961ea}; \texttt{Matcher.SC2\_PCR} with the official 3DMatch settings, PyTorch on the CPU) on the \val{supp.off.n} fresh pairs above 30\,\% overlap of the published live run, with the same correspondences and in rotating order with our implementation (addendum~H4; \cref{tab:supp:official}).

The official code is slightly slower than ours on our CPU (full budget: 693 against 643\,ms per pair); it registers \val{supp.off.only} pairs that ours misses and misses \val{supp.ours.only} that ours registers.

Wrapped unchanged by \method, with the published controller, thresholds and gate (not recalibrated for it), it runs 1.85\X faster and loses none of the official full budget's registrations on these pairs: \val{supp.off.gated} pairs were gated, \val{supp.off.stop1} stopped after the first stage and \val{supp.off.cont} continued.

No calibration covers this transfer, since the controller was calibrated on our implementation; it shows that the speed-up is not an artefact of a slow re-implementation.

\begin{table}[h]
\centering\footnotesize\setlength{\tabcolsep}{30pt}
\caption{\textbf{Official \SCP code}, live on \val{supp.off.n} fresh pairs above 30\,\% overlap. Speed-up over the full budget of the same code [scene-stratified 95\,\% interval]; Lost: pairs that full budget registers and the job does not. First 500: a fixed budget of 500 in our order, the first stage of \method's ladder.}
\label{tab:supp:official}
\begin{fitbox}
\begin{tabular}{@{}l cccc@{}}
\toprule
Job & ms & RR (\%) & Speed-up & Lost\\
\midrule
Official, full budget & 693 & 92.7 & -- & -- \\
Official, first 500 (our order) & 36 & 80.7 & 19.29\X\ [18.67, 19.90] & 37 \\
\method wrapping the official code & 375 & 92.7 & 1.85\X\ [1.67, 2.06] & 0 \\
Ours, full budget & 643 & 91.0 & -- & -- \\
\method (ours, as published) & 374 & 91.0 & 1.72\X\ [1.58, 1.89] & 0 \\
 
\bottomrule
\end{tabular}
\end{fitbox}
\end{table}

\subsection{GPU}
\label{sec:supp:gpu}

Addendum~C and its amendment timed PyTorch ports of the three estimators, the two-pass order, the gate's signals and the controller on an NVIDIA \val{gpu.device}

On the same 300 pairs per test set as on the CPU (\cref{tab:supp:gpu}).
MAC's maximal-clique search runs on the host CPU, as in the authors' code.

\newpage
The GPU stopping decisions equal the CPU's offline decisions on \val{gpu.agree.mean}\,\% of the pairs on average (at least \val{gpu.agree.min}\,\% per test set), and the full budget registers the same pairs on the GPU as on the CPU for at least \val{gpu.fullagree.min}\,\% of the pairs of every test set.

The final method is faster than \method without the gate in \val{gpu.gate.faster} of the \val{gpu.conds.n} conditions (main paper, Sec.~5.4).

The ports are not tuned for speed (one pair at a time, with host synchronisations); each speed-up compares a configuration with the full budget of the same code on the same pairs.

\begin{table}[h]
\centering
\footnotesize
\setlength{\tabcolsep}{11.5pt}
\caption{\textbf{Live timing on a GPU} (\val{gpu.device}; 300 pairs per test set; two-pass order, group-conditional calibration). Full: mean time of the full budget (ms); v2: speed-up of \method without the gate; \method: speed-up of the final method.}
\label{tab:supp:gpu}
\begin{tabular}{@{}l ccc ccc ccc@{}}
\toprule
& \multicolumn{3}{c}{\SCP} & \multicolumn{3}{c}{TurboReg} & \multicolumn{3}{c}{MAC}\\
\cmidrule(lr){2-4}\cmidrule(lr){5-7}\cmidrule(l){8-10}
Test set & Full & v2 & \method & Full & v2 & \method & Full & v2 & \method\\
\midrule
Fresh blind test & 550 & 1.74\X & \textbf{1.78\X} & 618 & 1.51\X & \textbf{1.98\X} & 2,064 & 3.45\X & \textbf{3.44\X} \\
Fresh blind test, low overlap & 591 & 0.97\X & \textbf{1.00\X} & 662 & 0.95\X & \textbf{1.02\X} & 1,170 & 1.01\X & \textbf{1.00\X} \\
\midrule
Held-out scenes & 589 & 1.57\X & \textbf{1.73\X} & 661 & 1.42\X & \textbf{1.78\X} & 1,848 & 2.17\X & \textbf{3.04\X} \\
Held-out scenes, low overlap & 528 & 0.93\X & \textbf{0.98\X} & 595 & 0.93\X & \textbf{0.98\X} & 975 & 0.95\X & \textbf{0.99\X} \\
KITTI raw & 741 & 0.93\X & \textbf{1.07\X} & 803 & 0.91\X & \textbf{1.01\X} & 926 & 1.10\X & \textbf{1.08\X} \\
\midrule
3DMatch & 621 & 1.60\X & \textbf{1.66\X} & 699 & 1.37\X & \textbf{1.68\X} & 1,523 & 1.86\X & \textbf{2.43\X} \\
3DLoMatch & 555 & 0.97\X & \textbf{1.01\X} & 630 & 0.94\X & \textbf{1.01\X} & 988 & 0.97\X & \textbf{1.02\X} \\
KITTI & 742 & 1.08\X & \textbf{1.21\X} & 802 & 1.08\X & \textbf{1.11\X} & 841 & 1.24\X & \textbf{1.30\X} \\
3DMatch (FCGF) & 654 & 1.03\X & \textbf{1.01\X} & 738 & 0.99\X & \textbf{1.04\X} & 2,508 & 1.05\X & \textbf{1.04\X} \\
3DLoMatch (FCGF) & 592 & 1.04\X & \textbf{1.02\X} & 667 & 1.00\X & \textbf{1.02\X} & 1,788 & 1.07\X & \textbf{1.03\X} \\
 
\bottomrule
\end{tabular}
\end{table}

\section{Further results}
\label{sec:supp:results}

\paragraph{Pose accuracy.}
On the fresh pairs above 30\,\% overlap that both register, the median rotation\,/\,translation errors of the full budget and of \method are \val{supp.pose.sc.full.re}\textdegree\,/\,\val{supp.pose.sc.full.te}\,cm and \val{supp.pose.sc.cab.re}\textdegree\,/\,\val{supp.pose.sc.cab.te}\,cm for \SCP, \val{supp.pose.tr.full.re}\textdegree\,/\,\val{supp.pose.tr.full.te}\,cm and \val{supp.pose.tr.cab.re}\textdegree\,/\,\val{supp.pose.tr.cab.te}\,cm for TurboReg, and \val{supp.pose.mc.full.re}\textdegree\,/\,\val{supp.pose.mc.full.te}\,cm and \val{supp.pose.mc.cab.re}\textdegree\,/\,\val{supp.pose.mc.cab.te}\,cm for MAC.

\paragraph{Binomial bounds.}
The exact one-sided 95\,\% (Clopper--Pearson) bounds on the risk in main Tab.~3 are at most \val{supp.cp.max}\,\% (MAC, second blind test, 10--30\,\% overlap, one lost pair among \val{supp.n.s2l}).

\paragraph{Headroom.}
\Cref{tab:supp:headroom} compares \method with two oracles on its own ladder (main paper, Sec.~5.3).
Above 30\,\% overlap, \method reaches \val{supp.hr.th.frac.min}--\val{supp.hr.th.frac.max}\,\% of the speed-up of the oracle that stops each pair at its first successful stage.
At low overlap that oracle gains little, because pairs no stage registers dominate the time; stopping them after the first stage, which costs no risk, is the remaining lever.

\begin{table}[h]
\centering\footnotesize\setlength{\tabcolsep}{21.4pt}
\caption{\textbf{Headroom} on the fresh blind test: offline speed-up over the full budget on the final method's ladder. Oracle: each pair stops at its first successful stage, pairs no stage registers run the whole ladder; give-up oracle: these stop after the first stage. Unsolved: share of pairs no stage registers.}
\label{tab:supp:headroom}
\begin{fitbox}
\begin{tabular}{@{}llccccc@{}}
\toprule
Overlap & Estimator & Ladder & \method & Oracle & Give-up & Unsolved\\
\midrule
${>}\,30$\,\% & \SCP & 500--4000 & 1.90\X & 3.59\X & 4.89\X & 6\,\% \\
 & TurboReg & 500--4000 & 2.19\X & 3.40\X & 4.66\X & 7\,\% \\
 & MAC & 500--2000--4000 & 2.66\X & 6.12\X & 12.97\X & 7\,\% \\
\midrule
10--30\,\% & \SCP & 500--4000 & 1.04\X & 1.31\X & 3.44\X & 46\,\% \\
 & TurboReg & 500--4000 & 1.08\X & 1.28\X & 3.41\X & 47\,\% \\
 & MAC & 500--2000--4000 & 1.06\X & 1.35\X & 5.97\X & 45\,\% \\
 
\bottomrule
\end{tabular}
\end{fitbox}
\end{table}

\paragraph{Equal time on 3DLoMatch.}
\label{sec:supp:eqlo}
\Cref{tab:supp:eqlo} completes main Tab.~2 on 3DLoMatch, where the cheaper variants lose registrations that the full budget makes (main paper, Sec.~5.2).
Recall is measured on every second pair (\val{eq.n.lo} pairs; FastMAC-style second order on every fourth, fewer seeds or cliques and MAC's Top-$K$ on every eighth), and time offline.

\begin{table}[h]
\centering
\scriptsize
\setlength{\tabcolsep}{17pt}
\caption{\textbf{Equal time on 3DLoMatch.} Time: offline time relative to the full budget on the same pairs (sampling signal included). $\Delta$: recall minus that of the full budget on the same pairs (pp; full budget on all \val{eq.n.lo} pairs: \val{eq.sc.lo.fullrr}\,\% for \SCP, \val{eq.tr.lo.fullrr}\,\% for TurboReg, \val{eq.mc.lo.fullrr}\,\% for MAC). Risk: share of all pairs that the full budget registers and the variant does not (\%; \method is calibrated to 1\,\%). (a)/(b): seed ratio 0.025/0.01 (\SCP), $K_1=500/250$ (TurboReg), Top-$K$ with $K=200/100$ (MAC, addendum~D). FastMAC-style sampling follows~\cite{zhang2024fastmac}.}
\label{tab:supp:eqlo}

\begin{tabular}{@{}lccccccccc@{}}
\toprule
& \multicolumn{3}{c}{\SCP} & \multicolumn{3}{c}{TurboReg} & \multicolumn{3}{c}{MAC}\\
\cmidrule(lr){2-4}\cmidrule(lr){5-7}\cmidrule(l){8-10}
Variant & time & $\Delta$ & risk & time & $\Delta$ & risk & time & $\Delta$ & risk\\
\midrule
\method (ours) & 1.00 & +0.0 & 0.0 & 0.99 & \ensuremath{-}0.1 & 0.2 & 0.95 & +0.0 & 0.0 \\
\midrule
\multicolumn{10}{@{}l}{\textit{Uniform sampling}} \\
\quad $N{=}250$ & 0.02 & \ensuremath{-}24.6 & 24.9 & 0.00 & \ensuremath{-}25.5 & 26.2 & 0.01 & \ensuremath{-}25.8 & 26.0 \\
\quad $N{=}500$ & 0.06 & \ensuremath{-}14.8 & 16.3 & 0.01 & \ensuremath{-}15.0 & 16.4 & 0.01 & \ensuremath{-}16.7 & 18.0 \\
\quad $N{=}1{,}000$ & 0.16 & \ensuremath{-}7.2 & 8.5 & 0.10 & \ensuremath{-}8.8 & 10.2 & 0.06 & \ensuremath{-}7.2 & 8.8 \\
\quad $N{=}2{,}000$ & 0.37 & \ensuremath{-}3.7 & 4.8 & 0.35 & \ensuremath{-}3.4 & 5.3 & 0.32 & \ensuremath{-}3.0 & 4.8 \\
\multicolumn{10}{@{}l}{\textit{FastMAC-style, 1st-order graph}} \\
\quad $N{=}250$ & 0.40 & \ensuremath{-}12.7 & 13.7 & 0.23 & \ensuremath{-}12.0 & 13.4 & 0.12 & \ensuremath{-}11.0 & 12.9 \\
\quad $N{=}500$ & 0.44 & \ensuremath{-}8.8 & 10.0 & 0.26 & \ensuremath{-}8.0 & 9.8 & 0.13 & \ensuremath{-}7.2 & 9.3 \\
\quad $N{=}1{,}000$ & 0.53 & \ensuremath{-}5.9 & 7.6 & 0.36 & \ensuremath{-}6.5 & 8.1 & 0.19 & \ensuremath{-}4.9 & 7.0 \\
\quad $N{=}2{,}000$ & 0.75 & \ensuremath{-}2.6 & 4.5 & 0.58 & \ensuremath{-}2.2 & 3.9 & 0.45 & \ensuremath{-}1.3 & 3.6 \\
\multicolumn{10}{@{}l}{\textit{FastMAC-style, 2nd-order graph}} \\
\quad $N{=}250$ & 1.03 & \ensuremath{-}7.2 & 9.2 & 0.62 & \ensuremath{-}7.8 & 9.4 & 0.44 & \ensuremath{-}6.1 & 8.7 \\
\quad $N{=}500$ & 1.06 & \ensuremath{-}3.8 & 6.1 & 0.65 & \ensuremath{-}3.8 & 6.3 & 0.46 & \ensuremath{-}3.1 & 5.2 \\
\quad $N{=}1{,}000$ & 1.15 & \ensuremath{-}4.3 & 5.6 & 0.75 & \ensuremath{-}3.8 & 4.9 & 0.52 & \ensuremath{-}0.9 & 3.1 \\
\quad $N{=}2{,}000$ & 1.36 & \ensuremath{-}1.1 & 2.7 & 0.96 & \ensuremath{-}2.2 & 3.1 & 0.79 & +0.0 & 1.8 \\
\multicolumn{10}{@{}l}{\textit{Fixed budget, ratio order}} \\
\quad $N{=}250$ & 0.02 & \ensuremath{-}23.5 & 24.1 & 0.00 & \ensuremath{-}24.0 & 24.6 & 0.01 & \ensuremath{-}23.9 & 24.6 \\
\quad $N{=}500$ & 0.06 & \ensuremath{-}18.6 & 19.2 & 0.02 & \ensuremath{-}18.2 & 19.3 & 0.01 & \ensuremath{-}17.8 & 18.4 \\
\quad $N{=}1{,}000$ & 0.15 & \ensuremath{-}11.8 & 13.1 & 0.11 & \ensuremath{-}12.0 & 13.1 & 0.05 & \ensuremath{-}9.5 & 10.5 \\
\quad $N{=}2{,}000$ & 0.38 & \ensuremath{-}5.5 & 6.7 & 0.37 & \ensuremath{-}5.7 & 6.4 & 0.26 & \ensuremath{-}5.1 & 5.9 \\
\multicolumn{10}{@{}l}{\textit{Fixed budget, two-pass order}} \\
\quad $N{=}250$ & 0.03 & \ensuremath{-}16.4 & 16.9 & 0.04 & \ensuremath{-}16.4 & 16.9 & 0.02 & \ensuremath{-}14.6 & 15.3 \\
\quad $N{=}500$ & 0.07 & \ensuremath{-}13.0 & 13.9 & 0.08 & \ensuremath{-}13.2 & 13.9 & 0.03 & \ensuremath{-}12.0 & 12.8 \\
\quad $N{=}1{,}000$ & 0.15 & \ensuremath{-}9.3 & 10.5 & 0.17 & \ensuremath{-}10.0 & 10.7 & 0.08 & \ensuremath{-}8.2 & 9.5 \\
\quad $N{=}2{,}000$ & 0.38 & \ensuremath{-}5.2 & 6.2 & 0.39 & \ensuremath{-}5.5 & 5.9 & 0.29 & \ensuremath{-}4.8 & 5.4 \\
\multicolumn{10}{@{}l}{\textit{Fewer seeds (\SCP) / cliques (TurboReg, MAC)}} \\
\quad (a) & 0.84 & \ensuremath{-}3.6 & 4.0 & 0.69 & \ensuremath{-}1.3 & 2.7 & 0.61 & \ensuremath{-}1.3 & 1.3 \\
\quad (b) & 0.81 & \ensuremath{-}7.2 & 8.1 & 0.65 & \ensuremath{-}1.3 & 3.1 & 0.59 & \ensuremath{-}0.9 & 1.8 \\
 
\bottomrule
\end{tabular}%

\end{table}

\section{Exploration that did not help}
\label{sec:supp:exploration}

After protocol~v2, an exploration on fitting, calibration and development data only (no blind pair was loaded) produced the two changes of the final method. The classifier chosen on the fitting pairs and the hardness gate.
We report the directions that did not lead to a change, so that the final method is not read as the best of many tested on the same data.

\paragraph{Predicting the budget directly.}
Labelling each pair by its smallest successful budget, the labels are bimodal: on 3DMatch, \SCP registers \val{supp.bp.sc.m.at250}\,\% of the pairs at $N=250$, \val{supp.bp.sc.m.mid}\,\% need 500--4{,}000 and \val{supp.bp.sc.m.fail}\,\% fail at every budget (3DLoMatch: \val{supp.bp.sc.lo.at250}, \val{supp.bp.sc.lo.mid} and \val{supp.bp.sc.lo.fail}\,\%).

A perfect one-shot choice of the budget would be \val{supp.bp.sc.m.oneshot}\X faster than the full budget on 3DMatch but only \val{supp.bp.sc.lo.oneshot}\X on 3DLoMatch. At low overlap only skipping the pairs that no budget registers helps (\val{supp.bp.sc.lo.skip}\X).

From the gate's signals, a classifier separates the pairs registered at $N=250$ (AUC \val{supp.bp.sc.m.auc250} on 3DMatch, \val{supp.bp.sc.lo.auc250} on 3DLoMatch) but not the intermediate budgets, and choosing the first budget this way, verified with the ground truth, would give at most \val{supp.bp.sc.m.ptv}\X and \val{supp.bp.sc.lo.ptv}\X. Without a verified stop, a one-shot budget has no guarantee relative to the full budget, and with one it reduces to choosing the first stage of the ladder, which the gate and the controller already do.

\paragraph{Controller signals.}
A factorial study on the development benchmarks (protocol~v2 data) crossed four signal sets (the base signals; plus a geometric verification of each stage's pose; plus the uncertainty of the correspondence geometry; both) with three classifiers, the gate on and off, and two estimators: 48 configurations through the full choose-then-calibrate pipeline, with a selection rule fixed in advance (lowest out-of-fold cost on the fitting pairs, one-standard-error ties, simplest wins). The selected configurations were not better on the development benchmarks: 1.68\X and 0.98\X on 3DMatch and 3DLoMatch for \SCP, against 1.71\X and 1.03\X with the base signals, and 1.69\X and 0.87\X for TurboReg, against 1.77\X and 1.04\X.

The differences in fitting cost between the leading configurations were about one standard error, so 1{,}000 fitting pairs cannot rank them; no extra signal was adopted.

\paragraph{A larger protocol.}
Protocol~v4 would have enlarged the fitting and calibration sets and widened the candidates; it was not executed, and the evaluation of the final method was strengthened instead (addenda A--H).

\FloatBarrier

\end{document}